\documentclass[10pt,letterpaper]{article}
\usepackage[T1]{fontenc}
\usepackage{newtxtext,amsmath,amsthm,newtxmath,booktabs,graphicx,microtype,fancyhdr,xcolor}
\usepackage[letterpaper,left=1in,right=1in,top=.96in,bottom=.95in,headheight=14pt]{geometry}
\usepackage[numbers,sort&compress]{natbib}
\definecolor{ink}{HTML}{162F4A}
\definecolor{sea}{HTML}{006B67}
\definecolor{rust}{HTML}{A9421C}
\definecolor{figblue}{HTML}{1B6FB5}
\definecolor{figorange}{HTML}{D9743F}
\definecolor{panel}{HTML}{EDF2F7}
\newcounter{algo}
\newcommand{\figfont}{\fontfamily{phv}\fontsize{8.6}{10}\selectfont}
\usepackage[colorlinks=true,urlcolor=sea,linkcolor=ink,citecolor=sea,
  bookmarksnumbered=true,bookmarksopen=true,bookmarksopenlevel=1,
  pdftitle={Auditing world models with limited controller access},
  pdfauthor={Ayush Bhardwaj and Aditya V. Iyer}]{hyperref}
\usepackage[hypcap=false,font=small,labelfont=bf]{caption}
\newtheorem{theorem}{Theorem}
\newtheorem{lemma}{Lemma}
\newtheorem{corollary}{Corollary}
\newtheorem{proposition}{Proposition}
\newcommand{\E}{\mathbb E}\newcommand{\R}{\mathbb R}
\newcommand{\ind}{\mathbf 1}
\newcommand{\Var}{\operatorname{Var}}\newcommand{\Cov}{\operatorname{Cov}}
\newcommand{\TV}{\operatorname{TV}}
\newcommand{\KL}{\operatorname{KL}}\newcommand{\ex}{\operatorname{e}}

\newcommand{\supp}{\operatorname{supp}}

\newcommand{\norm}[1]{\lVert#1\rVert}

\newcommand{\heading}[1]{\par\smallskip\noindent\textbf{#1}\enspace}
\newcommand{\fig}[3]{\par\medskip\noindent\begin{minipage}{\linewidth}
\centering#1
\captionof{figure}{#2}\label{#3}
\end{minipage}\par\medskip}
\newcommand{\pa}{\clearpage}

\usepackage[shortlabels]{enumitem}
\usepackage{titlesec}
\usepackage{needspace}
\usepackage{array}
\usepackage{mathtools}
\usepackage{bm}
\usepackage{tikz}
\usepackage{xurl}
\titleformat{\section}{\large\bfseries\color{ink}}{\thesection}{0.65em}{}
\titleformat{\subsection}{\normalsize\bfseries\color{ink}}{\thesubsection}{0.55em}{}
\titlespacing*{\section}{0pt}{8pt plus 1pt}{4pt}
\titlespacing*{\subsection}{0pt}{5pt plus 1pt}{2pt}

\newcommand{\Un}{\mathrm{Unif}}

\newcommand{\Bin}{\mathrm{Bin}}

\newcommand{\base}{\varnothing}

\renewcommand{\arraystretch}{1.05}
\setlist{itemsep=0pt,topsep=2pt,leftmargin=1.5em}
\newcommand{\startmain}{\thispagestyle{plain}
\fontsize{10.4}{12.6}\selectfont
\captionsetup{font=normalsize}
\setlength{\parskip}{3pt}
\renewcommand{\arraystretch}{1.12}
\setlength{\abovedisplayskip}{6pt plus 1pt minus 2pt}
\setlength{\belowdisplayskip}{6pt plus 1pt minus 2pt}
\setlength{\abovedisplayshortskip}{3pt}
\setlength{\belowdisplayshortskip}{4pt}
\setlength{\abovecaptionskip}{4pt}
\setlength{\belowcaptionskip}{2pt}
\titleformat{\subsection}{\large\bfseries\color{ink}}{\thesubsection}{0.55em}{}
\titlespacing*{\subsection}{0pt}{8pt plus 1pt}{4pt}
}
\newcommand{\restorebody}{\pa\normalsize
\captionsetup{font=small}
\titleformat{\subsection}{\normalsize\bfseries\color{ink}}{\thesubsection}{0.55em}{}
\setlength{\parskip}{1.65pt}
\renewcommand{\arraystretch}{1.05}
\setlength{\abovedisplayskip}{5pt plus 2pt minus 2pt}
\setlength{\belowdisplayskip}{5pt plus 2pt minus 2pt}
\setlength{\abovedisplayshortskip}{3pt}
\setlength{\belowdisplayshortskip}{3pt}
\setlength{\abovecaptionskip}{10pt}
\setlength{\belowcaptionskip}{0pt}
\titlespacing*{\subsection}{0pt}{5pt plus 1pt}{2pt}
}
\newcommand{\topic}[1]{\textcolor{sea}{\textbf{#1}}}

\newcommand{\frontabstract}[1]{\par\smallskip\begin{center}\begin{minipage}{.932\linewidth}
\noindent\textbf{Abstract.} #1\end{minipage}\end{center}\vspace{-2pt}}
\newcounter{guideindex}
\newcommand{\appstart}{%
  \pa\appendix
  \lfoot{\small\csname appnav\arabic{section}\endcsname}%
  \rfoot{\small\hyperref[nav:guide]{Appendix guide}}%
  \setcounter{equation}{0}\renewcommand{\theequation}{\thesection.\arabic{equation}}%
  \numberwithin{equation}{section}}
\makeatletter
\AddToHook{env/tabular/begin}{\let\input\@@input}
\makeatother

\newcommand{\runP}{P^\pi}

\newcommand{\eps}{\varepsilon}
\ifdefined\pdfglyphtounicode
  \InputIfFileExists{glyphtounicode-cmr.tex}{}{}
  \pdfglyphtounicode{summationtext.1}{2211}
  \pdfglyphtounicode{producttext.1}{220F}
  \pdfglyphtounicode{productdisplay.1}{220F}
  \pdfglyphtounicode{ddotacc}{0308}
  \pdfglyphtounicode{barex}{23D0}
  \pdfglyphtounicode{bardblex}{2016}
  \pdfglyphtounicode{parenlefttpA}{239B}
  \pdfglyphtounicode{parenleftexA}{239C}
  \pdfglyphtounicode{parenleftbtA}{239D}
  \pdfglyphtounicode{parenrighttpA}{239E}
  \pdfglyphtounicode{parenrightexA}{239F}
  \pdfglyphtounicode{parenrightbtA}{23A0}
\fi
\begin{document}
\pdfbookmark[0]{Main paper}{mainpaper}
\phantomsection\label{nav:main}
\startmain
\begin{center}
{\color{ink}\rule{\linewidth}{1.1pt}}\par\vspace{3pt}
{\LARGE\bfseries Auditing world models with limited controller access\par}
\vspace{2pt}
{\large\bfseries Ayush Bhardwaj\textsuperscript{1}\hspace{2.2em}Aditya V. Iyer\textsuperscript{1,2}\par}
{\normalsize \textsuperscript{1}ALLOS AI LIMITED\qquad\textsuperscript{2}Clarendon Laboratory, Department of Physics, University of Oxford, UK\par}
{\normalsize Code, data and Lean proofs\enspace\href{https://github.com/ay-bh/world-model-audit}{\texttt{github.com/ay-bh/world-model-audit}}\par}
{\color{ink}\rule{\linewidth}{.5pt}}
\end{center}
\vspace{-3pt}
\frontabstract{A world model can accurately predict how often a robot succeeds while recommending actions that substantially reduce its achievable performance. In a selected CartPole experiment, a learned model predicts average success within 0.05 percentage points of the reference estimate, yet its final recommendation sacrifices 11.23 percentage points relative to the best decision using the recorded history. Can such failures be established from historical trajectories alone?
\par\smallskip\noindent
We study this question when an evaluator observes the robot's actions and outcomes but has limited access to the controller that selected those actions. With one trajectory per continuously distributed starting condition and unrestricted dynamics and feedback, we prove that no uniformly valid statistical test can reliably establish positive loss from the model's final recommendation using ordinary logs alone. We also characterize precisely how much discrepancy between real and simulated trajectories can remain hidden.
\par\smallskip\noindent
We then quantify the value of additional controller access. For a specified class of positive, homogeneous finite-tree systems with a known world model, the optimal shortfall of a lower confidence bound scales as $n^{-1/2}+k^{-1}$ when the error exceeds what ordinary logs alone can establish. Here $n$ is the number of trajectories and $k$ the number of controller inspections. Surprisingly, one predetermined binary comparison per inspected trajectory achieves this order, even against methods with adaptive access to complete controller probabilities. Experiments demonstrate both the potential and limitations of the approach. Our results provide a framework for deciding what controller information should be documented or recorded to support reliable evaluation of learned world models.}

\section{Introduction}
A pole leaning right could be falling or recovering. In our CartPole example, we trained 24 models to predict success from the tilt and the last push. The first predicted $17.43\%$ average success for the controller that produced the log, against an estimated $17.38\%$. Following its advice for the last push raised success to $19.77\%$, the best possible from tilt alone. With the full history, the best rule achieved $31.00\%$. Could we establish this 11.23-point loss from the log alone?

Figure~\ref{fig:access} reduces the problem to one push. The log gives each start, the chosen push and the outcome. In System~1, following the model's advice costs 40 percentage points compared with push B. In System~2, push A is best even at the starts where the controller always chooses B.

\par\medskip\noindent\begin{minipage}{\linewidth}
\centering
\begin{tikzpicture}[x=1pt,y=1pt,every node/.style={inner sep=0pt,font=\figfont,text height=6.4pt,text depth=1.8pt},w/.style={anchor=west},c/.style={anchor=center}]
\path[use as bounding box] (0,0) rectangle (463,132);
\fill[panel] (0,0) rectangle (113,132);
\fill[panel] (118,0) rectangle (263,132);
\fill[panel] (268,0) rectangle (463,132);
\newcommand{\outcome}[5]{  \fill[#4] (#1,#2-5) rectangle (#1+.45*#3,#2+5); \draw[line width=.4pt,#5] (#1,#2-5) rectangle (#1+45,#2+5);}
\node[c] at (56.5,123) {Overall rates};
\node[c] at (56.5,110) {each push half the time};
\node[w] at (6,91) {push A}; \outcome{40}{91}{40}{figblue}{solid} \node[w] at (90,91) {40\%};
\node[w] at (6,76) {push B}; \outcome{40}{76}{80}{figblue}{solid} \node[w] at (90,76) {80\%};
\node[c] at (56.5,22) {The model};
\node[c] at (56.5,10) {recommends push A};
\node[c] at (190.5,123) {System 1};
\node[c] at (190.5,110) {controller picks at random};
\node[w] at (125,83.5) {every start};
\node[w] at (175,91) {A}; \outcome{185}{91}{40}{figblue}{solid} \node[w] at (234,91) {40\%};
\node[w] at (175,76) {B}; \outcome{185}{76}{80}{figblue}{solid} \node[w] at (234,76) {80\%};
\node[c] at (190.5,22) {Following A loses 40 points};
\node[c] at (190.5,10) {Logged push had chance 50\%};
\node[c] at (365.5,123) {System 2};
\node[c] at (365.5,110) {the start fixes the push};
\node[w] at (275,83.5) {half of starts};
\node[w] at (336,91) {A}; \outcome{346}{91}{40}{figblue}{solid} \node[w] at (395,91) {40\%};
\node[w] at (336,76) {B}; \outcome{346}{76}{0}{figorange}{dash pattern=on 2pt off 1.4pt} \node[w] at (395,76) {0\%, unseen};
\node[w] at (275,49.5) {other half};
\node[w] at (336,57) {A}; \outcome{346}{57}{100}{figorange}{dash pattern=on 2pt off 1.4pt} \node[w] at (395,57) {100\%, unseen};
\node[w] at (336,42) {B}; \outcome{346}{42}{80}{figblue}{solid} \node[w] at (395,42) {80\%};
\node[c] at (365.5,22) {Following A loses nothing};
\node[c] at (365.5,10) {Logged push had chance 100\%};
\end{tikzpicture}

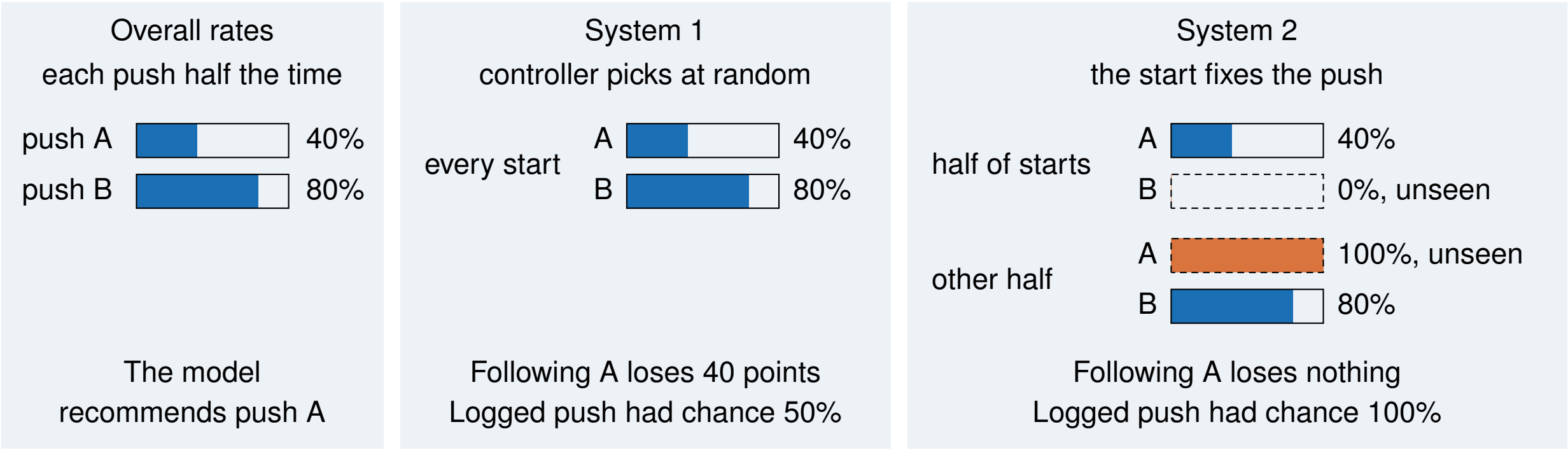
\captionof{figure}{The success rates by push agree when we pool the starts. At each start, System~1 randomizes and System~2 always makes the same choice. Dashed bars show success probabilities for pushes never made at those starts.}\label{fig:access}
\end{minipage}\par\medskip

With one run per start, both systems can produce the same log. Recording the probability of the chosen push separates them in one run. Given $n$ logged runs, how many require this extra information?

Replay fixes the action sequence \citep{cornish}. WorldGym and TwinTrial let the controller react to simulated observations \citep{worldgym,twintrial}. We study this second setting. The auditor sees the actions and outcomes of every run, but can inspect the controller's action probabilities at only $k$ of the $n$ starts.

Prior work shows that predictive accuracy need not translate into good control \citep{lambert2020,grimm,ariq}. \citet[Theorem 1]{dualfrontier} fix total regret and ask how much to attribute to the planner or the model. In our audit the loss itself must be inferred from the log. Two statistical difficulties are well documented. Unknown action probabilities can obstruct reliable inference \citep{robinsritov,aronowknown,zengdiscrete}, and fine variation across inputs can limit distribution-free tests of model error \citep{priorFalsification}.

We quantify these limits under shared feedback. A controller consistent with the log must also act in the simulator, where different observations may lead it to choose different actions. This constraint determines how much trajectory error the log can hide (Appendix~\ref{app:context}).
\begin{itemize}[itemsep=2pt,topsep=2pt]
\item With one run per continuously distributed start and unrestricted dynamics and feedback, an ordinary log cannot reliably establish any positive decision loss (Theorem~\ref{th:ordloss}).
\item We derive the exact limits for trajectory error when the simulator generates starts or reuses recorded ones. With one run per recorded start, at most 25 percentage points can remain hidden as the log grows. Two independent real runs per start let a lower bound converge to the full error under either protocol (Theorems~\ref{th:many}--\ref{th:gap}).
\item We give a lower bound on the number of inspections needed for a given power (Theorem~\ref{th:budgetmain}). We then compare two auditors. One chooses $k$ starts adaptively and sees the controller's action probabilities at every possible history after each start. The other fixes $k$ runs and a threshold for each before collection. On each selected run, the controller reports one bit indicating whether the product of the probabilities it assigned to its actions exceeded the threshold. Under the conditions of Theorem~\ref{th:mainrates}, the optimal rate for both auditors is $n^{-1/2}+k^{-1}$. Exact probabilities can still improve the bound at a fixed sample size.
\item In CartPole, 4,096 bits establish a positive loss for all 24 reduced models (Figure~\ref{fig:cart}). In FetchReach the planned test gives a lower bound of $2.09\%$ on a trajectory error estimated at $7.64\%$, and a zero bound on loss (Table~\ref{tab:reach}).
\end{itemize}
Theorems~\ref{th:ordloss}--\ref{th:trichotomy} are verified in Lean (Appendix~\ref{app:repro}).

In an exploratory analysis of 3,345 physical robot episodes, replaying recorded commands instead of responding to simulated observations changed which model ranked first on seven of nine tasks (Appendix~\ref{app:robotoverview}). We tested the one-bit audit in simulation. A physical test would require logging those bits and independently measuring the error.

\section{Problem formulation}\label{sec:setting}
A run starts with an observation $X$, such as the angle of the pole. At each decision the controller samples an action from $\pi_h$, where $h$ is the history of observations and actions so far. At each observation the real system draws from $p_h$ and the model draws from $q_h$. We call each conditional distribution a \emph{row}. We also specify unreached rows.

\heading{Trajectory error.} The same controller $\pi$ acts in both systems. It can encounter different histories because the model can predict a different response to an action. Write $P^\pi$ and $Q^\pi$ for the resulting laws of real and simulated trajectories. The largest error in the probability of any event $E$ is their total variation distance (TV),
\begin{equation}
 V=\TV(P^\pi,Q^\pi)=\sup_E\big|P^\pi(E)-Q^\pi(E)\big| .
 \label{eq:VR}
\end{equation}
A ten-point difference in success rates implies $V\ge .10$. Two systems that succeed equally often can also have large $V$ if they reach the goal by different routes.

\heading{Decision loss.} Follow the controller to the last decision. At history $h$ the model recommends the action $d(h)$ with the highest predicted success. Fix a rule for ties and unseen histories. If action $a$ succeeds with real probability $v(h,a)$, the loss is
\begin{equation}
 r(h)=\max_a v(h,a)-v(h,d(h)),\qquad
 \mathcal D_\pi=\E_{P^\pi}r(h). \label{eq:decisiontarget}
\end{equation}
The best action can use all of the recorded history, including observations the model ignores. We assume no hidden signal affects both action and outcome given $h$.

\Needspace{5\baselineskip}
\subsection{The log, the simulator and the controller}
We observe $n$ independent starts $X\sim\mu$. An \emph{ordinary log} contains the observations and actions in one real run per start. In a \emph{pair} we observe two runs from the same $X$, with independent draws from both the dynamics and the controller. The possible continuations form a finite tree. The start space is standard Borel. A start law is \emph{atomless} if each individual start has probability zero.

A simulator can generate its own starts from a law $\nu$, or it can reuse the recorded $X$. In the first case the evaluator must allow $\nu\ne\mu$ even if the laws happen to agree. We assume a known model. Appendix~\ref{app:paired} also treats sample-only simulators.

An \emph{inspection} reveals the controller's action probabilities at every possible history after one start. The evaluator can inspect up to $k$ of the $n$ starts, choosing each one using the full log, earlier replies and independent randomness.

The controller must use only recorded information. If an operator sees an unrecorded signal whose distribution given $h$ differs in simulation, the same operator may act differently at $h$. Our results then describe a controller confined to the recorded information.

\subsection{Establishing an error}
Suppose we will reject the model if some event probability is wrong by more than five percentage points. A lower bound $L_n$ is \emph{honest} at confidence $1-\alpha$ if
\begin{equation}
 \Pr\{L_n>V\}\le\alpha\qquad\text{for every allowed real system $P$ and controller $\pi$.}
 \label{eq:honest}
\end{equation}
Rejecting when $L_n>.05$ then gives a false rejection probability of at most $\alpha$. A zero bound is inconclusive. An honest bound $L_D$ on $\mathcal D_\pi$ is defined in the same way. We choose the candidate model independently of validation. Selecting among models on the validation data requires simultaneous coverage or a fresh sample.

\subsection{A running example}
Both systems draw $X$ uniformly on $[0,1]$ and issue a fair binary progress report $O$. After either report the controller chooses action zero or one with equal probability. In reality both actions succeed ($Y=1$) with probability $7/8$. The model predicts $5/8$ after action zero and $1/8$ after action one. Averaging the differences $1/4$ and $3/4$ gives $V=.50$. Since both actions work equally well in reality, $\mathcal D_\pi=0$. The evaluator must also allow for biased reports and actions.

\section{Impossibility from ordinary logs}\label{sec:decision}
Return to Figure~\ref{fig:access}. Divide the starts into many pairs of equally likely regions. In System~2, toss a fair coin once per pair to assign push A to one region and B to the other. Fix any set of starts in distinct pairs. Averaging over the coin flips gives the same distribution of pushes and outcomes as in System~1. For any sample size, enough pairs make a repeat unlikely. The loss in System~2 is zero whatever the coin flips, so an honest lower bound is positive with probability at most $\alpha$. The same must hold in System~1, where the loss is 40 points.

\begin{theorem}[Decision loss from ordinary logs]\label{th:ordloss}
Take one run per start, an atomless real start law, unrestricted rows and a known model. Each path ends with at least two actions to choose from and a binary outcome. At every such system, any honest lower bound $L_D$ at confidence $1-\alpha$ based on ordinary logs satisfies $\Pr\{L_D>0\}\le\alpha$, however large $\mathcal D_\pi$ is.
\end{theorem}

\noindent For the general case, draw one action from the controller in advance at each last history. Always take it and keep its success probability. If the model recommends another action, let that action always succeed. Let the rest fail. This makes the recommendation optimal and averaging over the draws recovers the law of one run.

Requiring every final action to be possible does not help. In each replacement choose uniformly with probability $\epsilon$. The recommendation stays optimal and the chance of changing any of $n$ records is at most $n\epsilon$. We can take $\epsilon$ arbitrarily small. A \emph{known} minimum probability $\eta>0$ rules out that argument. Since $\Pr(a,\text{success}\mid h)\ge\eta v(h,a)$, the log can bound the recommendation's average success from above. This can raise the limit (Proposition~\ref{pr:floor}).

\Needspace{5\baselineskip}
\section{Information limits of ordinary logs}
An ordinary log can establish part of the trajectory error $V$. How much depends on where the simulator starts.

\subsection{Model-generated starts}\label{sec:many}
Suppose we let the simulator use whichever controller $\rho$ makes its trajectories look most like those in the real log. Its best fit gives a lower bound on the error,
\[
 R=\min_{\rho}\TV(P^\pi,Q^\rho)\le \TV(P^\pi,Q^\pi)=V .
\]

\begin{theorem}[Generated starts]\label{th:many}
Suppose the model draws starts from an atomless law $\nu$. Given one run per start and a finite continuation tree, require honesty for every real start law $\mu$ and all measurable dynamics and policies. At every such system and sample size $n$, a lower bound at confidence $1-\alpha$ satisfies
\begin{equation}
                       \Pr\{L_n>R\}\le\alpha .\label{eq:limit}
\end{equation}
For a known model the same limit applies and a single sequence of honest bounds converges almost surely to $R$ at each system.
\end{theorem}

In the running example, let the simulator choose action one with probability $\theta$ after either report. Its overlap with the real log sums the smaller of the real and simulated probabilities of each outcome $(A,Y)$ and equals one minus TV. The overlap is largest at $\theta=.30$, where the simulator assigns probability $.70\times 5/8=7/16$ to success with action zero, exactly the real probability. It is then $.60$, so $R=.40$ even though $V=.50$.

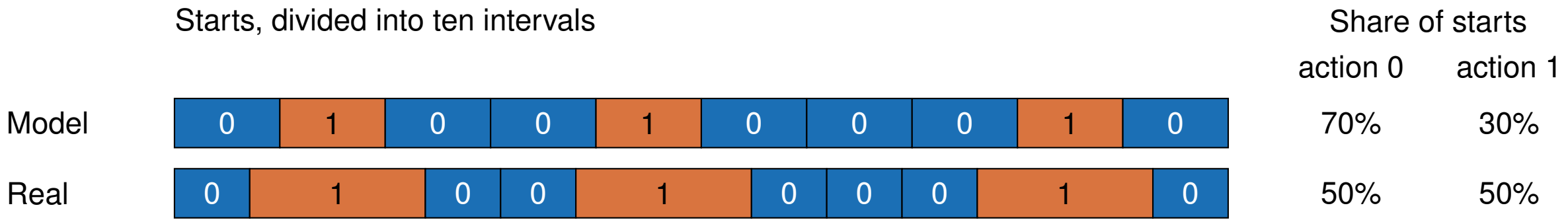
\begin{figure}[t]
\centering
\begin{tikzpicture}[x=1pt,y=1pt,every node/.style={inner sep=0pt,font=\figfont}]
\path[use as bounding box] (0,0) rectangle (457,66);
\node[anchor=west] at (48,58) {Starts, divided into ten intervals};
\node[anchor=center] at (405,58) {Share of starts};
\node[anchor=center] at (383,45) {action 0}; \node[anchor=center] at (428,45) {action 1};
\node[anchor=west] at (0,29) {Model}; \node[anchor=west] at (0,9) {Real};
\newcount\lab \newdimen\xm \newdimen\xr \xm=48pt \xr=48pt
\foreach \v [remember=\a as \la (initially 48), remember=\b as \lb (initially 48),
  evaluate=\v as \a using \la+30, evaluate=\v as \b using \lb+300*(\v ? 1/6 : 1/14)] in {0,1,0,0,1,0,0,0,1,0}{
  \ifnum\v=1 \def\cc{figorange}\def\tc{black}\else \def\cc{figblue}\def\tc{white}\fi
  \draw[fill=\cc,line width=.4pt] (\la,22) rectangle (\a,36);
  \draw[fill=\cc,line width=.4pt] (\lb,2) rectangle (\b,16);
  \node[text=\tc] at ({(\la+\a)/2},29) {\v}; \node[text=\tc] at ({(\lb+\b)/2},9) {\v};}
\node at (383,29) {70\%}; \node at (428,29) {30\%};
\node at (383,9) {50\%}; \node at (428,9) {50\%};
\end{tikzpicture}
\caption{One controller, two mixes of actions. Each interval of starts has a fixed action (0 or 1), the same in the model and in reality. The model gives every interval probability $1/10$. In the real system each interval labeled 0 has probability $1/14$ and each labeled 1 has probability $1/6$, shown by the widths. The real log therefore looks like a fair random choice of action.}\label{fig:cells}
\end{figure}

The alternative system in Figure~\ref{fig:cells} uses a single controller in both worlds. Each interval of starts has a fixed action, and the intervals have different probabilities in the real system. The controller chooses action one on half the real starts and on $30\%$ of simulated starts, so its trajectory error is $.40$. Repeat the construction with many more intervals in the same proportions and shuffle their labels once before collecting the data. For any fixed sample size, the chance of visiting an interval twice can be made arbitrarily small. Averaging over the shuffles then gives almost the same log as a fair random action at every start.

A test must be valid for every shuffle. In the running example a 95\% lower bound can therefore exceed $.40$ at most 5\% of the time. Appendix~\ref{app:mixture} extends the argument to arbitrary finite trees and constructs a bound attaining $R$.

\subsection{Recorded starts}\label{sec:protocols}
Giving the simulator the recorded start rules out the change of probabilities in Figure~\ref{fig:cells}. But the model may still produce a report too often, and the same controller may then choose an action more often in simulation.

At start $x$ let $z$ be the real continuation law and $q$ the model's observation rows. Write $\Phi_q(z)$ for TV when the model uses the action probabilities in $z$. Action probabilities at histories absent from $z$ cannot affect the overlap.

One run from $z$ has the same law as one run from a randomly chosen $z_j$ if the $z_j$ average to $z$. Each component has its own controller, shared by the two systems. Their smallest possible average error is the lower convex envelope
\begin{equation}
 C_q(z)=\min_{\substack{\lambda_j\ge0,\ \sum_j\lambda_j=1\\ \sum_j\lambda_j z_j=z}}
                  \sum_j\lambda_j\Phi_q(z_j),\qquad
 C=\int C_{q_x}(z_x)\,\mu(dx).
 \label{eq:C}
\end{equation}

\begin{theorem}[Recorded starts and independent repeats]\label{th:pair}
Allow all measurable dynamics and policies on a finite continuation tree. With one run per recorded start and atomless $\mu$, the sharp limit for an honest lower bound is $C$. Computing $R$ with the same start law gives $R\le C\le\min(V,2R-R^2)$, with the quadratic bound sharp. With two conditionally independent real runs per start the sharp limit is $V$ under either protocol, for any start laws.
\end{theorem}

\noindent As in Theorem~\ref{th:many}, a valid bound exceeds the limit with probability at most $\alpha$ for every $n$, and one procedure converges to it almost surely at each system. Table~\ref{tab:limits} gives the values for our example (Appendix~\ref{app:values}).

\begin{center}
\captionof{table}{What an honest lower bound can establish as the log grows. The running example has true error $V=.50$.}\label{tab:limits}
\smallskip
\begin{tabular}{@{}llcr@{}}
\toprule
Real runs per start & Simulator starts from & Sharp limit & Example\\
\midrule
One & Its own draw & $R$ & $40.00\%$\\
One & Recorded observation & $C$ & $43.18\%$\\
Two independent & Either source & $V$ & $50.00\%$\\
\bottomrule
\end{tabular}
\end{center}

\noindent For one run, assigning a component at random in each small region of starts reproduces the log on average until a region repeats. Two runs from the same start also reveal the chance of seeing a path twice. If its probability is $w$, the component probabilities must have mean $w$ and second moment $w^2$. Their variance is zero. This fixes every path probability and hence the overlap (Appendices~\ref{app:recorded} and~\ref{app:paired}).

\subsection{The largest possible gap}\label{sec:gap}
\begin{theorem}[Error hidden by a single run]\label{th:gap}
In the recorded setting of Theorem~\ref{th:pair}, suppose a report with $m$ possible values precedes one action and a final outcome. Then
\[
                   0\le V-C\le\frac{m-1}{4m},
\]
with equality possible for two actions and a binary outcome. At any finite horizon $V-C\le V-R\le1/4$ for the same start law. No smaller constant holds for all horizons and report alphabets.
\end{theorem}
\noindent A binary report can therefore hide at most 12.5 percentage points in the limit. An individual test can fall farther short. Appendix~\ref{app:gap} proves the bound and sharpens it for uneven report probabilities.

An upper bound can be much less informative. If both systems produce a fair coin toss, $V=0$. With one run per recorded start, even a known controller leaves the best limiting upper bound at $.50$ (see Appendix~\ref{app:upper} and \citet{horebarber}).

\section{Controller access}\label{sec:access}
Inspecting the controller on a few runs can establish errors that the ordinary log hides. Let $B_0$ be the limit for trajectory error from ordinary logs. Set $B_0=R$ for generated starts with atomless $\nu$ and $B_0=C$ for recorded starts with atomless $\mu$. The corresponding limit for decision loss is zero.

\begin{theorem}[Power at a fixed tolerance]\label{th:budgetmain}
Take a known model, one real run per start and unrestricted feedback and dynamics. Every honest lower bound $L$ on $V$ at confidence $1-\alpha$ satisfies, for $0\le k\le n$ and $0<p<1$,
\begin{equation}
  p^k\,\Pr\{L>B_0+p(V-B_0)\}\le\alpha .\label{eq:power}
\end{equation}
In the setting of Theorem~\ref{th:ordloss}, every honest lower bound $L_D$ on $\mathcal D_\pi$ satisfies
\begin{equation}
 p^k\,\Pr\{L_D>p\,\mathcal D_\pi\}\le\alpha .
 \label{eq:directpower}
\end{equation}
At a tolerance $B_0<V_0<V$, rejecting $V\le V_0$ with probability at least $1-\beta>\alpha$ by the rule $L>V_0$ requires
\[
 k\ \ge\ \frac{\log((1-\beta)/\alpha)}{\log((V-B_0)/(V_0-B_0))}.
\]
The same count holds for a loss tolerance $0<D_0<\mathcal D_\pi$ with $V-B_0$ and $V_0-B_0$ replaced by $\mathcal D_\pi$ and $D_0$.
\end{theorem}

\noindent With generated starts, $.46$ lies $60\%$ of the way from $B_0=.40$ to $V=.50$. Setting $p=.60$ gives a minimum of six inspections for $80\%$ power at $5\%$ risk. With 8,192 runs a test that asks only whether the chosen action had probability above $1/2$ reaches that power with 61 inspections (Table~\ref{tab:costs}).

\begin{center}
\captionof{table}{Inspections for $80\%$ power at $5\%$ risk in the running example. Counts for the one-bit tests hold under both starting protocols. The grid uses even $k$. A dash means the test falls short even at $k=n$ (Appendix~\ref{app:counts}).}\label{tab:costs}
\smallskip
\begin{tabular}{@{}rrrrrr@{}}
\toprule
& & \multicolumn{2}{c}{Necessary for any test} & \multicolumn{2}{c}{Enough for a one-bit test}\\
\cmidrule(lr){3-4}\cmidrule(l){5-6}
Runs $n$ & Tolerance $V_0$ & Generated & Recorded & Fixed threshold & Uniform grid\\
\midrule
8,192 & .46 & 6 & 4 & 61 & 248 \\
8,192 & .49 & 27 & 18 & --- & --- \\
65,536 & .46 & 6 & 4 & 49 & 200 \\
65,536 & .49 & 27 & 18 & 289 & 1,158 \\

\bottomrule
\end{tabular}
\end{center}

\heading{Adaptive choice of starts.} Partition the starts into small regions so repeat visits are rare \citep{priorFalsification,zengdiscrete}. Independently in each region, keep the original system with probability $p$. Otherwise use the alternatives that reproduce the log on average with error near $B_0$, or with zero loss. The new error concentrates near $B_0+p(V-B_0)$. For a log with starts in distinct regions, the evaluator's random seed and the original controller's replies determine at most $k$ inspections. If all those regions retain the original system, the replies agree at every step. Averaging recovers the record density in the other regions. The alternative mixture thus retains at least $p^k$ of the weight of the original log and replies, up to a vanishing error (Appendix~\ref{app:mask}). Earlier work budgets for missing outcomes \citep{chaeseq,xiangbudget}. Our log includes every outcome.

\subsection{One comparison per inspected run}\label{sec:implementation}
Let $D$ be the product of the probabilities the controller assigned to its actions, each given its history. Two successive actions with probabilities $.6$ and $.5$ give $D=.30$. A bit records whether $D$ exceeded a threshold. Here the bit is 1 at $.25$ and 0 at $.30$. We vary the threshold across runs \citep{onebitmean,comparison}. The bits do not depend on the model, which we can choose later on separate data.

We look for an event more common in real runs than in simulations. On pilot runs choose its indicator $f$ and fit a controller $\gamma$. On a validation run let $G$ be the product of the probabilities $\gamma$ assigns to the recorded actions. Let $c$ be the model probability of the event under $\gamma$, conditional on $X$ for recorded starts.

If $G<D$, the real controller favors this action sequence more than $\gamma$ does. Counting it at full weight could exaggerate the discrepancy. With $D$ known we could use $f\min(1,G/D)-c$. The weighted indicator lies in $[0,1]$ and its simulated mean under the real controller is at most $\E c$ since $D\min(1,G/D)\le G$. Thus the real mean of the score is at most $V$, even for a poor fit.

\begin{figure}[t]
\fontsize{10}{12}\selectfont
\hrule height .8pt\vspace{3pt}
\refstepcounter{algo}\label{alg:bits}\noindent\textbf{Algorithm~\thealgo}\enspace A lower confidence bound on trajectory error with $1\le k\le n$
\vspace{3pt}\hrule height .4pt\vspace{4pt}
\begin{enumerate}[label=\arabic*.,leftmargin=1.6em,itemsep=2pt,topsep=0pt]
\item Before collection, reserve $m$ of $n$ runs for validation and use the other $n-m$ for the pilot. Mark the first $K=\min(k,m)$ validation runs. Choose a grid $0=t_0<\cdots<t_K=1$.
\item On marked run $i$, save the bit $\chi_i=\ind\{D_i>t_{i-1}\}$ alongside the ordinary log.
\item Choose $f$ and fit $\gamma$ using only the pilot. On all $m$ validation runs compute $S_i=f_i G_i/T(G_i)-c_i$, where $T$ rounds up to the grid and $0/0=0$.
\item Set $Z_i=0$ on each marked run. Only if $\chi_i=1$ and $0<G_i\le t_{i-1}$, set
\[
 Z_i=K f_i G_i\big(1/t_{i-1}-1/t_i\big).
\]
\item Use all $m$ scores to bound $\E S$ from below by $L_S$ and the $K$ corrections to bound $K^{-1}\sum_i\E Z_i$ from above by $U_Z$. Allow risk $\alpha/2$ for each. Report $\max(0,L_S-U_Z)$.
\end{enumerate}
\vspace{2pt}\hrule height .8pt
\end{figure}

Imagine asking all $K$ questions on one path with $G>0$. Only thresholds in $[T(G),T(D))$ can trigger a correction. Subtracting the average correction cancels intermediate reciprocals and leaves weight $G/\max\{T(G),T(D)\}\le\min(1,G/D)$. Since runs have the same law, one question per run gives this identity in expectation.

Given a cap $Z_i\le b$ fixed before validation, we can use $L_S=\bar S-\sqrt{2\log(2/\alpha)/m}$ and $U_Z=2\bar Z+2b\log(2/\alpha)/K$ (Appendix~\ref{app:budget}). We may take $b=K$, or $b=1/a$ on a uniform grid if the pilot guarantees $G\ge a>0$ whenever $G$ is positive. The experiments use tighter bounds (Appendix~\ref{app:refits}).

\subsection{A test for decision loss}\label{sec:losstest}
On the pilot, fit a controller $\gamma$ bounded away from zero and a competing action $s(h)$. If $s=d$, set $F=2$. Otherwise score success with $s$ or failure with $d$ as $F=1+1/g$, where $g$ is the fitted probability of the logged action. All other outcomes score $F=1$. Under the fitted controller $F-2$ has mean $\E_{P^\gamma}[v(h,s)-v(h,d)]$, which is at most the average of $r(h)$ over the histories that $\gamma$ visits. The real controller may visit those with large $r(h)$ less often. In Algorithm~\ref{alg:bits}, replace $f$ by $F$, set $c=2$ and multiply the score margin and correction cap by $\sup F$. The weights and corrections allow for this, giving a lower bound on $\mathcal D_\pi$ (Appendix~\ref{app:decisionproof}). The same bits serve both errors.

\Needspace{5\baselineskip}
\section{Optimal precision for a given inspection budget}\label{sec:rates}
A poor controller estimate can weaken the bound in Algorithm~\ref{alg:bits} without invalidating it (Table~\ref{tab:assume}).

Fix $0<\alpha,\beta\le1/4$. At the system of interest, called the \emph{design}, the optimal shortfall $d_{n,k}$ is the infimum of $e\ge0$ for which an honest bound achieves $\Pr(L\ge V-e)\ge1-\beta$. We may tune the bound to the design but must maintain coverage everywhere. For decision loss, replace $V$ by $\mathcal D_\pi$.

At a \emph{positive homogeneous design}, both start laws are uniform on $[0,1]$. Each feasible branch of the finite tree has a fixed positive probability across starts. For $V$, real and model probabilities differ on every complete path.

\begin{theorem}[Precision with limited access]\label{th:mainrates}
For a known model at each positive homogeneous design with $V>B_0$ and $1\le k\le n$,
\[
                \boxed{d_{n,k}=\Theta\big(n^{-1/2}+k^{-1}\big)}.
\]
If each path ends with a decision and a binary outcome and $\mathcal D_\pi>0$, the optimal shortfall for decision loss has the same order. The lower bounds allow adaptive inspection of complete policies at $k$ starts. One procedure for each error, using the same schedule of at most $k$ bits, attains the upper order at all these designs. Constants may depend on the design and the risks $\alpha,\beta$. If $V=B_0>0$, ordinary logs alone attain order $n^{-1/2}$ for $V$.
\end{theorem}

\begin{table}[t]
\centering
\caption{Assumptions used for a valid bound from Algorithm~\ref{alg:bits} and for the optimal rate in Theorem~\ref{th:mainrates}. The tree is finite in both cases.}\label{tab:assume}
\begin{tabular}{@{}lcc@{}}
\toprule
Assumption & Valid bound & Optimal rate\\
\midrule
Independent runs, with a separate pilot & Yes & Yes\\
Controller uses only recorded information, and the bits are correct & Yes & Yes\\
Known model (for decision loss, only its recommendations) & Yes & Yes\\
Accurate estimate of the controller & No & From the pilot\\
Uniform starts & No & Yes\\
Positive branch probabilities, constant across starts & No & Yes\\
Real and simulated probabilities differ on every path & No & For $V$ only\\
Error above the ordinary limit, $V>B_0$ or $\mathcal D_\pi>0$ & No & Yes\\
\bottomrule
\end{tabular}
\end{table}

\noindent\textbf{How many inspections?} Above the ordinary limit, \eqref{eq:power} and~\eqref{eq:directpower} force a shortfall of at least order $1/k$, however large the log. Sampling error alone limits the rate to $n^{-1/2}$. The two terms balance at $k=\lceil\sqrt n\rceil$. With $k=o(\sqrt n)$, even adaptive inspection cannot match the rate for $k=n$.

To attain the rate, reserve $\lfloor n/2\rfloor$ pilot runs, so $K\ge k/2$, and report zero for $n=1$. The pilot selects the correct event with high probability and estimates the controller to order $n^{-1/2}$. A uniform grid adds error of order $1/k$.

The rate can also hold if smoothness lets us pool nearby starts, but close pairs can be rare in high dimensions.

\Needspace{5\baselineskip}
\begin{theorem}[Smooth dynamics]\label{th:smoothcost}
For each $m\ge2$ there is a known model and a target with uniform recorded starts on $[0,1]^m$ and a binary report, action and outcome. Require all rows to be $C^\infty$ and $10m/3$-Lipschitz in maximum norm, with both action probabilities at least $1/4$. At this target the optimal shortfall for either error at 95\% coverage and power is $\Theta(n^{-1/2}+k^{-1})$ with absolute constants for $1\le k\le n$ and $4n^2\le2^m$.
\end{theorem}
\noindent At fixed dimension this covers only a finite range of sample sizes (Appendix~\ref{app:smoothcost}).

\section{Experiments}\label{sec:evidence}
\subsection{The cost of ignoring history in CartPole}\label{sec:cart}
We chose a task where ignoring the direction of motion preserved average success but changed the best push, then trained fresh models (Appendices~\ref{app:pole} and~\ref{app:refits}). In our version of Gymnasium CartPole \citep{gympole}, the controller sees the initial angle $X$ and whether angular velocity is positive ($H$). It pushes for four steps ($A$), observes tilt direction $O$ and pushes for eight more ($A'$). Success requires staying within the termination limits and finishing within four degrees of vertical. The last push goes right with probability $.28$ or $.72$ depending only on $O$.

For each of 24 fits, we trained both models on a fresh set of 65,536 runs to predict reports and success. For success the history model used $(X,H,A,O,A')$ with 64 bins for $X$. The reduced model used only $(O,A')$. In the first fit, it predicted $17.43\%$ success under the controller, close to the reference estimate of $17.38\%$. Across all 24 fits the median absolute difference was 0.07 points and the largest was 0.36.

At 65,536 reference angles we tried all four push pairs at 13 velocities. We averaged over velocities consistent with each history before choosing the better push. The reduced model and the best rule based on tilt alone both achieved $19.77\%$ success, above the $17.38\%$ of the logging controller. Using the full history raised success to $31.00\%$, so the reduced model's decision loss is 11.23 points.

On separate data, 65,536 pilot runs supplied a competing push and an event for TV. We fitted the controller on $(\ind\{X\ge0\},H)$ for $A$ and $O$ for $A'$, clipped to $[.25,.75]$. The first 4,096 of 262,144 validation runs carried bits.

\begin{figure}[t]
\centering
\includegraphics[width=\linewidth]{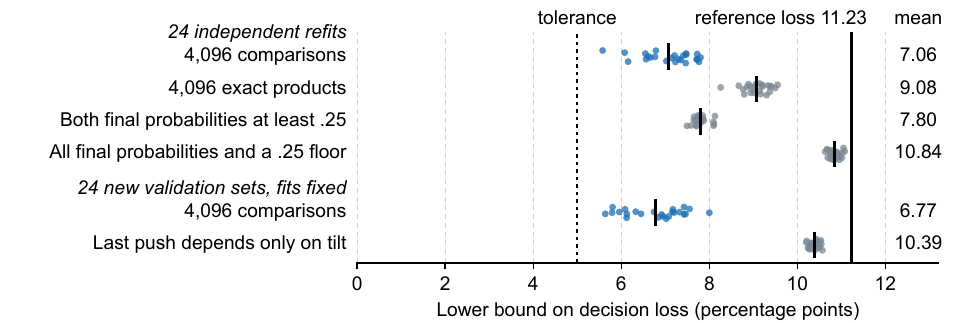}
\caption{Lower bounds on the reduced CartPole model's decision loss. Each dot uses risk $.05/3$. Black bars mark means. Blue rows use one bit on each of 4,096 runs. We evaluated the gray alternatives after the planned bit test (Table~\ref{tab:access}).}\label{fig:cart}
\end{figure}

Every bound in Figure~\ref{fig:cart} exceeds five points. All 24 reduced models chose the same push at each shared reference history. Exact products improved the bound in every refit.

Without restrictions, no finite ordinary log can reliably establish a positive loss here (Theorem~\ref{th:ordloss}). If we know that each final push has probability at least $0.1\%$, the estimated limit for the first reduced fit is 4.51 points. On 1,048,576 fresh angles the 95\% interval was 4.49--4.52 points, simultaneous across 280 guarantees (Appendix~\ref{app:minprobability}).

The first reduced model's TV lower bound was $20.98\%$. We estimated an upper bound $C^+=19.60\%$ on the ordinary limit $C$ using feasible mixtures at the reference angles and an empirical Bernstein margin \citep{maurerPontil2009variance}. These two bounds and the decision bound shared $5\%$ risk equally. Correcting across 144 bounds, all 24 reduced models exceeded $C^+$ and 18 showed loss above five points. No history model cleared either threshold.

\Needspace{5\baselineskip}
\subsection{A missed error in FetchReach}\label{sec:discussion}
Before collecting data we fixed the task, controller, networks, seed, budget and five-point tolerances in a local plan without public registration. We used the final trained model without screening for failures.

The simulated arm has 50 steps to come within five centimeters of a target \citep{fetch,reachdocs}. At four decisions a learned controller uses two distance flags to choose horizontal or vertical motion. A 32-unit gated recurrent network \citep{gru} learned to predict the next reports and final success from the initial displacement and recorded history in 16,384 episodes. A 64-unit pilot trained on 65,536 separate episodes proposed a competing last action and, for TV, selected paths more likely under the pilot than under the model.

With 4,096 comparisons in 262,144 validation runs, the planned test gave a TV lower bound of $2.09\%$ (Table~\ref{tab:reach}). We estimated TV on 32,768 independent starts at $7.64\%$ (simultaneous interval $6.64$--$8.63\%$). Even with the actual controller, the event frequencies differed by only 4.18 points, below five even before sampling error.

\begin{table}[t]
\centering
\caption{FetchReach lower bounds on TV in percent (reference estimate $7.64\%$). The planned test used risk $.025$. The simultaneous column shares $5\%$ risk across ten bounds and six reference intervals. All five loss bounds were zero at both risk levels.}\label{tab:reach}
\begin{tabular}{@{}lrr@{}}
\toprule
Controller information & Risk $.025$ each & Simultaneous\\
\midrule
Ordinary log, maximum over all actions & 0.00 & 0.00 \\
Controller inputs known & 3.40 & 3.25 \\
4,096 comparisons & 2.09 & 1.62 \\
4,096 exact products & 3.38 & 3.30 \\
Executable controller & 4.02 & 3.99 \\

\bottomrule
\end{tabular}
\end{table}

The first test maximizes the model probability of the event over all possible actions. Requiring agreement with the logged commands raised the result for ordinary logs to $3.76\%$ at nominal risk $.025$. We chose this comparison after seeing the results, so it is outside the simultaneous guarantee (Appendix~\ref{app:reachpost}).

The recorded start and commands determine every response in FetchReach, so $C=V$. A test that uses this property can detect the discrepancy from ordinary logs alone (Appendix~\ref{app:reachscore}). The reference runs also let us try both last actions. Following the model succeeded $98.10\%$ of the time, and changing its recommendation never improved success. The simultaneous interval for decision loss was zero to 0.99 points.

\section{Practical implications}\label{sec:limits}
\heading{What to record.} Before collecting more data, check which inputs drive the controller. On the same 24 fresh CartPole validation sets, knowing that only tilt affected the odds of the final push gave a mean lower bound of 10.39 points on the loss, versus 6.77 with 4,096 bits. The test with known inputs uses only the ordinary log. We added it after the planned bit test and fixed it before drawing these sets (Table~\ref{tab:fixedaccess}). A mistaken assumption about the inputs can undermine its guarantee. Document the controller's inputs and save exact action probabilities whenever feasible. At 64 bits each, 4,096 products take 32 KiB before indexing. The one-bit result shows how little access can suffice. We know of no deployed controller limited to one bit.

\heading{Which event to test.} On a task with a directly measurable error, compare it with the discrepancy on the event the pilot selects. A large gap, as in FetchReach, is a reason to improve the pilot first.

\heading{Limitations.} The ordinary-log limits assume one run per start and no known restriction on how responses vary with the start. A known bound on action probabilities or a documented list of controller inputs can make such a log informative. The constants in our rates depend on the design, so they do not give a sample size for a learned model.

Both main studies are simulations. We selected CartPole because average success hid its loss, so we cannot infer how common this failure is. FetchReach used one trained model. We have yet to test the method on a physical robot with recorded action probabilities and independent resets to measure the reference error.

\label{endmain}
\restorebody
\pdfbookmark[1]{References}{paperrefs}
\phantomsection\label{nav:refs}
\bibliographystyle{unsrtnat}
\begingroup
\interlinepenalty=10000\relax
\bibliography{literature}
\endgroup
\pa
\pdfbookmark[0]{Guide to the appendices}{suppguide}
\phantomsection\label{nav:guide}
\section*{Guide to the appendices\hfill{\normalfont\normalsize
  \hyperref[nav:main]{Main paper}\enspace\textperiodcentered\enspace
  \hyperref[nav:refs]{References}\enspace\textperiodcentered\enspace
  \hyperref[nav:checklist]{ICWM checklist}}}
\begingroup
\newcommand{\guideitem}[2]{%
  \stepcounter{guideindex}%
  \expandafter\gdef\csname appnav\arabic{guideindex}\endcsname{%
    \hyperref[app:#1]{\textbf{Appendix~\ref*{app:#1}}\enspace #2}}%
  \par\noindent\hyperref[app:#1]{\makebox[1.55em][l]{\textbf{\ref*{app:#1}}}#2\hfill\pageref*{app:#1}}\par}
\newcommand{\guidelink}[2]{\hyperref[#1]{#2, p.~\pageref*{#1}}}
\setlength{\parskip}{3.2pt}
\medskip\noindent\topic{Main results}\par
\noindent\guidelink{th:ordloss}{Decision loss}\hfill
\guidelink{th:gap}{Hidden error}\hfill
\guidelink{alg:bits}{One-bit audit}\hfill
\guidelink{th:mainrates}{Optimal rate}\hfill
\guidelink{sec:evidence}{Experiments}\par
\medskip
\noindent\begin{minipage}[t]{.475\linewidth}
\topic{Theory and computation}\hfill\topic{Page}
\guideitem{mixture}{Model-generated starts}
\guideitem{recorded}{Recorded starts}
\guideitem{paired}{Independent repeats and model replies}
\guideitem{sweep}{One comparison per run}
\guideitem{budget}{Controller inspections and precision}
\guideitem{supportbudget}{Rates at the support boundary}
\guideitem{learnedloss}{Fitting and rounding errors}
\guideitem{decisionproof}{Loss, smoothness and controller inputs}
\guideitem{agreement}{Independent action draws}
\guideitem{actionrates}{Rates for alternative types of access}
\guideitem{trichotomy}{Finitely many starting observations}
\guideitem{compute}{Scores and sample sizes}
\end{minipage}\hfill
\begin{minipage}[t]{.475\linewidth}
\topic{Evidence and reproducibility}\hfill\topic{Page}
\guideitem{robotoverview}{Feedback and replay in robot logs}
\guideitem{robot}{Robot data and methods}
\guideitem{dependence}{Sensitivity to episode dependence}
\guideitem{known}{Calibration with known error}
\guideitem{pushoverview}{FetchPush results}
\guideitem{sim}{Physics and validation}
\guideitem{confirm}{Equal budgets for runs}
\guideitem{offset}{Shifting the success sensor}
\guideitem{bitstudy}{Testing the bit on its own}
\guideitem{budgetstudy}{Controller budgets in FetchPush}
\guideitem{pole}{Cart-pole with a fixed model}
\guideitem{refits}{Cart-pole refits and FetchReach}
\guideitem{context}{Related work and limitations}
\guideitem{repro}{Reproduction and responsible use}
\end{minipage}

\medskip\noindent\topic{Limits of ordinary logs and the cost of inspections}\par
\noindent\hyperref[app:gap]{Sharp gap, p.~\pageref*{app:gap}}\hfill
\hyperref[app:horizoncap]{Any horizon, p.~\pageref*{app:horizoncap}}\hfill
\hyperref[app:upper]{Upper bounds, p.~\pageref*{app:upper}}\hfill
\hyperref[app:counts]{Rate calculation, p.~\pageref*{app:counts}}\hfill
\hyperref[app:small]{Five-point tolerance, p.~\pageref*{app:small}}

\medskip\noindent\topic{Restrictions on the controller and the FetchReach study}\par
\noindent\hyperref[app:smooth]{Smooth example, p.~\pageref*{app:smooth}}\hfill
\hyperref[app:smoothcost]{Inspection rate, p.~\pageref*{app:smoothcost}}\hfill
\hyperref[app:structure]{Known inputs, p.~\pageref*{app:structure}}\hfill
\hyperref[app:reach]{FetchReach, p.~\pageref*{app:reach}}\hfill
\hyperref[app:reachgap]{Error analysis, p.~\pageref*{app:reachgap}}
\medskip\par\noindent\topic{Notation}\par\smallskip
\noindent\begin{tabular*}{\linewidth}{@{}l@{\extracolsep{\fill}}p{.894\linewidth}@{}}
\toprule
$V$ & trajectory error: total variation between real and simulated trajectories under the same controller\\
$R$, $C$ & sharp limits for ordinary logs with one run per start, for model-generated and recorded starts\\
$B_0$ & whichever of $R$ and $C$ applies\\
$\mathcal D_\pi$ & success probability lost by following the model's final recommendation\\
$L$, $L_D$ & lower confidence bounds on $V$ and on $\mathcal D_\pi$\\
$C^+$ & upper confidence bound on $C$. With joint coverage, $L>C^+$ establishes that $V$ exceeds the ordinary-log limit under unrestricted feedback\\
$n$, $k$ & number of runs and number of inspected runs\\
$D$, $G$ & product of the actual and of the fitted action probabilities along one run\\
$\chi_i$ & bit saved on inspected run $i$: whether $D$ exceeded the threshold assigned to that run\\
\bottomrule
\end{tabular*}

\medskip\noindent\topic{Checks on the experimental claims}\par
\noindent \hyperref[tab:lead]{The first CartPole refit (p.~\pageref*{tab:lead})} gives the success rates for both models. \hyperref[app:baseline]{The fixed-model study (p.~\pageref*{app:baseline})} holds the fitted models constant while varying the validation data.

\noindent For FetchReach, the \hyperref[app:reachscore]{deterministic response calculation (p.~\pageref*{app:reachscore})} and the \hyperref[app:reachpost]{test using the logged commands (p.~\pageref*{app:reachpost})} both followed the planned comparisons. The \hyperref[app:reachgap]{error analysis (p.~\pageref*{app:reachgap})} accounts for the discrepancy the pilot event missed.

\noindent The \hyperref[app:pushoverview]{FetchPush experiments (p.~\pageref*{app:pushoverview})} distinguish the nominal task from a selected sensor shift. The \hyperref[app:robotoverview]{robot archive (p.~\pageref*{app:robotoverview})} compares replay with feedback. Its exploratory rejections disappeared when we \hyperref[app:dependence]{grouped neighboring episodes (p.~\pageref*{app:dependence})}.
\endgroup

\appstart

\section{Single-run limit for model-generated starts}\label{app:mixture}
We supply the general version of Theorem~\ref{th:many}. All statements concern a fixed finite suffix with arbitrary measurable dependence on the first reading. A finite depth bound suffices by padding terminated paths with dummy symbols. The initial observation distribution of the model is denoted by $\nu$. The action rows may vary at \emph{every} suffix history. No restriction is imposed on the corresponding real observation law.

\subsection{The projection and its dual}
Let $\Omega$ be the finite set of possible suffix paths, with impossible paths assigned mass zero. Write the real law on $X,\Omega$ as the sum of its part singular in $X$ with respect to $\nu$, of mass $s_0$, and $z(x)\nu(dx)$, where $z$ is an integrable vector of nonnegative entries. Fix a measurable $\nu$-null support $N_0$ for the first part. Let $\mathcal T$ be the finite set of deterministic action strategies on the suffix tree. For $t\in\mathcal T$ let $q^t(x)$ be the probability vector for the model suffix given $x$ and $t$.

Every controller gives a mixture of these vectors at $x$. Sample all actions at all nodes in advance using the specified kernels independently. In the reverse direction, every measurable mixture $\lambda_t(x)$ is attainable. Choose a strategy according to the mixture, then use it throughout the suffix. Conditional on a reached history the observation factors are the same for all consistent strategies. Thus one can instead recompute their normalized weights from the initial mixture and the recorded actions alone. Assign arbitrary defaults at zero denominators. This produces a measurable history policy. The argument uses the complete recorded history and permits arbitrary action probabilities.
Consequently
\begin{align}
 R&=\tfrac12s_0+\tfrac12\int\min_{\lambda\in\Delta(\mathcal T)}
 \Big\|z(x)-\sum_t\lambda_t q^t(x)\Big\|_1\,\nu(dx) \label{eq:projmeasure}\\
 &=\sup_{0\le f\le1}\left\{\E_{\runP}f-\sup_{\rho}\E_{Q^\rho} f\right\}.
 \label{eq:dual}
\end{align}
For the first equality, measurable minimizers exist by the measurable maximum theorem for a continuous function on a fixed compact metric space with measurable coefficients. Alternatively, among minimizers take the one of smallest Euclidean norm. To see measurability, add $j^{-1}\|\lambda\|_2^2$ to the objective, approximate its unique minimizer by the first rational point within $1/i$ of its infimum and pass to the limits in $i$ and then $j$. Compactness and strict convexity justify both limits.

For the second equality, replace the distance by the total positive mass of the signed difference before integrating. This changes the singular contribution to $s_0$. At each $x$, minimax for a bilinear function on two finite-dimensional compact polytopes gives
\[
 \min_\lambda\max_{0\le v\le1}
       \langle z-\textstyle\sum_t\lambda_t q^t,v\rangle
 =\max_{0\le v\le1}\big\{\langle z,v\rangle-
                \max_t\langle q^t,v\rangle\big\}.
\]
The vector inequality is coordinatewise. On $N_0$ set $f=1$. Elsewhere choose measurable maximizing vectors by the same argument. A maximizing model strategy at any reading is a finite maximization with a fixed tie order. Integrating gives \eqref{eq:dual}. This is the convex testing identity applied to the family of model laws \citep{kraft,zhang}.

\subsection{A single attaining procedure}
Fix a countable generating algebra of the reading space. Use all $[0,1]$-valued simple scores $f_i$ with rational values on its finite partitions crossed with the suffixes. It suffices to take the supremum in \eqref{eq:dual} over this library. Indeed, simple functions from the algebra approximate bounded measurable scores in $L^1$ of the finite measure
\[
                  P^\pi+\nu\otimes \#_{\Omega},
\]
where $\#_{\Omega}$ is counting measure. This follows by the monotone class theorem, followed by rational approximation of the coefficients. The measure dominates \emph{all} the comparison laws, so convergence also controls the price uniformly. The library does not depend on the real law.

For a known model, compute the price $c_i=\int\max_t\langle q^t(x),f_i(x,\cdot)\rangle\,\nu(dx)$. This is an existence statement allowing exact integration. Let $\alpha_n=\alpha/[n(n+1)]$. With $\bar f_i$ the mean over $n$ real trajectories put
\[
       L_n=\max\left(0,\ \max_{i\le n}(\bar f_i-c_i)
                          -\sqrt{\log(n/\alpha_n)/(2n)}\right).
\]
Hoeffding's inequality and a union bound give honesty simultaneously in $n$. Borel--Cantelli bounds the limsup by $R$. The strong law for each of the countably many fixed scores yields the reverse liminf. In particular the attainability claim in Theorem~\ref{th:many} requires neither a pilot knowing the policy nor a different procedure at every design.

\pa
\subsection{A lower-error family approximating any fixed sample law}
Suppose $\nu$ is atomless. Fix a sample size $n$ and a tolerance $\xi>0$. We show that the $n$-record law is arbitrarily close in TV to a mixture of iid sample laws, each from a world with error at most $R+\xi$. The simulator is identical in all worlds. We may therefore append any audit randomization or one-step model samples via a common conditional distribution. This can only decrease the TV distance.

\heading{Coarse partition.}
Keep the real law on $N_0$ unchanged. On the rest, approximate $z$ and the finitely many $q^t$ by their averages $z_C,q_C^t$ on a common finite partition into positive-$\nu$ cells $C$. The total error
\[
 e=\sum_C\int_C\left(\|z(x)-z_C\|_1+
                        \sum_t\|q^t(x)-q_C^t\|_1\right)\nu(dx)
\]
can be made arbitrarily small by integrability. Replacing only $z$ by its averages changes the $n$-sample law by TV at most $ne/2$ by a product coupling. Replacing both sets of vectors in \eqref{eq:projmeasure} changes the value by at most $e/2$. For each $C$ choose a strictly positive rational vector $\lambda_{Ct}$ attaining the averaged minimum to arbitrarily small error. Existence follows from density in the simplex. Keep the partition and all these weights fixed in the following steps.

\heading{Alignment and feasible alternatives.}
Within $C$ put $W_C=\sum_t\lambda_{Ct}q_C^t$. If $W_C(\omega)>0$, define
\[
 z_{Ct}(\omega)=
 \frac{\lambda_{Ct} q_C^t(\omega)}{W_C(\omega)}\,z_C(\omega).
\]
For the remaining paths put all mass in any one consistent strategy, possible because each recorded history occurs at most once on the path. The vectors sum to $z_C$. They need not be probabilities. On a positive denominator their signed differences from $\lambda_{Ct}q_C^t$ are nonnegative multiples of the common scalar $z_C(\omega)-W_C(\omega)$. At a zero denominator the differences are all nonnegative. Consequently
\begin{equation}
 \sum_t z_{Ct}=z_C,\qquad
 \tfrac12\sum_t\|z_{Ct}-\lambda_{Ct}q_C^t\|_1=\tfrac12\|z_C-W_C\|_1 .
 \label{eq:align}
\end{equation}
Write $b_{Ct}=\sum_\omega z_{Ct}(\omega)$ and $b_C=\sum_t b_{Ct}$. On all positive-mass types, the normalized vector $z_{Ct}/b_{Ct}$ can be implemented with policy $t$ by setting each real observation kernel to its conditional distribution under this vector. On unreached histories use any row. At zero mass use any dynamics with $t$.

Because $\nu$ is atomless, each $C$ admits a partition into $N$ subcells of equal $\nu$-mass. Choose $N\ge n$ divisible by all denominators. Independently within each $C$, draw a uniform permutation of $N\lambda_{Ct}$ copies of each type $t$. Draw this assignment \emph{once}, before the sample. In a subcell of type $t$ implement the real joint density vector $z_{Ct}/\lambda_{Ct}$ relative to $\nu$, with controller $t$. It has integrated mass $\nu(C)b_{Ct}/(N\lambda_{Ct})$ there. Total mass in $C$ is exactly $\nu(C)b_C$, so no global renormalization occurs. In that same subcell the model rollout has density vector $q^t(x)$. If $q_C^t$ were used instead, the TV would be exactly the aligned comparison value. Allowing the actual model rows changes it by at most $e/2$, uniformly over assignments. Therefore every fixed assignment gives a legitimate world with error at most $R+e$ plus the rational approximation error.

\heading{Collision coupling.}
For both sample laws first draw the $n$ coarse labels independently, including $N_0$ with probability $s_0$. Couple singular cases identically. For each observed $C$, draw iid types with probabilities $b_{Ct}/b_C$ and draw the corresponding normalized suffixes. Cells with $b_C=0$ are never reached by the real sample. For the coarse design, independently choose uniform subcell indices. For the alternative, assign the subcell types by the random permutations and, for each occurrence, independently choose a uniform subcell of the indicated type. This order of sampling works because the coarse labels, type probabilities and suffix distributions are independent of the realized permutations. Given all types and suffixes, conditional on distinct indices within each $C$, permutation symmetry makes the ordered indices uniform over all distinct choices under either construction. One may take $N$ large enough that $N\lambda_{Ct}\ge n$ throughout. Conditional on indices, use the same within-subcell distribution under both laws, namely normalized $\nu$.

The probability of a collision under the design is at most $\binom n2/N$. Under the mixture it is at most
\[
 \binom n2\,\frac1N
       \sum_C \nu(C)^2 \sum_t b_{Ct}^2/\lambda_{Ct}.
\]
This follows by summing the squared masses of subcells for each fixed assignment. A coupling of the distinct parts gives TV at most the sum of the two bounds. There is no assertion that the permutation mixture is itself an iid law.

\heading{Order of limits.}
For any fixed $\xi$, make $e$ and the rational error small enough for the TV of every constructed world to be at most $R+\xi$. They can be made arbitrarily smaller still to meet any desired $n$-sample approximation tolerance. For these choices the coefficient of $1/N$ is finite. Increase $N$ last. Honesty applies separately in every fixed world, so the probability of reporting above $R+\xi$ is at most $\alpha$ in the mixture. The approximation tolerance is arbitrary, giving the same inequality at the original law. Now decrease $\xi$ to zero and use continuity of probability from below.

\heading{Boundary of the theorem.}
If a finite block of actions precedes the reading, apply the construction independently conditional on each initial block, holding its distribution fixed. The resulting limit is the average of the conditional projections. The dual library may likewise use a score and subtract its model price separately for each observed initial block. If the first reading instead has a guaranteed common distribution in the two worlds, our alternatives can violate that guarantee. Appendix~\ref{app:recorded} gives the exact limit for that protocol. Restrictions such as known action probabilities or smoothness with a known modulus also change the class in \eqref{eq:honest}.

\section{Single-run limit for recorded starts}\label{app:recorded}
Write $\mu$ for the law of $X$ throughout this section. Both systems begin with this same law by design. The kernels below are conditional on $X=x$. We suppress the argument $x$. Let $z$ be a probability vector on the suffix paths $\Omega$. Every such vector can be realized by taking its conditional probabilities at observation and action rows, with arbitrary completions at missing prefixes. Let $q$ denote the simulator's observation kernels, $Q^t$ its suffix law under pure strategy $t$, and $\Omega_t$ the set of paths consistent with $t$. A path is in $\Omega_t$ even if its probability under $Q^t$ is zero, provided its actions agree with $t$.

\subsection{A finite program for the lower convex envelope}
Define $\Phi_q(z)=\TV(z,Q^{\pi_z})$, where $\pi_z$ uses the action rows in $z$. These rows are needed only on paths of positive $z$-mass to calculate overlap. The lower convex envelope of $\Phi_q$ equals
\begin{equation}
 C_q(z)=\min_{\substack{a_t\ge0,\ \supp(a_t)\subseteq\Omega_t\\\sum_t a_t=z}}
 \tfrac12\sum_t \norm{a_t-b_t Q^t}_1,\qquad b_t=\sum_\omega a_t(\omega).
 \label{eq:clampLP}
\end{equation}
In fact, split any real law into pure strategies by drawing an independent action at each node in advance and keeping the same observation kernels. The weight assigned to the strategies consistent with any path is the product of the action probabilities on that path. Both physical and simulated path masses have this identical factor. Taking absolute values before or after summing over consistent strategies therefore gives the same TV. This replaces each point in any convex decomposition by pure-strategy points of the same average cost. Combining points of the same strategy can only lower the cost by convexity of the norm. Conversely each feasible solution in \eqref{eq:clampLP} is such a convex decomposition, with law $a_t/b_t$ and mixing weight $b_t$ whenever positive. Compactness gives the minimum.

We can choose solutions measurably in $x$. Parameterize $a_t(\omega)$ as $z(\omega)$ times a simplex of allocation fractions on consistent strategies, one simplex per path. This gives a fixed compact domain and a continuous convex objective in the fractions. Use the smallest-norm construction of Appendix~\ref{app:mixture}. Write $C=\int C_{q_x}(z_x)\,\mu(dx)$. Comparing \eqref{eq:clampLP} with a free choice of strategy weights, then using the unsplit law as a convex decomposition, yields $R\le C\le V$ at equal initial laws.

\subsection{A sharp upper bound on what can be certified}
Suppose $\mu$ is atomless. Partition the space into finitely many measurable cells of mass at most $\delta$. Draw one independent uniform variable per cell. At each $x$ in the cell use this common variable to select a pure strategy $t(x)$ according to the cumulative weights $b_t(x)$ of \eqref{eq:clampLP} in any fixed order. Keep the entire assignment fixed for all records. Use the same initial law $\mu$ and the conditional real law $a_{t(x)}(x)/b_{t(x)}(x)$ wherever the chosen weight is positive. Use the chosen strategy even off support in both systems. This is a valid measurable environment and policy for each fixed assignment. Zero-weight choices can be avoided using half-open intervals.

Under the mixture of assignments, conditional on $n$ starting values in distinct cells, the real suffixes are independent with precisely the design laws $z_x$. The simulator stays fixed. Therefore the joint experiment, including any independent simulator calls, differs in TV from that at the design by at most $\binom n2\delta$. The true error $V_*$ in a random assignment is a sum of independent cell contributions, each in $[0,\mu(\mathrm{cell})]$. Its mean is $C$ and its variance is at most $\delta$. Thus for every honest procedure and $\eta>0$,
\[
   \Pr_{\mathrm{design}}\{L_n>C+\eta\}
       \le \alpha+\binom n2\delta+\delta/\eta^2 .
\]
Take $\delta\downarrow0$ at fixed $n,\eta$, then $\eta\downarrow0$. The lower construction in Appendix~\ref{app:paired} proves sharpness. The conclusion permits full knowledge of $\mu$ and the model. No smoothness across nearby $x$ is assumed.

\pa
\subsection{Computing signed scores}\label{app:signed}
A signed path score $g$ has $\E_zg\le \Phi_q(z)$ for every $z$ if and only if
\begin{equation}
  \E_{Q^t}\max\{g,M_t-1\}\le0
   \quad\text{for each }t,\qquad M_t=\max_{\omega\in\Omega_t}g(\omega).
 \label{eq:signed}
\end{equation}
Pure strategies suffice by the pathwise common-factor argument. At a fixed strategy, decompose a candidate real law into its overlap with $Q^t$ and excess mass. The excess earns at most $M_t$ and costs one per unit. Hence the largest violation is at most the left side of \eqref{eq:signed}. Keep the simulator mass where $g>M_t-1$ and move the rest to a maximizing compatible path to attain the bound. A maximizing path already belongs to the retained set. All such laws are realizable.

Every valid score is at most one pointwise by testing laws concentrated at individual paths. Clipping it from below at $-1$ preserves \eqref{eq:signed}. Indeed, if $M_t\ge0$ the maximum is unchanged and if $M_t<0$ all clipped values remain nonpositive. The supremum of $\E_zg$ over valid scores is $C_q(z)$ by the separating argument in Appendix~\ref{app:scorelibrary} applied to $(z,\Phi_q(z))$. It is attained by compactness after clipping.

\begin{proposition}[Limit on the value of supplying the recorded start]\label{prop:parabola}
If the initial laws agree then $C\le 2R-R^2$. For every $r\in[0,1]$ there is an instance with $R=r$ and $C=V=2r-r^2$.
\end{proposition}
\begin{proof}
At a fixed start put $r=\min_\rho\TV(z,Q^\rho)$ and fix an admissible $g$. For $m\in[0,1]$ and $c=1-2m$, take $B=\{g>c\}$ and $a=Q^t(B)$. The conditional simulator law given $B$ at a pure strategy $t$ is a possible real law of TV $1-a$ if $a>0$. Thus $\int_B g\,dQ^t\le a(1-a)$, also true for $a=0$. This gives
\[
   \E_{Q^t}(g-c)_+\le 2ma-a^2\le m^2 .
\]
The same inequality holds for a minimizing mixture, and $0\le(g-c)_+\le2m$. Hence $\E_zg\le 1-2m+m^2+2mr$. Take $m=1-r$, maximize, and integrate using concavity. For equality let the real response always succeed after a binary action of probability $r$ for action one. The simulator never succeeds after one and succeeds with probability $1-r$ after zero. Its largest overlap is $1-r$, attained by always choosing zero. At the real policy the overlap is $(1-r)^2$. The score given by success minus the model's success probability for the actual action satisfies \eqref{eq:signed} and attains $V$.
\end{proof}

\subsection{Exact values in the running example}\label{app:values}
The first suffix observation $O$ is fair and the action is fair independently of $O$. Order the eight paths lexicographically by $(O,A,Y)$. Write $t=ij$ for the strategy choosing $i$ at $O=0$ and $j$ at $O=1$. A feasible split in \eqref{eq:clampLP} is given by the following weights and nonzero entries of the normalized laws. Omitted entries are zero.
\begin{center}
\begin{tabular}{@{}cccc@{}}
\toprule
$t$& $b_t$ & $(O=0,A=i,Y=0,1)$ & $(O=1,A=j,Y=0,1)$\\
\midrule
$00$ & $3/11$ & $(11,37)/96$ & $(11,37)/96$\\
$01$ & $4/11$ & $(0,5)/16$ & $(11,77)/128$\\
$10$ & $4/11$ & $(11,77)/128$ & $(0,5)/16$\\
\bottomrule
\end{tabular}
\end{center}
Direct substitution gives cost $19/44$. For a matching lower bound take $g=Y-5/8$ at action zero and $g=Y-23/88$ at action one. At $00$ the left side of \eqref{eq:signed} is zero. At $11$ it is $1/8-23/88<0$. At either mixed strategy it is
$\tfrac12[(5/8)(3/8)-(3/8)(23/88)+1/8-23/88]=0$.
The design expectation is $7/8-(5/8+23/88)/2=19/44$.

\pa
\subsection{The largest gap with a single report}\label{app:gap}
The difference $V-C$ concerns one run per recorded start. Throughout this subsection the real and model start laws agree. We use unrestricted real observation rows and controller rows, as in Theorem~\ref{th:pair}. Fix a start $x$. In the next calculation $V_x$ and $C_x$ denote the conditional trajectory error and the value of \eqref{eq:clampLP} at $x$.

\heading{One report before one action.}
Suppose the report has $m$ possible values and the outcome after the action has any finite alphabet. Let $p_i$ be the real probability of report $i$ given $x$. We prove the slightly stronger inequality
\begin{equation}
  V_x-C_x\ \le\ \frac{m-1}{4m}-\frac18\sum_{i=1}^m(p_i-1/m)^2 .
  \label{eq:sharp-gap}
\end{equation}
Thus the largest possible gap requires a uniform real report law. Probabilities can vary with $x$. Integrating gives the first bound in Theorem~\ref{th:gap}.

Draw a strategy $t$ with weight $b_t$ in a minimizing split \eqref{eq:clampLP}, omitting zero weights. In this component the real law is $a_t/b_t$ and the model law is $Q^t$. Let $r_i$ be its real probability of report $i$, so $\E_t r_i=p_i$. Write $f_{iy}$ and $g_{iy}$ for the component laws' respective masses at report $i$, action $t(i)$ and outcome $y$, before multiplying by $b_t$.

For each report with $p_i>0$, the true policy chooses action $u$ with probability $\sum_{t:t(i)=u}b_t r_i/p_i$. The model's mass at $(i,u,y)$ is therefore the sum of $b_t(r_i/p_i)g_{iy}$ over these strategies. The real mass sums $b_t f_{iy}$ over the same set. Taking the minimum after summing gives at least the sum of the separate minima. Reports with $p_i=0$ have no overlap and can be omitted from the ratios. Since $\min(a,sb)\ge\min(1,s)\min(a,b)$ for $a,b,s\ge0$, subtracting the two overlaps gives
\begin{align*}
 V_x-C_x &\le \E_t\sum_{i:p_i>0}\sum_y
  [\min(f_{iy},g_{iy})-\min(f_{iy},r_i g_{iy}/p_i)]\\
 &\le \E_t\sum_i h_i,\qquad
 h_i=\begin{cases}r_i(1-r_i/p_i)&r_i<p_i,\\0&r_i\ge p_i.\end{cases}
\end{align*}

\heading{A bound for a random probability vector.}
Set $\sigma=\sum_i(p_i-1/m)^2$ and $w_i=2r_i-p_i$. For each realization of $r$, choose $j$ with largest $p_j$ among the indices where $r_j\ge p_j$. This set is nonempty because both vectors sum to one. For such indices $(p_i-p_j)w_i\le0$ and $h_i=0$. For the others, $4h_i=p_i-w_i^2/p_i$ and completing the square gives
\[
 (p_i-p_j)w_i+4h_i\le p_i+p_i(p_i-p_j)^2/4\le p_i+p_i\sigma/2.
\]
The last step uses $(p_i-p_j)^2\le2[(p_i-1/m)^2+(p_j-1/m)^2]\le2\sigma$ for $i\ne j$. Since $\sum_i w_i=1$ and the indices with $r_i<p_i$ have total $p$-mass at most $1-p_j$,
\[
 \sum_i p_iw_i+4\sum_i h_i
 =p_j+\sum_i[(p_i-p_j)w_i+4h_i]\le 1+\sigma/2 .
\]
Now $\E_t w_i=p_i$ and $\sum_i p_i^2=\sigma+1/m$. Taking expectations proves \eqref{eq:sharp-gap}, including the case of zero report probabilities.

\heading{Equality.}
For $m\ge2$ let both report laws be uniform. Take action zero with probability $a=(m-1)/(2m)$ at every report. The real success probabilities under actions zero and one are $(1,2/(m+1))$ and the model probabilities are $(1/2,1)$. Directly $V_x=3a/2$. Failure after action one has real probability $a$ and model probability zero for every controller. Hence $C_x\ge a$.

Give each of $m$ strategies weight $1/m$. Strategy $j$ takes action one only at report $j$. Its real component gives that report probability $(m+1)/(2m)$ and every other report $1/(2m)$, keeping the real success rows fixed. The mixture recovers the log. At report $j$ the two laws overlap by $1/m$ and at each other report by $1/(2m)$. Each component thus costs $a$, giving $C_x=a$ and $V_x-C_x=a/2$. Repeat this construction at all starts. For $m=1$ the gap is zero.
\pa
\subsection{A bound for any finite horizon}\label{app:horizoncap}
At a fixed start and on each complete path, let $p,q$ denote the products of real and model observation probabilities. Let $d,b$ denote the action products under the true and a replacement controller. The increase in overlap when the model uses the replacement is at most
\begin{equation}
 \min(dp,bq)-d\min(p,q)\le bp/4 .
 \label{eq:pathcap}
\end{equation}
Indeed, if $q\ge p$ the increase is nonpositive. Otherwise $p>0$. Put $s=q/p$. Bound the first minimum by the weighted average $s\,dp+(1-s)bq$. After subtracting $dq$ this leaves $bp\,s(1-s)\le bp/4$.

The products $bp$ sum to one because the replacement policy can act in the real system. Summing and integrating over the shared start law gives $V-R\le1/4$, hence $V-C\le1/4$. The preceding family approaches this value as $m$ increases. The bound concerns the gap between the population error and the ordinary limit. At a fixed sample size a particular test may fall farther short.

\subsection{An upper confidence bound on trajectory error}\label{app:upper}
To conclude that a model meets a tolerance, one needs an upper bound on $V$. This differs from the upper bound on $C$ in Section~\ref{sec:cart}. Let the model be known and let $X$ be a recorded start. The same controller acts on recorded histories in both systems. Use $p,q,d$ from \eqref{eq:pathcap} and write $q_{\rm obs}$ for $q$ evaluated on the observed continuation. Since $\min(p,q)\ge pq$,
\begin{equation}
 V=1-\E_X\sum_{\omega}d\min(p,q)
 \ \le\ 1-\E_X\sum_{\omega}dpq
 =\E_{P^\pi}(1-q_{\rm obs})=:U .
 \label{eq:upper}
\end{equation}
Here $\omega$ ranges over continuations. With $n$ independent records, a valid upper bound at risk $\alpha$ is
\[
 \widehat U_n=\min\left\{1,\ \frac1n\sum_{\ell=1}^n(1-q_{{\rm obs},\ell})
                 +\sqrt{\frac{\log(1/\alpha)}{2n}}\right\}
\]
by Hoeffding's inequality. It converges almost surely to $U$. For deterministic real observations $p$ is zero or one, so $U=V$. With noisy observations even a perfect model can have large $U$. A single fair binary observation shared in law gives $U=1/2$ and $V=0$.

For example, on the 262,144 validation runs for the first refit of the CartPole history model, the mean of $1-q_{\rm obs}$ was $.63257$. The retrospective upper bound at risk $.025$ is $63.52\%$, far above the $2.43\%$ reference estimate of TV in Table~\ref{tab:lead}. Even a good model can assign little probability to any one realized path.

\heading{Limit with one real continuation.}
For an atomless real start law and unrestricted real observation rows, every uniformly valid upper confidence bound $U'_n$ satisfies $\Pr\{U'_n<U\}\le\alpha$ at every system, even with the entire controller known. Uniform coverage determines this limiting value. Individual procedures can have different margins at finite sample sizes.

Partition the start space into cells of mass at most $\delta$. For each cell and each observation node draw an independent uniform number. At every $x$ in the cell, use that node's number to sample from the true row there by inverse transform. Fix the assignment, making the new real observations deterministic at each $x$. The controller, model and start law are unchanged. On distinct sampled cells, averaging over assignments gives the original record distribution because each visited node uses an independent number. A repeated cell has probability at most $\binom n2\delta$.

In the assigned system the error is its mean of $1-q_{\rm obs}$. Across assignments this has expectation $U$ and variance at most $\delta$ by independence across cells. Uniform coverage in every assigned system and Chebyshev's inequality give, for every $\epsilon>0$,
\[
 \Pr\{U'_n<U-\epsilon\}\le\alpha+\binom n2\delta+\delta/\epsilon^2 .
\]
Let $\delta$ and then $\epsilon$ decrease to zero. This argument places no restriction on the controller beyond the shared recorded history. It relies on the freedom to vary the real dynamics across nearby starts.

\heading{Generated starts.}
\citet[Theorem 1.1]{horebarber} prove triviality of distribution-free TV upper bounds in the two-sample problem when the distributions share no atoms. Their empirical resampling argument also applies to Theorem~\ref{th:many} with a known model. Replace the real start law by the empirical law of $M$ independent starts. Every realization has TV one because the model start law is atomless. Averaging over the $M$ starts recovers the original experiment except for repeated indices, of probability at most $\binom n2/M$. As $M\to\infty$ this gives $\Pr\{U'_n<1\}\le\alpha$.

\pa
\section{Independent repeats and simulator replies}\label{app:paired}
With \emph{sampling access}, the evaluator receives independent model draws at each visited observation row after $X$, conditional on the real history. For generated starts, each sampled unit also includes one independent model start. Honesty must hold for every allowed model. Two replies per visited row suffice to attain the limits for single runs. One per row suffices for pairs. These claims give no uniform rate across continuous starts.

\subsection{A finite conditional experiment}
Use $\Omega$ for the finite suffix of observations and actions after the initial reading $X$. Given $X=x$, write $z$ for its real law, $w$ for its model law under the same policy, and $u_m$ for the law of the real suffix augmented by $m$ independent model replies at every visited observation node. No action replies are used. Sampling uses the real prefix, regardless of earlier replies. The unknown real and model kernels and the policy range over a compact product of simplexes. Each of $z,w,u_m$ is a continuous function of these parameters. When $z(\omega)>0$, the policy probabilities along $\omega$ can be read from $z$, and the model probabilities there can be read from the reply marginals at reached prefixes in $u_m$. Thus $u_1$ identifies $w(\omega)$ on the support of $z$. This suffices to identify
\begin{equation}
 \phi(t,z,w)=\sum_{\omega\in\Omega}
                \big[t z(\omega)-(1-t)w(\omega)\big]_+,\quad 0\le t\le1.
 \label{eq:phi}
\end{equation}
At zero real masses every corresponding term is zero. In particular $\Phi_q(z)=\TV(z,w)=2\phi(1/2,z,w)$ depends only on $z$ and the model rows $q$, including when some policies are undefined off support. Each of these induced functions on its compact image is continuous. To see this, take a convergent sequence of image points. Any subsequence has parameter representatives with a converging subsubsequence by compactness. All such limits yield the same target value by identification.

\subsection{A score library lemma}\label{app:scorelibrary}
Let $\mathcal K$ be a compact set of pairs $(v,s)$ with $v$ a finite probability vector and $0\le s\le1$. For each feasible $v$ define
\[
 h(v)=\min\{s:(v,s)\in\operatorname{conv}\mathcal K\}.
\]
By finite-dimensional convexity the hull is compact. The function $h$ is a supremum of a countable library of linear scores $g\cdot v$ satisfying $g\cdot v\le s$ throughout $\mathcal K$. Indeed for any rational vector $a$ use
\[
 g=a+\left[\min_{(v',s')\in\mathcal K}(s'-a\cdot v')\right]\mathbf1 .
\]
The scores are admissible. Strictly separate $(v,h(v)-\delta)$ from the hull. The separating affine functional has nonzero coefficient on the last coordinate, with sign fixed by the hull point $(v,h(v))$. Scaling it gives an affine minorant exceeding $h(v)-\delta$ at $v$. Rational approximation of its slope and adjustment of the intercept as displayed above prove the assertion. Include the zero score.

For an observation $X$ of arbitrary law, one may choose these scores differently on cells of any finite partition from a fixed countable generating algebra. This still gives a countable library. Its supremum of expectations is the integral of $h(v_x)$ whenever $v_x$ is a measurable family of feasible vectors. To verify this, first maximize among the first $K$ scores at each $x$, breaking ties by order. Approximate the finitely many measurable selection sets in probability by algebra sets. Taking the first matching set gives a partition with arbitrarily small extra loss since the first $K$ scores are bounded. Now let $K$ increase and use monotone convergence.

If each library score has a per-record unbiased implementation $Z_i$ in a known interval of length $b_i<\infty$, use
\[
 \max\left\{0,\ \max_{i\le n}
 \left(\bar Z_i-b_i\sqrt{\frac{\log(n/\alpha_n)}{2n}}\right)\right\},
 \qquad \alpha_n=\alpha/[n(n+1)] .
\]
The interval need not be the same for different scores. By the union bound and Borel--Cantelli the statistic does not exceed the supremum of expected scores eventually almost surely. By the strong law for each fixed score it converges to that supremum. It is honest at every $n$ by Hoeffding's inequality. The library and its intervals are fixed before seeing the validation data. All scores may use the same data.

\subsection{Paired physical runs}
With a recorded start, $X$ has the same law in both worlds and the target is the average of $\Phi_q(z)$. Draw two conditionally independent real suffixes at each sampled $X$, with independent replies and independent action randomness. Then $v=u_1\otimes u_1$. Use the library with $\mathcal K$ the feasible set of $(u_1\otimes u_1,\Phi_q(z))$. If a mixture represents the observed $v$, its components $u_i$ satisfy
\[
      \sum_i\lambda_i u_i=u_1,\qquad
      \sum_i\lambda_i u_i u_i^\top=u_1u_1^\top .
\]
The first identity follows by marginalization. Every coordinate has zero variance in this mixture. Hence every positive-weight component has $u_i=u_1$. The target is identical in all of them. The library therefore attains $V$.

\heading{Generated first observation.}
Write $\mu,\nu$ for the real and model laws of $X$, $\sigma=(\mu+\nu)/2$ and $t=d\mu/d(\mu+\nu)$. Now $V=2\int\phi(t,z,w)\,d\sigma$. Each independent unit gives a real $X$ with paired augmented suffixes, and an independently sampled model first reading $\widetilde X\sim\nu$. For the geometry, use
\[
             v=(t\,u_1\otimes u_1,1-t),\qquad s=\phi(t,z,w).
\]
At $t>0$, a representation by $\sum_i\lambda_i v_i=v$ forces $u_i=u_1$ for all contributing real components, by the same zero-variance argument with weights $\lambda_i t_i/t$. The function $t\mapsto\phi(t,z,w)$ is convex, fixed by $u_1$ for all $t$, and vanishes at zero. Thus $\sum_i\lambda_i s_i\ge s$ by Jensen's inequality, including any components with $t_i=0$. At $t=0$ the result is immediate. To implement a score $(g_x,c_x)$ on this vector, take $g_X$ on the observed pair and add $c_{\widetilde X}$. Its expectation is exactly twice the integral of the corresponding linear form against $\sigma$. Each such statistic is bounded, and the library attains $V$. No model replies on unvisited branches or knowledge of $\mu,\nu$ are needed.

\subsection{One physical run and two simulator replies}
For a recorded start take $v=u_2$ and $s=\Phi_q(z)$. Consider any mixture of augmented laws giving $u_2$. Conditional on any visited observation prefix $h$, take a candidate symbol $y$ and write $d_i$ for the probability assigned to it by the model in component $i$. The probability of the first reply equalling $y$ and the probability of both equalling $y$ give
\[
      \sum_i r_i d_i=q_h(y),\qquad
      \sum_i r_i d_i^2=q_h(y)^2 ,
\]
where $r_i$ are the mixture weights conditional on reaching $h$. Thus every component reaching $h$ has the same model row there. The unvisited rows of that component may be replaced by the design rows without altering its augmented law or target. With $q$ fixed, the map $z\mapsto u_2$ is linear and $z$ is a marginal. Hence the minimum mixture value is exactly the lower convex envelope of $\Phi_q$ in $z$, denoted $C_q(z)$.

For a generated first observation use $(v,s)=((t\,u_2,1-t),\phi(t,z,w))$. Apply the preceding argument with weights proportional to $\lambda_i t_i$. After replacing unvisited model rows, every component with $t_i>0$ uses the same $q$. For $t_i=0$ we are free to choose the entire suffix, so also use $q$. By convexity of the positive part,
\[
 \sum_i\lambda_i \phi(t_i,z_i,w_i)
  \ \ge\ \sum_\omega [t z(\omega)-\textstyle\sum_i\lambda_i(1-t_i)w_i(\omega)]_+
  \ \ge\ \min_{\rho}\sum_\omega[t z(\omega)-(1-t)Q^\rho_x(\omega)]_+ .
\]
The model combination in the first line is attainable by a history policy after normalization, as in Appendix~\ref{app:mixture}. At $t=1$ the inequality is immediate. Integrating gives at least $R$. For equality take a minimizing mixture $\lambda'_j$ of pure strategies for $Q_x^\rho$. Split $t z$ into aligned masses $z'_j$ proportional to their comparator contributions, assigning paths with zero comparison probability to consistent strategies. Use component weights $\lambda_j=\|z'_j\|_1+(1-t)\lambda'_j$ and $t_j=\|z'_j\|_1/\lambda_j$, omitting zero weights. Each real conditional law is the normalized $z'_j$ when nonzero. The weighted real mass is $t z$, and the signed differences align on every path. This proves equality and the library yields the claimed sampler guarantee for any first-reading laws.

\subsection{A counterexample with one real run and one reply per row}\label{app:one-reply}
Here the interface returns one independent response at each observation row on the logged continuation. The evaluator has no information about unvisited rows. Take a uniform start $X$ on $[0,1]$, two real bits $O,Y$, and no actions. Under both starting protocols let the model's first bit be fair. At the design the real first bit is fair, $\Pr(Y=1\mid O)=3/4$ and the model returns one with probability $1/4$ at either second row. All three functionals $R,C,V$ equal $1/2$.

Divide the starts into $2N$ equal cells and group the cells in pairs. Independently in each pair, randomly permute two types. Freeze this assignment for the whole experiment. At the two types set the real probability of $O=1$ and model probability of $Y=1$ after $O=1$ to $(2/5,2/5)$ and $(3/5,3/20)$ respectively. All other conditional probabilities stay as before. For a single record the law including the model replies is unchanged after averaging over the type. Indeed, the real first bit averages to a fair bit and
\[
   \tfrac12\big[(2/5)(2/5)+(3/5)(3/20)\big]=(1/2)(1/4).
\]
This matches the entire joint law of the first bit and the visited model reply. The real second bit and model first reply use the original, independent randomness.

In either type the positive difference between real and model path probabilities occurs precisely at $Y=1$. Averaging gives $V=3/4-(1/2)(1/4)-(1/2)(11/40)=39/80$ for every fixed assignment. For $n$ logged runs, the sample law of the mixture is within $\binom n2/N$ in TV of the design by the probability of two starts entering the same pair of cells. Independent model starts, where supplied, are uniform and reveal no type. Honesty over unknown model samplers therefore forces $\Pr_{\rm design}(L_n>39/80)\le\alpha$ by letting $N$ grow. Two replies distinguish the mixture since the probability of $O=1$ and two ones in the second row increases by $3/400$. The finite equalities for all 16 augmented records are checked in \texttt{Logged.lean}. This example concerns unknown model kernels. The construction changes the model between worlds.

\pa
\subsection{A bounded score for independent pairs at a specified design}\label{app:pairedscore}

\begin{proposition}\label{prop:pairtouch}
For any fixed finite suffix design $(z,w)$, including zero masses,
a bounded signed score of two conditionally independent copies of
$u_1$ has expectation $\TV(z,w)$ at the design and expectation at
most $\TV(z',w')$ at every other suffix law pair. It uses one reply
per visited observation and no policy queries.
\end{proposition}

\begin{proof}
Fix $A=\{\omega:z(\omega)>w(\omega)\}$. For each $\omega\in A$ write
$w(\omega)=\prod_{i=1}^T r_i$ for the model row probabilities along
the path, including policy rows. Here $T$ may depend on the path.
Let $p_i=z(h_i)>0$ be the real probability of the prefix just
before row $i$. Primes denote the actual probabilities in any fixed
fiber. All unprimed quantities are constants of the chosen score.

For each of the two records $j$, let $B_{ij}$ indicate that it
reaches $h_i$. At an observation let $Y_{ij}$ indicate that the first
reply equals the next symbol specified by $\omega$. At an action use
the actual logged action for that indicator. Set
\[
 D_{ij}=B_{ij}-p_i,\qquad F_{ij}=B_{ij}(Y_{ij}-r_i),
\]
taking the product to be zero on a missed prefix. Their conditional
means given the start are $d_i=p'_i-p_i$ and $f_i=p'_i(r'_i-r_i)$.
Put $a_i=\prod_{\ell\ne i}r_\ell$ and form
\begin{equation}
 H_\omega=w(\omega)+
 \sum_i a_i\,\frac{F_{i1}+F_{i2}}{2p_i}
 +(T+1)\sum_i\frac{D_{i1}D_{i2}+F_{i1}F_{i2}}{p_i^2}.
 \label{eq:pairupper}
\end{equation}
We claim that $\E(H_\omega\mid X)\ge w'(\omega)$, with equality at
the design. Write $u_i=r'_i-r_i$. The identity
$p_i u_i=f_i-d_i u_i$ and $|u_i|\le1$ imply
\[
 |u_i|\le\frac{|f_i|+|d_i|}{p_i},\qquad
 |u_i-f_i/p_i|\le\frac{2(f_i^2+d_i^2)}{p_i^2}.
\]
These hold even if $p'_i=0$. The product function on $[0,1]^T$ has
zero diagonal second derivatives and off-diagonal second derivatives
bounded by one in magnitude. Taylor's formula along the segment from
$r$ to $r'$ and $2|u_i u_j|\le u_i^2+u_j^2$ give
\[
 \prod_i r'_i
 \le \prod_i r_i+\sum_i a_i u_i+\frac{T-1}{2}\sum_i u_i^2
 \le \prod_i r_i+\sum_i a_i f_i/p_i
                   +(T+1)\sum_i(f_i^2+d_i^2)/p_i^2 .
\]
The right side is the conditional expectation of \eqref{eq:pairupper}
by independence between records given the start. At the design all
$d_i,f_i$ vanish, proving the claim.

For real suffixes $\omega_1,\omega_2$ the required score is
\[
 G=\tfrac12\big(\ind_{\{\omega_1\in A\}}+
                  \ind_{\{\omega_2\in A\}}\big)
           -\sum_{\omega\in A}H_\omega .
\]
Its conditional expectation is bounded by
$z'(A)-w'(A)\le\TV(z',w')$, with equality at the design. All sums
are finite and the denominators use only positive design prefix
probabilities.
\end{proof}

For example, a deterministic range bound is
$1+\sum_{\omega\in A}\sum_i[2/p_i+4(T+1)/p_i^2]$.
Integrate conditional validity over $X$ and apply Hoeffding's inequality
to the $n$ independent pair scores. With range bound $B$, the empirical
mean less $B\sqrt{\log(1/\alpha)/(2n)}$ is honest. At a homogeneous
design, with probability at least $1-\beta$ the mean is within
$B\sqrt{\log(1/\beta)/(2n)}$ of its expectation on the lower side.
This proves the paired upper bound in Theorem~\ref{th:actionrates} for recorded starts.
The constant can grow substantially when positive design prefixes
are rare. The rate is pointwise in the design.

\pa
\section{One logged comparison per independent run}\label{app:sweep}
Suppose every run records the entire trajectory and one extra bit. The controller can compute the probabilities of its issued commands conditional on the recorded histories and multiply them. The evaluator knows the sample size and the order of independent runs. The schedule is fixed before data collection and can be used for different models and pilot choices. The same confidence guarantee for a data-dependent choice among many audits requires a simultaneous correction or fresh validation. This setting differs from the agreement measurement in Appendix~\ref{app:agreement}, which needs an extra draw and no evaluation of the action probability.

\begin{theorem}[A comparison bit for future audits]\label{th:sweep}
For either starting protocol, on $n$ independent, identically distributed runs with a finite continuation, take $t_0=0$ and $t_i=n^{(i-n)/(n-1)}$ for $1\le i\le n$, $n\ge2$. At run $i$ save $\chi_i=\ind\{D_i>t_{i-1}\}$. For any fixed known model there is an honest procedure converging almost surely to $V$ at every admissible law. The design-specific shortfall is $\Theta(n^{-1/2})$ at the positive designs of Section~\ref{sec:rates} with $V>0$.

Conversely, if all runs use a common deterministic encoder of fixed finite alphabet size, some positive design prevents consistency. The encoder may use the entire trajectory and the controller table at its start, and may vary with $n$. It has no run index or external randomness.
\end{theorem}

\subsection{An exact expectation identity}
For an action sequence along path $\omega$ let $D(\omega)$ and $G(\omega)$ be the respective products of probabilities for the actual and surrogate controllers. Paths include $X$. The real law gives $D>0$ almost surely. Let $0=t_0<t_1<\cdots<t_n=1$ be known. At position $i$ log
$\chi_i=\ind\{D(\omega_i)>t_{i-1}\}$. The score may use any fixed measurable event payoff $0\le f\le1$, surrogate $\gamma$ and cutoff $a>0$. Define
\[
   k_g(t)=\min(1,g/t)\ (t>0),\qquad k_g(0)=1,\qquad
   \Delta_i(g)=k_g(t_{i-1})-k_g(t_i).
\]
The model price $c_i$ is $\E_{Q^\gamma}f$ for generated starts. With a recorded start it is the model expectation under $\gamma$ conditional on $X_i$. Set
\[
 S_i=f(\omega_i)\ind\{G(\omega_i)\ge a\}
            [1-n \chi_i\Delta_i(G(\omega_i))]-c_i .
\]
In this display the action probabilities in $G$ are those of the surrogate, evaluated on the \emph{real} history. The price instead uses the model's own histories. For any fixed $D>0$ there is a unique $j$ with $t_{j-1}<D\le t_j$. For that same path, summing its debits over all positions gives
\[
       \sum_{i=1}^n\ind\{D>t_{i-1}\}\Delta_i(G)=1-k_G(t_j).
\]
Independence and the common path law allow evaluation of the mean of the $n$ different score functions on a common generic path in expectation. Writing $T(D)=t_j$,
\begin{equation}
 \frac1n\sum_i \E S_i
   =\E_{P^\pi}\big[f\ind\{G\ge a\}\min(1,G/T(D))\big]-\E_{Q^\gamma}f
   \le V .\label{eq:sweep}
\end{equation}
For the inequality, complete the clipped payoff by zero where $D=0$. It lies in $[0,1]$, and its expectation under $Q^\pi$ is at most $\E_{Q^\gamma}f$, since $D\min(1,G/T(D))\le G$. This uses the common probability product for the recorded-history policy in the two worlds. The identity concerns the average expectation. A single $S_i$ can have a different expectation, including one above $V$. The ordering must be independent of the paths, and the bit must stay attached to its assigned threshold.

\subsection{One schedule and a single consistent procedure}
For $n\ge2$ take $a=1/n$ and $t_i=n^{(i-n)/(n-1)}$ for $1\le i\le n$. The first debit vanishes when $G\ge a$. Every subsequent debit lies in $[0,b_n]$ where $b_n=1-n^{-1/(n-1)}$. Indeed, if $g$ is between successive endpoints the drop is at most $1-t_{i-1}/t_i$. Below both endpoints the drop is smaller, and above both it is zero. Hence
\[
        -B_n\le S_i\le1,\qquad B_n=\max(1,n b_n)\le\max(1,2\log n).
\]
The first range bound follows from $c_i\le1$. This controls large inverse weights even if issued commands can be arbitrarily unlikely. The equal-spacing variant with cutoff $a$ has $B_n\le\max(1,1/a)$ by the same calculation.

Take a countable library of $(f,\gamma)$ consisting of rational-valued simple payoffs and rational action rows on finite partitions of $X$ from a countable generating algebra, separately at each finite continuation node. For a given pair, \eqref{eq:sweep} converges by bounded convergence to
\[
        \E_{P^\pi}[f\min(1,G/D)]-\E_{Q^\gamma}f .
\]
This uses $D>0$ almost surely and $T(D)\to D$ for each fixed $D>0$, including when $G=0$. The supremum over the library is $V$. To see this, approximate a maximizing event and $\pi$ simultaneously on every path and at every decision, almost everywhere for $\mu+\nu$. Such sequences follow by approximation in measure and subsequence extraction on the finite tree. The real integrand tends to the maximizing event, and the model path masses converge to those under $\pi$. Apply dominated convergence.

At size $n$ use the largest empirical mean of the first $n$ members minus
$(1+B_n)\sqrt{\log(n^2(n+1)/\alpha)/(2n)}$, truncated below at zero. This has failure probability at most $\alpha/(n(n+1))$ by Hoeffding for independent bounded observations, which need not have the same law. The penalty vanishes. Summability prevents eventual overstatement almost surely, and the analogous lower-tail argument for every fixed member proves convergence to $V$. This is a triangular experiment with a specified horizon. Almost sure convergence holds for any coupling of the experiments across $n$. For an indefinite stream, use consecutive blocks of sizes $2^j$ with their own schedules. Report the last completed block's estimate, using its size as $n$. It contains a constant fraction of all runs after the first completed block. This version needs no advance knowledge of the stopping horizon. The fixed-sample guarantees alone do not justify optional stopping.

\subsection{Local precision without a positivity assumption}
At a specified design choose $f$ attaining $V$ and $\gamma=\pi$. As in Section~\ref{sec:rates}, tuning concerns the law at which power is measured. The procedure must remain honest when the true controller differs from this chosen $\gamma$. At the design $G=D$. If $D\ge1/n$, then $D/T(D)\ge1-b_n$. Moreover,
\[
     \Pr_{P^\pi}\{D<1/n\}\le |\Omega|/n ,
\]
where $\Omega$ is the finite continuation alphabet. Conditional on the start, the path probability is at most its action product. Thus the average score expectation is at least $V-b_n-|\Omega|/n$. The dependence on the tree can be large.

The range bound alone would lose a logarithmic factor in accuracy. At the design, only the crossing interval can give a nonzero debit for a given path. Therefore $n^{-1}\sum_i\E S_i^2\le2+2B_n^2/n=O(1)$ by averaging over positions first. For a deterministic stake $\lambda=1/(4\sqrt n)$ one has $\lambda B_n\le1/2$. Under any admissible law
\[
        \E\prod_i\frac{1+\lambda S_i}{1+\lambda V}\le1
\]
by independence, \eqref{eq:sweep} and the arithmetic--geometric mean inequality. Invert the product at $1/\alpha$ to obtain an honest lower bound. Since $\log(1+u)\ge u-u^2$ for $u\ge-1/2$ and $\exp(u)\ge1+u$, it is at least
\[
          \bar S-\lambda n^{-1}\sum_i S_i^2-\log(1/\alpha)/(n\lambda).
\]
At the design use Chebyshev on $\bar S$ and Markov on the average of the squares, allocating $\beta/2$ to each. This gives $O(n^{-1/2})$ shortfall for fixed $\alpha,\beta$. The upper order holds even at nonhomogeneous designs. On the positive homogeneous designs of Theorem~\ref{th:mainrates}, it is sharp for $V>0$. Mix the real continuation law with weight $\varepsilon$ of the model continuation under the same policy. This is a valid environment by conditioning on prefixes. All action rows and hence the encoding as a function of path are unchanged. The error falls by $\varepsilon V$ while the per-run chi-square divergence is $O(\varepsilon^2)$ by finite positive support. Take $\varepsilon$ a sufficiently small constant times $n^{-1/2}$. The testing lower bound follows by product divergence and TV comparison.

\subsection{Limits of a fixed finite encoding}\label{app:fixedcode}
Fix the binary example of Section~\ref{sec:setting}, except that the probability of command zero after report one is a parameter $\theta$ and remains $1/2$ after report zero. Let $X$ be uniform on $[0,1]$. At a given size $n$, suppose every run uses the same measurable deterministic function of $x$, its continuation path and the policy table \emph{at that start}, with at most $K$ possible messages. It may know the model and $n$. It has no record index, extra randomness, other runs or external policy information. We allow a different such function at every $n$, with $K$ fixed.

For each $x$, the list of messages on the eight possible paths has at most $K^8$ values as $\theta$ ranges over a grid of $2K^8+1$ distinct points in $[1/4,3/4]$. Three grid points $\theta_-<\theta_0<\theta_+$ must give the same list. There are finitely many triples. Hence for infinitely many $n$ one fixed triple has an equality set $E_n$ of Lebesgue measure at least the reciprocal of the number of triples. The design uses $\theta_0$ everywhere. Its rows are constant, positive and have no tied path probabilities.

Write $r=(\theta_0-\theta_-)/(\theta_+-\theta_-)$ and choose $b=r+\eta$ with $\eta=\min(r,1-r)/8$. On $E_n$ mix two types with probabilities $b,1-b$ using $\theta_+,\theta_-$ respectively. Change the \emph{real} probability of report one in the two types to
\[
          u_+=r/(2b),\qquad u_-=(1-r)/(2(1-b)).
\]
The model still emits a fair report. The identities $b u_++(1-b)u_-=1/2$ and $b u_+\theta_++(1-b)u_-\theta_-=\theta_0/2$ preserve the entire ordinary record law in the mixture. The messages also agree path by path. Outside $E_n$ leave the design unchanged. In both types the probability of either real report lies in $[.4,.6]$. Consequently the positive differences between real and model path probabilities occur precisely at $Y=1$. In the mixture the real success probability stays fixed, while the model's average success probability increases by
\[
           \mu(E_n)\,\eta(\theta_+-\theta_-)/4 .
\]
This is uniformly bounded below by some $c>0$ along the subsequence.

Partition $E_n$ into cells of mass at most $\delta$ and choose one independent type per cell, fixed across all records. The mixture of sample laws differs from the design by at most $\binom n2\delta$. The variance of the error of the assigned world is at most $\delta$. As in Appendix~\ref{app:recorded}, first let $\delta\downarrow0$ at fixed $n$. Every honest audit at the stated design satisfies $\Pr(L_n>V-c/2)\le\alpha$ along the subsequence. The construction works under both starting protocols. It shows that the order of the quantifiers matters. We fix a common encoding scheme first, then find a design where it fails. A code tailored to a particular design can work well there. Stochastic encodings such as an extra action draw are outside this converse.

\pa
\section{Controller inspections and statistical precision}\label{app:budget}

Consider a budget of $k$ disclosures among $n$ independent ordinary records, $1\le k\le n$. A disclosure is attached to one sampled start. It may reveal the \emph{entire} controller table at that start. The auditor can choose up to $k$ distinct records adaptively after seeing the ordinary sample, using previously disclosed rows and independent randomness. The index choice cannot itself depend on undisclosed controller information. The model is known at evaluation. No assumption on which starts are similar enters the honesty requirement.

For the upper bound we use a strictly smaller interface. On a fixed set of $k$ positions the controller writes one bit per position using only the recorded path, its own probabilities, the index and a public schedule. Neither the model nor a fitted surrogate is needed when these bits are written. If a pilot is used it consists of ordinary records disjoint from those used to construct the final statistic. The pilot still counts towards $n$.

\begin{theorem}[Partial disclosure]\label{th:budget}
At the positive homogeneous designs of Section~\ref{sec:rates} with $V>B_0$, the shortfall in Appendix~\ref{app:actionrates} satisfies, for either starting protocol,
\[
   d_{n,k}=\Theta\!\left(n^{-1/2}+k^{-1}\right),\qquad 1\le k\le n .
\]
The lower bound allows adaptive access to full tables. One fixed sequence of procedures attains the upper order at every such design with only the preassigned comparison bits. Constants may depend on the design and confidence levels. If $V=B_0>0$ the rate is $\Theta(n^{-1/2})$ already with zero disclosures.
\end{theorem}

\subsection{A finite-sample lower bound even for adaptive full-table queries}\label{app:mask}
The next result also covers heterogeneous designs, ties and zero probabilities. Write $B_0=R$ when $\nu$ is atomless and the model generates its own start, and $B_0=C$ when $\mu$ is atomless and the start is supplied. Unknown policies and dynamics are unrestricted as in Section~\ref{sec:setting}.

\begin{theorem}[Tolerance and power]\label{th:budgetpower}
For every $n$, every law in the corresponding protocol, and every honest procedure with $0\le k\le n$ local controller disclosures, one has
\begin{equation}
  \Pr\{L>B_0+p(V-B_0)\}\le \min\{1,\alpha p^{-k}\},\qquad 0<p<1 .
  \label{eq:budgetpower}
\end{equation}
This includes adaptive choices among the recorded starts and full local policy tables. When $k=0$, sending $p$ down to zero recovers the ordinary-log upper bounds.
\end{theorem}

\begin{proof}
We construct a random world with two properties. Its error concentrates near or below $pV+(1-p)B_0$. Its transcript law contains a portion of the original experiment of weight at least $p^k$, up to a vanishing error. We fix $n,k,p$ throughout. The simulator stays fixed.

\heading{Local mixtures.}
In the generated protocol keep the part of the real log law singular in $X$ with respect to $\nu$ unchanged for now. Use $N_0,s_0,z(x),q^t(x)$ as in Appendix~\ref{app:mixture}. Off $N_0$, real path masses are densities $z(x)$ with respect to $\nu$, with $m(x)=\|z(x)\|_1$ and $\int m\,d\nu=1-s_0$. Write $w(x)$ for the model path probabilities under the original policy.

For $\varepsilon>0$ choose a measurable minimizing vector of strategy weights in \eqref{eq:projmeasure} and mix in weight $\varepsilon$ of the uniform distribution on strategies, taking $\varepsilon<1$. Denote these positive weights by $\lambda_t(x)$. This increases the integrated distance by at most $\varepsilon$. At each $x$ split $z(x)$ into $z_t(x)$ by the proportional construction of \eqref{eq:align}, assigning zero-denominator paths to the first compatible strategy. This gives measurable nonnegative vectors with sum $z(x)$ and
\[
 \tfrac12\sum_t\|z_t(x)-\lambda_t(x)q^t(x)\|_1
  =\tfrac12\left\|z(x)-\sum_t\lambda_t(x)q^t(x)\right\|_1 .
\]
Selecting $t$ with probability $\lambda_t(x)$ gives the real density vector $z_t(x)/\lambda_t(x)$ and the model conditional vector $q^t(x)$. Both use the same controller $t$. The real suffix law is obtained by normalizing the vector and conditioning on prefixes. A zero vector needs only arbitrary compatible dynamics. The real mass at a location is bounded by $M m(x)$ with $M=|\mathcal T|/\varepsilon$.

In the recorded protocol use $\nu=\mu$, $s_0=0$, $N_0=\varnothing$, $m(x)=1$, and the minimizing strategy split from Appendix~\ref{app:recorded}. Select strategy $t$ with probability $\lambda_t(x)=\|a_t(x)\|_1$, giving real vector $a_t(x)/\lambda_t(x)$ and model vector $q^t(x)$. Skip zero weights. Here $M=1$. The mean cost integrated over $x$ equals $C$.

In either protocol these replacements average to the original real path densities. The expected cost of replacing everywhere, including $s_0/2$ from the singular part, is at most $B_0+\varepsilon$.

\heading{Random assignments and normalization.}
Partition $N_0^c$ into cells of $(\mu+\nu)$-mass at most $\delta$. This is possible by atomlessness on that part. Independently per cell, leave it untouched with probability $p$, keeping every policy row, including off-path rows. Otherwise select a replacement with the above probabilities, using one uniform random number for the cell and cumulative weights at each $x$. Fix these choices for all records.

Let $\widetilde P$ be the resulting possibly unnormalized real measure, $Z=\widetilde P(1)$ its mass, and $\widetilde V$ half the integral of the absolute difference from the model with the assigned policy. We have
\[
   \E Z=1,\qquad \E\widetilde V\le pV+(1-p)(B_0+\varepsilon),
   \qquad \Var Z+\Var\widetilde V=O_M(\delta).
\]
Indeed the cell contributions are independent, each bounded by $(M+1)$ times the cell's $(\mu+\nu)$-mass. Sum their squared bounds. In the recorded case $Z=1$. In the generated case normalize by $Z$ when positive and use the original world if $Z=0$. This changes no controller row on the positive-mass assignments. With $V_*$ denoting the resulting world's error we have $|V_*-\widetilde V|\le |1-Z|/2$ when $Z>0$. Also $0\le Z\le M$ and
\[
              \E|Z^n-1|\longrightarrow0\qquad(\delta\downarrow0).
\]
The last statement uses fixed $n$ and fixed $\varepsilon$. Replacing the resulting world's sample probability by its unnormalized weight under $\widetilde P^{\otimes n}$ costs at most this expectation, including zero-mass assignments. In particular, for $v=pV+(1-p)B_0+2\varepsilon$ we have $\Pr(V_*>v)\to0$.

\heading{The cost of adaptive inspections.}
Fix an ordinary sample in which all starts outside $N_0$ occupy distinct cells. Fix the auditor's random coins and any model randomness. Run the queries with the \emph{original} controller tables to determine a list of at most $k$ locations. If every queried cell is untouched, the same queries, replies and decision occur under the assignment, by induction over the queries. Locations in $N_0$ are always untouched.

Integrate the unnormalized sample weight over assignments subject to this event. Each of the $j\le k$ distinct queried regular cells contributes $p$ times its original density. Each other sampled regular cell contributes its original density by the local mixture identity. The singular component contributes its unchanged measure, even at repeated starts. This calculation is valid for each sample and each realized list separately, so it does not require the adaptive choices to be independent of the data. The factor $p^j$ is at least $p^k$. The ordinary sample in the original experiment has a regular cell collision with probability at most $\binom n2\delta$.

Applying this comparison to the event $L>v$ and then using honesty in each normalized world gives
\[
 p^k\big[\Pr_{\rm original}(L>v)-\tbinom n2\delta\big]
    \le \alpha+\Pr(V_*>v)+\E|Z^n-1| .
\]
Send $\delta\downarrow0$ first and then $\varepsilon\downarrow0$. Continuity from below gives \eqref{eq:budgetpower}.
\end{proof}

\heading{A budget in expectation.}
Let $J$ count the distinct starts inspected, with $J\le n$. Retaining the factor before replacing it by $p^k$ gives the stronger inequality
\[
  \E_{\rm original}\left[p^J\ind\{L>B_0+p(V-B_0)\}\right]\le\alpha.
\]
Indeed $j\le J$ on collision-free samples, the discarded contribution is bounded by the collision probability, and the same limits apply. If $\E_{\rm original}J\le k$ and this event has probability $r\ge1-\beta$, Jensen's inequality conditional on the event gives
$\alpha\ge r p^{k/r}\ge(1-\beta)p^{k/(1-\beta)}$.
Thus a constraint in expectation still gives the $1/k$ obstruction below, with exponent $(1-\beta)/k$ in place of $1/k$.

\heading{Implication for shortfall.}
If $V>B_0$, $k\ge1$ and power $1-\beta$ is required at $V-e$, then
\begin{equation}
 e\ge(V-B_0)\left[1-\{\alpha/(1-\beta)\}^{1/k}\right].
 \label{eq:budgetgap}
\end{equation}
Otherwise one can take $p$ slightly larger than $\{\alpha/(1-\beta)\}^{1/k}$ while $B_0+p(V-B_0)<V-e$, contradicting \eqref{eq:budgetpower}. The right side is of order $1/k$ at fixed gap and risks. At the positive homogeneous designs, the fixed-policy perturbation in Appendix~\ref{app:actionrates} still costs order $n^{-1/2}$ when all controller rows are known. The larger of these bounds gives the claimed lower order in Theorem~\ref{th:budget}.

\pa
\subsection{A rounded payoff and a correction visible on a subset}
Let $m$ be the number of validation runs and write $k$ here for the number of bits on that set. For any grid $0=t_0<\cdots<t_k=1$, put $T(d)=\min\{t_i:t_i\ge d\}$ for $d>0$ and $T(0)=0$. Each marked position $i$ stores $\chi_i=\ind\{D_i>t_{i-1}\}$. Use the notation $D,G,f,c,k_g(t)$ from Appendix~\ref{app:sweep}. Choose $f,\gamma$ independently of the validation sample. On every validation trajectory compute
\[
   S=f\,G/T(G)-c.
\]
Set the ratio to zero at $G=0$. On a marked trajectory also compute
\[
   Z_i=k f_i \chi_i\ind\{0<G_i\le t_{i-1}\}
                [k_{G_i}(t_{i-1})-k_{G_i}(t_i)].
\]
For $G>0$, at a common path the charged intervals begin at $T(G)$ and end at $T(D)$ if $T(D)>T(G)$. They contribute zero if $D\le G$ or both products occupy the same cell. Thus
\begin{align}
  \E S-k^{-1}\sum_i\E Z_i
    &=\E_{P^\pi}\left[f\,\frac{G}{\max\{T(D),T(G)\}}\right]-\E_{Q^\gamma}f
      \le V .\label{eq:sparse}
\end{align}
Indeed the fraction is at most one, and multiplied by $D$ it is at most $G$. This proves validity even when the surrogate is wrong. The score uses all $m$ runs to estimate the first term. Only the nonnegative correction requires controller information. The base and correction may use the same trajectories.

\heading{Finite-sample bounds.}
Let $\rho=\alpha/2$ and let $L_S$ be a lower confidence bound on $\E S$ with risk $\rho$, for example Hoeffding using $-1\le S\le1$. Write $b$ for any deterministic upper bound on the charges given the pilot. If all positive surrogate products are at least $a>0$, one choice is
\[
 b=k\max_{i:\ t_{i-1}\ge a}(1-t_{i-1}/t_i)
      \le k\,\max_i(t_i-t_{i-1})/a .
\]
An empty maximum is zero. One can always take $b=k$. Bounds may use the minimum of a pilot table, and must be valid beyond the validation data. For $b>0$, use a finite set of fixed stakes $\Lambda\subset (0,1/b)$ and
\begin{equation}
 U_Z=\min_{\lambda\in\Lambda}\frac{1-\exp\!\left\{k^{-1}
           [\log(\rho/|\Lambda|)+\sum_i\log(1-\lambda Z_i)]\right\}}{\lambda}.
 \label{eq:negative}
\end{equation}
With $u=k^{-1}\sum_i\E Z_i$, independence and arithmetic--geometric means give
$\E\prod_i(1-\lambda Z_i)\le(1-\lambda u)^k$. Apply Markov's inequality and a union bound. With probability at least $1-\rho$, $U_Z\ge u$. Use $U_Z=0$ if $b=0$. Therefore $(L_S-U_Z)_+$ is honest. With $\Lambda=\{1/(2b)\}$,
\[
  U_Z\le 2\bar Z + 2b\log(1/\rho)/k ,
\]
using $1-\exp(-x)\le x$ and $-\log(1-v)\le2v$ for $0\le v\le1/2$.

\subsection{A single upper procedure at all positive homogeneous designs}
For $n=1$ report zero. Otherwise use $\lfloor n/2\rfloor$ ordinary pilot runs and mark the first $\min(k,\lceil n/2\rceil)$ other runs. This replaces $k$ by at least $k/2$. Use the uniform grid or any fixed grid family of maximum interval length $O(1/k)$. For the pilot, fit constant action rows at each suffix prefix by add-one frequencies, pooling over $X$. Let $G$ be their product on the observed suffix. Estimate the real suffix law by the empirical frequencies, and let $f$ indicate the paths where these exceed the model law using the fitted policy. With recorded starts use the model's rows at the current $X$. With generated starts one may use the model's integrated suffix law. At the homogeneous design both yield the same comparison. Any definition for zero-frequency pilot histories consistent with the positive smoothing suffices.

At a fixed positive homogeneous design the empirical frequencies differ from the design probabilities by $O_\beta(n^{-1/2})$ simultaneously with probability at least $1-\beta/3$, by Hoeffding and the finite alphabet. Here $O_\beta$ permits constants depending on the design and the fixed confidence parameters. Each prefix has a positive denominator. Taking ratios on this event gives that same order for the fitted action rows, products, and model path probabilities. By \eqref{eq:noties}, for sufficiently large $n$ the event $f$ is correct. Let $a$ be the smallest fitted product over the finite suffixes. On the good pilot event it is bounded away from zero, so $b=O_\beta(1)$. No lower bound on any unknown probability is used in the actual test.

On that event the rounding loss $1-G/T(G)$ is $O_\beta(1/k)$ uniformly. The model price differs from that under the true policy by $O_\beta(n^{-1/2})$. Consequently $\E S\ge V-O_\beta(n^{-1/2}+k^{-1})$, conditional on the pilot. The mean charge is $O_\beta(n^{-1/2}+k^{-1})$ as well, since for each path it is at most
\[
    \frac{(T(D)-T(G))_+}{T(D)}
       \le \frac{|D-G|+\max_i(t_i-t_{i-1})}{a}
       \quad\text{when } T(D)>T(G).
\]
For the positive-charge case $T(D)>T(G)\ge a$. Markov's inequality on $\bar Z$ and a lower-tail Hoeffding bound on the ordinary average, each at risk $\beta/3$, finish the upper bound using \eqref{eq:negative}. Increasing the constant covers finitely many smaller sample sizes. In particular, disclosing a bit at order $\sqrt n$ of the positions suffices for the root-$n$ rate. This conclusion is local to the stated designs. It gives no sample size guarantee at a heterogeneous fitted world model.

\heading{Scope.}
The lower proof uses the same hidden types as the ordinary-log obstruction but places them on a small random fraction of starts. This leaves the ordinary records unchanged after mixing, even for a rule choosing which recorded starts to inspect. A controller sending a summary of its entire function over the start space, or using unreported information to choose disclosure locations, would have a different communication budget. The theorem counts additional controller disclosures. It does not count the full trajectories, which are required in all cases.

\subsection{Costs of two explicit tests in the running example}\label{app:counts}
Both tests target $Y$ with $\gamma$ the fair action rule, $G=1/2$ and model price $3/8$. At every world the probability of a success minus the price, less the mean one-sided correction, lower-bounds $V$. This price is constant for the specified model under both starting protocols. Let $N$ count the successes in $n$ records and set $\eta=\alpha/2$. Use the one-sided exact binomial lower endpoint
\[
 \ell(N)=
 \begin{cases}
  0 & N=0,\\
  \operatorname{Beta}^{-1}_{N,n-N+1}(\eta)& N>0 .
 \end{cases}
\]
This is the largest success probability rejected by an upper-tail binomial test of size $\eta$ when $N>0$. Spend the remaining risk $\eta$ on the charge.

\heading{Tailored bit.}
Write $\ind\{D>1/2\}$ at $k$ positions. The missing payoff $Y(1-G/D)_+$ is bounded by one half times this indicator since $D\le1$. On zero flags use a correction
\[
                  a_k=\tfrac12(1-\eta^{1/k}).
\]
This uses the exact probability of no successes in $k$ Bernoulli trials. With any flag report zero.

\heading{Uniform grid.}
Use $k$ even. The rounded score retains all ordinary payoffs since $T(G)=G$. The largest charge is $b=2k/(k+2)$, achieved for a successful crossing at left endpoint $1/2$. Use \eqref{eq:negative} with the single stake $.9999/b$ when all charges are zero. This gives
\[
                  a_k=\frac{2k}{k+2}\frac{1-\eta^{1/k}}{.9999}.
\]
Again report zero if any charge is positive.

At the design neither test ever sees a positive charge and $N\sim\mathrm{Bin}(n,7/8)$. Hence the probability of clearing $V_0$ is the upper tail at the smallest $N$ with $\ell(N)>V_0+3/8+a_k$, zero if no such $N$ exists. We compute these tails without simulation. Code checks the chosen budget and its previous admissible value. The working budgets in Section~\ref{sec:access} are specific to these procedures. The rule tuned to $G=1/2$ wins here but may be uninformative for another controller. Neither procedure assumes that the real controller is fair for validity.

\par\medskip\noindent\begin{minipage}{\linewidth}
\centering
\includegraphics[width=.948\linewidth]{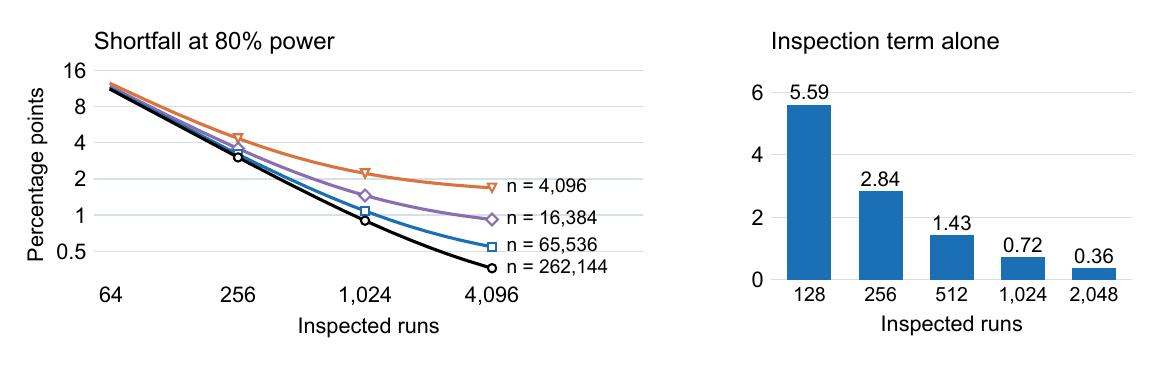}
\captionof{figure}{Exact shortfall of the uniform grid test in the binary example. For $j$ the largest count with $\Pr(N\ge j)\ge .80$, the shortfall is $7/8-\ell(j)+a_k$ for the budgets shown. Both panels use percentage points. Doubling $k$ from 512 to 1,024 lowers $a_k$ from 1.43 to 0.72. These curves concern a fixed event and a fair controller.}\label{fig:rate}
\end{minipage}\par

\pa
\section{Local rates at the support boundary}\label{app:supportbudget}
This extension concerns best possible performance at a specified law. It gives a separate answer for support boundaries. The learning procedure in Section~\ref{sec:implementation} does not need support knowledge.

Fix a design $P^\gamma$ with controller $\gamma$. For another real trajectory law $M$ with the same controller, write $F_\gamma(M)$ for the model law under $\gamma$. In the generated case $F_\gamma(M)=Q^\gamma$ is fixed. In the recorded case its initial law is the start marginal $M_X$ and it uses the model's conditional rows. The honesty requirement ranges over all start distributions in this last experiment. Define
\[
  H_\gamma=\inf\left\{\TV(M,F_\gamma(M)):
       M\ll P^\gamma,\quad M\text{ uses }\gamma\right\}.
\]
It is the smallest error possible by reweighting existing trajectories while preserving the controller. In particular $H_\gamma=0$ if the design model law is dominated by the real law. This differs from the maximum over controllers in Appendix~\ref{app:trichotomy}.

\begin{theorem}[Local rate at an arbitrary design with a gap]\label{th:supportbudget}
Assume the atomlessness condition for the chosen protocol, a finite continuation and $V>B_0$. Under the local definition of shortfall, for $1\le k\le n$,
\[
 d_{n,k}=\begin{cases}
  \Theta(n^{-1/2}+k^{-1}) & V>H_\gamma,\\
  \Theta(k^{-1})          & V=H_\gamma .
 \end{cases}
\]
The upper procedures may be tailored to the design but must be honest everywhere. They use one bit at each of $k$ fixed positions. The lower bounds allow adaptive full-table queries. Appendix~\ref{app:fixedbits} also removes dependence of the logging rule on the design for this statement.
\end{theorem}

\begin{proof}
The $1/k$ lower bound is \eqref{eq:budgetgap}. Suppose $V>H_\gamma$ and choose a feasible $M$ giving a strict reduction. We can require a bounded likelihood ratio. Indeed $M_X\ll P_X=\mu$. Restrict the starts to those where $dM_X/d\mu\le j$ and every positive design suffix probability is at least $1/j$, then renormalize. These sets increase to full measure under $M_X$ by finiteness. The resulting likelihood ratio is at most $j^2$ divided by the retained mass. Both the restricted law and its model comparison converge in TV to the originals. For the recorded case this follows by applying a common conditional kernel to the start laws. Retain a restriction giving a strict reduction.

Mix this restricted $M$ into $P^\gamma$ with weight $\varepsilon$. All action rows remain $\gamma$ by conditioning on prefixes. The corresponding model law also mixes linearly. Joint convexity reduces TV by at least a fixed positive constant times $\varepsilon$. The one-record chi-square divergence from the design is $O(\varepsilon^2)$ and every disclosed table is unchanged. The product testing argument of Appendix~\ref{app:actionrates} with a sufficiently small $\varepsilon$ of order $n^{-1/2}$ proves the other lower bound.

\heading{A simple tailored upper bound.}
Set the reference controller to $\gamma$ and use a maximizing event $f$ at the design. On each of $k$ runs log $\ind\{D>G\}$, comparing the actual and reference controller products. If no flags appear, upper-bound the flag probability by $1-(\alpha/2)^{1/k}$ and otherwise use one. This holds by the probability of zero flags under iid sampling. Subtract this upper bound from a lower bound at risk $\alpha/2$ for the mean of $f-c$ on all $n$ runs. This is honest by the price inequality since $(1-G/D)_+\le\ind\{D>G\}$. At the design the flags are absent, giving $O(n^{-1/2}+k^{-1})$ shortfall. The code is common across positions but tailored to a single reference policy. It is outside the universal-consistency claim of Appendix~\ref{app:fixedcode}.

\heading{Support certificate.}
For the faster upper bound write $z_x$ for the design suffix law, and $S_x$ for its support. For each $x$ consider all suffix laws using $\gamma$ and supported on $S_x$. They are a nonempty compact polytope. Their defining constraints impose nonnegative mass, total mass one, support, and child mass equal to the fixed action probability times parent mass at action nodes. They can equivalently be generated by arbitrary observation policies restricted to the design's positive observation branches. Thus the minimum $h(x)$ of TV to the model at this $x$ is measurable, with a measurable minimizer. One way to see this is to mix finitely many deterministic choices at observation nodes, supported at positive design prefixes. This gives a fixed simplex with measurable coefficients on each of finitely many support patterns.

In the recorded case $H_\gamma$ is the essential infimum of $h(x)$ under $\mu$. Every admissible law has average cost at least that infimum. Conversely, restrict $\mu$ to a positive-measure set where $h$ approaches the infimum and use the minimizing suffixes. The resulting real law is dominated by the design. Choose a measurable full-$\mu$ set $E$ where $h(x)\ge H_\gamma$. In the generated case choose a full-$\mu$ set $E$ such that $\nu|_E\ll\mu$, by removing a $\mu$-null support of the singular part of $\nu$ relative to $\mu$. In both cases require valid conditional laws and support descriptions on $E$. Let $S=\{(x,\omega):x\in E,\ \omega\in S_x\}$.

We claim the following inequality for \emph{every} actual environment and controller, with laws $P',Q'$ and actual error $V'$. The reference $G$, set $S$ and constant $H_\gamma$ stay fixed:
\begin{equation}
      V'\ge H_\gamma-\E_{P'}\!\left[1-\ind_S\min(1,G/D)\right].
      \label{eq:supportbit}
\end{equation}
Define the subprobability $U=\ind_S\min(1,G/D)P'$, setting the factor to zero at $D=0$. Let $W$ be the model under $\gamma$ with the appropriate current start law. Multiplying $Q'$ by this same factor gives a measure bounded above by $W$, since $D\min(1,G/D)\le G$. Hence
\[
     (U-W)_+(\text{all})\le V',
\]
where the left side means total positive mass of a signed measure. This follows by integrating the common factor against $P'-Q'$.

At any $x\in E$, change the actual controller to $\gamma$ in the real dynamics, and redirect probability at unsupported observation edges to a supported sibling. This never decreases the observation factors of a supported path. Its new action product is $G$. Consequently with the actual start marginal, this construction dominates $U$ and has suffix support within $S_x$. This only uses changes to rows at positive design prefixes. Choose the first supported sibling to ensure measurability.

For recorded starts the overlap of $U$ with $W$, the integral of the smaller densities, is at most $1-H_\gamma$. Indeed at each such $x$ the larger constructed probability vector has overlap at most $1-h(x)$ with the conditional model, and $U$ vanishes outside $E$. For generated starts keep the portion of the constructed law on $E$ whose starting measure is absolutely continuous with respect to $\mu$. Any discarded singular part there lies on a $\nu$-null set, hence contributes no overlap with $W$. Complete the kept subprobability to mass one by adding a multiple of $P^\gamma$. The completed law is feasible for $H_\gamma$ and has at least the overlap of $U$ with $W$. In either case
\[
  \|U\|_1-(U-W)_+(\text{all})
       =\operatorname{overlap}(U,W)\le1-H_\gamma .
\]
This proves \eqref{eq:supportbit}.

At $V=H_\gamma$ count a failure on a marked trajectory when it is outside $S$ or $D>G$. Its probability dominates the correction in \eqref{eq:supportbit}. At the design there are no failures. Report $(H_\gamma-1+\alpha^{1/k})_+$ on zero failures and zero otherwise. This is honest and gives shortfall at most $\log(1/\alpha)/k$. The test requires prior knowledge of the support at this design.
\end{proof}

\heading{The boundary occurs with a strict ordinary-log gap.}
Modify Section~\ref{sec:setting} so that real success is certain and model success probabilities are $(1/2,0)$. Keep the initial law and both fair choices. Then $V=H_\gamma=3/4$ since all supported real laws always succeed and the reference controller gives model success $1/4$. Always choosing zero in the model gives $R=1/2$, attaining its largest possible success and overlap. To see that $C<V$ as well, mix strategies $00,01,10$ with weights $1/4,3/8,3/8$. At $00$ the report is fair. At each mixed strategy the report producing action zero has probability $1/3$. These assignments average to the original real law. Their mean TV is $11/16$. Thus both protocols have a positive gap but neither has a root-$n$ lower term independent of $k$.

\subsection{One predetermined binary code for the two local rates}\label{app:fixedbits}
There is also a way to keep the logging function independent of both reference and model in Theorem~\ref{th:supportbudget}. This construction allows nonmonotone questions. It uses shifted bins as in locality-sensitive hashing \citep{datar2004}. We give the elementary argument because the spacing and the form of the one-sided loss matter. The construction is a theoretical alternative to the monotone comparisons tested in the experiments.

For $k$ available bits use $2m$ positions, $m=\lfloor k/2\rfloor$, ignoring any leftover position. Let $t(d)=-\log(\max\{d,1/k\})$. For $i=0,\ldots,m-1$ put $h_i(t)=\lfloor t+i/m\rfloor$. In the first group of $m$ runs write the parity of $h_i(t(D))$ at index $i$. In the second group use the same index range and write the binary inner product modulo two of $h_i(t(D))$ with $i\bmod L$, where $L$ is the least power of two at least $\lceil\log k\rceil+2$. Both numbers fit into $\log_2 L$ binary digits. No element of the record other than the additional bit and its position is used to specify the question.

Let $\delta(d,g)$ be the fraction of different bits if \emph{the same} $d,g$ were passed to every position. Put $s=|t(d)-t(g)|$. For $s\le1$ the two bin indices differ by at most one. The number of differing indices per group is between $ms-1$ and $ms+1$, by counting equally spaced shifts in the crossing interval. Every change flips parity. For $s\ge1$ the bin indices differ at every position. The ordered pair of indices is constant on at most three contiguous ranges. In each range, every complete cycle of $L$ consecutive second-group columns gives exactly $L/2$ disagreements. Indeed, flipping one binary coordinate at which the row labels differ pairs agreements with disagreements. Discarding incomplete cycles loses at most $3L$ positions. Thus $\delta\ge1/8$ once $m\ge6L$. Combining cases,
\[
           \min(1,s)\le8\delta(d,g)+1/m.
\]
For positive $d$ and $g\ge1/k$ this gives
$(1-g/d)_+\le8\delta(d,g)+1/m$
by $1-e^{-u}\le u$ for $u\ge0$.

For a fixed reference policy, compare each actual bit with the bit computed from $G$ at that same position. Let $M_i$ be the disagreement indicator. Independent trajectories with a common law give $(2m)^{-1}\sum_i \E M_i=\E\delta(D,G)$. Consequently
\[
 V'\ \ge\ \E_{P'}[f\ind\{G\ge 1/k\}-c]
               -8(2m)^{-1}\sum_i\E M_i-1/m
\]
for any fixed $0\le f\le1$, by the clipping inequality. Use Hoeffding for the ordinary term and \eqref{eq:negative} for the mismatch mean. At the design all bits agree and the price for dropping $G<1/k$ is at most $|\Omega|/k$, since a path's conditional mass is at most its action product. This proves the first upper order without a uniform positive floor. At $V=H_\gamma$ apply \eqref{eq:supportbit} instead, bounding the correction by
\[
  P'(S^c\ \text{or}\ G<1/k) +8(2m)^{-1}\sum_i\E M_i+1/m .
\]
Use \eqref{eq:negative} for both probabilities, splitting risk equally. At the design the ordinary indicator has expectation at most $|\Omega|/k$. The upper bound using one half-stake is therefore $O_\beta(1/k)$ by Markov and $k\le n$. All small $k$ omitted by $m\ge6L$ are covered by reporting zero and enlarging the constant. The evaluation uses the design, even though the logger does not. This distinction matters for extrapolating the rates to a fitted audit.

\pa
\section{Error from fitting and rounding}\label{app:learnedloss}
Conditioning on an independent pilot separates the errors in learning the event and policy from the cost of constructing a confidence bound. We allow heterogeneous scenes, ties and zero probabilities. The model is known at evaluation.

Use a common dominating measure for the initial laws, for example their sum, and counting measure on leaves. Write $p$ and $q$ for the respective starting densities times the products of observation probabilities, \emph{without} the action factors. For recorded starts the initial law is common. Thus the real and model densities under the controller are $Dp,Dq$, and under the surrogate they are $Gp,Gq$. Let $\Lambda_P=\int p$. With at most $J$ action nodes on a path and at most $a$ commands per node, $\Lambda_P\le a^J$. To see this, propagate unit mass through each observation rule but copy it to each command. Alternatively, under a uniformly random action rule each path's action product is at least $a^{-J}$. For the single binary command in Appendix~\ref{app:pushoverview}, $\Lambda_P=2$.

Put $u=\max(T(D),T(G))$, $s=\min(D,G)$ and use $DG/u=0$ if $u=0$. Let $\Delta$ denote the maximum interval length. Write $J_f$ for the right side of \eqref{eq:sparse} before the inequality. The notation $(w)_+$ denotes the positive part.

\begin{proposition}[Expected shortfall of the rounded score]\label{pr:loss}
Set $r_f=(p-q)_+-f(p-q)$. Then
\begin{align}
 V-J_f&=\underbrace{\int s r_f}_{\mathcal E}
     +\underbrace{\int\left[(D-G)_+(p-q)_+ +(G-D)_+f q\right]}_{\mathcal P}
     +\underbrace{\int fp(s-DG/u)}_{\mathcal G}.\label{eq:exactloss}
\end{align}
All terms are nonnegative. The first measures event selection on the action mass common to both controllers, the second the remaining cost of controller mismatch at this event, the third discretization. Define
\[
 \tau=\TV(P^\pi,P^\gamma),\qquad
 r_\gamma= \TV(P^\gamma,Q^\gamma)-
       (\E_{P^\gamma}f-\E_{Q^\gamma}f)=\int G r_f .
\]
Then $\mathcal E+\mathcal P\le r_\gamma+2\tau$, $\mathcal G\le\Lambda_P\Delta$ and
$k^{-1}\sum_i\E Z_i\le \tau+\Lambda_P\Delta$.
\end{proposition}
\begin{proof}
The two quantities are $V=\int D(p-q)_+$ and $J_f=\int f(pDG/u-qG)$. Subtract and distinguish $D\le G$ from $D>G$. This gives \eqref{eq:exactloss}. The sign follows from $0\le f\le1$ and $DG/u\le s$. If $G\ge D$ use $fq\le r_f+p$. When $D\ge G$ use $(p-q)_+\le p$. In either case the sum of the first two integrands is at most $G r_f+|D-G|p$. The last summand integrates to $2\tau$. Since $s-DG/u=s(u-\max(D,G))/u\le\Delta$ when $u>0$, the grid term follows, including the zero case by convention. Finally the expected charge is
\[
  \int fp\left[D\,G/T(G)-DG/u\right]
     \le \int p[(D-G)_++\Delta]=\tau+\Lambda_P\Delta .
\]
Here $G/T(G)$ is zero when $G=0$. The last equality uses equal total mass of the two real laws.
\end{proof}

\heading{Estimating the event and the controller.}
For instance let the pilot supply a joint estimate $\widehat P^\gamma$ of the ordinary log law, with conditional action rows $\gamma$. Choose $f$ to maximize the difference between this estimate and $Q^\gamma$. For recorded starts one can fit conditional laws only, integrate against the actual common start marginal in this argument and compare conditional probabilities pointwise. Put $\xi=\TV(P^\pi,\widehat P^\gamma)$. Then
\begin{equation}
 r_\gamma\le2\TV(P^\gamma,\widehat P^\gamma)\le 2(\tau+\xi),
 \qquad \tau\le2J\xi .\label{eq:fitlearn}
\end{equation}
The first claim follows by comparing the two event optima and evaluating $f$ under the two real laws. For the second, switch action rules starting from the last action and working backwards. At the $j$th switch the prefix still follows $P^\pi$. Applying common continuation kernels cannot increase TV. Thus the cost is at most the average under $P^\pi$ of the row TV at the $j$th decision. Pad missing decisions with a forced action. If $H$ is that prefix and $A$ the command, the average equals
$\TV(P^\pi_{H,A},P^\pi_H\gamma)$, which is at most
$\TV(P^\pi_{H,A},\widehat P^\gamma_{H,A})+\TV(\widehat P^\gamma_H,P^\pi_H)\le2\xi$.
Sum over decisions. This bound only uses accuracy of the fitted log law, even when the simulator visits histories absent from that law. The pilot need not be correct for coverage. The bound can be loose, particularly for long trajectories.

\begin{corollary}[Finite power guarantee conditional on a pilot]\label{cor:oracle}
With $m$ validation trajectories of which $k$ are marked, use Hoeffding for the ordinary term and the half stake from Appendix~\ref{app:budget} with deterministic charge bound $b$. With conditional probability at least $1-\beta$ over validation,
\begin{align}
 V-L &\le r_\gamma+2\tau+\Lambda_P\Delta
 +2(\ex-1)(\tau+\Lambda_P\Delta)\nonumber\\
 &\quad+\sqrt{2\log(2/\alpha)/m}+\sqrt{2\log(2/\beta)/m}
 +2b\,[\log(2/\alpha)+\log(2/\beta)]/k .\label{eq:oracle}
\end{align}
\end{corollary}
\begin{proof}
The ordinary lower bound is within the two square roots of its population mean with probability at least $1-\beta/2$. For $b>0$, convexity gives $\E\exp(Z_i/b)\le1+(\ex-1)\E Z_i/b$. Multiply and apply Markov, giving
$\bar Z\le(\ex-1)k^{-1}\sum_i\E Z_i+b\log(2/\beta)/k$
with the same probability. Apply the bound on $U_Z$ after \eqref{eq:negative}, discarding the nonpositive term $-k^{-1}\sum_i\E Z_i$ in $V-\E S$. If $b=0$ the correction is zero. Apply Proposition~\ref{pr:loss} and the union bound.
\end{proof}

For a fixed finite tree the uniform grid gives $\Delta=1/k$ and bounded $b$ if all positive surrogate action products are bounded away from zero. With these conditions and a root-$n$ accurate log estimate, splitting a constant fraction for fitting recovers the order in Theorem~\ref{th:mainrates} even at heterogeneous designs. This is a sufficient condition. An unrestricted conditional law on continuous scenes need not admit this estimation rate. The next result removes the product floor by changing the questions.

\heading{Binary code without a floor.}
Use Appendix~\ref{app:fixedbits}, writing $l=\lfloor k/2\rfloor$ for its group size. Assume $l\ge6L_{\rm code}$ where $L_{\rm code}$ denotes the cycle length there. At a common path both halves can change only when their bins change, so
\[
 \delta(D,G)\le \min(1,|t(D)-t(G)|)+1/l
       \le \frac{|1-G/D|}{1-\exp(-1)}+1/l,\qquad D>0 .
\]
For $G>0$ truncation contracts distance in log coordinates. For $z\ge1$, $\log z\le z-1$. For $0<z\le1$, use $1-\exp(-v)\ge(1-\exp(-1))\min(1,v)$ at $v=-\log z$. The case $G=0$ is immediate. It follows that
$\E\delta(D,G)\le 2\tau/(1-\exp(-1))+1/l$,
since integrating over $D>0$ can only decrease $\int p|D-G|$. Also $P^\pi(G<1/k)\le \tau+\Lambda_P/k$ by switching to $P^\gamma$. Since $|\TV(P^\pi,Q^\pi)-\TV(P^\gamma,Q^\gamma)|\le\tau$ by integrating $(D-G)(p-q)_+$, the mean of the ordinary payoff in Appendix~\ref{app:fixedbits} falls below $V$ by at most $r_\gamma+3\tau+\Lambda_P/k$. For the displayed TV difference use $0\le(p-q)_+\le p$ and the fact that the positive and negative parts of $(D-G)p$ each integrate to $\tau$.

Applying the same concentration calculation to the disagreement indicators, with cap one and the factor eight outside the bound, yields with probability at least $1-\beta$
\[
 V-L\le r_\gamma+O_{\alpha,\beta}\left(\tau+m^{-1/2}+(1+\Lambda_P)/k\right).
\]
All constants are independent of the two laws and of the pilot, with trivial zero output for the omitted small budgets. Thus with \eqref{eq:fitlearn} the cost of fitting enters through prediction of the ordinary log law. This bound is for the binary code. The empirical studies use simpler monotone comparisons.

\heading{Checks.}
Our local implementation checks the decomposition and inequalities on 10,880 finite trees with up to five binary action nodes per path, including ties and zeros. It checks the support inequality against linear programs on 1,100 four-stratum examples and the code separation on all ordered bin-class pairs at $k=128,129,256,512,1024$. These are checks on examples. Proposition~\ref{pr:loss} and Corollary~\ref{cor:oracle} are also proved in Lean.

\pa
\section{Decision loss, access and assumptions}\label{app:decisionproof}
We prove Theorem~\ref{th:ordloss} and the statements on decision loss in Theorems~\ref{th:budgetmain} and~\ref{th:mainrates} for finite continuation trees in which every path has a final decision followed by a binary outcome. A fixed bounded reward after the last action also suffices for the score. The lower construction assumes the freedom to assign either extreme of the reward distribution. Fix the known world model's recommendation at every history. It may be a deterministic function of the fitted simulator and recorded prefix. Honesty means \eqref{eq:honest} with $\mathcal D_\pi$ in place of $V$.

\heading{Lower bound.}
At each $x$ and each possible last history, choose one command independently according to the true action row. Change the last controller to these deterministic choices and modify the responses as specified in Section~\ref{sec:decision}. If the chosen command is $d(h)$ it keeps its original response and all other commands get zero. If the choice differs, the command $d(h)$ gets success one. In either case $r(h)=0$. All prefix probabilities are unchanged. Drawing the commands can be implemented measurably using one random vector per cell because the continuation is finite. Mixing over the commands recovers the original real conditional trajectory law, since every realized response row is the original one. Keeping the original law at an independent fraction $p$ of the cells in probability yields mean loss $p\mathcal D_\pi$ and variance bounded by the maximum cell mass. There is no normalization step. The adaptive comparison of Appendix~\ref{app:mask} gives \eqref{eq:directpower} by sending the maximum cell mass and then the testing slack to zero. Setting $k=0$ and letting $p$ decrease to zero proves Theorem~\ref{th:ordloss}. Even requiring every action probability to be strictly positive, with no known lower bound, does not remove the obstruction at a positive design. Mix each replacement action row with an arbitrarily small weight of the uniform distribution. Regret stays zero in each replacement and the ordinary record law changes by at most that weight in TV. For fixed $n$, the cost in a transcript comparison is at most $n$ times the weight by coupling the last draws, keeping queried cells unchanged.

For positive $\mathcal D_\pi$ the same inversion as \eqref{eq:budgetgap} yields the $1/k$ term. For the other term mix each true final success row with a fair coin with weight $\delta$. The prefix law and every controller reply stay fixed. The loss is multiplied by $1-\delta$. At a positive homogeneous design the one-record chi-square divergence from the design is $O(\delta^2)$. Take $\delta$ a sufficiently small constant times $n^{-1/2}$ so that the two experiments have TV below $1-\alpha-\beta$. Honesty in the perturbed experiment rules out shortfall below $\delta\mathcal D_\pi$ at the design.

\heading{Validity of the score.}
Take $F$ from Section~\ref{sec:losstest}. Conditioning on $h$ gives
\[
 \E_{P^\gamma}F-2=\E_{P^\gamma}[v(h,s)-v(h,d)]\le\E_{P^\gamma}r(h).
\]
The fitted controller may visit histories with large losses more often than the real one. Put $M=DG/\max\{T(D),T(G)\}$ with $0/0=0$. Since $M\le\min(D,G)$ and $0\le r\le1\le F$,
\begin{equation}
 (G-D)r(h)\le(G-M)F . \label{eq:transport}
\end{equation}
Integrating over real observation probabilities gives $\E_{P^\pi}[FM/D]-2\le\mathcal D_\pi$. Algorithm~\ref{alg:bits} with $f$ replaced by $F$ and $c=2$ bounds the left side from below.

\heading{Upper bound.}
Use the notation of Appendix~\ref{app:learnedloss}. In this calculation $p$ denotes the product of real observation probabilities. The two controllers give path densities $Dp$ and $Gp$. Let $a^*(h)$ be an optimal last action. Write $e_s^\gamma=\E_{P^\gamma}[v(h,a^*)-v(h,s)]$. If $s\ne d$, conditioning on $h$ gives $\E_{P^\gamma}(F-1\mid h)=v(h,s)+1-v(h,d)$. When $s=d$, $F-1=1$. For $J_D=\int p M F-2$,
\begin{align}
 \mathcal D_\pi-J_D
 &=e_s^\gamma+\int p[(D-G)r+(G-M)F]\nonumber\\
 &\le e_s^\gamma+\tau+(\sup F)(\tau+\Lambda_P\Delta).
 \label{eq:directgap}
\end{align}
The equality uses the test identity of Section~\ref{sec:losstest}. Nonnegativity holds by \eqref{eq:transport}. The inequality uses $\int p(D-G)_+=\int p(G-D)_+=\tau$, $r\le1$ and $\min(D,G)-M\le\Delta$. The mean charge is at most $(\sup F)(\tau+\Lambda_P\Delta)$ by the proof of Proposition~\ref{pr:loss}. Its range bound is multiplied by $\sup F$.

Use smoothed action frequencies and smoothed conditional success frequencies pooled across starts on half the sample, taking $s$ to maximize the fitted success rate, with deterministic tie breaking. With high probability at the design every relevant denominator is bounded away from zero after dividing by pilot size. Finiteness and Hoeffding give root-$n$ error for all estimated rows. By coupling decisions, $\tau$ has the same order. The suboptimality of $s$ is at most twice the largest error in the estimated success probabilities, so ties are allowed. Both the fitted inverse action probabilities and the charge cap for a uniform grid are bounded with high probability. Apply the proof of Corollary~\ref{cor:oracle} with the enlarged ranges and at most $k$ marked validation runs. This gives the asserted upper order. Honest calibration continues to cover arbitrary dynamics and controller rows. At small sample sizes report zero if necessary.

\heading{Relation to policy evaluation.}
Confidence bounds for policy improvement and contextual-bandit evaluation are well studied \citep{thomas2015,anyope}. If the last behavior probability is supplied on every record and bounded below, the ordinary importance-weighted difference between the pilot and model decisions estimates their value contrast. Here the logger can be set before either decision rule is available. It records no separate probability for the last command. The term in \eqref{eq:transport} compensates for changes in the distribution of all earlier histories when comparing controllers. The target concerns the model's decision at the last step only. A claim about replacing all decisions would require a different analysis.

\subsection{The sharp ordinary limit with a guaranteed action interval}\label{app:floor}
Suppose the last command is binary. At every last history $h$, call the model recommendation $d$ and the other command $s$. Assume a promised interval $0<l\le\pi(s\mid h)\le u<1$, known at evaluation. It is enough here to take fixed $l,u$. With the probabilities below conditional on $h$, write
\[
 a=P(s,1),\quad c=P(s,0),\quad b=P(d,0),\quad e=P(d,1).
\]
The two coordinates in each joint event denote the chosen action and its outcome. Define
\[
      B_{l,u}(h)=
  \left[\max\{a/u,1-c/l\}-\min\{e/(1-u),1-b/(1-l)\}\right]_+ .
\]
\begin{proposition}[Access through an assumption]\label{pr:floor}
At atomless real starts, under the stated interval restriction and otherwise unrestricted laws, the sharp ordinary-log limit on $\mathcal D_\pi$ is $\E_{P^\pi}B_{l,u}(h)$. The bound \eqref{eq:directpower} with $p\mathcal D_\pi$ replaced by
$(1-p)\E_{P^\pi}B_{l,u}(h)+p\mathcal D_\pi$ holds with $k$ local inspections.
\end{proposition}
\begin{proof}
Each lower term in the maximum is at most $v(h,s)$ by the interval bounds, and each upper term in the minimum is at least $v(h,d)$. Thus $B_{l,u}\le r$. At each history the expression is the maximum of zero and four affine functions of the joint probabilities. Each is an expected bounded score. Fixing any measurable choice gives a valid mean bound. Use the countable simple selectors on a generating algebra for the prefix space and simultaneous confidence bounds as in Appendix~\ref{app:mixture}. Approximation under the actual prefix measure gives almost sure attainment of the expectation of the maximum.

For the converse let $l<u$. Keep the prefix law fixed. At each $h$ use two possible latent groups with probabilities $w=(a+c-l)/(u-l)$ and $1-w$, assigning action $s$ with probabilities $u$ and $l$ respectively. Allocate the potential success mass for $s$ and failure mass for $d$ by
\[
 x_H=\min(w,a/u),\quad x_L=(a-u x_H)/l,\qquad
 y_L=\min(1-w,b/(1-l)),\quad y_H=(b-(1-l)y_L)/(1-u).
\]
The masses $x_H,y_H$ lie in $[0,w]$, and $x_L,y_L$ in $[0,1-w]$, since $a\le wu+(1-w)l$ and $b\le w(1-u)+(1-w)(1-l)$. Divide by the group probabilities for the two conditional response rows and skip zero-weight groups. The mixture gives exactly the four observed probabilities. Direct substitution gives
\[
 x_H+x_L=\max(a/u,1-c/l),\qquad
 1-y_H-y_L=\min(e/(1-u),1-b/(1-l)).
\]
The mean regret is $(x_H+y_H-w)_++(x_L+y_L-(1-w))_+$. If the first residual is positive then $y_H>0$, forcing $y_L=1-w$ and the second residual nonnegative. If the second is positive then $x_L>0$, forcing $x_H=w$. Thus the sum equals $B_{l,u}$. When $l=u$ no split is necessary. Apply these choices independently for each last history with shared randomization inside tiny cells of the start, using the original rows with probability $p$ as before. The limit of the resulting argument is the claimed bound.
\end{proof}

The calculation is related to sensitivity bounds under restrictions on treatment assignment \citep{manski,dorn2021}. \citet{kallus2019interval} bound conditional treatment effects and study minimax regret under unobserved confounding. Here the hidden groups construct nearly indistinguishable finite samples while each system obeys the recorded-history policy assumption. A floor of zero is handled by Theorem~\ref{th:ordloss}, not by substitution into the formula. At zero response probabilities the limit as a positive floor decreases to zero can differ from the unrestricted bound.

\pa
\subsection{A finite sample with a smooth controller and both actions available}\label{app:smooth}
In Theorem~\ref{th:ordloss}, some actions can go unobserved and nearby starts can have unrelated policies. The following construction retains a finite-sample obstruction with overlap and smoothness. It allows many independently varying regions, as in high-dimensional missing-data and treatment-effect lower bounds \citep{robinsritov,aronowknown,zengdiscrete,kennedycate}.

\begin{proposition}[Uniform starts]\label{pr:smooth}
Let $n=262{,}144$, $k=4{,}096$, and give the model the recorded start, uniform on $[0,1]^{48}$. Suppose the evaluator knows this distribution, all observation and action probabilities after the start are smooth ($C^\infty$) and $160$-Lipschitz in the start under the maximum norm at fixed discrete history, and both actions have probability at least $1/4$. There are a known model and a target system in this class with the same conditional mean success given the start, $V\ge .28632$ and $\mathcal D_\pi\ge .08632$. At this target any ordinary bound honest over the class at level $.95$ satisfies
\[
 \Pr(L>.275)\le .050123,\qquad \Pr(L_D>0)\le .050123,
\]
for the corresponding endpoint. For simultaneous bounds the same upper bound holds for the union. With $k$ comparisons a pair of jointly honest $.95$ bounds satisfies
$\Pr(L>.275,\ L_D>.0628)\ge .95$.
\end{proposition}

\heading{A family of single decisions.}
After $X=x$ there is a binary report $O$, a binary command and a binary success $Y$. The model recommends the command matching the report. Write $J=0$ for following the recommendation and $J=1$ for taking the other command. For an amplitude $a=a(x)\in[0,1]$ let $t=a^2$. A sign $\sigma(x)\in\{-1,1\}$ determines $u=(2O-1)\sigma(x)a$ for each report. In the table $p$ is the probability of that particular report, $e$ the probability of $J=1$ given the report, and $v_j$ the probability of success given $J=j$. Set $c=0$ for the uniform example. We allow $|c|\le .01$ for a variant below.
\begin{center}
\begin{tabular}{@{}lcccc@{}}
\toprule
 & $p$ & $e$ & $v_0$ & $v_1$\\
\midrule
Model & $1/2$ & shared & $19/20$ & $11/20-t/10$\\
Target & $1/2$ & $1/2$ & $3/4+c-t(17-t)/160$ & $3/4+c+t(1-t)/160$\\
Alternative & $(3+u)/6$ & $(8-3u+t)/16$ & $3/4+c-3u/20$ & $3/4+c-3u/20$\\
\bottomrule
\end{tabular}
\end{center}
The two report probabilities sum to one, $3/8\le e\le3/4$ and all success probabilities lie in $[0,1]$. In each world the model uses that world's controller on its own reports. At the target both systems have success probability $3/4-t/20$ when $c=0$.

For a given report, put $w=(p(1-e)(1-v_0),\,p(1-e)v_0,\,pe(1-v_1),\,pev_1)$. Expanding the four entries gives
\[
 \tfrac12\{w_{\rm alt}(u)+w_{\rm alt}(-u)\}=w_{\rm target}(u^2).
\]
The sign average leaves the whole ordinary record unchanged. It does change what the model will do. Under a fair model report the mean probability of $J=1$ is $1/2+t/16$ for either alternative sign and $1/2$ at the target.

\heading{An event attaining TV.}
Set $f=\ind\{J=Y\}$. After canceling the common action factor the four inequalities needed for the positive real excess to be on this event are
\[
 p(1-v_0)\ge1/40,\quad pv_0\le19/40,\quad
 p(1-v_1)\le9/40+t/20,\quad pv_1\ge11/40-t/20 .
\]
For the target, both success probabilities are in $[.64,.77]$. For the alternative,
$6pv_j=2.25+.30u-.15u^2+(3+u)c\in[1.76,2.44]$, and $6p(1-v_j)=.75+.70u+.15u^2-(3+u)c\ge .16$. For the upper failure bound use $.56-.70u+.15u^2\ge .01$ on $[-1,1]$. These verify all four signs. Summing the first and fourth excesses over both reports gives
\[
\begin{array}{c|cc}
 & V(x)&\E[r\mid X=x]\\\hline
\text{Target}&1/5+t(17-t)/160&t(9-t)/80\\
\text{Alternative}&1/5+3t/40&0.
\end{array}
\]
Here $V(x)$ denotes conditional trajectory TV. It integrates to $V$ because starts are recorded. Thus every alternative has $V\le .275$. At the target $V(x)\ge .2+t/10$ and the loss is at least $t/10$.

\pa
\heading{Smooth variation on the whole cube.}
Divide the cube by the 48 coordinate midplanes. Assign a fixed sign to each resulting cell. To join opposite signs smoothly, set $b(x)=\min_j |x_j-1/2|$ on $\R^{48}$. Let $a$ be the convolution of $[512 b-1/32]_0^1$ with a nonnegative smooth unit-mass kernel invariant under coordinate sign flips and supported in the maximum-norm ball of radius $1/(64\cdot512)$. Brackets denote clipping. The amplitude is smooth, vanishes in a neighborhood of every cut, and is $512$-Lipschitz since $b$ is 1-Lipschitz. The signed amplitude remains smooth. For points in different cells use a point on their line segment at a cut, where the amplitude is zero. The two distances to that point sum to the distance between the endpoints. This gives the same Lipschitz bound for the signed function. The largest absolute derivative of the action probability with respect to $u$ is $5/16$. For the remaining rows the absolute derivatives with respect to $u$ or $a$ are bounded by $1/6$, $3/20$, $34/160$ or $1/5$. This proves the claimed common constant including complementary rows.

The kernel radius gives $a\ge[512 b-1/16]_0^1$. On $0<z<1/2$, $\Pr(b>z)=(1-2z)^{48}$, so the density is at most 96. Consequently
\[
 \E[1-t]\le\frac{96}{512}\left(\frac1{16}+\int_0^1(1-z^2)\,dz\right)
 =\frac{70}{512},\qquad \E t\ge\frac{221}{256}.
\]
This proves the lower bounds on the target parameters. The use of 48 coordinates controls both the number of cells and the mass near their boundaries.

\heading{Ordinary data.}
Draw independent fair signs once per cell. These signs index fixed environments. They do not give the controller any unrecorded information. Conditional on the observed starts, if their cells are distinct the average of the joint ordinary likelihood is the product of the sign averages. By the identity for $w$, this equals the target likelihood. The two sample laws therefore differ in TV by at most
\[
 \Pr(\text{a repeated cell})\le\binom n2\,2^{-48}=.00012206985\ldots .
\]
The known model is identical in every case. Coverage for every sign assignment gives coverage in the mixture. Transferring the resulting probability bound to the target costs at most the displayed amount. This proves the ordinary claims, including the union under simultaneous coverage.

\heading{Comparisons and joint power.}
Take a uniform grid and the fair fitted controller $G=1/2$. Use $f$ for TV, and always challenge the recommendation for loss. The two ordinary scores in Sections~\ref{sec:implementation} and~\ref{sec:losstest} are $f-(.30-.05t)$ and $2f-1$. Their range widths are $1.05$ and $2$. The correction caps are $b_V=2$ and $b_D=6$ because a nonzero correction requires $t_{i-1}\ge1/2$ and the loss payoff is $1+2f$. These caps hold for every real controller. For each score subtract its width times $\sqrt{\log(80)/(2n)}$ from the empirical mean. Also subtract
\[
 U_b=2b\left[1-\left(\frac1{80}\prod_{i=1}^k(1-Z_i/(2b))\right)^{1/k}\right].
\]
The product inequality used for \eqref{eq:negative} and Markov's inequality bound the risk for each correction by $1/80$. Each ordinary mean costs the same risk by Hoeffding's inequality. Their sum is $.05$.

At the target $D=G=1/2$, so rounding is exact and every correction vanishes. The mean scores are $V$ and $\mathcal D_\pi$. For power, allocate lower-tail probabilities $.001$ to the TV mean and $.049$ to the loss mean. After adding the coverage margins the deviations in units of range width are at most $.00654$ and $.00530$, respectively, with probability at least $.95$. Since $1-\exp(-z)\le z$ for $z\ge0$, the two $U_b$ are below $.0043$ and $.0129$. On that event,
\[
 L\ge .2+\frac{221}{2560}-1.05(.00654)-.0043>.275,\qquad
 L_D\ge\frac{221}{2560}-2(.00530)-.0129>.0628 .
\]
The script \texttt{uniform.py} brackets the logarithms and square roots by rational inequalities. This concludes the proof.\hfill$\square$

\pa
\subsection{A unit Lipschitz constant on separated start regions}\label{app:separated}
An alternative geometry permits a smaller regularity constant. Let each coordinate of $X$ independently select $[0,1/8]$ or $[7/8,1]$ with equal probability and then be uniform in that interval. On these $2^{48}$ boxes use the same table with $a=1$ and $c=(2X_1-1)/100$. Per box choose a sign. The report with $u=1$ occurs with probability $2/3$, the other with probability $1/3$. The controller takes the other command with probability $3/8$ after the common report and $3/4$ after the rare report. Success is $.60+c$ and $.90+c$ respectively under either command. At the target following the recommendation gives $.65+c$, while taking the other command gives $.75+c$.

The rows admit smooth extensions with Lipschitz constant one throughout the cube. Extend each box by $1/8$ in every direction and give it its original constant rows before adding $c$. Distinct enlarged boxes are at least $1/2$ apart. For each scalar row the largest difference is at most $3/8$. For a row $w$ on the enlarged boxes $S$, extend by
\[
 x\longmapsto \inf_{z\in S}\{w(z)+(3/4)\|x-z\|_\infty\}
\]
clipped to its previous range. This agrees with $w$ on $S$ and is $3/4$-Lipschitz by the triangle inequality. Convolve with a nonnegative smooth probability density supported strictly inside a ball of radius $1/8$. This preserves the original boxes' values, the range and the Lipschitz constant. Add $c$ to the success rows, costing at most $.02$ in Lipschitz constant. Extend one probability for each binary row and use its complement.

At the target, both systems average $70\%$ success since $\E c=0$. The parameters are $V=.30$ and $\mathcal D_\pi=.10$ versus $.275$ and zero for every alternative. The sign averages and collision argument of Appendix~\ref{app:smooth} apply unchanged. With the uniform grid, the price of $f$ is now constant at $.25$, replacing the width $1.05$ by one. Both scores increase with the count of this event, which has distribution $\Bin(262144,.55)$. A single lower-tail bound with risk $.05$ on its frequency suffices for joint power. Substitution into the two tests above gives endpoints at least $.29044$ and $.07660$ with probability at least $.95$.

\heading{The confidence procedure used in the cart-pole experiment.}
We also ran the cart-pole grid, stakes and guards of Appendix~\ref{app:refits} on this example with fixed $G=1/2$ and the same event and challenger. Each endpoint uses risk $.05/3$. Under the target every correction again vanishes. The grid need not contain $1/2$ for this to happen. Rounding can still reduce the ordinary scores. Both endpoints increase with the event count. Its binomial probability of reaching 143,760 is above $.95$. At that count the implemented bounds are at least $.28935$ and $.06294$ (\texttt{smooth\_calibration.py}). These numbers concern the separated boxes only. Proposition~\ref{pr:smooth} uses the simpler uniform grid and confidence rule.

\heading{Scope of the examples.}
Even with overlap and quantitative regularity, many independent variations of the controller and dynamics can hide finite-sample errors under feedback. The target is favorable to the fair surrogate. A tailored comparison might also work. Neither example establishes a fixed-dimensional asymptotic impossibility under a common Lipschitz constant. There is no bound here on the number of parameters needed to describe the alternative controllers. Low-dimensional input restrictions lead to a different conclusion, as the next calculation illustrates.

\pa
\subsection{The inspection cost when the dynamics vary smoothly}\label{app:smoothcost}
Here we prove the finite-sample statement of Theorem~\ref{th:smoothcost}. For $W\in\{V,\mathcal D_\pi\}$ take the definition of shortfall in Section~\ref{sec:rates} with $\alpha=\beta=.05$ and $W$ in place of $V$. Denote it by $d^W_{n,k}$. Honesty is over the stated smooth class for the fixed known model and start distribution. All local inspections in Section~\ref{sec:access} are allowed. We evaluate the shortfall at one target for each dimension, with no change of target with $n$ or $k$.

\heading{Construction and constants.}
For $m$ coordinates use the target, model and alternatives of Proposition~\ref{pr:smooth}, replacing $512$ by $B=32m/3$ everywhere in the smoothing step. Choose a kernel invariant under sign flips of any coordinate. The bound on the density of the distance to the midplanes is $2m$, so $\tau=\E t\ge 1-(2m/B)(1/16+2/3)=221/256$. The common Lipschitz constant is $5B/16=10m/3$. By reflection the conditional law of $t$ is the same in every cell. In a cell we may use either the target or an alternative with either sign. All their rows agree on an open strip around each cut. This preserves smoothness and the common Lipschitz constant, by splitting a segment at each cut. Write $W_+$ for the target value and $W_-$ for the value using alternatives everywhere. The table in Appendix~\ref{app:smooth} gives $W_+-W_-\ge\tau/40$ for both quantities. We show that
\begin{equation}
 \max\left\{\frac{\tau}{20\sqrt n},\frac{\tau}{160k}\right\}
 \ \le\ d^W_{n,k}\ \le\ \min\left\{1,\frac{6}{\sqrt n}+\frac{80}{k}\right\}.
 \label{eq:smoothwindow}
\end{equation}

\heading{Inspection term.}
Let $M=2^m\ge4n^2$ and $s$ be the smallest power of two at least $2k$. Thus $2k\le s<4k\le M$. Group the cells into $s$ equally likely blocks by their first $\log_2 s$ side labels. Select one block uniformly. Replace every cell in that block by an independently signed alternative. Leave all other cells unchanged. Every realized world has the same parameter
\[
 W'=W_+-(W_+-W_-)/s\ \le\ W_+-\tau/(160k).
\]
Conditional on starts in distinct cells and on any selected block, averaging the signs gives exactly the target distribution of all ordinary records. Thus the block remains uniform after observing those records. The signs themselves need not remain fair.

Fix the records and the auditor's random seed. Run the adaptive inspection rule on the target. It visits at most $k$ blocks. Unless the selected block is one of these, induction over the queries gives the same full responses and output in the mixed experiment. This argument applies even to queries about histories absent from the log, since entire controller tables agree outside the selected block. With $E$ the event that the endpoint exceeds $W'$, it follows that
\[
 \Pr_+(E)\le\Pr_{\rm mix}(E)+ k/s+\binom n2/M\le .05+1/2+1/8 < .95 .
\]
Coverage applies to every realized world in the mixture. Any shortfall strictly smaller than $W_+-W'$ would require the event with probability at least $.95$. This proves the inspection term.

\heading{Sampling term.}
Keep the target controller and replace the real success probabilities $v_0,v_1$ by $v_0+\delta t,v_1-\delta t$, with $\delta=1/(20\sqrt n)$. Derivatives with respect to amplitude are bounded by $34/160+2\delta\le5/16$. The actions keep their order since $v_1-v_0\ge t/10$. The same event still attains TV. The decreases in TV and loss are respectively $\delta\tau$ and $2\delta\tau$. The controller replies are identical functions of the queries. Against the target the one-run chi-square divergence is at most $6\delta^2$, since each changed Bernoulli row contributes $\delta^2 t^2/[v_j(1-v_j)]$ and $.64\le v_j\le .77$. By independence and Cauchy--Schwarz the TV of the observations, including all replies, is at most
$\tfrac12\sqrt{(1+6\delta^2)^n-1}\le\tfrac12\sqrt{\exp(6/400)-1}<.1$.
Coverage under the perturbation therefore precludes $.95$ power above its parameter at the target.

\heading{Attainment.}
For $k\ge2$ apply the uniform test of Proposition~\ref{pr:smooth} with the largest even $k'\le k$. The two corrections vanish at the target. For power allocate $.025$ per lower tail. The combined ordinary margins are at most $2(\sqrt{\log(80)/2}+\sqrt{\log(40)/2})/\sqrt n<6/\sqrt n$. The correction costs at most $12\log(80)/k'<80/k$. The zero bound covers $k=1$ and caps the shortfall at one. This proves \eqref{eq:smoothwindow}.\hfill$\square$

\pa
\subsection{Ordinary records when the controller's inputs are known}\label{app:structure}
Suppose the evaluator knows which part of the history determines each binary action probability. Ordinary trajectories then suffice for the tests below, even when the probabilities are unknown. Fix the model, pilot and rules $d,s$ independently of validation.

\heading{Loss when the last action uses a finite report.}
Among the histories where $s\ne d$, group by the last report and the action $s$. Within each group $j$ the direction of the contrast is fixed. The final command is independent of the remaining history conditional on the group because its probability depends only on the report. Conditioning on a disagreement between the two rules preserves this property.

Let $n_j$ be the group size, $w_j=n_j/n$ and $m_{sj},m_{dj}$ the counts for the two commands. Omit groups with a missing arm. Let $\widehat\Delta_j$ be the difference in success proportions for $s$ and $d$. With risk $\rho$ use the positive part of
\begin{equation}
 \sum_{j\ {\rm retained}}w_j\widehat\Delta_j
 -\sqrt{\frac{\log(2/\rho)}{2}\sum_{j\ {\rm retained}} w_j^2(1/m_{sj}+1/m_{dj})}
 -\sqrt{\frac{\log(2/\rho)}{2n}} .
 \label{eq:ordinarybaseline}
\end{equation}
Conditional on the group and action labels, the outcomes are independent and the contrasts have conditional means $\E[v(h,s)-v(h,d)\mid j]\le\E[r(h)\mid j]$. The first margin follows from Hoeffding's inequality with the indicated weights. The right-hand expectations of regret are nonnegative, so adding the missing groups and agreements cannot decrease their empirical average. The second margin applies to this average over \emph{all} $n$ records, using an extra group for agreements. Each fixed group expectation is in $[0,1]$ and their population average is $\mathcal D_\pi$. A union bound suffices. The use of group and action counts to omit cells is important. Selecting on realized outcomes would require a different argument.

\heading{Trajectory TV when the inputs to each command are finite.}
For each time and input value form a two-sided exact binomial interval for the probability of command one. For $J$ possible time-input combinations assign risk $\rho/(4J)$ to each tail and use $[0,1]$ at a missing combination. At a given time condition only on the current input labels across runs. There is one action per run at this time, drawn independently with the specified probability. No conditioning on later reports is needed for that interval. Simultaneous coverage over times follows by a union bound without independence across times.

For the pilot event $f$, compute an upper model probability $U(x)$ by backward induction. At observation nodes average with the known model probabilities. For command continuations $t_0,t_1$ take the larger value of $(1-p)t_0+pt_1$ at the two endpoints of the interval. Allowing a separate maximizing choice at each history only enlarges the policy class. Use
\begin{equation}
 L=\left[n^{-1}\sum_i\{f_i-U(X_i)\}-\sqrt{2\log(2/\rho)/n}\right]_+ .
 \label{eq:structuredTV}
\end{equation}
Indeed, replacing $U(X_i)$ by the true conditional model probability under $\pi$ gives independent differences in $[-1,1]$ of mean at most $V$. Apply Hoeffding at risk $\rho/2$ before substituting the upper prices. This allows the same sample for the prices and the empirical mean. As with the comparison bits, the controller must use the stipulated inputs on simulated histories too. This calculation is for recorded starts.

\heading{Interpretation.}
The last report restriction buys a comparison of actions at the same distribution of histories. Knowing the inputs to all commands also lets us constrain which controller could have generated a simulated path. Fitting such a controller on a pilot without trusting its input list would give neither guarantee. The bit tests permit an inaccurate pilot. Their power can nevertheless depend heavily on its quality.

\pa
\subsection{Allowing smooth variation within a report group}\label{app:slope}
Rescale the continuous start to $x\in[0,1]^d$. Suppose the probability of the last command is $\lambda$-Lipschitz in $x$ for each fixed discrete prefix, in maximum norm. Impose no smoothness on success or earlier commands. Partition each axis into $B$ equal intervals and group disagreements by prefix, direction $s$ and start cell.

In group $j$ let $e(h)=\pi(s\mid h)$, $p=\E[e(h)\mid j]$ and $\delta=\min(1,\lambda/B)$. Abbreviate $v(h,s),v(h,d)$ by $v_s,v_d$. For $0<p<1$ the excess of the observable success contrast over the desired group contrast equals
\begin{align}
 \frac{\E[e v_s\mid j]}p-\frac{\E[(1-e)v_d\mid j]}{1-p}
 -\E[v_s-v_d\mid j]
 &=\frac{\Cov(e,v_s\mid j)}p+\frac{\Cov(e,v_d\mid j)}{1-p}.
 \label{eq:assignmentbias}
\end{align}
Its absolute value is at most $\delta/[4p(1-p)]$. Each covariance has absolute value at most $\delta/4$ by Cauchy--Schwarz and the variance bounds for variables of ranges $\delta$ and one.

\heading{Finite-sample test without an assumed probability floor.}
Construct simultaneous exact binomial intervals $[l_j,u_j]$ for all possible groups. The conditional probability of choosing $s$ given the group is $p$, averaging over the remaining histories. Counts conditional on group labels are binomial even with variation inside groups. For $\delta>0$ subtract from each contrast
\[
 b_j=\frac{\delta}{4\min\{l_j(1-l_j),u_j(1-u_j)\}},
\]
taking infinity if the denominator vanishes. Set $b_j=0$ when $\delta=0$. Keep groups with both arms present and $b_j<1$. Conditional on group and action labels the outcomes are still independent and their contrast now has mean given by the first two terms of \eqref{eq:assignmentbias}. On interval coverage the penalty accounts for the possible excess. Apply \eqref{eq:ordinarybaseline} with the adjusted contrasts, dividing the risk equally among intervals, outcomes and population weights. In particular use $\log(3/\rho)$ in the two margins at risk $\rho$ for one resolution. Subdivide the interval budget over all groups and both tails. When maximizing over resolutions, divide the risk across resolutions first.

\heading{An achievable rate with a floor.}
For a separate analytic result suppose both final actions have a known floor $\eta>0$. Retain a group when both counts are positive and at least $\eta n_j/2$. Use the deterministic penalty $\lambda/[4B\eta(1-\eta)]$ and the two margins of \eqref{eq:ordinarybaseline}. Suppose there are at most $C_0 B^d$ groups and write $e_s=\E_{P^\pi}[\max_b v(h,b)-v(h,s)]$. For fixed risk $\rho$ and failure probability $\beta$, with probability at least $1-\beta$,
\[
 \mathcal D_\pi-L_D\ \le\
 e_s+O_{\eta,C_0,\rho,\beta}\left(n^{-1/2}+\lambda/B+B^d/n\right).
\]
To prove this, the sum inside the first margin is at most $4/(\eta n)$. Use the opposite Hoeffding tail for the weighted contrast, then the absolute bias bound for both the bias and the penalty. With all groups included, the empirical average of the fixed group contrasts, taking zero on agreements, concentrates about $\mathcal D_\pi-e_s$ by Hoeffding on $[-1,1]$. The omitted weight bounds the cost of dropping groups. Given a group size $m>0$, the chance of missing the count threshold is at most $2\exp(-\eta m/8)$ by a binomial Chernoff bound. Since $2m\exp(-\eta m/8)$ is uniformly bounded, the expected omitted weight is $O_\eta(C_0B^d/n)$. Apply Markov's inequality and allocate $\beta/3$ to each of the two tails and the omitted weight.

For one coordinate and fixed $\lambda$, taking $B$ of order $\sqrt n$ gives root-$n$ accuracy for the pilot contrast. A suboptimal challenger still costs $e_s$. This sufficient rate makes no claim of minimax optimality. The numerical sensitivity analysis uses the interval procedure without a supplied floor.

\pa
\section{Compressing extra draws to an agreement count}\label{app:agreement}
An extra draw can supply information about the controller without requiring the evaluator to run it in simulation. We give a protocol for a known world model and one for a model that can only sample the next observation. The latter counts a second draw from the model in its data collection budget.

\subsection{One record, an extra draw and a bounded error correction}\label{app:propensity}
Take a fixed surrogate policy $\gamma$ and measurable $0\le f\le1$. A pilot independent of the validation units may select them. Write
\[
    D(f,\gamma)=\E_{P^\pi}f-\E_{Q^\gamma}f,\quad
    U_\gamma(\omega)=
    \left(1-\prod_{h\in\mathcal A(\omega)}
        \frac{\gamma_h(A_h)}{\pi_h(A_h)}\right)_+ .
\]
Here $\mathcal A(\omega)$ contains action nodes visited on the real path, including their starting value. The denominators are positive almost surely. Use an empty product of one. With a recorded start, the second term in $D$ averages the model conditional on $X$ against the real starting law. All prices below can therefore be estimated on the same real $X$ as their corresponding scores.

\begin{lemma}[Charging only errors on the observed path]\label{lem:overlap}
For any kernels and either starting protocol,
\begin{align}
 D(f,\gamma)-V
 &\le \E_{P^\pi}U_\gamma
 \le \E_{P^\pi}\sum_{h\in\mathcal A(\omega)}\TV(\pi_h,\gamma_h)
 \le \tfrac12\sqrt{K H\,D_2(\gamma)},\label{eq:excess}\\
 D_2(\gamma)&=\E_{P^\pi}\sum_{h\in\mathcal A(\omega)}
                \|\pi_h-\gamma_h\|_2^2. \label{eq:residual}
\end{align}
Here there are at most $H$ action positions and $K$ possible actions at each.
\end{lemma}
\begin{proof}
On a real path of density $p>0$, let $w$ be the model density with the shared policy. The model density under $\gamma$ equals $w$ times the product $d$ in $U_\gamma$. Use the sum of starting laws times suffix counting measure as a reference. The gain in overlap satisfies
\[
           \min(p,w)-\min(p,dw)\le p(1-d)_+ .
\]
Where $p=0$ the gain is zero. Integrate and use $D(f,\gamma)\le\TV(P^\pi,Q^\gamma)$. For nonnegative factors $d_i$, $(1-\prod_i d_i)_+\le\sum_i(1-d_i)_+$, by first clipping the factors above one. The expected contribution for a reached action is $\sum_a(\pi_h(a)-\gamma_h(a))_+=\TV(\pi_h,\gamma_h)$. Apply Cauchy--Schwarz over actions, positions and paths. There is no lower bound on action probabilities, and the simulator can visit histories arbitrarily rare under the real law.
\end{proof}

\heading{Probability logging.}
Recording the product $\prod_h\pi_h(A_h)$, or its logarithm, suffices for $U_\gamma$. Use the observed score $f-U_\gamma$ and subtract the model price, either fixed or conditional on the start as above. This score including the price is in $[-2,1]$. A one-sided bounded-mean confidence bound is honest. At $\gamma=\pi$ and an optimal event its expectation is $V$. If a surrogate is specified \emph{before} data collection and the logger can evaluate probabilities, it could instead transmit one Bernoulli draw of mean $U_\gamma$. This last message targets that particular surrogate. The result does not assert an advantage for a fixed number of bits independent of their contents.

\heading{A controller that only returns an action.}
Choose a position uniformly in $\{1,\ldots,H\}$ independently for each log. If a corresponding action occurs, ask for an independent action under the same row, without executing it. Keep $B=1$ on agreement and zero otherwise, including a missing position. The extra choice must be independent of execution randomness conditional on that history, and must have no effect on execution. In particular, copying a seed or advancing the controller's hidden state can violate the protocol. Then
\begin{equation}
 Z_\gamma=H B+\sum_{h\in\mathcal A(\omega)}
       \{\|\gamma_h\|_2^2-2\gamma_h(A_h)\},\qquad
 \E Z_\gamma=D_2(\gamma).
 \label{eq:onebit}
\end{equation}
Indeed $H\E B=\E\sum_h\|\pi_h\|_2^2$. This is a sum of conditional collision probabilities. Estimating squared conditional error from repeated labels has a direct precedent in \citet[Proposition~2]{mimori}. Here the extra draw can be hidden and only a total number of agreements is needed for trajectory error. The product of the number of agreement reports and $H$ is all the extra information used. Neither the unexecuted action nor the position index need be released. One can sample at most one action even if termination is random.

A lower bound $\underline D$ for $D(f,\gamma)$ and upper bound $\overline D_2$ for the residual, each failing with probability at most $\alpha/2$, give
\begin{equation}
 L_n=\big[\underline D-\tfrac12\sqrt{K H\,[\overline D_2]_+}\big]_+ .
 \label{eq:boundbit}
\end{equation}
One may use Hoeffding's inequality, since $Z_\gamma\in[-H,2H]$. The first score lies in $[-1,1]$. At an exact surrogate the confidence cost for the residual is $O(n^{-1/2})$, giving a shortfall of order $n^{-1/4}$ after the square root. At finite samples these constants can dominate the gain.

\heading{Attainment with a known model.}
Take the countable score library from Appendix~\ref{app:mixture}, and the analogous library of rational, piecewise constant action distributions at all finite histories. Bound both means simultaneously for the first $n$ pairs of choices with summed failure probability $\alpha/[n(n+1)]$ at sample size $n$. Take their largest corrected bound. The eventual upper bound $V$ follows by Borel--Cantelli. For the reverse inequality, approximate $\pi$ in $L^1(\mu+\nu)$ for every suffix action row, and an optimal event under the same finite reference measure. For recorded starts set $\nu=\mu$. Finite products of factors in $[0,1]$ differ by at most the sum of absolute factor differences. Thus $D(f,\gamma)$ approaches $V$ while $D_2(\gamma)$ approaches zero. The strong law for each fixed choice proves almost sure convergence. The argument applies to logged propensities as well, by \eqref{eq:excess}. A model with no actions needs no extra action draw.

\pa
\subsection{A single pooled count when even the simulator is sampled}\label{app:tally}
Now use one real log, one independent model reply at each visited observation in its finite suffix, and one independent model starting value in the generated case. Choose a position uniformly among $T$ possible suffix positions covering both actions and observations. For an action compare the executed choice with a fresh unexecuted choice. For an observation compare the first model reply with a second independent model reply at that real prefix. A missing position contributes zero. A draw at a history is permitted only if that history is reached. Only one of these comparisons is made in each log. The first model reply is always recorded at all observation nodes. The extra message can be reduced to the \emph{total number of agreements over the entire batch}.

\begin{theorem}[One aggregate statistic]\label{th:compressed}
In this protocol a single honest sequence based on the logs, ordinary replies and total agreement count converges to $V$ almost surely for every admissible world under either starting rule.
\end{theorem}
\begin{proof}
Use $u=u_1$ of Appendix~\ref{app:paired} for the data \emph{before} adding the comparison. At each suffix node $h$ let $p_h$ denote its real probability of being reached and let $r_h$ denote the row of the recorded action or of the model reply. Both $p_h$ and $p_hr_h$ are linear functions of $u$. The conditional expected agreement bit is
\[
       b(u)=T^{-1}\sum_h p_h\|r_h\|_2^2.
\]
A summand is zero when $p_h=0$. For any representation $\sum_i\lambda_i u_i=u$ by feasible vectors, expansion of the squares gives
\begin{equation}
 T\left(\sum_i\lambda_i b(u_i)-b(u)\right)=
 \sum_{i,h}\lambda_i p_{ih}\|r_{ih}-r_h\|_2^2 .
 \label{eq:jensenbit}
\end{equation}
Thus matching the one expectation forces every reached action and model row to agree. The probability of each actual real observation may still differ. Replacing unused rows by the design rows preserves the target, since only overlap on real paths matters. With these completions all components have the same model path law $w$. Convexity of TV in the real argument then bounds the mixture cost below by $\Phi_q(z)$.

For a recorded start use $(v,c,s)=(u,b(u),\Phi_q(z))$. For a generated start use $v=(tu,1-t)$, $c=t b(u)$ and $s=\phi(t,z,w)$ from Appendix~\ref{app:paired}. In the latter case use weights $\lambda_i t_i/t$ for components contributing real mass. When $t_i=0$ choose the design $w$ freely. Convexity of the positive part gives
\[
 \sum_i \lambda_i\sum_\omega[t_i z_i(\omega)-(1-t_i)w(\omega)]_+
 \ \ge\ \phi(t,z,w).
\]
If $t=0$ this inequality holds directly. Thus among mixtures with the observed $v$, the smallest possible average $c$ is the observed one. At that smallest value, the least average $s$ is the target at the design. Here and below $c$ is a continuous function on feasible $v$, using $p\|r\|^2\le p$ at zero mass.

We must still justify discarding the association of bits with starts. For an integer $j\ge0$ define $h_j(v)$ as the least average of $s+j c$ among mixtures having mean $v$. These minima exist by compactness. At a feasible vector with values $(v,c,s)$,
\[
               0\le h_j(v)-j c \ \uparrow\ s .
\]
Monotonicity follows from the minimum property of $c$. Minimizing mixtures have excess mean $c$ at most $1/j$ for $j>0$, by comparison with the design itself. Every limit point of their triples therefore has mean cost at least $s$. This proves convergence.

For each fixed $j$, apply the affine library lemma to the graph with target $s+j c$ (rescale by $1+j$). Allow the score to vary across start cells as before. Subtract $j$ times the \emph{same batch mean of the bits} from every empirical score at this $j$. For generated starts, use the two-part score of Appendix~\ref{app:paired}, so the mean bit already estimates $2\int c\,d\sigma$. Although only a count is transmitted, each corrected score is the mean of bounded independent unit contributions. Its interval length can be increased by $j$. The simultaneous bounds and strong law of Appendix~\ref{app:scorelibrary} apply to the joint countable library over scores and $j$. Monotone convergence shows that the supremum of expectations is $V$.
\end{proof}

\heading{Partial coverage.}
If the extra comparison is performed on an independently chosen set of $k$ of $n$ episodes, an auditor can use just those $k$. Diverging $k$ suffices for consistency along nested samples, however slowly $k/n$ decays. This statement requires unbiased selection of episodes and access at every relevant position with positive known probability. It does not authorize using convenient repeats selected on outcomes.

\pa
\section{Rates for alternative forms of controller access}\label{app:actionrates}
For a known world model, we compare the best precision each protocol allows at a given design. The procedure may be tailored to that design. Appendix~\ref{app:learnedloss} treats the cost of estimating the event and controller from an independent pilot.

\subsection{Design and interfaces}
At the point of comparison, $X$ is uniform on $[0,1]$ in both systems. The real, model and action rows of the finite suffix are constant across $X$. All row probabilities are positive after removal of structurally impossible branches. Let $z,w$ denote the real and model suffix laws under their common policy $\pi$. Assume
\begin{equation}
                z(\omega)\ne w(\omega)\quad(\omega\in\Omega).
 \label{eq:noties}
\end{equation}
The condition makes the optimal event $f=\ind_{\{z>w\}}$ locally constant. The model, including its initial law in the generated case, is fixed and known. Honesty still ranges over arbitrary real dynamics and history policies varying with $X$. It imposes the shared initial law in the recorded case only. Put $B_0=C$ for a recorded start and $B_0=R$ for a generated start. Define the local shortfall
\[
 d_n=\inf_{L_n\ {\rm honest}}\inf\{e\ge0:\Pr_{\rm design}(L_n\ge V-e)\ge1-\beta\}.
\]
Here $0<\alpha,\beta\le1/4$ are fixed. Constants may depend on the conditional design, tree and confidence probabilities. The procedure may be chosen for the design but must satisfy coverage in every world.

\begin{theorem}[Cost of resolving a hidden policy]\label{th:actionrates}
Under \eqref{eq:noties}, if $V>B_0$, the following orders hold with $n$ independent starts.
\begin{center}
\begin{tabular}{@{}lll@{}}
\toprule
Information per start & Recorded start & Generated start\\
\midrule
One run alone & $\Theta(1)$ & $\Theta(1)$\\
One run and the agreement bit of \eqref{eq:onebit} & $\Theta(n^{-1/4})$ & $\Theta(n^{-1/4})$\\
One run and $m\ge1$ extra actions per visited action row &
$\Theta(a_{n,m})$ & $\Theta(a_{n,m})$\\
Two independent real runs at the same start &
$\Theta(n^{-1/2})$ & $\Theta(n^{-1/4})$\\
One run with the executed action probability product &
$\Theta(n^{-1/2})$ & $\Theta(n^{-1/2})$\\
\bottomrule
\end{tabular}
\end{center}
Here $a_{n,m}=n^{-1/2}+m^{-1/2}n^{-1/4}$, uniformly for integer $m\ge1$. The extra actions are independent samples without execution, all revealed to the auditor. The paired orders hold for any fixed number of physical repetitions greater than one. If $V=B_0>0$, one run alone gives order $n^{-1/2}$.
\end{theorem}

\heading{Information in a second run.}
In the running example let $\bar Y$ and $\bar A$ average the two successes and commands. A valid paired score for recorded starts is
\[
              \bar Y-5/8+\bar A\,\ind\{O_1\ne O_2\}.
\]
Charging $5/8$ assumes the model always takes its most successful command. Seeing different reports gives credit for using the less successful one. At the design the mean credit is $1/4$, and the score earns $1/2$. If reports become unbalanced, the chance of seeing different reports falls. The resulting loss is quadratic in the report probability error and has the safe sign even if the controller changes. Equation~\eqref{eq:pairbias} gives the general correction.

\subsection{Action rows that affect the optimal event}
At an action node $h$ define $v_h(a)=\E_{Q^\pi}[f\mid h,a]$ using the conditional design. Call the node \emph{relevant} if this number varies with $a$. For a generated start all action nodes are eligible. For a recorded start only those preceded in the suffix by an observation with at least two possible outcomes are eligible. The observation may lie several steps before the action.

\begin{lemma}[A criterion for a strict gap]\label{lem:eligibility}
Under the assumptions above $V>B_0$ if and only if some eligible action node is relevant.
\end{lemma}
\begin{proof}
If no eligible node is relevant, backward induction gives the same model expectation of $f$ under every continuation policy after the first branching observation in the recorded case, or throughout in the generated case. At a model observation this follows by averaging, and at an action it follows because all continuation values coincide. For a generated start, subtract the resulting constant price from $f$ to get a valid score attaining $V$. For a recorded start, subtract the model continuation expectation at the prefix immediately before the first branching observation. If the path terminates before such a node, use the event value itself as price. The distribution over these initial prefixes is the same in both systems for any policy and real dynamics, since only actions and forced edges have occurred. The resulting score has expectation $\E_{P^\pi}f-\E_{Q^\pi}f$ in every world and attains $V$ at the design.

Conversely, fix an eligible relevant node $h$ and two actions, with $a_+$ having the larger model value. Put $l=e_{a_+}-e_{a_-}$ and $\Delta=v_h(a_+)-v_h(a_-)>0$. Construct two types $s\in\{+1,-1\}$, given equal initial weights. Fix a small constant $t>0$. In the recorded case change the real probability of one edge on the path to $h$ at a preceding branching observation by a factor $1+st$, offsetting it at a sibling. In the generated case instead change the real starting density to $1+st$ on the part of the start space assigned type $s$, keeping equal lengths for the two parts. In both cases the real mass reaching $h$, including the density if applicable, is multiplied by $1+st$. Only the policy row at $h$ changes, to
\begin{equation}
       \pi^s_h=\pi_h+\delta(t-s)l,\qquad \delta>0.
 \label{eq:tiltpolicy}
\end{equation}
All rows remain admissible for small $t,\delta$. The model probability of reaching $h$ is $w(h)>0$ under both types. Denote by $z_s,w_s$ the full density vectors at a start of type $s$. The two real vectors average exactly to $z$. Away from $h$ the terms linear in $s$ cancel. Through $h$ use
\[
       \tfrac12\sum_{s=\pm1}(1+st)(t-s)=0 .
\]
By strict separation \eqref{eq:noties} and finiteness, first $t$ and then a positive upper bound on $\delta$ can be chosen so $f$ remains optimal on every path for both types. The model expectation of $f$ averaged over the two types increases by $w(h)\Delta t\delta$. Consequently the TV of any world using the types on sets of measure one half each is
\begin{equation}
                 V_\delta=V-w(h)\Delta t\delta .
 \label{eq:discount}
\end{equation}
For recorded starts the two types give a feasible convex decomposition of the design with that lower cost. For generated starts the average of the two model vectors is attainable by a history policy, so the projection costs at most $V_\delta$. This proves the strict gap.
\end{proof}

\subsection{Lower bounds in Theorem~\ref{th:actionrates}}
\heading{From mixtures to independent records.}
Divide $[0,1]$ into $2N$ equal intervals grouped into $N$ adjacent pairs. In each pair independently choose which interval receives type $+1$ and which receives $-1$. Hold the assignment fixed for all observations. Each assignment is an admissible world with target \eqref{eq:discount}. Each pair of intervals has real probability $1/N$ under every assignment. Averaging over assignments differs in TV by at most $\binom n2/N$ from drawing independent units from the one-unit mixture. Indeed, conditional on distinct pair indices the assignments are independent across units under either construction. In the one-unit mixture $X$ is uniform, and the conditional type weights at any $X$ are $(1+st)/2$ for generated starts and $1/2$ for recorded starts. We may send $N$ to infinity at each fixed $n,m,\delta$. This device does not resample the underlying policy between records.

\heading{Extra action draws.}
Consider the full transcript of a run with $m$ fresh draws at every reached action node. Off $h$ the perturbation leaves the mixture law of paths avoiding $h$ unchanged, including all auxiliary draws. Conditional on reaching $h$, the mixture weights under either starting protocol are $(1+st)/2$. Only the $k=m+1$ action outcomes at $h$, including the executed one, need comparison. All earlier auxiliary draws use fixed rows, and the subsequent record is generated from the executed choice by a common kernel. Thus the chi-square divergence of one mixture unit from a design unit is at most the corresponding divergence of
\[
       \sum_{s=\pm1}\frac{1+st}{2}
                  (\pi_h+\delta(t-s)l)^{\otimes k}
             \quad\text{from}\quad
       \pi_h^{\otimes k}.
\]
To see the bound directly, the event of reaching $h$ has the same probability in both laws. Given its complement the transcript laws agree. Given reach, appending a common kernel leaves the likelihood ratio unchanged when all $k$ choices are retained.

Let $D=t-s$ with probabilities $(1+st)/2$, and $J=\sum_a l_a^2/\pi_h(a)$. Since $\E D=0$ and $|D|\le2$, multiplying likelihood ratios for two independent copies gives
\begin{equation}
 \chi^2_{\rm unit}\le\sum_{j=2}^{k}\binom{k}{j}
          (\delta^2 J)^j(\E D^j)^2
   \le e^{4 k\delta^2J}-1-4 k\delta^2J .
 \label{eq:actchi}
\end{equation}
This is the classical first-moment cancellation for testing heterogeneity \citep{kania2025binomial}, applied at a reached policy row. Set $\delta=c n^{-1/4}/\sqrt{k}$ for sufficiently small fixed $c$. Then $n\chi^2_{\rm unit}=O(c^4)$ uniformly in $k$. By Cauchy--Schwarz and the product formula, the TV distance between the two $n$-unit laws is at most
$\frac12\sqrt{(1+\chi^2_{\rm unit})^n-1}$, smaller than $1-\alpha-\beta$. Honesty in each assignment and the preceding interval comparison imply
\[
        \Pr_{\rm design}(L_n>V_\delta)<1-\beta.
\]
By \eqref{eq:discount}, this proves the lower order $n^{-1/4}/\sqrt m$. The agreement tally is a randomized function of the full transcript with $m=1$, so inherits that lower bound.

\heading{Repeated real runs with generated starts.}
Under the generated alternative, all physical observation rows after the start are unchanged. For a single real suffix the conditional path vector under type $s$ is $z+\delta(t-s)u$ for a fixed vector $u$ of total mass zero, by linearity in the altered policy row. With $b$ independent continuations of the same $X$, apply \eqref{eq:actchi} with $k=b$ and $J=\sum_\omega u(\omega)^2/z(\omega)$. The one-unit mixture again has weights $(1+st)/2$. It follows that a fixed $b$ leaves an order $n^{-1/4}$ obstruction. This construction changes the distribution of real starts and is unavailable when the simulator receives the recorded start.

\heading{A parametric lower bound.}
Move the real conditional suffix law to $(1-\eta)z+\eta w$ for all $X$. This retains the same policy since both conditional laws use it at every action prefix, and is realized by disintegrating the mixture at observation nodes. The target falls by $\eta V$. The chi-square divergence for a single path (in the convention $\chi^2=\int(dP/dQ-1)^2dQ$) is $\eta^2\sum_\omega (w-z)^2/z$. All extra action information, including the recorded propensities, is supplied by unchanged kernels given the path. The product bound with $\eta$ a small multiple of $1/\sqrt{bn}$ for fixed physical multiplicity $b$ yields the root-$n$ lower order. Combining the two lower bounds uses $\max(a,b)\ge(a+b)/2$. Without any extra information the constant obstruction follows from the definition of $B_0$.

\subsection{Matching upper bounds}
Choose $f$ and $\gamma$ equal to the design event and policy, held fixed as the true world varies. Throughout, an upper confidence bound for a bounded nonnegative target can be clipped below at zero. The conclusions about the achieved shortfall are under the design law with probability at least $1-\beta$.

\heading{One bit and logged probabilities.}
Apply \eqref{eq:boundbit} and the probability score in Appendix~\ref{app:propensity}. At the design the mean of the residual is zero and $D(f,\gamma)=V$. Hoeffding's inequality at the two fixed tail probabilities yields the claimed orders. If $V=B_0$ use the bounded score from the first part of Lemma~\ref{lem:eligibility} directly.

\heading{Many extra action draws.}
At every reached action row let $A_0$ be the executed action, $A_1,\ldots,A_m$ its extra draws, and $\xi_i=e_{A_i}-\gamma_h$. Replace $Z_\gamma$ in \eqref{eq:onebit} by the sum over reached action rows of
\begin{equation}
    U_h=\binom{m+1}2^{-1}\sum_{0\le i<j\le m}\langle\xi_i,\xi_j\rangle .
 \label{eq:rowU}
\end{equation}
This is the repeated-label quadratic estimator of \citet{mimori} applied to an action row. Condition only on reaching the row, before observing its action. The draws are independent with the same distribution. The conditional expectation is $\|\pi_h-\gamma_h\|_2^2$ and the sum is bounded in absolute value by $2H$. At the design $\E[\xi_i\mid h]=0$. Products for distinct pairs are uncorrelated even when sharing one index, so $\E[U_h^2\mid h]\le4/\binom{m+1}2$. By Cauchy--Schwarz over at most $H$ terms, the sum over visited rows has variance at most $4H^2/\binom{m+1}2$. No independence is needed across rows of a path.

Apply a one-sided empirical Bernstein inequality \citep[Theorem~4]{maurerPontil2009variance} across independent starts. For a statistic with range length $b$ and sample variance $\widehat v$ (denominator $n-1$), the upper radius at risk $\rho$ can be taken to be
\[
     \sqrt{2\widehat v\log(2/\rho)/n}
        +7b\log(2/\rho)/(3(n-1)) \qquad(n\ge2).
\]
At the design, Markov's inequality for the unbiased sample variance and Chebyshev's inequality for the sample mean bound the resulting upper confidence limit by $O(1/(m\sqrt n)+1/n)$ with probability at least $1-\beta/2$. Use $\rho=\alpha/2$ and spend the remaining risk on $D(f,\gamma)$. Inserting the upper bound in \eqref{eq:boundbit} gives $O(a_{n,m})$.

\heading{Two real runs.}
For recorded starts the bounded score in Proposition~\ref{prop:pairtouch} gives the root-$n$ order. The known model can supply all needed replies by randomization. For generated starts let $z_x'$ be the actual conditional real path law and $z$ the fixed design law. The pair of continuations $\omega_1,\omega_2$ gives a bounded observation
\[
    \langle e_{\omega_1}-z, e_{\omega_2}-z\rangle
       \quad\text{of conditional mean}\quad \|z'_x-z\|_2^2 .
\]
For a prefix $h$ before an action, put $p'_h=z'_x(h)$ and $p_h=z(h)$. If the actual action row is $\pi'_h$ then
\[
  p'_h \|\pi'_h-\gamma_h\|_1
     \le \sum_a|z'_x(ha)-z(ha)|+|p'_h-p_h|.
\]
Summing over action nodes at the same depth bounds the right side by $2\|z'_x-z\|_1$. Thus the middle quantity in \eqref{eq:excess} is at most
$T\sqrt{|\Omega|\,\E_\mu\|z'_X-z\|_2^2}$ with $T$ the tree depth. Use an upper Hoeffding bound on the expected squared deviation and subtract the resulting correction from a lower bound on $D(f,\gamma)$. At the design the squared deviation vanishes, giving order $n^{-1/4}$. This completes the proof of Theorem~\ref{th:actionrates}.

\section{Sample size with finitely many starting observations}\label{app:trichotomy}
Fix a finite suffix tree and a conditional design with real observation rows $p$, model rows $q$ and action rows $\pi$. Let $z$ and $w$ be its real and model suffix laws on $\Omega$. At the design, both initial laws are uniform on $[M]=\{1,\ldots,M\}$ and every reading has this same conditional design. Write
\[
 V=\TV(z,w),\qquad R=\min_\rho\TV(z,Q^\rho),\qquad
 S=\supp z,\qquad H=1-\max_\rho Q^\rho(S).
\]
Here $Q^\rho$ denotes the model suffix law under the indicated history policy. The values $V,R$ are also the corresponding joint distances with the first reading included, by summing over readings. The event $S$ gives $0\le H\le R\le V$.

Fix $\alpha,\beta>0$ with $\alpha+\beta<1$. Write $N(M,\eps)$ for the least number of independent records allowing an honest lower bound with
\begin{equation}
       \Pr_{\mathrm{design}}\{L_n\ge V-\eps\}\ge1-\beta .
       \label{eq:finpower}
\end{equation}
The procedure may be chosen for this design. Its probability of exceeding the actual joint TV must be at most $\alpha$ in \emph{every} allowed world, including arbitrary real initial laws and arbitrary dependence of the suffix rows on the reading. For a known model the model stays fixed, including its uniform initial law. With sampled replies the same procedure must be honest for every model as well.

\begin{theorem}[Finite generated first observation]\label{th:trichotomy}
For a known model and any fixed finite conditional design with $V>0$,
\begin{equation}
 N(M,\eps)\asymp
 \begin{cases}
  \eps^{-2}+\sqrt M/\eps & V>R,\\
  \eps^{-2}              & V=R>H,\\
  \eps^{-1}              & V=H .
 \end{cases}                                                     \label{eq:trichotomy}
\end{equation}
For $V>R$ the first line holds also with just one independent model reply per visited observation node, including the first reading. The comparisons hold for all $M\ge1$ and $0<\eps\le\eps_0$, with positive constants depending only on the fixed conditional design and $\alpha,\beta$. No positivity or absence of ties is required. If $V=0$, zero always suffices.
\end{theorem}

The two statistical ingredients are a collision test and a second-moment comparison for randomized perturbations, familiar from uniformity testing \citep{finitepaninski,finitedgpp}. We give the details to make explicit how the conditional tree, support and variable first-reading laws enter.

\subsection{An upper bound from one reply at each observation}

\begin{lemma}[Collision test]\label{lem:fincollision}
Let $r_x/M$ be a probability law on $[M]$ and put $B=M^{-1}\sum_x(r_x-1)^2$. Given $n$ independent draws, one can distinguish $B=0$ from $B\ge\tau$ with both error probabilities at most $\delta$ whenever $0<\tau\le1$ and $n\ge c_\delta\sqrt M/\tau$.
\end{lemma}
\begin{proof}
On observations $I_1,\dots,I_n$ average $K(I_i,I_j)=M\ind\{I_i=I_j\}-1$ over all unordered pairs. Its expectation is $B$. Pairs of terms on disjoint index sets are independent. Two terms sharing one index have covariance $\Var(r_{I_1}-1)$, by conditioning on that index. This is at most $\|r\|_\infty B\le(1+\sqrt{MB})B$. Also $\E K^2\le M(1+B)$. Counting coincident pairs and pairs sharing one index gives
\[
 \Var(\widehat B)\le
       \frac{4(1+\sqrt{MB})B}{n}+\frac{2M(1+B)}{n(n-1)}.
\]
Reject uniformity for $\widehat B>\tau/2$. At $B=0$ divide the variance by $(\tau/2)^2$. At $B\ge\tau$ divide it by $(B/2)^2$. In both cases the result is at most a universal constant times $1/c_\delta+1/c_\delta^2$ for $c_\delta\ge2$. Chebyshev's inequality proves the claim.
\end{proof}

\begin{lemma}[Finite-tree upper bound]\label{lem:finupper}
One model reply per visited observation node suffices for $N(M,\eps)=O(\eps^{-2}+\sqrt M/\eps)$.
\end{lemma}
\begin{proof}
Let $W$ be the recorded suffix with its replies, excluding the independent model first reading $\widetilde X$. Let $u_1$ be the design law of $W$ on its finite alphabet of size $d$. At an arbitrary world write
\[
 y_x=M\Pr\{X=x,W=\cdot\},\qquad v_x=M\Pr\{\widetilde X=x\},
 \qquad \bar y=M^{-1}\sum_x y_x .
\]
Bars denote uniform averages over readings. Take $E=\{\omega:z(\omega)>w(\omega)\}$ and let $f$ be its indicator on the physical part of $W$. Let $s_x$ be the actual conditional model probability of $E$ under the actual policy at $x$, and $s_*=w(E)$. We claim that a fixed vector $a$ and a finite constant $K$ satisfy, at every reading in every world,
\begin{equation}
 v_x s_x\le s_*+s_*(v_x-1)+a\cdot(y_x-u_1)
              +K\{\|y_x-u_1\|_2^2+(v_x-1)^2\}.                     \label{eq:fintaylor}
\end{equation}
Indeed each path in $E$ has positive real design probability. Near $y_x=u_1$, the action probability at every prefix of such a path is the ratio of the physical masses of the corresponding child and parent. The model observation probability is the ratio of the mass reaching that prefix with the specified reply to the mass reaching it. These are ratios of linear forms in $y_x$ with strictly positive denominators at $u_1$. Multiply the appropriate ratios along each path and sum over $E$. The resulting function $s(y_x)$ equals $s_x$ near $u_1$ and has bounded first and second derivatives on a sufficiently small closed ball there. Taylor expansion of $v s(y)$ at $(u_1,1)$ proves the local inequality. Outside that neighborhood the left side is at most $v_x$ and the displayed quadratic dominates any affine growth after increasing $K$. This covers zero-mass readings and arbitrary completions at unreached prefixes.

Denote the actual joint TV by $V'$. Test the event $E$ in both laws and average \eqref{eq:fintaylor}. Since $\bar v=1$,
\begin{align}
 V'&\ge V+(f-a)\cdot(\bar y-u_1)
    -K\left(\|\bar y-u_1\|_2^2+\sum_{j=1}^d B_j+B_0\right),          \label{eq:finbound}\\
 B_j&=\frac1M\sum_x(y_{x,j}-\bar y_j)^2,\qquad
 B_0=\frac1M\sum_x(v_x-1)^2 .                                     \notag
\end{align}
The draw $\widetilde X$ tests $B_0$. For coordinate $j$ retain $X$ when $W=j$ and replace it otherwise by an independent uniform draw. This variable has probabilities $(1+y_{x,j}-\bar y_j)/M$, so Lemma~\ref{lem:fincollision} applies to $B_j$ as well.

Take $\tau=c\eps$ with $c$ small enough that $\|\bar y-u_1\|_\infty\le\tau$ and all $B_j\le\tau$ imply $V'\ge V-\eps$ by \eqref{eq:finbound}. Accept only when every collision test accepts and the empirical marginal of $W$ is within $\tau/2$ of $u_1$ in every coordinate. A bounded-mean inequality tests each coordinate with error at most $\delta$ both at design and when its deviation exceeds $\tau$, for $n\ge c'_\delta/\tau^2$. Take $\delta\le\min(\alpha,\beta)/(2d+1)$. All tests pass at design with probability at least $1-\beta$. If $V'<V-\eps$ at least one tested discrepancy exceeds its cap, so acceptance has probability at most $\alpha$. Report $(V-\eps)_+$ on acceptance and zero otherwise. No independence between coordinate tests is needed. A known model can generate the required replies internally.
\end{proof}

\subsection{The cost of a positive projection gap}

We first isolate a probability calculation. A block construction below will have the same total physical mass in every assignment, even though masses of individual readings may change.

\begin{lemma}[Perturbing a random set of blocks]\label{lem:finblocks}
At the design let $(X,W)$ have law $\Un([M])\otimes u$ with $u$ fixed and finite. One may also have an independent uniform draw $\widetilde X$ per record. Fix $D$ types, possibly repeated, with nonnegative likelihood ratios $\ell_i(W)$ in the first sample and $b_i$ in the second, bounded on the design support. Assume
\[
     D^{-1}\sum_{i=1}^D \ell_i(w)=1\quad (w\in\supp u),
      \qquad D^{-1}\sum_{i=1}^D b_i=1 .
\]
Use $b_i=1$ if there is no second sample. Divide the readings into $B=\lfloor M/D\rfloor$ complete blocks of size $D$ and a remainder. Choose exactly $k\le B$ complete blocks uniformly, and independently permute the $D$ types within each chosen block. At a reading assigned type $i$, multiply the joint probabilities of $(X,W)$ by $\ell_i(W)$ and the probabilities of $\widetilde X$ by $b_i$. Elsewhere keep both laws unchanged. Freeze the assignment and take independent samples of size $n$ from the two laws. Let $\mathcal M_n$ be the mixture over assignments and $\mathcal D_n$ the design sample law. For a constant $K$ depending only on the type list,
\begin{equation}
 1+\chi^2(\mathcal M_n,\mathcal D_n)
 \le \exp\left[\frac{k^2}{B}
       \left\{\exp(Kn^2D^2/M^2)-1\right\}\right] .                  \label{eq:finblockchisq}
\end{equation}
\end{lemma}
\begin{proof}
Both modified laws are probabilities since the total mass of each block is unchanged. The left side is the expected inner product under $\mathcal D_n$ of two likelihood ratios drawn independently from the prior. Condition on the two sets of blocks and let $J$ be their intersection size. Unmodified and singly modified blocks give exactly their original masses in each one-draw inner product. Each common block contributes $D/M$ times one plus an excess, say $Z_j$ in the first sample and $Z'_j$ in the second. For instance, writing $i(x),i'(x)$ for the two assigned labels on that block,
\[
 Z_j=D^{-1}\sum_{x\text{ in block }j}
              \E_{u}[\ell_{i(x)}(W)\ell_{i'(x)}(W)]-1 .
\]
The pairs $(Z_j,Z'_j)$ are independent across blocks. Both coordinates are bounded and centered by the two averaging identities and independence of the two assignments. Dependence within a pair is harmless. The inner product for all records is
\[
 \left(1+\frac D M\sum_{j=1}^J Z_j\right)^n
 \left(1+\frac D M\sum_{j=1}^J Z'_j\right)^n
 \le \exp\left(\frac{nD}{M}\sum_{j=1}^J(Z_j+Z'_j)\right).
\]
By Hoeffding's lemma the conditional expectation is at most $\exp(K n^2D^2 J/M^2)$. Conditional on the first set, each of its $j$-element subsets is contained in the second set with probability at most $(k/B)^j$. Hence $\E\binom Jj\le\binom kj(k/B)^j$. Expand $(1+s)^J$ for $s\ge0$ to obtain $\E(1+s)^J\le(1+ks/B)^k\le\exp(k^2s/B)$. This proves \eqref{eq:finblockchisq}.
\end{proof}

\heading{Consequence for confidence bounds.}
Suppose every modified block can be implemented by valid worlds and reduces the block's contribution to joint TV by $(D/M)g$ for some fixed $g>0$. For $M\eps^2\ge1$, take $k=\lceil 2M\eps/(Dg)\rceil$. For all sufficiently small $\eps$, $B\ge M/(2D)$ and $k\le B$, with $k=O(M\eps)$. Every alternative has error at most $V-2\eps$. For $n\le c\sqrt M/\eps$ with $c\le1$, we have $n/M\le c$. Thus the logarithm of the right side of \eqref{eq:finblockchisq} is at most $K' n^2\eps^2/M\le K'c^2$ for a fixed $K'$. Taking $c$ small gives
\[
 \TV(\mathcal M_n,\mathcal D_n)\le
      \tfrac12\sqrt{\chi^2(\mathcal M_n,\mathcal D_n)}<1-\alpha-\beta .
\]
This is impossible for a procedure satisfying \eqref{eq:finpower}, since the event there has probability at most $\alpha$ in every alternative. Independent audit randomization, and any simulation from a fixed known model conditional on the logs, preserve the comparison by data processing.

\heading{Constructing the types for a generated start.}
Assume $V>R$. Choose a comparison policy with positive rational rows and $r=\TV(z,Q^\rho)<V$ by continuity. Pre-sampling its action at every node independently gives a mixture $U=Q^\rho=\sum_t\lambda_t Q^t$ over deterministic strategies, with positive rational weights. Where $U(\omega)>0$ set $z_t(\omega)=z(\omega)\lambda_t Q^t(\omega)/U(\omega)$. Otherwise give the path's entire mass to any strategy consistent with its actions. The vectors $z_t$ sum to $z$, each lives on compatible paths, and the differences $z_t(\omega)-\lambda_tQ^t(\omega)$ have a common weak sign at each path. Therefore
\[
      \tfrac12\sum_t\|z_t-\lambda_tQ^t\|_1=r .
\]
Choose $D$ with all $D\lambda_t$ integral. Use $D\lambda_t$ copies of type $t$, with likelihood ratio $\ell_t(\omega)=z_t(\omega)/(\lambda_t z(\omega))$ on $S$ for the physical suffix $W=\omega$. The type averages are one, and ratios are bounded on this fixed finite support.

At such a reading take real joint masses $z_t/(M\lambda_t)$, choosing the real reading probability as their sum and using the normalized vector conditionally when nonzero. Its real observation rows are obtained by conditioning, since all actions follow the same deterministic strategy $t$. At zero real mass use that strategy with arbitrary observation rows. The model retains all its original observation rows, including the uniform first law, and uses $t$ there. Thus the modified block contributes $Dr/M$ to TV in place of $DV/M$. The preceding comparison applies with $g=V-r$. It uses only physical logs since model information is common to all alternatives.

\pa
\subsection{The remaining cost, including ties and zero probabilities}

\begin{lemma}[A decreasing direction or an optimal support event]\label{lem:findirection}
Suppose $V>0$. Vary the real observation and shared action rows of the conditional design within their current supports, keeping the model observation rows fixed. If $V>H$, there is a straight line in these coordinates and a constant $c>0$ along which the conditional TV is at most $V-ct$ for all sufficiently small positive distances $t$.
\end{lemma}
\begin{proof}
The conditional design is in the relative interior of the product of its row faces. In those coordinates TV is the maximum over the finite family of polynomials
\[
          \E_{P^\pi}f-\E_{Q^\pi}f,\qquad
                     f\in\{0,1\}^{\Omega}.
\]
Here the two expectations refer to the conditional suffix. If zero lies outside the convex hull of the gradients of the maximizing polynomials, taken on the row tangent space, strict separation yields a direction with strictly negative derivatives for all of them. The finite number of inactive polynomials have a strict gap at the design. For small positive distances all the values are therefore at most $V-ct$ for a common $c>0$.

Otherwise take the convex combination of maximizing indicators whose gradient vanishes on that tangent space, and denote this score by $f$. Its payoff is $V$. We have $f=1$ where $z>w$ and $f=0$ where $z<w$. We may put $f=0$ everywhere off $S$, since paths null in both laws remain null under all these variations.

For each prefix $h$ let $p(h),q(h)$ denote its real and model probabilities and let $A_h,B_h$ be the expected continuation scores in the respective subtrees. Use the specified rows to define continuation scores also at zero mass. Then
\[
 d_h=p(h)A_h-q(h)B_h
    =\sum_{\omega\text{ extending }h}(z(\omega)-w(\omega))f(\omega)
    \ge0 .
\]
It is the sum of the child values $d_{hy}$. At a real observation node with $p(h)>0$, transferring probability between any two supported children gives equality of their $A_{hy}$, since the model law is unchanged. At a shared action node with $p(h)>0$, transfer between supported actions gives equality of $p(h)A_{ha}-q(h)B_{ha}$. Their common value is their $\pi_h$-average $d_h$. Hence $d_{ha}=\pi_h(a)d_h$ for each supported action.

Backward induction shows $d_h>0$ implies $A_h=1$. At a leaf this follows from the sign of $z-w$. At an observation node at least one child has positive $d_{hy}$ and therefore real mass and score one. The equality of continuation scores extends this to every supported real child. At an action node all supported children have positive $d_{ha}$ and the same conclusion follows. Since $d_{\base}=V>0$, $f$ is one on $S$, so $f=\ind_S$.

It remains to show that $\pi$ maximizes the model probability of $S$. At a prefix of positive real and model mass all supported actions have real continuation score one. The action identity makes their model continuation scores equal. Every unsupported action rules out $S$. A prefix of zero real mass also rules out $S$ under every continuation. Finally, a real-positive prefix of zero model mass cannot be reached by any model policy, since its recorded actions have positive $\pi$-probabilities and some model observation factor must be zero. Thus backward induction, retaining the fixed observation rows and maximizing at action rows, shows that $\pi$ is optimal for $S$ in the model. This gives $V=1-Q^\pi(S)=H$, proving the lemma.
\end{proof}

\heading{Proof of Theorem~\ref{th:trichotomy}.}
If $V>H$, repeat the perturbation of Lemma~\ref{lem:findirection} in each reading with $t=2\eps/c$. The new error is at most $V-2\eps$. The physical suffix probabilities vary smoothly on a fixed finite support, so their one-draw chi-square distance to $z$ is at most $K t^2$. The uniform first law is unchanged and the model is fixed. The sample chi-square plus one is bounded by $(1+Kt^2)^n\le\exp(nKt^2)$. For $n$ at most a sufficiently small multiple of $\eps^{-2}$ the resulting TV is strictly below $1-\alpha-\beta$, contradicting \eqref{eq:finpower} as before. When $V>R$, combine this with the block lower bound for $M\eps^2\ge1$. In the complementary regime $\sqrt M/\eps\le\eps^{-2}$. Lemma~\ref{lem:finupper} supplies the matching upper in both regimes.

For $V=R>H$ there is a fixed $f\in[0,1]^\Omega$ with $\E_z f-\max_\rho\E_{Q^\rho}f=R$. Indeed the model laws are the convex hull of the pure strategy laws. A mixture is implemented by updating its weights at each prefix to retain the strategies consistent with the recorded actions, since the observation factors are identical among them. Minimax for the bilinear payoff on this hull and the score cube gives the assertion. In every actual world with this model, the model mean of $f$ is bounded by the same maximum, even with arbitrary dependence of actions on the reading. A lower one-sided bounded-mean confidence bound on the real expectation minus that maximum therefore suffices. The usual bounded-mean tail bound in both directions gives \eqref{eq:finpower} for $n=O(\eps^{-2})$.

If $V=H$, report $(\alpha^{1/n}-\max_\rho Q^\rho(S))_+$ when all physical suffixes lie in $S$, and zero otherwise. This is honest because a real probability below $\alpha^{1/n}$ gives an all-success event of probability below $\alpha$. At design all suffixes lie in $S$ and the shortfall is at most $\log(1/\alpha)/n$. Conversely replace the real conditional law by $(1-t)z+t w$ in every reading, retaining the policy and the model. The mixture uses the same action rows because both components do, and conditioning supplies its real observation rows. Its TV to the model is $(1-t)V$ and its physical one-record distance to the design is $tV$. With $t=2\eps/V$ the sample TV is at most $2n\eps$ by product coupling. This proves the lower bound of order $\eps^{-1}$ and completes the theorem.\hfill$\square$

\subsection{The recorded-start protocol}\label{app:finrecorded}

\begin{corollary}[Finite recorded start]\label{cor:finrecorded}
If the two systems are required to share the same first-reading law, replace $R$ in \eqref{eq:trichotomy} by $C=C_q(z)$, the lower convex envelope at $z$ of the conditional function $\Phi_q(z')=\TV(z',Q^{\pi_{z'}})$. Here $\pi_{z'}$ uses the action rows of $z'$ and arbitrary completions at unreached prefixes. The result holds for a fixed known conditional model, whether the common reading law is known uniform or can vary. When $V>C$ the same order holds with one model reply per visited suffix observation node.
\end{corollary}
\begin{proof}
We give the details of the changes. Every probability vector $z'$ on the suffix paths is realized by its conditional rows. The overlap defining $\Phi_q$ uses model probabilities only on real-positive paths, so arbitrary completions do not matter. Splitting into pure strategies by pre-sampling actions preserves the average TV exactly. For each path, the real and model masses both have the same product of action probabilities as a factor, and all compatible strategies have the same observation factors. Combining components with the same strategy by convexity of TV then gives
\[
 C=\min\left\{\tfrac12\sum_t\|a_t-b_t Q^t\|_1:
     a_t\ge0,\quad \sum_t a_t=z,\quad b_t=\|a_t\|_1,\quad
     a_t\text{ supported on paths consistent with }t\right\}.
\]
Conversely each feasible split is implemented by the laws $a_t/b_t$ with weights $b_t$ for positive masses, proving equality. The feasible set is compact. The triangle inequality gives $R\le C\le V$.

When $V>C$, take an optimal split and choose a fixed large integer $D$. Include $\lfloor D b_t\rfloor$ copies of each positive-mass law $a_t/b_t$ in a list of $D$ types. Put $r=1-\sum_t\lfloor D b_t\rfloor/D$. If $r>0$, fill the remaining $Dr$ positions with the same conditional law
\[
             z_0=\frac1r\sum_{t:b_t>0}
                     \left(b_t-\frac{\lfloor D b_t\rfloor}{D}\right)
                      \frac{a_t}{b_t}.
\]
This residual law has its own shared history policy given by conditioning. The type average is exactly $z$ and the average TV is at most $C+r<V$ for large enough $D$. Give every reading mass $1/M$ in both laws. The physical likelihood ratio for a type with law $z_i$ is $z_i/z$ on $S$, bounded since the list is fixed. Apply Lemma~\ref{lem:finblocks} and the same block comparison. The parametric lower bounds above preserve the common uniform start. For the general one-reply upper bound use $v_x=\sum_j y_{x,j}$ in \eqref{eq:fintaylor}. In \eqref{eq:finbound} the term $B_0$ is bounded by $d\sum_{j=1}^d B_j$ by Cauchy--Schwarz, since $\sum_j\bar y_j=1$. Thus no independent model initial draw is needed.

When $V=C>H$, the displayed program is linear after introducing variables for the positive and negative parts of $a_t-b_tQ^t$. The only nonzero right-hand side is $z$ in $\sum_t a_t=z$. Finite linear programming duality gives an attained linear score $g\cdot z=C$ whose fixed dual feasible vector has $g\cdot z'\le C_q(z')\le\Phi_q(z')$ for every $z'$. The score is bounded on the fixed finite alphabet. Average $g$ on the physical suffixes and subtract its one-sided bounded-mean radius. This is honest after averaging conditionally over the common start law, and suffices for $n=O(\eps^{-2})$. The support-event bound for $V=H$ is unchanged.
\end{proof}

\pa
\section{Scores and finite-sample calculations}\label{app:compute}

Use an independent pilot set to learn which events best distinguish the model from reality. Use separate validation data to measure the discrepancy. The pilot dynamics $\widehat p$ and controller $\gamma$ can be wrong. Reliability comes from controlling the payoff under every controller acting in the specified model.

\subsection{Choosing the event without querying the controller}
For a known finite tree and prefix $h$, let $F_h(c)$ be the largest expected pilot payoff from a terminal score in $[0,1]$ whose model expectation stays below $c$ under every continuation policy. Start with $F_{\rm leaf}(c)=c$. At an action or observation respectively,
\begin{align}
 F_h(c)&=\sum_a\gamma_h(a)F_{ha}(c), \label{eq:decisiondp}\\
 F_h(c)&=\max_{\{0\le c_y\le1:\ \sum_yq_h(y)c_y\le c\}}
             \sum_y\widehat p_h(y)F_{hy}(c_y). \label{eq:watchdp}
\end{align}
A controller can pick any action, so each action has the same budget. At an observation the model assigns known probabilities. The curves are concave and piecewise linear. In \eqref{eq:watchdp} sort child segments by slope times $\widehat p_h(y)/q_h(y)$ and fill in descending order. Zero model mass allows free allocation. At action nodes take the union of breakpoints.

Maximize $F_{\rm root}(c)-c$ and propagate the budgets forward. This attains $R$ at the pilot law. Recompute the model price of the selected score by averaging at observations and maximizing at actions. This check certifies the price even for an approximate optimizer. The cost scales with the explicit tree, which can be exponential in the horizon. At recorded starts we can also fit $C$ via the finite program in Section~\ref{sec:protocols} and recheck the resulting signed score using \eqref{eq:signed}.

\subsection{The probability of the recorded command}
Consider the progress--command--outcome model of Section~\ref{sec:setting} at a recorded scene $x$. A binary command and its logged probability reveal the policy row $\pi_o$ at the observed report $o$. The model probability of an event may also depend on the row at the unobserved report.

Choose a pilot event $f$ and reserve a conditional model budget $d_o=\sum_{a,y}\gamma_o(a)q(y\mid o,a)f(o,a,y)$ for each report. The price $\sum_o q(o)d_o$ is now known. At the visited report choose a payoff $g_o(a,y)\in[0,1]$ by solving
\begin{equation}
 \max_{g_o}\ \sum_{a,y}\pi_o(a)\widehat p(y\mid o,a)g_o(a,y)
 \quad\text{subject to}\quad
 \sum_{a,y}\pi_o(a)q(y\mid o,a)g_o(a,y)=d_o .
 \label{eq:allocate}
\end{equation}
Spend the budget in descending order of the pilot-to-model likelihood ratio, allowing a fractional last entry. Break ties in a fixed order independent of the realized command. This is the Neyman--Pearson rule \citep{neyman}. Evaluate only the entry for the observed command and outcome. Under the model every possible action row spends precisely its reserved budget. The expected real payoff less the known price therefore lower-bounds $V$. The choice of $g_o$ may depend on the row, never on which draw from that row occurred. Appendix~\ref{app:allocation} gives details and simpler alternatives.

\subsection{Exact optimization of the projection score}
For a finite tree with known observation kernels, \eqref{eq:decisiondp}--\eqref{eq:watchdp} follow by induction. At an action the constraint for an arbitrary policy is that each action subtree has maximum model expectation at most $c$. This separates the optimization into independent subproblems, including actions with zero pilot mass. At an observation node assign the actual subtree prices $c_y$ to any feasible score. They meet the constraint in \eqref{eq:watchdp}. Conversely gluing any feasible selection of subtree scores gives a feasible score at the parent. A child segment of length $u$ and slope $s$ contributes length $q_h(y)u$ and slope $\widehat p_h(y)s/q_h(y)$ to the merged curve. A higher-slope segment always weakly improves on a lower one of the same length. Within a child the slopes are nonincreasing, so sorting, breaking ties in child order, respects precedence. Zero model probabilities cost zero and can be given full child payoff. This proves the recursion for both the values and the terminal scores.

For strictly positive model probabilities we allocate the full budget, even on flat regions. Every continuation policy then pays the same price. At an action, the weighted sum of concave curves has breakpoints only at the union of their breakpoints. Thus a curve contains at most one segment per descendant leaf, counting repeated knots with zero length. Sorting directly on a depth-$T$ tree of $L$ leaves takes at most $O(TL\log L)$ operations and $O(TL)$ storage with the allocation maps. This is a finite-alphabet procedure. There is no polynomial-in-horizon claim.

Independently, a flow program computes $R$. Give the root unit mass. Split incoming model mass among actions and distribute it at observations according to $q$. Maximize the sum of auxiliary leaf variables bounded by both the incoming model mass and the physical leaf mass. Any policy gives such a flow. Dividing the flow by the incoming mass at each positive action node recovers a policy. The optimum is the largest possible overlap, hence $1-R$. One can omit zero-real-mass leaves and allow unused flow. Completing it arbitrarily cannot reduce the optimum. We checked all 144 robot model--task optima against this program with absolute tolerance $10^{-7}$, and recomputed maximum and minimum policy prices of the fitted scores. The implementation adds $10^{-12}$ to the recalculated upper price. Numerical checks use double precision.

\subsection{A practical paired score for a progress report}\label{app:binaryscore}
Fix the recorded start $x$. Let $o$ be a progress report, $a$ a command and $y$ an outcome. All three are finite. Use any pilot-fixed event $f(o,a,y)\in[0,1]$ and any strictly positive pilot estimates $d_o$ of the real report probabilities $m_o$. Write
\[
 a_{oj}=q(o)\sum_y q(y\mid o,j)f(o,j,y),\qquad
 b_o=\max_j a_{oj},\qquad
 \bar a_o=\sum_j\pi(j\mid o)a_{oj}.
\]
For independent real continuations $i,k$ at this $x$ set
\[
 D_{ik}=f(O_i,A_i,Y_i)-\sum_o b_o
      +(b_{O_i}-a_{O_i A_i})
        \left[\frac{2}{d_{O_i}}-\frac{\ind\{O_i=O_k\}}{d_{O_i}^2}\right],
 \qquad G=(D_{12}+D_{21})/2 .
\]
Conditional independence gives, including at zero $m_o$,
\begin{align}
 \E G
 &=\E_z f-\sum_o b_o+
   \sum_o (b_o-\bar a_o)m_o(2/d_o-m_o/d_o^2) \notag\\
 &=\E_z f-\E_w f-\sum_o(b_o-\bar a_o)(1-m_o/d_o)^2
 \ \le\ \TV(z,w).\label{eq:pairbias}
\end{align}
The last loss is nonnegative, and zero for exact report estimates. Averaging over starts proves validity. For the running example use $d_o=1/2$ and $f=Y$. Then $\sum b_o=5/8$, and $b_o-a_{oA}$ equals $A/4$. This gives the main-text formula, of range $[-5/8,11/8]$.

\subsection{Testing the mean of bounded scores}
For independent scores $Z_i\ge-B$ and fixed $0<d<1$ use the betting product \citep{betting} of $(1+d Z_i/B)/(1+d u/B)$ for candidate mean $u\ge0$. Under $\frac1n\sum_i\E Z_i\le u$ the product has expectation at most one by the arithmetic--geometric mean inequality. For a grid $\mathcal D$ of stakes we can test each separately at risk $\alpha/|\mathcal D|$. The resulting lower bound on the positive part of the average mean is
\[
 \max\left\{0,\max_{d\in\mathcal D}\frac{B}{d}
 \left[\exp\left(\frac{\log(\alpha/|\mathcal D|)+
   \sum_i\log(1+d Z_i/B)}{n}\right)-1\right]\right\}.
\]
This is the simulated-study bound, with $\mathcal D=\{.006,.012,.025,.05,.1,.2,.4,.7,.95\}$. The risk is one-sided, fixed-sample and per specified procedure. Results for different methods are separate comparisons. For positive episode scores on the robot tasks use the product mixture described in Appendix~\ref{app:dependence} with stakes $.01,.025,.05,.1,.2,.4,.8,1$, before subtracting the fixed model price. The product decreases in the tested mean, so inversion is by bisection. All confidence statements condition on model and audit fitting, which precede validation.

\subsection{The numerical control}
In the positive control, $\Pr(Y=1\mid O,A)=.875$. The boundary case replaces this probability by $.835$ for both actions, giving $V=.46$. The matched case uses the simulator probabilities. In all three controls real reports and actions are independent fair bits. We enumerate the path probabilities and sample multinomial counts to avoid Monte Carlo noise in the truth. Scores for singles, pairs and logged probabilities use $B=.625,.625,.875$, respectively. The propensity score is $Y-.375-U$ and $U\le.5$ for the fair surrogate and any actual binary policy. For the comparison bit $D_2=\Pr(B_{\rm agree}=1)-1/2$ at the fair surrogate. In \eqref{eq:boundbit} use exact one-sided binomial bounds on the success and agreement probabilities, each at risk $.025$. Each group of runs is independent. Each model row is known. All methods are allowed design-specific tuning. The lower bounds are valid for arbitrary real policies and dynamics under the protocol assumptions.

The error threshold was deliberately chosen between $C$ and $V$ before Monte Carlo validation, after inspection of the analytical example. At 8,192 continuations the single, paired, probability and agreement methods respectively reject in 0, 8,172, 8,192 and 468 of 8,192 trials. Rounded two-sided exact-binomial 95\% intervals for these rejection probabilities in percent are $[0,.05]$, $[99.62,99.85]$, $[99.95,100]$ and $[5.22,6.24]$. The intervals capture Monte Carlo variation only. The risk statement follows from the expectation inequalities. In the broken-pair control set $O_2=1-O_1$ while actions remain fresh and dynamics match the model. The paired score then has mean $1/4$ even though $V=0$.

\begin{center}
\captionof{table}{Counts of tests rejecting $V\le .46$ in 8,192 experiments per cell at $V=.50$. A pair consumes two continuations and a single start. Agreement requires one additional unexecuted draw per trajectory. The logged-probability test uses the actual probability of the issued command.}\label{tab:control}
\medskip
\begin{tabular}{@{}rrrrr@{}}
\toprule
Continuations & Ordinary & Paired & Logged probability & Agreement\\
\midrule
128 & 0 & 48 & 133 & 29 \\
512 & 0 & 394 & 1,900 & 122 \\
2,048 & 0 & 3,361 & 7,924 & 272 \\
8,192 & 0 & 8,172 & 8,192 & 468 \\
32,768 & 0 & 8,192 & 8,192 & 1,337 \\
131,072 & 0 & 8,192 & 8,192 & 4,525 \\
524,288 & 0 & 8,192 & 8,192 & 8,130 \\

\bottomrule
\end{tabular}
\end{center}

The extra-draw agreement bit eventually yields high power at this design, but the finite cost is substantial. By 2,048 continuations the logged-probability score rejects in over 96\% of trials. Achieving comparable observed power with the specified agreement procedure takes 524,288 on this grid. These are observations about particular valid tests, with no claim of a sharp sample-size ratio. Table~\ref{tab:control} varies the resolution of a known example. It does not empirically establish an asymptotic minimax rate.

\subsection{Spending a conditional budget using the reported probability}\label{app:allocation}
We detail the construction of \eqref{eq:allocate}. Given a recorded $x$, denote by $p(o)$ and $q(o)$ the two report probabilities. For a pilot $\widehat p,\gamma$ define the event
\[
 f(o,a,y)=\ind\{\widehat p(o)\widehat p(y\mid o,a)>q(o)q(y\mid o,a)\}.
\]
The common action factor cancels along positive paths. At each report, set
\[
 d_o=\sum_{a,y}\gamma_o(a)q(y\mid o,a)f(o,a,y),\qquad
 m_o=\sum_{a,y}\pi_o(a)q(y\mid o,a)f(o,a,y).
\]
Only $m_o$ at the realized report needs the logged row. If the command is binary and has issued probability $s$, reconstruct $\pi_o(1)$ as $s$ when $A=1$ and $1-s$ otherwise. With more commands the construction assumes the whole visited row. A probability given unrecorded private state need not equal the required probability given recorded history.

\heading{An elementary adjustment.}
For each realized row, shrink $f$ by $d_o/m_o$ when $m_o>d_o$. When $m_o<d_o$, replace $f$ by $1-(1-f)(1-d_o)/(1-m_o)$. When the two are equal, keep $f$. Denominators are positive in their respective cases. Each score stays in $[0,1]$ and has model mean $d_o$ conditional on that row. The model price integrated over reports is $\sum_o q(o)d_o$ for every $\pi$. For the calculation, define the score at every row using the true controller there. Only one of these entries is used and the total price is known from the pilot. Hence the TV inequality applies with the same function on both path laws, even though the unvisited policy rows are unavailable.

\heading{Optimal allocation at fixed budgets.}
Let $i=(a,y)$, $w_i=\pi_o(a)q(y\mid o,a)$, $v_i=\pi_o(a)\widehat p(y\mid o,a)$. The fractional allocation in \eqref{eq:allocate} maximizes the conditional pilot expectation. Set entries with $w_i=0$ to one. At positive weights sort by $v_i/w_i$ and fill up to $d_o$. For a threshold $t\ge0$ at the last segment, the resulting $g$ takes value one when $v_i>tw_i$ and zero when $v_i<tw_i$. At zero budget take the largest finite ratio as threshold, and at full budget take zero. Thus for any other feasible $h$,
\[
    \sum_i v_i(h_i-g_i)\le t\sum_i w_i(h_i-g_i)\le0 .
\]
This comparison is conditional on the budgets. An imperfect pilot can still select a poor event. At the true pilot and policy, $f$ itself is feasible and optimal, so the expected score attains the actual TV. The estimator uses a fixed tie order for equal ratios. The finite validity and optimality inequalities are checked in \texttt{Logged.lean}.

\heading{Other access levels.}
For a general tree with only issued probabilities, write $d=\prod_h\gamma_h(A_h)/\pi_h(A_h)$ over the observed path. Clipping gives $g=f\min(1,d)\ge f-U_\gamma$. Since $Q^\pi g\le Q^\gamma f$ pointwise in path densities, using the original price $\E_{Q^\gamma}f$ is valid. On paths with zero policy product set $g=0$. For the one-decision case the clipped payoff has conditional model cost at most $d_o$, so \eqref{eq:allocate} also dominates it in conditional pilot mean. With full controller access one may instead price unmodified $f$ under $Q^\pi$. A fitted clone using $f$ with the price under $Q^\gamma$ and no correction lacks this guarantee.

\pa
\subsection{A five-point tolerance with a closed-form limit}\label{app:small}
In a second control the design has fair $O,A$. At either report the model success probabilities are $(u,1-u)$, and the real probabilities are $(u+\delta,1-u+\delta)$, with $1/2\le u<1$ and $0\le\delta\le1-u$. Set $r=\delta/(2u)$ and $\delta_0=u(1-u)/(2-u)$. Then
\begin{equation}
 V=\delta,\qquad R=r,\qquad C=\max\{r,\delta-\delta_0+\delta_0/(2u)\}.
 \label{eq:small}
\end{equation}
For $R$, the model assigning probability $1/2+r$ to command zero has TV $r$. To bound $R$ below use the payoff $(1-u)Y/u$ on command zero and $Y$ on command one. Both model prices are $1-u$ and the gain is $r$.

For $\delta\le\delta_0$, let $b=r/(1-u)$ and give strategies $00,01,10,11$ respective weights
$1/2+r-b,b,b,1/2-r-b$. A strategy lists its commands after the two reports. The weights are nonnegative and sum to one. Start the split at the weighted model laws. In each of the two mixed-command strategies move $r/2$ mass from failure under command zero to success under command one on the opposite report. This uses exactly the available failure mass $b(1-u)/2$. The four vectors now sum to the real distribution while preserving their strategy weights. Their cost is $r$.

For larger $\delta$ take the split at $\delta_0$ and shift additional mass from failures to successes within each report--command cell in proportion to available failures. This preserves all strategy weights and increases the cost by at most $\delta-\delta_0$. For a matching lower bound use $g=Y-u$ on command zero and $g=Y-v$ otherwise, with $v=(1-u)(1+u)/(2-u)$. Since $1-u\le v\le u$, the left side of \eqref{eq:signed} at strategies $00,11$ is respectively zero and $1-u-v\le0$. At either remaining strategy twice that left side is
$u(1-u)-(1-u)v+1-u-v=0$. Its real expectation is $\delta-\delta_0+\delta_0/(2u)$ as required. We checked \eqref{eq:small} numerically at 420 settings.

\heading{Decisions.}
Set $u=.8$ and $\delta=.07$, giving $R=C=.04375<V=.07$. This example was chosen to straddle $.05$. For pairs, substitute $f=Y$ and $d_o=.5$ in \eqref{eq:pairbias} to get the score
\[
    \tfrac12(Y_1+Y_2)-u+(2u-1)(A_1+A_2)\ind\{O_1\ne O_2\}.
\]
For the fair surrogate, probability logging uses $Y-.5-U_\gamma$ with floor $-1$. The row adjustment spends $.5$ conditionally and has floor $-.5$. We use the same exact confidence construction for agreement as in the preceding control. Simulating 8,192 independent experiments at each budget (seed 6197734), the numbers rejecting with 8,192 continuations are 0, 2,504, 4,926, 4,926 and 205 for the single score, pair, probability, adjusted probability and agreement methods. At 32,768 continuations the corresponding counts are 0, 8,111, 8,192, 8,192 and 279. The probability procedures use the same random counts and rounded rejection frequencies coincide here. All budgets, the matched case, the tolerance boundary and the invalid-pair control are included in \texttt{five-point.csv}. There is no assertion of optimal finite-sample power.

\pa
\section{Feedback and replay in robot logs}\label{app:robotoverview}
We analyzed nine R1Lite tasks in which a human could intervene during autonomous control \citep{hil,rwrl}. Removing two duplicate recordings left 3,345 episodes. We split whole episodes by hash, using approximately 40\% to train the world models, 20\% for the pilot and 40\% for evaluation. Each of 297,512 test windows contains six command--motion pairs. A command records the control source and whether the requested change in position exceeds a training threshold. The response indicates a large change in measured position. We weight episodes equally, then windows equally within an episode. This tree has no continuous start.

We fit a test on the pilot by computing the best gain at each prefix for every model budget. A leaf pays its budget. At a decision, each action inherits the same budget and we average over the pilot policy. At observation nodes we allocate the budget to children in descending order of pilot gain per unit model cost. This recursion attains $R$ for the pilot \eqref{eq:decisiondp}--\eqref{eq:watchdp}.

\subsection{Changes in model rankings}
Factoring the distribution of each test archive into motion probabilities and a feedback controller reproduces the archive exactly. Replaying an independently drawn command sequence yields TV of $.088$--$.163$. An event chosen on training data compares the first motion with the next five commands given the first command. Its discrepancy is $.053$--$.096$. Among 16 predictors per task, replay changed the winner on seven tasks. On five of these, the two winners reversed order in at least 95\% of episode resamples. These rankings describe the archive. They cannot predict how a human would react in simulation.

With $8^6=262{,}144$ possible windows, sparse counts alone can make a correct model look inaccurate. In simulations with independent command sequences, the true replay discrepancy was zero. The full archive calculation gave a median of $.035$, while the event chosen on training data averaged near zero.

\fig{\includegraphics[width=\linewidth]{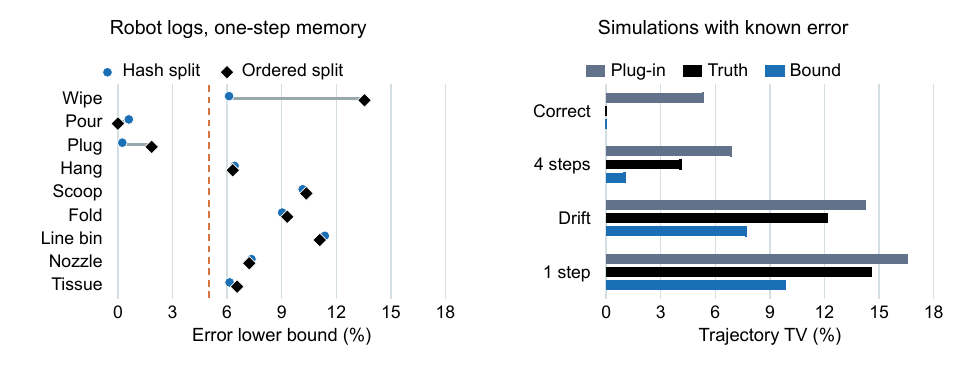}}{Left, the same seven tasks exceed $.05$ under two exploratory episode splits. Right, synthetic episodes on the nine task trees. Each bar is the median across tasks of the mean over 64 repetitions. The plug-in method compares the sparse validation histogram with a model using the estimated policy.}{fig:robot}

\subsection{Sensitivity to dependence and to the choice of event}
We had examined this archive previously. In an exploratory test with a four-step pilot, the bound exceeded $.05$ for seven one-step predictors and no four-step predictors. The test treated 1,346 episodes as independent at nominal risk $.05/432$. Scores can be correlated across adjacent IDs. Targeting the average conditional law gave the same decisions, but grouping five or ten IDs left no rejections. IDs need not follow time order (Appendix~\ref{app:dependence}).

We also simulated independent episodes with correlated windows using reference dynamics and controllers fitted to each task. For one-step predictors, the audit rejected a five-point tolerance in 512 of 576 trials, and in 491 under a systematic log-odds shift. For four-step predictors, true error was below five points on seven tasks. On Tissue, true error was $.089$ but the fitted test rejected in only 3 of 64 trials. Supplying the true dynamics and controller raised this to 55. On Fold, even the optimal controller-independent event score gave a gain of only $.042$ at error $.053$. A better event could help on Tissue. On Fold, the score itself limits the gain.

\pa
\section{Robot archive, measurement and inference}\label{app:robot}
\subsection{The unit of evaluation}
We used the numeric episode files of the RW-RL human-in-the-loop dataset \citep{hil,rwrl}, revision \nolinkurl{9290f5a96dc91ea58256e81d9ce2dd9621890b51}. The nine task labels in Figure~\ref{fig:robot} denote wiping a table, pouring from a kettle, plugging a charger into a power strip, hanging clothes, scooping litter, folding clothes, lining a bin, installing a spray nozzle and replacing a tissue box. No video, human identity or task-success annotation enters the analysis. We check frame order, timestamps and agreement of the intervention flag with the control-source field.

Within each task, order episodes by the SHA-256 digest of the string \texttt{r1lite\_1207289\_}, the short task key, an underscore and the episode index in decimal. Of $n$ episodes the first $\lfloor2n/5\rfloor$ train the predictor, the next $\lfloor n/5\rfloor$ fit the audit and the rest are test episodes. This assigns IDs before exclusions.

\heading{Checking recording content.}
Of 3,347 files, two Pour pairs have identical measured and requested positions, control source, intervention flags and timestamps over 3,487 and 3,677 frames. They have different episode IDs. We retained 0 and 1, removed 175 and 176 and kept every other split assignment fixed. This leaves 1,333 training, 666 pilot and 1,346 test episodes. For the ID-ordered split it leaves 1,335, 666 and 1,344. After this correction no two retained episodes share an identical 32-frame stretch of positions, commands and intervention flags in 4,329,296 overlapping windows. We verified every candidate match on raw arrays. These checks cannot rule out dependence or approximate copies.

The duplicates were discovered in review of the initial analysis. We recomputed calibration, fitting and all task results after removal. The number of tasks whose winning model changed on replay fell from eight to seven. Pour no longer changes winner. The seven one-step tolerance rejections are unaffected.

Let $u_t$ and $s_t$ be commanded and measured positions in 14 coordinates. Use the training standard deviation of each measured coordinate as a scale $\sigma_j$. For either vector define $D(v)=(\sum_j(v_j/\sigma_j)^2/14)^{1/2}$. Record
\[
 A_t=2\,\ind\{\text{intervention at }t\}+\ind\{D(u_t-u_{t-1})>c_u\},
 \qquad Y_t=\ind\{D(s_{t+1}-s_t)>c_s\},
\]
where the cuts are medians of these two magnitudes on eligible training frames in the task. Starting at the first valid frame, concatenate six successive $(A_t,Y_t)$ into a window and drop the final incomplete window of each episode. The median elapsed time is $0.40$ seconds. There are $8^6$ possible windows. The target draws an episode and then one of its eligible windows uniformly. Thus a long episode receives the same weight as a short one.

\heading{The shared controller.}
The reference controller is the conditional distribution of $A_t$ given the preceding recorded pairs in a sampled window. This includes partial information about the control source. Coarsening, selecting a window and discarding the rest of the episode change its interpretation. We hold this mathematical rule fixed during the comparison. We do not assume that a human with access to the rest of the episode or to video would follow it.

\subsection{Measuring the cost of breaking feedback}
Let $z$ be the weighted test histogram, $p$ its empirical observation kernel and $\pi$ its empirical action kernel. On unseen rows fill in uniform probabilities. The exact model uses $q=p$. For $z$-positive paths, the replay likelihood ratio relative to $z$ is
\[
  \frac{z_A(a_{1:6})}{\prod_t\pi(a_t\mid h_t)}
  \prod_t\frac{q(y_t\mid h_t,a_t)}{p(y_t\mid h_t,a_t)},
\]
where $z_A$ is the marginal law of the full command sequence. Averaging the positive part of one minus this ratio over $z$ gives TV, including when some model paths have no real mass. For the exact model the second factor is one. For a policy clone replace $z_A$ by the product of fitted conditional action probabilities. We verified the closed-loop calculations by enumerating the entire tree. Arbitrary completions at zero-real-probability rows do not change these overlap calculations.

For the event in Appendix~\ref{app:robotoverview}, use the training analogue $z'$ of the archive law. Select triples $(A_1,Y_1,A_{2:6})$ for which their joint mass exceeds $z'(A_1)z'(Y_1\mid A_1)z'(A_{2:6}\mid A_1)$. Evaluate its signed difference on the test archive and the corresponding replay distribution. The command suffix length was explored from one to five. Only this event uses the training split for selection. The full replay TV is a descriptive optimum over test-archive events.

\pa
\subsection{Fitting the world models and the audit}
The marginal predictor pools every training frame. The magnitude predictor conditions on the low bit of the command. History $d$ uses the entire current command and the last at most $d$ recorded pairs. Each training window is counted once. For a binary row with $s$ successes in $m$ trials, the estimate at depth zero is $(s+.5)/(m+1)$. At each additional depth use $(s+8\hat p_{\rm shorter})/(m+8)$. We report every depth from zero through four.

For the recurrent alternative we embed the command, the previous pair (a distinct first-step token) and the position in the window into eight dimensions each. A single-layer 32-unit gated recurrent unit (GRU) maps these inputs to one logit per time step. Train by binary cross-entropy with AdamW, learning rate $.003$, weight decay $.01$, gradient norm clipped at one, shuffled batches of 256 windows. Use seeds $904318+50j+s$ for zero-based task index $j$ in the code and $s\in\{0,1,2\}$. Evaluate epochs 2, 8 and 32 for every seed. Each row of the model is obtained by supplying the corresponding prefix and current command. The largest allowed discrepancy from direct forward evaluation on the first 300 training windows is $2\cdot10^{-6}$.

On the pilot, scale episode-balanced weights to sum to the number of windows. Use the same backoff smoother for the observation rows and an analogous four-way smoother for the policy, with total uniform prior mass two at depth zero and mass eight at later depths. Compare depth four, depth two and unsmoothed empirical probabilities, using uniform defaults for missing empirical rows. For each fit compute a pilot-optimal payoff and recheck its model price as in Appendix~\ref{app:compute}. Only this fixed function is averaged over the test episodes. Fitting and testing on the same archive is used separately to verify the reference optimization.

\begin{center}
\captionof{table}{Test archive and separately fitted pilot scores by task. All columns after the counts are percentages. Replay and Clone use the exact archive model. Event is the training-selected replay discrepancy. The next four columns describe history four, with raw gain $G$ and individual lower bound $L$. The final column is the simultaneous lower bound for history one.}\label{tab:tasks}
\smallskip
\setlength{\tabcolsep}{4.2pt}
\begin{tabular}{@{}lrrrrrrrrrr@{}}
\toprule
Task & Episodes & Windows & Replay & Clone & Event & $V_4$ & $R_4$ & $G_4$ & $L_4$ & $L^{\rm all}_1$\\
\midrule
Wipe & 155 & 37,091 & 13.09 & 6.27 & 7.08 & 5.75 & 4.72 & 1.17 & 0 & 6.11 \\
Pour & 72 & 37,101 & 8.79 & 5.91 & 5.29 & 6.02 & 4.98 & 1.21 & 0 & 0.61 \\
Plug & 110 & 14,632 & 13.41 & 7.23 & 7.84 & 7.01 & 5.69 & 1.92 & 0 & 0.25 \\
Hang & 117 & 37,696 & 15.52 & 5.53 & 8.06 & 6.42 & 5.38 & 1.27 & 0 & 6.41 \\
Scoop & 202 & 36,341 & 13.58 & 5.62 & 9.60 & 6.54 & 5.44 & 1.54 & 0.40 & 10.15 \\
Fold & 129 & 36,377 & 15.51 & 5.89 & 8.30 & 7.93 & 6.26 & 1.82 & 0 & 9.02 \\
Line bin & 185 & 37,610 & 16.02 & 6.61 & 9.25 & 6.73 & 5.53 & 1.11 & 0 & 11.36 \\
Nozzle & 171 & 39,099 & 11.51 & 4.67 & 5.62 & 5.91 & 4.70 & 0.84 & 0 & 7.34 \\
Tissue & 205 & 21,565 & 16.29 & 10.38 & 8.21 & 12.50 & 9.98 & 4.20 & 2.19 & 6.14 \\

\bottomrule
\end{tabular}
\end{center}

\heading{Assumptions for coverage.}
The population interpretation requires independent episodes from the target distribution, independent of the two fitting splits. If episodes share hidden operator or session effects, a count of episodes can overstate effective sample size. Session independence cannot be established from these files. There is no independence assumption on windows in an episode. The reported 95\% simultaneous calculation divides $.05$ by $9\cdot16\cdot3$. It covers that specified family under fixed analysis rules. The archive had already been explored while developing the audit. The correction does not cover arbitrary changes of preprocessing or a search over other datasets. We treat the task comparisons as exploratory.

\pa
\subsection{Discrepancies missed by the pilot}
\begin{center}
\captionof{table}{Medians over nine tasks for the depth-four audit. Entries from $V$ through $L^{\rm all}$ are percentages. $V$ and $R$ refer to the test archive. $G$ is the held-out score before the uncertainty penalty. $L$ is its individual 95\% lower bound, $L^{\rm all}$ its simultaneous version. The last columns count tasks with $L$ at least half the archive TV and with $L^{\rm all}>.05$.}\label{tab:fits}
\smallskip
\begin{tabular}{@{}lrrrrrrr@{}}
\toprule
Predictor & $V$ & $R$ & $G$ & $L$ & $L^{\rm all}$ & Half TV & Above $.05$\\
\midrule
Marginal & 69.36 & 66.89 & 65.98 & 64.10 & 59.53 & 9 & 9 \\
Magnitude & 55.77 & 51.68 & 50.91 & 47.92 & 44.29 & 9 & 9 \\
\midrule
History 0 & 55.80 & 50.89 & 50.16 & 47.65 & 43.22 & 9 & 9 \\
History 1 & 16.28 & 13.77 & 11.14 & 9.48 & 6.41 & 6 & 7 \\
History 2 & 9.00 & 7.32 & 4.15 & 2.45 & 0 & 0 & 0 \\
History 3 & 6.94 & 5.72 & 1.62 & 0 & 0 & 0 & 0 \\
History 4 & 6.54 & 5.44 & 1.27 & 0 & 0 & 0 & 0 \\
\midrule
GRU 2, seed 0 & 9.16 & 7.32 & 3.98 & 2.13 & 0.22 & 0 & 0 \\
GRU 2, seed 1 & 8.99 & 7.28 & 3.75 & 2.34 & 0.59 & 0 & 0 \\
GRU 2, seed 2 & 9.43 & 7.66 & 4.05 & 2.63 & 0.82 & 0 & 0 \\
\midrule
GRU 8, seed 0 & 7.59 & 6.11 & 2.46 & 0.73 & 0 & 0 & 0 \\
GRU 8, seed 1 & 7.41 & 5.99 & 2.33 & 1.23 & 0 & 0 & 0 \\
GRU 8, seed 2 & 7.74 & 6.01 & 2.50 & 0.61 & 0 & 0 & 0 \\
\midrule
GRU 32, seed 0 & 7.05 & 5.80 & 2.40 & 1.01 & 0 & 0 & 0 \\
GRU 32, seed 1 & 7.76 & 6.04 & 2.61 & 0.63 & 0 & 0 & 0 \\
GRU 32, seed 2 & 7.23 & 5.95 & 2.30 & 0.79 & 0 & 0 & 0 \\

\bottomrule
\end{tabular}
\end{center}

A diagnostic for practical usefulness was to recover at least half of archive TV in at least six tasks using the individual lower bound. The criterion was chosen after an earlier analysis with a different model interface and before running the direct probability audit. History one meets it with all three pilot choices. History four misses it on all nine tasks for each choice. No recurrent predictor meets it with the depth-four pilot. For history four, even the raw gain with this pilot is at most $33.61\%$ of archive TV. These comparisons have a random, potentially upward-biased denominator. They do not measure the fraction of true population error recovered.

In a fixed archive, $V-R$ measures how much discrepancy a change of controller can explain. The difference $R-G$ compares the optimal score on that archive with the score chosen by the pilot. Optimizing and evaluating on the same archive can pick up discrepancies peculiar to that sample. The statistical penalty may erase a small gain. The median of a sum across tasks need not equal the sum of the reported medians.

Here the start is fixed and the path alphabet finite. The atomless converse does not apply. With enough data the finite law can be estimated directly. The pilot score provides a valid finite-sample lower bound even when there are many more possible trajectories than independent observations. This study tests the feedback issue and the score construction. It provides no empirical validation of the limiting impossibility statement for a continuous start.

\pa
\section{Dependence, splitting and feedback in the robot archive}\label{app:dependence}
The original screen and subsequent diagnostics use the same public archive. All risk allocations below refer to specified families of procedures taken as fixed before validation. They do not cover other modeling choices made after examining this archive. In particular these calculations are exploratory evidence. We use independent simulations to study power at known errors.

\subsection{An alternative target when episodes are dependent}
Index validation episodes in increasing identifier order. Condition initially on all fitting data and the score. Let $\mathcal F_{i-1}$ contain these and the preceding validation episodes. Let $P_i$ be the conditional window law in episode $i$, sampling a window uniformly, and $\bar P=m^{-1}\sum_{i=1}^m P_i$. These can be random probability measures. This argument also applies to any preassigned order. We do not assume the identifiers give acquisition times.

For a fixed payoff $f$ from the pilot, let $S_i$ be its average across the windows in episode $i$ and put $\mu_i=\E[S_i\mid\mathcal F_{i-1}]$. Then $\bar\mu=\bar P f$ is the average conditional mean. If $c$ is the supremum model price over all history policies, then
\[
        \bar\mu-c\le R(\bar P,Q)\le V(\bar P,Q).
\]
Here the controller in $V$ is the effective action law of $\bar P$. The left side also lower-bounds the average of the separate $V(P_i,Q)$, by applying the price argument to each $i$. This is a statement about the sequence of conditional laws along the observed history. It makes no stationarity or future-deployment guarantee.

Fix $u_*=c+.05$ in advance and $h_\lambda(v)=1-\lambda+\lambda v/u_*$, using stakes $.01,.025,.05,.1,.2,.4,.8,1$. At a fixed stake,
\[
 M_\lambda=\prod_i\frac{h_\lambda(S_i)}{h_\lambda(\mu_i)},\qquad
 \frac{\prod_i h_\lambda(S_i)}{h_\lambda(\bar\mu)^m}\le M_\lambda.
\]
The running products defining $M_\lambda$ form a nonnegative martingale. Use factor one if a conditional denominator vanishes, in which case the numerator also vanishes almost surely. The inequality follows by arithmetic--geometric means. If all means vanish, all scores vanish and we report zero. Average the ratios on the left of the inequality over the fixed stakes. The event that this average exceeds $1/\alpha$ at the true $\bar\mu$ has probability at most $\alpha$. Substitute $u$ for $\bar\mu$ and invert the decreasing expression. Subtract the price from the lower endpoint and truncate at zero. At $u=u_*$ the test exactly agrees with the independent-episode test used at the five-point threshold. The independent test instead uses the candidate $u$ inside the factors $1-\lambda+\lambda S_i/u$ and assumes independent episodes with a fixed average mean.

\heading{Coarser sampling units.}
Group IDs by integer division by $b\in\{1,5,10\}$ and omit empty groups. Divide each group sum of episode averages by the largest group size $m_{\max}$. The result lies in $[0,1]$. Multiplying the overall average of these scores by $F=m_{\max}/\bar m$, with $\bar m$ the mean group size, recovers equal episode weights. Apply the test at $(c+.05)/F$ and multiply the endpoint by $F$ before subtracting $c$. With dependence, changing groups also changes which past data the target conditions on. Differences can come from the number of units, unequal sizes, or this change in conditioning.

\subsection{Splits and competing audit scores}
The alternative split sorts episode identifiers within each task and uses the same cuts before exclusions. All thresholds and models are refitted. For two candidate memories (one and four), the pilot uses four previous pairs. Compare the dynamic program to three lower-cost scores. With $p$ the pilot prediction and $q$ the candidate probability at the recorded prefix and action, the response score is
\[
 \frac12+\frac12\operatorname{sgn}(p-q)\frac{Y-q}{\max(q,1-q)} .
\]
The first comparison averages all six response scores, the second uses the single position with largest pilot average. Both have model price $1/2$ for every controller. The third comparison chooses a trajectory likelihood-ratio cutoff from
$.25,.5,.65,.8,.9,.95,.975,1,1.025,1.05,1.1,1.25,1.5,2,4$
by maximizing pilot gain after charging the largest model probability of the event. We recompute that price for validation. This score also uses all six steps.

The sensitivity family has $9\times2\times2\times4\times3=432$ cells (task, split, memory, score and group width). Its nominal risk allocation is $.05/432$ per cell. This is distinct from the original $9\times16\times3$ family in Appendix~\ref{app:robot}. Only the dynamic program with individual episodes and one-step memory clears $.05$, on the same seven tasks in both splits. At widths five and ten no method rejects. In Wipe on the hash split the centered one-step scores, divided by their empirical standard deviation, have mean adjacent product $.373$ over 62 adjacent-ID pairs. Among 9,999 permutations the one-sided add-one value is $.0015$. The ordered split gives $-.033$ for the same task. This diagnostic flags a sensitivity to order and has no adjustment for the tasks explored.

\Needspace{5\baselineskip}
\subsection{Replay, feedback and rankings}
Let $\bar P$ here denote a fixed path law and let $\bar P_A$ be its marginal distribution of the entire action sequence. For a specified observation model $Q$, write $Q^{\rm tape}(\omega)=\bar P_A(a_{1:T})\prod_t q(y_t\mid a_{\le t},y_{<t})$. Replay uses this marginal without seeing the model observations. If $\pi$ is the corresponding action rule of $\bar P$, then, wherever the divergences are finite,
\[
    \KL(\bar P\|Q^{\rm tape})=\KL(\bar P\|Q^\pi)
            +\sum_{t=1}^T I_{\bar P}(A_t;Y_{<t}\mid A_{<t}).
\]
Divide the two model likelihoods, cancel their common observation probabilities and take log expectations under $\bar P$. The sum is feedback directed information \citep{directed}. Thus KL rankings on the same archive are preserved by this replay protocol. TV has no such guarantee.

Across the 1,080 within-task pairs of predictors, 137 reverse their TV ordering under replay. Selecting by replay increases the median closed-loop archive TV by $.0091$, with maximum $.0210$. With 1,024 whole-episode bootstrap resamples per task and the fitted models fixed, 45 of the 137 inversions hold in their original direction in at least 95\% of resamples. Eight tasks have at least one such pair. Of the seven pairs selected by the two minimum-TV criteria, five reverse in at least 95\% of resamples. The Plug and Tissue pairs reverse in 60.2\% and 54.0\%, respectively. Selection and resampling use the same archive. These descriptive checks cannot establish policy-value loss.

\heading{A tape control with zero true discrepancy.}
For each task use the trained four-step observation model. Draw command sequences independently of subsequent motion using either the original archive tape distribution or the tape marginal of the model with a four-step feedback policy fitted on the test archive. These are both open-loop laws. In the third condition let the controller respond to the simulated motion. Enumerate the true joint and replay distributions. For each of 128 independent replicates preserve the validation window counts and episode weights but generate independent windows. Refit an empirical observation model for the replay calculation and evaluate the training-selected event. The task medians of per-task means are $.0349$ and $.0353$ for empirical replay TV under the two nulls. For the selected event they are $-.00005$ and $.00012$. With feedback, median true replay TV is $.1266$ and median empirical replay TV is $.1363$. The corresponding event discrepancies are $.0792$ and $.0793$. These simulations illustrate finite-count effects. They do not estimate bias in an arbitrary robot population.

\subsection{A lower bound using just the first response and later commands}\label{app:profile}
Let $A$ be the first command, $Y\in\{0,1\}$ the first motion bit and $W$ the remaining command sequence. For the fixed training event $f$ in Appendix~\ref{app:robot}, put $D=f(A,1,W)-f(A,0,W)$. Under exact dynamics with tape replay, the marginal law of $(A,W)$ is unchanged and $Y$ is independent of $W$ given $A$. Thus at any path law $P$, with $\theta_a=\E_P[Y\mid A=a]$, the event difference equals
\[
     J(P)=\E_P[(Y-\theta_A)D]
          =\E_P[(Y-\theta_A)(D+1-2\theta_A)] .
\]
Unused rows can have arbitrary means. The positive part of $J(P)$ lower-bounds replay TV. The training event is fixed before computing this difference.

For $s(t)=(Y-t)(D+1-2t)$ the lower bound is $-1/2$ for $0\le t\le1$ and $|D|\le1$. Linear interpolation between consecutive multiples of $1/8$ overstates $s(t)$ by $2(t-l)(r-t)\le1/128$ on interval $[l,r]$. Consequently each episode score at any $\theta$ is at least a convex combination of the scores at the $9^4$ grid vertices minus $1/128$, with the same weights across episodes. Use corrected vertex scores, radius $B=1/2+1/128$ and stakes $\lambda\in\{.03,.1,.2,.3,.4,.5,.6,.75,.85,.95\}$. For $J(P)\le u$ and independent episodes, apply the product test to the unknown but fixed vector of means. Concavity of $\log(1+\lambda s/B)$ bounds the product at that vector below by the smallest corrected vertex product at each stake. Average these minima over stakes, divide each product by $(1+\lambda u/B)^m$ before averaging, and invert. No grid multiplicity factor is needed in this fixed-mean argument.

For the conditional-law version, use a simultaneous bound at every corrected vertex by the preceding martingale argument with affine factor $1+\lambda s/B$, paying a factor $9^4$ and taking the minimum of the vertex limits. This permits random $\theta$ induced by the average conditional law. Two simpler comparisons replace $1-2\theta_A$ by zero or by minus the conditional training mean of $D$. Their scores are affine in $\theta$, so the $2^4$ corners suffice and no interpolation correction is needed. Use radius one plus the maximum absolute centering term. Budget $.05$ over all 54 choices of nine tasks, two splits and three methods within each regime. For the quadratic score with independent episodes, Line bin and Scoop clear $.05$ on both splits. Under the conditional target no task clears $.05$. Those same two still have positive lower bounds in both splits. This analysis was prompted by the observed discrepancy. Its reported confidence levels are nominal for the stated procedures.

\begin{center}
\captionof{table}{Replay diagnostics by task. Reverse counts strict reversals among the 120 predictor pairs. Stable counts reversals in the original direction in at least 95\% of whole-episode resamples. Loss is the increase in archive TV from choosing by replay. For each split, Event is the archive contrast, Ind.\ its lower bound under independent episodes and Cond.\ its bound for the conditional-law target. Values after Stable are percentages.}\label{tab:replaycheck}
\smallskip
\setlength{\tabcolsep}{4.1pt}
\begin{tabular}{@{}lrrrrrrrrr@{}}
\toprule
&\multicolumn{3}{c}{Ranking (hash)}&\multicolumn{3}{c}{Hash split}&\multicolumn{3}{c}{Ordered split}\\
\cmidrule(lr){2-4}\cmidrule(lr){5-7}\cmidrule(lr){8-10}
Task&Reverse&Stable&Loss&Event&Ind.&Cond.&Event&Ind.&Cond.\\
\midrule
Wipe & 20 & 10 & 0.91 & 7.078 & 2.545 & 0 & 5.528 & 1.184 & 0 \\
Pour & 15 & 0 & 0 & 5.290 & 0 & 0 & 5.020 & 0 & 0 \\
Plug & 15 & 3 & 0.11 & 7.844 & 2.210 & 0 & 7.527 & 2.091 & 0 \\
Hang & 16 & 8 & 1.03 & 8.061 & 2.292 & 0 & 8.105 & 2.353 & 0 \\
Scoop & 15 & 4 & 0.69 & 9.595 & 5.014 & 2.427 & 9.717 & 5.321 & 2.720 \\
Fold & 12 & 1 & 0 & 8.297 & 2.895 & 0 & 8.598 & 3.067 & 0 \\
Line bin & 21 & 14 & 2.10 & 9.246 & 5.066 & 2.245 & 9.099 & 5.006 & 2.188 \\
Nozzle & 11 & 3 & 1.02 & 5.618 & 1.907 & 0 & 5.371 & 1.172 & 0 \\
Tissue & 12 & 2 & 1.14 & 8.213 & 2.970 & 0.496 & 7.304 & 2.267 & 0 \\

\bottomrule
\end{tabular}
\end{center}

\section{Calibrating the audit when the error is known}\label{app:known}
\subsection{Sparse histograms under an exact null}
We first study a setting with zero model error. On each robot task use the training four-step predictor as both generator and candidate. Drive it with either the empirical test action rule (uniform completion at missing prefixes) or a four-step controller estimated only on the pilot. Sample independent windows with the original test window counts and weights. For multiples of four and sixteen, repeat the weight pattern and renormalize. Estimate an empirical action law on each synthetic sample, then compare its empirical trajectory histogram with the candidate under that action law. The medians over tasks of the within-task medians over 256 samples are $5.21,2.68,1.37$ percentage points for the empirical controller and $5.31,2.74,1.40$ for the pilot controller, respectively. These quantities are positive although the generator and candidate agree. More data reduce the effect. No null figure is subtracted from a real archive estimate.

\subsection{Generating laws with nonzero error}
Denote by $q_1,q_4$ the training predictors retaining one and four pairs. For each task, fit a four-pair controller $\pi_*$ and dynamics $p_*$ to the original validation archive using episode-balanced weights rescaled to the window count. We use this fit to previously inspected data only to generate simulated runs. The true physical dynamics remain unknown. Compare
\[
   (p,q)=(q_4,q_4),\quad (p_*,q_1),\quad(p_*,q_4),\quad
    \left(\operatorname{logistic}(\operatorname{logit}(q_4)+.4),q_4\right)
\]
using $\pi_*$ throughout. The global log-odds shift is specified, with no search over its size. Evaluate $V$ by summing the path probabilities over all $8^6$ leaves and $R$ by the dynamic program. The two $p_*$ cases share their simulated data.

\heading{Dependence within episodes.}
The simulation retains the pilot and test episode sizes from each task. For the dependent version, fix the event $H$ of at least three large motion bits and let $r$ be its exact probability under the generating law. Obtain the original test episode fractions $u_i$ of windows in $H$ and their equally weighted mean $\bar u$. Use
\[
     w_i=r+\kappa(u_i-\bar u),\qquad
     \kappa=\min(1,r/\bar u,(1-r)/(1-\bar u)).
\]
All means in this study are interior. For each independent synthetic episode sample one $w_i$ uniformly from this list. Draw its windows independently conditional on the selected share by first sampling membership in $H$ with that probability, then sampling the exact law conditional on membership. The marginal law is unchanged since the shares average to $r$. The independent-window condition fixes the share to $r$. This construction models one source of common variation within episodes. It does not reproduce all temporal dependencies.

\heading{Inputs to each method.}
Each of the 64 repetitions per case uses a fresh pilot and validation sample. The main audit estimates both dynamics and actions with four-pair memory from the synthetic pilot. The restricted method fits a common log-odds shift to the candidate by weighted maximum likelihood and fits the same controller. The oracle uses the true generating dynamics and controller for choosing the optimal event under the worst-controller price. It still faces validation uncertainty. All three use the same candidate and the episode lower bound with individual risk $.05$. The fitted event gain is computed by integrating the pilot-selected payoff over the true distribution and subtracting its model price. We separately recompute plug-in $V,R$ on the validation histogram, including its own empirical policy.

\begin{center}
\captionof{table}{Simulated calibration over the nine robot trees. Columns through Oracle are medians over tasks of within-task means, in percent. Plug-in columns use the empirical validation law. Gain precedes uncertainty penalties. Bound and Oracle are average lower bounds. Last three columns count rejections of a five-point tolerance in 576 trials per row using the fitted, common-shift and oracle pilots.}\label{tab:known}
\smallskip
\setlength{\tabcolsep}{3.05pt}
\begin{tabular}{@{}llrrrrrrrrrr@{}}
\toprule
Windows&Case&$V$&$R$&Plug $V$&Plug $R$&Gain&Bound&Oracle&Fit&Shift&True\\
\midrule
Independent & Matched & 0 & 0 & 5.32 & 4.38 & 0 & 0 & 0 & 0 & 0 & 0 \\
 & 1 step & 14.54 & 11.82 & 16.55 & 13.90 & 11.41 & 9.80 & 10.22 & 517 & 0 & 564 \\
 & 4 steps & 4.08 & 3.45 & 6.87 & 5.68 & 2.40 & 0.92 & 1.89 & 13 & 0 & 64 \\
 & Drift & 12.11 & 9.54 & 14.20 & 10.66 & 8.98 & 7.70 & 8.23 & 510 & 512 & 512 \\
Grouped & Matched & 0 & 0 & 5.32 & 4.38 & 0 & 0 & 0 & 0 & 0 & 0 \\
 & 1 step & 14.54 & 11.82 & 16.54 & 13.91 & 11.42 & 9.80 & 10.22 & 512 & 0 & 553 \\
 & 4 steps & 4.08 & 3.45 & 6.86 & 5.68 & 2.41 & 1.00 & 1.92 & 3 & 0 & 55 \\
 & Drift & 12.11 & 9.54 & 14.23 & 10.68 & 8.98 & 7.69 & 8.22 & 491 & 512 & 512 \\

\bottomrule
\end{tabular}
\end{center}

\begin{center}
\captionof{table}{Four-step candidate under $p_*$ and correlated windows. Percentages use the conventions in Table~\ref{tab:known}. The two counts are out of 64.}\label{tab:tissue}
\smallskip
\begin{tabular}{@{}lrrrrrrrr@{}}
\toprule
Task&$V$&$R$&Plug $V$&Gain&Bound&Oracle&Fit&True\\
\midrule
Wipe & 3.63 & 3.08 & 6.02 & 2.14 & 0.83 & 1.79 & 0 & 0 \\
Pour & 3.81 & 3.27 & 6.20 & 2.27 & 0 & 0.05 & 0 & 0 \\
Plug & 4.50 & 3.67 & 7.50 & 2.51 & 0.50 & 1.49 & 0 & 0 \\
Hang & 4.08 & 3.45 & 6.86 & 2.42 & 0.47 & 1.44 & 0 & 0 \\
Scoop & 4.01 & 3.41 & 6.69 & 2.37 & 1.21 & 2.19 & 0 & 0 \\
Fold & 5.34 & 4.24 & 8.24 & 3.11 & 1.35 & 2.42 & 0 & 0 \\
Line bin & 4.18 & 3.52 & 6.98 & 2.41 & 1.21 & 2.31 & 0 & 0 \\
Nozzle & 3.84 & 3.09 & 6.14 & 2.13 & 1.00 & 1.92 & 0 & 0 \\
Tissue & 8.94 & 7.36 & 12.94 & 5.80 & 4.29 & 5.61 & 3 & 55 \\

\bottomrule
\end{tabular}
\end{center}

\heading{Implications.}
The fitted audit never exceeded the true error in 4,608 simulated comparisons. Neither did the two controls. This is consistent with conservative bounds and does not by itself prove coverage. A correct structural prior helps for global drift. Assuming that same prior for memory loss produces no rejections in this study. On Tissue the fitted test loses power under clustering, going from 13 of 64 to 3 of 64 detections. The oracle goes from 64 to 55. On Fold the best gain $R$ is already below $.05$. The $R$ comparison here is a restriction on the event-price method, since the alphabet is finite and there is no atomless initial observation.

\pa
\section{Auditing a learned FetchPush model}\label{app:pushoverview}
We use FetchPush physics \citep{fetch,fetchdocs} in a custom task with three continuous scene coordinates. A push has one of nine unobserved strengths. After eight steps, the supervisor sees whether the object advanced 5\,cm. It then brakes or continues with probabilities depending on progress and initial goal distance. Success means finishing within 5\,cm of the target. A frozen ensemble trained on 2,048 runs predicts progress and action-conditioned success. The model receives the recorded scene. The supervisor is withheld from the auditor.

\heading{Pilot size and independent repeats.}
In each of 24 groups of 16,384 runs, we used 2,048 pilot runs to choose an event and the rest for singles or independent pairs. The fitted $C$ score gives a mean lower bound of $.0308$, versus $.0278$ for pairs. The conditional allocation of Appendix~\ref{app:allocation} gives $.0311$. This improves on the original penalty by $.0307$ (paired 95\% interval $[.0287,.0326]$) but gains only $.0004$ over ordinary logs. Spending 8,192 of the same total on the pilot raises the ordinary mean to $.0417$. Here the larger pilot helped more than repeating runs.

\heading{A shift in the success sensor.}
Among 24 exploratory conditions, we found a larger gap for a deliberately large sensor fault. The instrument judged success 4\,cm closer than the model's target. We retained the same dynamics, policy and trained model for a fresh test with that offset and a nominal control. The pilot fits the real dynamics and controller using only ordinary records. Its event is where its predicted path probability exceeds the candidate's under a common controller.

We computed $V$ at each of 16,384 new reference scenes by enumerating all 18 strength--command outcomes. We bounded $C$ from above using a feasible split at each scene (Section~\ref{sec:protocols}) and added an empirical Bernstein margin to the average \citep{maurerPontil2009variance}. The audit used 32,768 pilot runs and 131,072 validation runs, counting each pair twice, with no reference access. The primary test compares the logged-probability lower endpoint with the reference upper endpoint $C^+$ at $.025$ risk each.

\begin{center}
\captionof{table}{Estimated limits and measured lower bounds, in percent. $V$ and $C$ are means from exhaustive enumeration at sampled scenes. The remaining entries are one-sided confidence endpoints.}\label{tab:mainshift}
\smallskip
\begin{tabular}{@{}lrrrrrr@{}}
\toprule
Goal measurement & $V$ & $C$ & $C^+$ & Ordinary & Pairs & Logged probability\\
\midrule
Nominal & 9.27 & 8.80 & 8.94 & 5.51 & 5.75 & 5.73\\
Offset of $-4$ cm & 35.31 & 32.54 & 32.86 & 31.62 & 33.94 & 34.07\\
\bottomrule
\end{tabular}
\end{center}
With the offset, the logged probability clears $C^+$ by $1.21$ points at joint coverage of at least 95\%. Even the simpler Hoeffding comparison gives $33.75\%$ against $33.60\%$. Under nominal measurement the best possible improvement over $C$ is estimated at only $0.48$ points. No tested bound reaches $C$ there. Appendices~\ref{app:confirm} and~\ref{app:offset} give all comparisons and the selection history.

\heading{An independent test of the comparison bit.}
We logged the comparison in Theorem~\ref{th:sweep} on a new sample with 65,536 pilot runs and 262,144 validation runs. A separate program received only the ordinary trajectories, the indexed bits and the frozen networks. We used 32,768 independent reference scenes to compute $C^+$.

\begin{center}
\captionof{table}{Fresh trajectories. Lower confidence endpoints for five methods and the reference upper endpoint $C^+$, in percent. Each has individual risk $.025$. Fixed uses the same one-bit binning of the command-one probability on every run. Scheduled uses Theorem~\ref{th:sweep}.}\label{tab:mainbit}
\smallskip
\begin{tabular}{@{}lrrrrrr@{}}
\toprule
Goal measurement & $C^+$ & Ordinary & Fixed & Scheduled & Full, clipped & Full, allocated \\
\midrule
Nominal & 8.98 & 5.69 & 5.16 & 5.44 & 5.47 & 5.83\\
Offset of $-3$ cm & 29.27 & 28.26 & 23.87 & \textbf{29.78} & 29.88 & 30.50\\
Offset of $-4$ cm & 32.69 & 31.62 & 26.11 & \textbf{33.77} & 33.83 & 34.28\\
\bottomrule
\end{tabular}
\end{center}

The scheduled bit clears $C^+$ at both offsets. With simultaneous risk allocation $.05/48$, the margins remain $0.35$ and $0.92$ percentage points. The offsets share motions. We chose $-4$ cm before this new sample as the primary test, with $-3$ cm as a new sensitivity check. The nominal task again shows little room for gain. This comparison covers one fixed encoding. Appendix~\ref{app:bitstudy} tests alternatives.

\pa
\section{Physics simulation and independent validation}\label{app:sim}
\subsection{A controlled experiment with known counterfactuals}
We modified the initial conditions and controller of FetchPush-v4 \citep{fetch,fetchdocs}. The action interval is $.04$ seconds. Reset the underlying environment with seed 3 and place the object at an offset of $(x_1,x_2)$ from the gripper in the table plane. Place the goal $x_3$ ahead of the object in the positive first coordinate. Independently sample the three coordinates in meters from
\[
  X\sim\Un\left([.101,.119]\times[-.012,.012]\times[.095,.135]\right).
\]
For eight steps the first action coordinate is $u_j=.34+.04j$, for a hidden index $0\le j\le 8$. All other coordinates are zero. At step eight observe $O=1$ if the first coordinate of the object advanced at least $.05$ meters. The supervisor then chooses brake ($A=0$, input $-.12$) or continue ($A=1$, input $.33$) for four steps. Apply zero input for three final steps. Success $Y=1$ means that the final Euclidean distance to the goal is strictly below $.05$ meters. The model predicts $O$ and then $Y$ given $(X,O,A)$. We evaluate the law of $(X,O,A,Y)$. Neither the learned model nor the supervisor receives $j$.

\heading{Exact reference probabilities.}
For each reference scene we can simulate all 18 combinations of strength and action, checking that progress is independent of the later command given strength and scene. With probability weights $w_j$, write
\[
 k_x(o,a,y)=\sum_j w_j\,\ind\{O_x(j)=o,\ Y_x(j,a)=y\},
 \qquad z_x(o,a,y)=k_x(o,a,y)\,\pi_x(a\mid o).
\]
The joint law has eight entries per scene. A linear program with four deterministic strategies computes $R_x$ and the split in \eqref{eq:C} gives $C_x$. Compute $V_x$ directly. The optimization covers the query at that scene, while averaging over random scenes approximates an integral. We use the same marginal distribution of starts for model and environment. In that case integrating $R_x$ gives $R$. Independent reference scenes yield the standard error for the estimated mean of $V_x-C_x$.

The linear programs use HiGHS dual simplex for the price and SciPy HiGHS for the split. For the single-run $R$ score we recompute its largest expectation over the four model strategies. For the $C$ score we retrieve the mass-constraint dual, truncate from below at $-1$ and remove any positive dual violation using the maximum over strategies. We check decomposition, primal--dual gap and feasibility with absolute tolerance $8\cdot10^{-7}$. These computations use floating point. The mathematical statements assume exact inequalities.

\heading{Split and model training.}
Draw 8,192 independent scenes with NumPy seed 1831100. Use 2,048 to fit the candidate, 2,048 for an exploratory audit pilot and 4,096 as a common integration sample. The reference table requires 147,456 simulated continuations, with 216 recomputed for a reset check. Training uses one trajectory sampled from the enumerated law at each training scene. The default supervisor continues with probabilities $.8$ and $.2$ for slow and fast progress. The training actuator is uniform. Enumeration permits measuring truth and imposes no extra training observations.

For a network, map each input coordinate affinely to $[-1,1]$. Use two 48-unit SiLU layers followed by seven logits for progress, success at four $(O,A)$ combinations, and continuation at each $O$. Use binary cross-entropy on the three observed entries per scene. Train for 450 AdamW updates with batches of 384 drawn with replacement, learning rate $.008$ and weight decay $.012$. Average the three fitted joint kernels from initializations separated by 23,451 seed units on the same log. The candidate seed is 1831110. The action outputs support auxiliary comparisons. The model is evaluated under the shared action rule.

\pa
\subsection{The gap between trajectory error and the ordinary limit}
The main grid changes only the distribution of the hidden actuator index to $w_j\propto\exp(\beta(j-4)/4)$. The mechanical model uses uniform weights and the exact response at each strength. The command-only and progress models estimate the first progress frequency globally and use a smoothed success frequency by $A$ or $(O,A)$ respectively. Both ignore the scene. A binary row uses $(s+.5)/(m+1)$. All learned models remain fixed across the grid.

In additional stress conditions, reverse the command inputs of the mechanical model or the network at test time, or use a central or extreme actuator distribution with $w_j\propto\exp(\mp4[(j-4)/4]^2)$ respectively. Use both the default feedback rule and a fair controller ignoring progress. These conditions were explored separately. The median $V-C$ over the 20 standard conditions is $.00517$. Excluding the exact mechanical null gives $.00535$ across 19 conditions.

\begin{center}
\captionof{table}{Integration estimates in percentage points, on 4,096 common reference scenes. SE measures Monte Carlo variation of the last difference. The first 20 rows use the standard actuator grid. The final eight are stress conditions.}\label{tab:grid}
\smallskip
\begin{tabular}{@{}lllr r r r r@{}}
\toprule
Model & $\beta$ & Rule & $R$ & $C$ & $V$ & $V-C$ & SE\\
\midrule
Mechanics & $-2$ & Feedback & 40.85 & 41.50 & 42.08 & 0.581 & 0.011 \\
 & $-1$ & Feedback & 25.25 & 25.25 & 25.50 & 0.254 & 0.007 \\
 & $0$ & Feedback & 0 & 0 & 0 & 0 & 0 \\
 & $1$ & Feedback & 25.15 & 25.15 & 25.30 & 0.147 & 0.003 \\
 & $2$ & Feedback & 40.86 & 41.36 & 41.73 & 0.370 & 0.004 \\
\midrule
Command only & $-2$ & Feedback & 49.56 & 51.59 & 52.12 & 0.535 & 0.006 \\
 & $-1$ & Feedback & 34.27 & 35.67 & 36.64 & 0.965 & 0.007 \\
 & $0$ & Feedback & 21.15 & 21.38 & 22.60 & 1.223 & 0.009 \\
 & $1$ & Feedback & 27.90 & 28.91 & 29.85 & 0.949 & 0.006 \\
 & $2$ & Feedback & 42.59 & 44.88 & 45.32 & 0.441 & 0.003 \\
\midrule
Progress & $-2$ & Feedback & 47.07 & 48.92 & 50.17 & 1.254 & 0.014 \\
 & $-1$ & Feedback & 31.91 & 32.50 & 33.87 & 1.376 & 0.018 \\
 & $0$ & Feedback & 17.69 & 17.70 & 18.45 & 0.745 & 0.009 \\
 & $1$ & Feedback & 28.63 & 28.84 & 29.41 & 0.574 & 0.009 \\
 & $2$ & Feedback & 43.38 & 44.15 & 44.53 & 0.386 & 0.005 \\
\midrule
Network & $-2$ & Feedback & 41.56 & 42.07 & 42.57 & 0.500 & 0.011 \\
 & $-1$ & Feedback & 26.22 & 26.29 & 26.66 & 0.368 & 0.010 \\
 & $0$ & Feedback & 8.66 & 8.71 & 9.11 & 0.400 & 0.006 \\
 & $1$ & Feedback & 26.48 & 26.67 & 27.29 & 0.624 & 0.009 \\
 & $2$ & Feedback & 42.11 & 42.77 & 43.24 & 0.475 & 0.008 \\
\midrule
Mechanics, reversed & 0 & Feedback & 35.41 & 37.64 & 40.16 & 2.523 & 0.036 \\
 & 0 & Fair & 34.00 & 36.98 & 40.16 & 3.182 & 0.044 \\
Network, reversed & 0 & Feedback & 35.63 & 37.54 & 39.80 & 2.259 & 0.024 \\
 & 0 & Fair & 33.71 & 36.10 & 39.06 & 2.963 & 0.031 \\
Network, central & -- & Feedback & 25.60 & 26.14 & 27.58 & 1.438 & 0.012 \\
 & -- & Fair & 23.63 & 24.38 & 26.88 & 2.506 & 0.023 \\
Network, extremes & -- & Feedback & 29.45 & 29.81 & 30.71 & 0.907 & 0.009 \\
 & -- & Fair & 24.29 & 25.05 & 26.55 & 1.500 & 0.016 \\

\bottomrule
\end{tabular}
\end{center}

Under the atomless assumptions, the gap bounds the asymptotic improvement over an optimal single-run procedure. With finite samples, fitting a better score can improve performance without another physical run. The grid reuses scenes and training data. Counting grid cells as independent experimental repetitions would overstate precision.

\pa
\subsection{Fresh pilots and fresh validation scenes}
Our first independent validation followed the exploratory grid. With the same frozen network and uniform actuator weights, set
\[
 \pi_x(1\mid o)=.74-.48o+.20\left(2(x_3-.095)/.040-1\right).
\]
This rule depends on initial goal distance as well as progress. Seed 415646013 generates 4,096 independent reference scenes and 20 new groups. Each group has 2,048 independent pilot scenes and 4,096 independent validation scenes. For every pilot fit the same three-network estimator, using base seed $415646013+700+j$ for group $j=0,\ldots,19$. Only the pilot trajectories contribute to fitting the audit. The frozen candidate's outputs were compared to the stored original network outputs on all 8,192 original scenes.

\heading{Equal costs.}
Collect a first continuation at every validation scene and an independent second continuation at the first 2,048. Independently redraw both strength and the random number for the action. Singles use all first continuations, pairs use both at the first half of scenes. The shared first paths reduce comparison noise. Each method uses 4,096 validation continuations plus the common pilot. There are 163,840 simulated continuations across the 20 groups, 73,728 extra continuations for reference enumeration and 30 deterministic rechecks. The repeat is an exact reset with fresh randomness. There is no hardware experiment.

\heading{Scores for each protocol.}
At the validation scene, let $\hat k$ and $\gamma$ be the pilot environmental kernel and policy. Fit the single-run scores using $\hat z=\hat k\gamma$ against known $q$. For the other methods take $f=\ind\{\hat k_x(o,a,y)>q_x(o,a,y)\}$, comparing kernels before the action factor. In the paired correction \eqref{eq:pairbias} use $d_o=\max\{.36,\hat p(o)\}$, giving floor $-1-\max(0,1-2\cdot.36)/.36^2$. For the original logged-probability method use $f-U_\gamma$ and the price under $\gamma$ in Appendix~\ref{app:propensity}, with floor $-2$. For the agreement method draw a fresh command from $\pi_x(\cdot\mid O)$, without executing it. Apply the identity in \eqref{eq:onebit}. Use a Hoeffding upper bound on the squared discrepancy, adding $3\sqrt{\log(1/.025)/(2n)}$ to the mean of the bounded statistic. Subtract the square root of half this upper bound from the surrogate score lower bound computed at risk $.025$. Remaining single-run scores use floor $-1$. A reference method prices $f$ using the actual feedback rule. A clone uses $\gamma$ and omits the correction, losing the guarantee.

\begin{center}
\captionof{table}{The first column gives the mean score on the reference law before confidence penalties, in percent. For agreement this includes the population discrepancy penalty. Direct columns summarize 20 independent lower bounds. Bank columns use 512 simulated samples per pilot from the same reference law and report the mean bound and percent of samples rejecting three tolerances. No direct bound exceeded $.05$. The clone is an unprotected diagnostic.}\label{tab:fresh}
\smallskip
\setlength{\tabcolsep}{4pt}
\begin{tabular}{@{}lrrrrrrrr@{}}
\toprule
 & &\multicolumn{3}{c}{Direct (\%)} &\multicolumn{4}{c}{Bank (\%)}\\
\cmidrule(lr){3-5}\cmidrule(l){6-9}
Method & Score & Mean & Median & SD & Mean & $>.01$ & $>.02$ & $>.05$\\
\midrule
One run, $R$ & 4.48 & 2.12 & 2.35 & 1.08 & 2.22 & 93.09 & 61.62 & 0.020 \\
One run, $C$ & 4.49 & 2.17 & 2.39 & 1.06 & 2.24 & 93.49 & 62.58 & 0.020 \\
Pair & 4.61 & 1.84 & 1.59 & 1.05 & 1.80 & 79.49 & 41.67 & 0.010 \\
Logged probability & 0.54 & 0.01 & 0 & 0.04 & 0.01 & 0.03 & 0 & 0 \\
Agreement & -0.82 & 0 & 0 & 0 & 0 & 0 & 0 & 0 \\
\midrule
Known rule & 4.73 & 2.19 & 2.28 & 1.16 & 2.29 & 93.18 & 63.80 & 0.059 \\
Clone (unprotected) & 4.80 & 2.27 & 2.38 & 1.14 & 2.37 & 93.94 & 66.65 & 0.127 \\

\bottomrule
\end{tabular}
\end{center}

The reference means are $R=.08826$, $C=.08894$ and $V=.09381$. The difference in mean direct lower bounds for pairs minus $C$ was $-.00329$. Its approximate 95\% interval $[-.00761,.00103]$ uses the standard error of 20 within-group differences and a $t_{19}$ critical value. It conditions on the trained candidate. The resampling experiments draw scenes with replacement, then fresh trajectories conditional on those scenes. They do not add independent pilot fits. No resampled bound exceeded the reference $V$. At $.05$, the mean change in rejection rate from $C$ to pairs was $-0.010$ percentage points. Our criterion for recommending repeats required an increase over ten points with a positive lower confidence limit. The observed difference fell well below it. The weak propensity result here reflects the estimated policy correction, which is zero at the correctly specified surrogate in Table~\ref{tab:control}.

\pa
\subsection{Reference evaluation with an executable controller}\label{app:classifier}
The archive problem disappears if the evaluator can run the original controller in the model. We included an additional, exploratory comparison for this stronger interface after analyzing the fresh trials. Hold the candidate world model and all 20 pilot fits fixed. At a scene $x$, the pilot event
\[
      f_x(o,a,y)=\ind\{\hat k_x(o,a,y)>q_x(o,a,y)\}
\]
is a likelihood-ratio classifier for the two fitted path laws with equal class priors and a common policy. The action factors cancel on every positive path. Selecting the event does not require executing the original policy. Evaluating the model probability of the event under the original rule does.

At each of the 4,096 validation starts, retain the real first continuation $\omega_i$ and sample one independent simulated continuation $\tilde\omega_i$ under the true supervisor. In particular, the command in the second trajectory responds to its own progress report. Use the signed classification score
\[
        f_{X_i}(\omega_i)-f_{X_i}(\tilde\omega_i).
\]
Its mean is the difference of event probabilities and hence at most $V$. The known-rule row in Table~\ref{tab:fresh} integrates out $\tilde\omega_i$ exactly. The sampled version pays an extra variance cost. Both are held-out two-sample comparisons in the spirit of \citet{michel}, with the starting scene shared within each unit.

For each fixed real validation sample we generated 256 independent sets of model paths, with base seed 12816931 and the pilot index. Each set gives a separate 95\% bound using the nine stakes in Appendix~\ref{app:compute} and $B=1$. Averaging the bounds over simulated sets and then over the 20 groups gives $.01245$ (standard deviation of the 20 conditional means $.00890$), compared with $.02193$ when integrating the simulator. Three of the 5,120 sampled bounds exceeded $.05$. These are repeated uses of the same 20 real samples. The average is a performance summary, without a claim that averaging confidence limits preserves coverage.

\heading{Scope of the comparison.}
All three of the sampled comparison, the integrated comparison and the paired correction \eqref{eq:pairbias} use the same pilot event. Knowing the exact policy removes the controller penalty, yet its expected score is still $.04725$ against a reference TV of $.09381$. This separates the error of selecting a useful event from the additional problem of pricing it. A different classifier could change these results. No claim of dominance over two-sample methods follows.

\pa
\section{Comparisons with the same total number of runs}\label{app:confirm}
\subsection{Using logged probabilities more effectively}
We first reused the 20 original pilot fits and validation samples in Table~\ref{tab:fresh}. At the unchanged fitted policy, mean lower bounds for the full overlap penalty, clipped event, linear adjustment, conditional likelihood ratio and known-policy price were respectively $.00009,.00569,.02139,.02188,.02193$. None exceeded $.05$ in any group. After changing every fitted controller logit by $-1$ or $+1$, the mean conditional likelihood-ratio bounds were $.01999$ and $.02160$, while the unmodified penalty and clipping gave zero. This analysis is exploratory. It motivated a new sample.

\subsection{A fresh comparison at fixed total cost}
We specified a primary contrast before generating 24 independent groups at seed 473820461. The study is an internal prospective comparison following earlier simulations. It has no public registration. Retain the frozen candidate, uniform strength distribution and goal-dependent feedback rule in Appendix~\ref{app:sim}. In each group, sample 16,384 independent scenes. For pilot size $m\in\{2048,8192\}$ use only the first $m$ ordinary runs to fit the audit with the original three-network procedure and base seed $473820461+9700+j$ for group $j$ beginning at zero. Use $n=16384-m$ trajectories for validation. Singles take one run at each of the remaining scenes. Pairs take both independent runs at the last $n/2$ scenes. Repeats redraw both actuator strength and the random number driving the command. The two pilot sizes share data within groups, but neither uses its own fitting records for evaluation. We generated 565,248 trajectories and performed 168 replay checks. The earlier independent 4,096-scene bank is used for reference means only.

\heading{The primary contrast.}
At $m=2048$, we required the mean difference in lower bounds between \eqref{eq:allocate} and $f-U_\gamma$ to exceed or equal $.01$ and a two-sided paired 95\% $t_{23}$ interval to lie above zero. The mean was $.030665$ with interval $[.028682,.032647]$. The conditional method won all 24 comparisons. These are approximate intervals over fitted pilots and held-out trials, conditional on the fixed candidate. They are separate from the nonasymptotic risk for an individual audit.

\begin{center}
\captionof{table}{24 groups per pilot size. All methods use 16,384 environment continuations including the pilot. Ref.\ is mean gain on the reference scenes, Mean and SD summarize the direct 95\% lower bounds in percent, and $k$ counts bounds above $.05$. The clone lacks a coverage guarantee.}\label{tab:pilots}
\smallskip\setlength{\tabcolsep}{4.5pt}
\begin{tabular}{@{}lrrrrrrrr@{}}
\toprule
&\multicolumn{4}{c}{2,048 pilot runs}&\multicolumn{4}{c}{8,192 pilot runs}\\
\cmidrule(lr){2-5}\cmidrule(lr){6-9}
Method&Ref.&Mean&SD&$k$&Ref.&Mean&SD&$k$\\
\midrule
Best controller fit $R$ & 4.27 & 3.05 & 0.53 & 0 & 5.59 & 4.10 & 0.49 & 1 \\
Recorded start $C$ & 4.29 & 3.08 & 0.54 & 0 & 5.63 & 4.17 & 0.46 & 1 \\
Independent pair & 4.34 & 2.78 & 0.62 & 0 & 5.80 & 3.87 & 0.56 & 1 \\
Full overlap penalty & 0.55 & 0.05 & 0.13 & 0 & 4.11 & 2.43 & 0.69 & 0 \\
Clipped event & 2.41 & 1.16 & 0.58 & 0 & 4.92 & 3.29 & 0.59 & 0 \\
Linear adjustment & 4.37 & 3.08 & 0.51 & 0 & 5.80 & 4.17 & 0.54 & 2 \\
Conditional likelihood ratio & 4.40 & 3.11 & 0.52 & 0 & 5.83 & 4.19 & 0.54 & 2 \\
Known policy & 4.47 & 3.16 & 0.54 & 0 & 5.87 & 4.20 & 0.54 & 2 \\
Agreement & -0.66 & 0 & 0 & 0 & 3.63 & 0 & 0 & 0 \\
Clone (unprotected) & 4.43 & 3.12 & 0.57 & 0 & 5.86 & 4.19 & 0.56 & 2 \\

\bottomrule
\end{tabular}
\end{center}

\heading{Costs of extra access.}
At the smaller pilot, the mean improvement of conditional allocation over the linear adjustment was $.00034$. Its difference from $C$ fitted on ordinary logs was $.00036$ with interval $[-.00048,.00120]$. The average difference for pairs versus fitted $C$ was $-.00300$ with interval $[-.00475,-.00124]$. At the larger pilot these differences from $C$ were $.00014$ and $-.00300$, respectively. Moving from 2,048 to 8,192 pilot runs improved the mean lower bound from fitted $C$ by $.01096$ with interval $[.00758,.01435]$. These secondary comparisons are descriptive. The design balances environment continuations. It does not equalize wall-clock reset costs, access to the command generator or storage.

\pa
\section{Testing the ordinary-log limit on a learned model}\label{app:offset}
\subsection{Exploratory stress conditions}
We screened 24 conditions on 384 original test scenes, indices 4096 through 4479. All use the original three frozen networks, uniform strengths and both the goal-dependent and fair supervisors. The nominal task declares success within a five-centimeter sphere. Radius changes only this threshold. Offset adds the specified displacement to the goal center along the push direction when measuring terminal success. Swap mixes the two physical command responses independently at the specified rate. Progress changes the threshold for the initial report. Flip independently reverses that report before the controller acts. The model is unchanged. The offset tests a reporting mismatch. Neither the model nor the supervisor sees the offset. No physical robot data enter this screen.

\begin{center}
\captionof{table}{Exploratory conditions, grouped by the mechanism changed. Entries are percentages over 384 common scenes. Gap is $V-C$. The largest observed gap for the goal-dependent rule motivated a fresh validation.}\label{tab:screen}
\smallskip\setlength{\tabcolsep}{4.5pt}
\begin{tabular}{@{}lrrrrrrrrr@{}}
\toprule
& &\multicolumn{4}{c}{Goal-dependent supervisor}&\multicolumn{4}{c}{Fair commands}\\
\cmidrule(lr){3-6}\cmidrule(lr){7-10}
Change&Value&$R$&$C$&$V$&Gap&$R$&$C$&$V$&Gap\\
\midrule
Nominal & -- & 8.58 & 8.64 & 9.10 & 0.46 & 7.71 & 7.81 & 8.49 & 0.68 \\
Radius (cm) & 2 & 32.66 & 32.95 & 34.25 & 1.30 & 25.56 & 26.40 & 28.13 & 1.73 \\
Radius (cm) & 3 & 24.61 & 24.75 & 25.98 & 1.23 & 19.68 & 20.20 & 21.85 & 1.66 \\
Radius (cm) & 4 & 14.33 & 14.41 & 15.20 & 0.80 & 11.95 & 12.11 & 13.29 & 1.17 \\
Radius (cm) & 6 & 15.63 & 15.70 & 16.73 & 1.03 & 13.20 & 13.34 & 14.72 & 1.38 \\
Radius (cm) & 7 & 24.21 & 24.48 & 26.36 & 1.88 & 20.46 & 20.94 & 23.37 & 2.43 \\
Radius (cm) & 8 & 29.40 & 30.09 & 32.41 & 2.32 & 26.20 & 27.12 & 30.37 & 3.25 \\
Offset (cm) & -4 & 31.14 & 32.41 & 35.10 & 2.69 & 30.69 & 32.71 & 36.43 & 3.72 \\
Offset (cm) & -2 & 23.18 & 23.41 & 25.22 & 1.81 & 19.51 & 20.20 & 22.46 & 2.25 \\
Offset (cm) & 2 & 23.01 & 23.06 & 24.18 & 1.12 & 16.90 & 17.07 & 18.71 & 1.63 \\
Offset (cm) & 4 & 35.38 & 35.66 & 36.86 & 1.20 & 25.86 & 26.30 & 28.07 & 1.77 \\
Swap (\%) & 25 & 11.01 & 11.11 & 11.77 & 0.66 & 10.78 & 10.94 & 11.96 & 1.01 \\
Swap (\%) & 50 & 18.20 & 18.48 & 19.54 & 1.06 & 17.59 & 18.25 & 19.93 & 1.68 \\
Swap (\%) & 75 & 26.64 & 27.31 & 28.78 & 1.48 & 25.44 & 26.79 & 29.21 & 2.42 \\
Swap (\%) & 100 & 35.60 & 36.83 & 38.65 & 1.82 & 33.70 & 36.08 & 39.09 & 3.01 \\
Progress (cm) & 3 & 24.33 & 24.50 & 25.16 & 0.66 & 23.87 & 24.01 & 25.03 & 1.01 \\
Progress (cm) & 4 & 13.86 & 13.98 & 14.63 & 0.65 & 13.21 & 13.31 & 14.32 & 1.01 \\
Progress (cm) & 6 & 14.22 & 14.25 & 15.45 & 1.20 & 13.56 & 13.67 & 15.26 & 1.59 \\
Progress (cm) & 7 & 23.11 & 23.20 & 24.32 & 1.12 & 22.71 & 22.94 & 24.32 & 1.37 \\
Flip (\%) & 10 & 8.24 & 8.31 & 8.76 & 0.45 & 7.57 & 7.66 & 8.33 & 0.66 \\
Flip (\%) & 25 & 10.00 & 10.09 & 10.63 & 0.54 & 9.54 & 9.69 & 10.47 & 0.78 \\
Flip (\%) & 50 & 16.41 & 16.50 & 17.48 & 0.99 & 15.94 & 16.11 & 17.63 & 1.52 \\
Flip (\%) & 75 & 24.01 & 24.21 & 25.53 & 1.32 & 23.39 & 23.69 & 25.91 & 2.21 \\
Flip (\%) & 100 & 31.90 & 32.42 & 33.87 & 1.45 & 31.14 & 31.93 & 34.44 & 2.51 \\

\bottomrule
\end{tabular}
\end{center}

\subsection{A held-out test after selection}
Before collecting a new sample we specified a comparison of the logged-probability lower bound with an independent upper bound on $C$. The design is uniform over a continuous three-dimensional scene domain. This matters because the alternatives may vary arbitrarily across scenes even where the fitted audit uses smooth features. A claim that all admissible systems follow this simulator family would change the limit. We use the simulator to know the answer in this validation, with no such restriction in the audit's honesty requirement.

At seed 921518367 generate 16,384 new reference scenes, a 32,768-run pilot, and 131,072 validation scenes. Enumerate all 18 strength--command paths per reference scene. In validation simulate a first run at every scene and an independent second run at the final 65,536 scenes. A single method uses 163,840 trajectories including fitting. The total across the shared bank is 524,288 trajectories plus 77 verification replays. The two terminal measurements are calculated from the same motions. For each one, fit the same audit ensemble with base seed 921518657. The event compares the fitted and frozen observation kernels on each leaf. No reference scene enters any fitted audit or model price.

\heading{Reference upper bound.}
At each reference scene recover the exact conditional law $z$ from the 18 evaluations and the known assignment rule. Solve \eqref{eq:clampLP}. To obtain a feasible upper value $U_i$, remove negative allocation entries and inconsistent cells, normalize allocations at each path and multiply by its real mass. For a zero normalizer distribute uniformly over consistent strategies. Compute the resulting cost, bounded by one. For a lower value recheck the signed supporting score against all four pure strategies by \eqref{eq:signed} and subtract the positive part of its worst violation. The largest numerical gap between the two costs was below $1.1\times10^{-7}$ over the two measurement rules. For $m$ iid reference scenes and sample variance $s_U^2$ with divisor $m-1$, report
\begin{equation}
 C^+=\min\left(1,\bar U+\sqrt{2s_U^2\log(2/\rho)/m}
          +\frac{7\log(2/\rho)}{3(m-1)}+10^{-7}\right).
 \label{eq:reference}
\end{equation}
Since $C\le\E U_i$, this has failure probability at most $\rho$ by \citet[Theorem~4]{maurerPontil2009variance}. We use an outward numerical margin of $10^{-7}$ here and on the validation endpoint. Computations use floating point, with feasibility and solver checks, without a formal rounding-error guarantee.

\heading{Interpreting $L>C^+$.}
Use $\rho=.025$ for \eqref{eq:reference} and $.025$ validation risk for the fixed primary score. With probability at least $.95$, $C\le C^+$ and the measured lower endpoint is at most the mean score and hence at most $V$, whenever the endpoint is positive. If the endpoint exceeds $C^+$, even its lower estimate exceeds what an ordinary-log procedure can reliably establish. Theorem~\ref{th:pair} bounds the probability of exceeding $C$ for any such procedure at any fixed sample size. It does not require every realized ordinary bound to lie below $C$. The reference calculation has privileged access and is separate from the proposed auditor.

\begin{center}
\captionof{table}{The shifted-goal comparison. Ref.\ is the mean score integrated over the reference scenes and Raw is the validation mean. L is an individual 97.5\% lower endpoint. All columns are in percent. The primary test is the conditional likelihood ratio under the shift.}\label{tab:offset}
\smallskip
\begin{tabular}{@{}lrrrrrr@{}}
\toprule
&\multicolumn{3}{c}{Nominal}&\multicolumn{3}{c}{Offset of $-4$ cm}\\
\cmidrule(lr){2-4}\cmidrule(lr){5-7}
Method&Ref.&Raw&L&Ref.&Raw&L\\
\midrule
Best controller fit $R$ & 5.75 & 5.89 & 5.47 & 30.79 & 30.86 & 30.44 \\
Recorded start $C$ & 5.81 & 5.93 & 5.51 & 32.03 & 32.04 & 31.62 \\
Independent pair & 6.00 & 6.26 & 5.75 & 34.68 & 34.50 & 33.94 \\
Full overlap penalty & 5.07 & 5.24 & 4.77 & 33.42 & 33.49 & 33.06 \\
Clipped event & 5.51 & 5.66 & 5.20 & 33.72 & 33.79 & 33.36 \\
Linear adjustment & 6.02 & 6.19 & 5.72 & 34.30 & 34.37 & 33.95 \\
Conditional likelihood ratio & 6.03 & 6.19 & 5.73 & 34.43 & 34.50 & 34.07 \\
Known policy & 6.05 & 6.22 & 5.75 & 34.75 & 34.83 & 34.40 \\

\bottomrule
\end{tabular}
\end{center}

The nominal values of $(R,C,V)$ were $(.08725,.08796,.09272)$, with Monte Carlo standard error $.000038$ for $V-C$. Under the shift they were $(.31250,.32542,.35310)$ with standard error $.000118$ for $V-C$. In the shifted case the primary lower endpoint $.34074$ exceeded $C^+=.32860$. At nominal calibration the same comparison was $.05730$ against $.08942$. The experiment was designed to find a separation under stress. It provides no frequency estimate for such failures in service.

\heading{Independent numerical formulations.}
An additional implementation used maximum overlap with auxiliary variables and an interior-point solver for the reference allocation. It recomputed the candidate in double precision and constructed the conditional allocation by a direct ordered loop at the single visited report. The largest difference between corresponding reference costs was $1.12\times10^{-7}$ or less. Validation scores matched within $10^{-12}$. Using only Hoeffding inequalities with ranges $1$ for reference costs and $2$ for the primary scores gives $.33747$ against $.33603$ under the shift. A separate sensitivity using $.05/18$ for the 16 audit endpoints and two upper limits gives $.34006$ for logging, $.33832$ for pairs and $.32949$ for the reference upper bound under the shift. All these checks use the same observations.

\pa
\section{One additional bit per run in FetchPush}\label{app:bitstudy}
\subsection{Exploration on the preceding trajectories}
After examining the shifted-goal results in Appendix~\ref{app:offset}, we applied the comparison protocol to the already collected probabilities in their original order. This is retrospective. At the $-4$ cm offset the geometric schedule of Theorem~\ref{th:sweep} gave a lower bound of $.33260$. A linear grid and a geometric grid with first positive point $.05$, each with surrogate probabilities clipped to $[.05,.95]$, gave $.33359$ and $.33386$. The price changes with the surrogate. The one-bit interval benchmark below gave $.26285$. The corresponding full-probability conditional allocation gave $.34074$. All five use individual risk $.025$. The results on this bank cannot validate choices made after seeing it.

\subsection{Decoding a fixed comparison}
For the binary action, store the bin containing $\theta=\pi(1\mid X,O)$ in a uniform partition of $[0,1]$ into $2^b$ intervals. Store this bin before seeing the command. For an interval $[l,r]$ solve \eqref{eq:allocate} with two upper constraints, one for each endpoint, and the midpoint in the pilot objective. For fixed $g$, the conditional price is affine in $\theta$, so these two constraints control every row in the interval. This guarantees the same conditional upper price as in the full-row method. Using a potentially different message for different realizations of an action from the same row would need a different argument.

We solve the two-constraint program exactly up to floating-point error. Let $c_0,c_1$ be the conditional prices at the two actions. For fixed $c_a$, allocate to the larger likelihood ratio first. The two possible outcomes yield a piecewise linear gain with one interior breakpoint per action. On each resulting rectangle the objective is linear. Check the corners, intersections of each price constraint with the grid lines and the intersection $c_0=c_1=d_o$ of the two price lines. Both prices can be taken nonnegative. We verified the solutions against 500 independently solved random linear programs. This is a comparison with a particular valid pilot-based method and fixed binning, with no finite-sample optimality claim over all $b$-bit protocols.

\subsection{New collection after choosing the protocol}
For a second simulation, we fixed the protocol and analysis before generating any new sample. The primary comparison is the index-dependent bit versus a reference upper bound on $C$ at the earlier $-4$ cm mismatch. Other outcomes were specified as sensitivity checks. We reused the trained world model and policy family. All reference, pilot and validation scenes are new. The earlier simulations motivated this particular test and determine what conclusions can be generalized.

Generate 32,768 reference scenes, 65,536 pilot scenes and $n=262{,}144$ validation scenes at seed 37081095. Enumerating every reference response and taking only one trajectory at every other scene costs 917,504 simulated trajectories. There are 96 additional deterministic verification runs. The plant measures success at three locations, the nominal goal, 3 cm nearer and 4 cm nearer. This yields three outcomes from each final state without changing either the dynamics or the action selection. These outcomes share the same motions. The nominal, $-3$ cm and $-4$ cm tasks are analyzed separately with their own pilot fits, all using seed 37081385 and the original optimizer. Only the appropriate success bit enters a given fit.

\heading{Input separation.}
At collection the controller evaluates the issued probability. The logging program assigns a single threshold in validation order according to Theorem~\ref{th:sweep}. Each validation record supplied to the bit procedure consists of the three scene coordinates, ordinary progress, command and outcome fields, and one comparison bit. The order supplies the index. Pilot records have no additional bit. A separate file contains policy probabilities for the competing methods, and another contains the reference enumeration. The standalone program \texttt{only\_bit.py} takes the ordinary record file and three frozen candidate weight files. It imports no simulator or project code. It computes all three lower bounds before comparison with any reference data. These checks document the inputs to the estimators. They offer no privacy guarantee. The reproduction archive also contains the generator and the auxiliary comparison data.

\heading{Confidence and comparisons.}
The bit procedure uses $a=1/n$, the unmodified fitted surrogate from the shared pilot, the full model price and the bound in Appendix~\ref{app:sweep} with a $10^{-9}$ range guard. Use the nine stakes in Appendix~\ref{app:compute}. The uncertainty calculation uses independent scores of different means. The reference upper bound uses \eqref{eq:reference}. The two individual risks are $.025$. We also examine a separate simultaneous allocation of $.05/48$ across 33 lower bounds for the eleven methods at three offsets and twelve one-sided reference quantities (lower bounds for $R,C,V$ and an upper bound for $C$ at each offset). The remaining sides in the data tables are descriptive. All methods in this comparison use 327,680 environment trajectories including fitting. The three measurement targets do not multiply the physical cost.

\begin{center}
\captionof{table}{New comparison-bit experiment. All entries are percentages. Each group gives validation mean, lower endpoint at individual risk $.025$ and lower endpoint at $.05/48$. Fixed rows give the number of bits per pre-command bin label. The scheduled procedure uses one stored comparison in addition to the indexed ordinary trajectory.}\label{tab:bitstudy}
\smallskip
\setlength{\tabcolsep}{3.8pt}
\begin{tabular}{@{}lrrrrrrrrr@{}}
\toprule
&\multicolumn{3}{c}{Nominal goal}&\multicolumn{3}{c}{$-3$ cm}&\multicolumn{3}{c}{$-4$ cm}\\
\cmidrule(lr){2-4}\cmidrule(lr){5-7}\cmidrule(lr){8-10}
Method&Mean&Lower&All&Mean&Lower&All&Mean&Lower&All\\
\midrule
Best controller fit $R$ & 5.91 & 5.61 & 5.53 & 27.88 & 27.58 & 27.50 & 30.69 & 30.39 & 30.31 \\
Recorded start $C$ & 5.99 & 5.69 & 5.61 & 28.56 & 28.26 & 28.18 & 31.93 & 31.62 & 31.55 \\
Fixed 1 & 5.45 & 5.16 & 5.10 & 24.13 & 23.87 & 23.82 & 26.36 & 26.11 & 26.06 \\
Fixed 2 & 5.47 & 5.18 & 5.11 & 26.00 & 25.72 & 25.65 & 29.06 & 28.78 & 28.73 \\
Fixed 3 & 5.50 & 5.21 & 5.14 & 27.74 & 27.44 & 27.36 & 31.20 & 30.90 & 30.84 \\
Fixed 4 & 5.67 & 5.37 & 5.29 & 29.21 & 28.90 & 28.81 & 32.85 & 32.55 & 32.47 \\
Fixed 6 & 5.97 & 5.65 & 5.56 & 30.45 & 30.13 & 30.04 & 34.20 & 33.89 & 33.81 \\
Fixed 8 & 6.11 & 5.79 & 5.69 & 30.74 & 30.42 & 30.33 & 34.50 & 34.20 & 34.12 \\
\textbf{Scheduled 1} & 5.80 & 5.44 & 5.37 & 30.16 & 29.78 & 29.70 & 34.12 & 33.77 & 33.69 \\
Probability, clipped & 5.79 & 5.47 & 5.37 & 30.19 & 29.88 & 29.78 & 34.13 & 33.83 & 33.75 \\
Probability, allocated & 6.16 & 5.83 & 5.74 & 30.82 & 30.50 & 30.41 & 34.59 & 34.28 & 34.20 \\

\bottomrule
\end{tabular}
\end{center}

\heading{Reference values and decisions.}
The three reference estimates of $(R,C,V)$ in percent are $(8.82,8.89,9.36)$ at the nominal goal, $(28.33,29.06,31.53)$ at $-3$ cm and $(31.18,32.48,35.27)$ at $-4$ cm. The upper endpoints for $C$ are $8.98,29.27,32.69$ at risk $.025$, and $9.02,29.35,32.77$ at $.05/48$.

For the primary comparison, the bit lower endpoint exceeds the upper endpoint on the ordinary limit by $1.08$ percentage points before rounding. It also rules out $V\le1/3$, a threshold motivated by the earlier sample. With simultaneous correction the separation remains $0.92$ points. At $-3$ cm the corrected separation falls to $0.35$ points. At the nominal goal the bit falls short by over three points. These are conditional results for this learned model, this policy and this task. They show that a separation is attainable without access to the real controller during the audit. They do not measure how often deployments have such a gap.

\subsection{A stronger fixed comparison and a change of surrogate}\label{app:band}
The original fixed one-bit bin is an unusually weak control. On these data the statement $\pi(1\mid X,O)>.5$ coincides exactly with $O=0$. This follows from the range of the original policy and holds on every validation record. A valid procedure that assumes only the indicated interval can still use the message to constrain alternative worlds. At this law it makes little distinction among the rows with a given report. We therefore examine a different common bit. All analyses in this subsection and the next use the same sample after inspecting the results. They are exploratory.

Regress the pilot commands on an intercept, the three centered and rescaled scene coordinates, and $O$ by ordinary least squares. Clip predictions to $[10^{-5},1-10^{-5}]$ for this comparison. A coarse alternative uses the mean command within each report. Keep the original neural event, substituting each surrogate in the price and correction. The recorded schedule can be reused for this change. For the fixed comparison, use the separately stored comparator probabilities to reconstruct the pre-command flag
\[
               B=\ind\{|\pi(1\mid X,O)-\gamma(1\mid X,O)|>.01\}.
\]
This logger requires the chosen fitted policy before the validation commands, a different timing assumption. Replacing that policy generally changes the flag itself.

For a report $o$ and hypothetical command-one probability $v$, let $c_o(v)$ be the conditional model expectation of the event. Put $d_o=c_o(\gamma(1\mid X,o))$. When the bit is zero take $I$ to be the indicated band intersected with $[0,1]$. Otherwise use $I=[0,1]$. Multiply the event on the logged path by
$\min(1,d_o/\max_{v\in I}c_o(v))$, taking multiplier one at zero denominator. Use the endpoints of $I$ for this maximum by affinity. The multiplier ensures conditional model expectation at most $d_o$ for every compatible row. Subtract $\sum_o q(o\mid X)d_o$ as usual.

\pa
\begin{center}
\captionof{table}{Effects of changing the surrogate on the same data. Individual lower endpoints in percent at risk $.025$. Bands are reconstructed from the comparator file. The last column counts band violations in the $-4$ cm study.}\label{tab:band}
\smallskip
\begin{tabular}{@{}llrrrr@{}}
\toprule
Surrogate&Message&Nominal&$-3$ cm&$-4$ cm&Violations\\
\midrule
Neural & Indexed & 5.44 & 29.78 & 33.77 & --- \\
Neural & Pilot band & 4.00 & 22.90 & 29.48 & 53,159 \\
Linear & Indexed & 5.67 & 30.59 & 34.32 & --- \\
Linear & Pilot band & 5.57 & 30.08 & 33.73 & 0 \\
Coarse & Indexed & 0.05 & 23.17 & 25.96 & --- \\
Coarse & Pilot band & 0 & 12.01 & 13.63 & 249,158 \\

\bottomrule
\end{tabular}
\end{center}

The linear regression is well matched to this policy. At $-4$ cm the band nearly matches the original indexed procedure with its neural surrogate. Reusing the existing indexed bits with the linear policy improves the lower bound further. These experiments provide no general dominance result. Whenever a suitable pilot is available before logging, a tailored bit is a serious alternative.

\heading{Few checks with a tailored flag.}
Use the score assuming no violation at every position. On a violation this score can exceed the valid score by at most one. Subtract the one-sided exact binomial upper confidence endpoint for the violation probability, using the first $k$ positions. Split risk $.025$ equally. With the linear policy at $-4$ cm the bounds for $k=256,512,4096$ are $.32013,.32858,.33603$. For comparison, retrospective application of the rounded procedure to the first 4,096 comparator probabilities with surrogate clipping to $[.05,.95]$ gives $.31243$ on a uniform grid and $.33686$ for $t_i=.01(101^{i/k}-1)$. These results informed the new grid in Appendix~\ref{app:budgetstudy}. No claim here uses retrospective flag generation as an independent validation.

\subsection{Cost of following the simulated decision}\label{app:decisions}
On the 32,768 reference scenes, sum over hidden strengths before selecting any action. For response probability mass $p(o,y\mid x,a)$ write $v(x,o,a)=p(o,1\mid x,a)$. For any deterministic command rule $d$ its success probability at $x$ is $\sum_o v(x,o,d(x,o))$. Compare the command maximizing this quantity at each report with the command maximizing the corresponding model probability. Ties take command zero. Both have exactly the information $(X,O)$. The reference knows the motion law but cannot use the hidden strength when choosing a command.

\begin{center}
\captionof{table}{Success rates and the effect of choosing a command from the model, in percent. The first two columns use the original stochastic controller. The last four concern a separate decision evaluation. The standard error (SE) of the success loss uses the paired scene differences.}\label{tab:decision}
\smallskip
\begin{tabular}{@{}lrrrrrr@{}}
\toprule
Goal&Predicted&Actual&Model choice&Best choice&Loss&SE\\
\midrule
Nominal & 41.768 & 42.304 & 53.934 & 54.808 & 0.874 & 0.018 \\
$-3$ cm & 41.768 & 67.335 & 70.540 & 77.654 & 7.114 & 0.049 \\
$-4$ cm & 41.768 & 69.164 & 69.083 & 78.058 & 8.975 & 0.058 \\

\bottomrule
\end{tabular}
\end{center}
The nominal goal has a small decision loss. At $-4$ cm success under the actual supervisor is substantially higher than predicted, but the model's greedy rule still leaves almost nine points of success unrealized. These quantities require the reference experiment. A lower bound on trajectory TV by itself implies neither a particular success discrepancy nor this loss in decision quality.

\pa
\section{Controller budgets in FetchPush}\label{app:budgetstudy}

\subsection{Design and isolation}
We fixed the primary test and the family of budget checks before collecting a new sample. The new sample tests a selected discrepancy in a favorable policy family. It cannot measure the prevalence of such discrepancies. We kept the world model trained in Appendix~\ref{app:sim}, the three measurement rules, the uniform distribution over hidden strengths and the same scene distribution. Let $s_1,s_2,s_3$ be the normalized coordinates in $[-1,1]$. The probability of continuing, given progress report $O$, is one of
\[
   .74-.48O+.20s_3,\qquad
   .68-.36O+.075s_3+.18s_1s_2.
\]
The first policy repeats the preceding supervisor with independent data. The second changes the policy and makes an additive fit misspecified. Since both the functional form and the gap change, the comparison cannot isolate the effect of policy class.

For each policy we simulated 65,536 pilot and 262,144 validation runs. The validation log has exactly 4,096 additional bits at its first 4,096 records, a fraction $1/64$. A separate bank of 16,384 scenes enumerates all 18 responses per scene, shared between policies. Total cost is 950,272 simulated trajectories, plus 144 deterministic replay checks. The three goals use the same motion and action. NumPy SeedSequence uses $812729764$ and indices $0,1,2$ for the independent banks. We checked the absence of repeated scene vectors across these banks and the earlier simulation samples.

\heading{The fixed comparison.}
With $K=4096$ and $b_0=K/16$, define $t_i=.05i/b_0$ for $i\le b_0$ and $t_i=.05(1/.05)^{(i-b_0)/(K-b_0)}$ afterwards. Save $\ind\{D_i>t_{i-1}\}$ for $1\le i\le K$. The minimum positive \emph{surrogate} action probability is $.05$, fixed by clipping at evaluation. The initial linear segment keeps the theoretical mesh order and does not assume any lower bound on the actual policy. For a smaller nested budget $k$ keep positions $1+jK/k$ for $0\le j<k$, using grid endpoints $t_{jK/k}$ for $0\le j\le k$. Every retained record has exactly the corresponding left threshold. The ordinary score uses all validation runs in every comparison.

\heading{Inputs to the audit.}
For each population a separate directory contains the pilot and validation records (scene, report, action, three success indicators and the ordered bit vector), the three candidate network weight files and the two evaluation scripts. Python runs in isolated import mode. The scoring code reads no generator, supervisor parameters, reference scenes, latent strengths or comparator files. We isolated the scoring code to prevent accidental access to these files. We first fit the event by the three-member training procedure in Appendix~\ref{app:sim}, with base seeds $812730054$ and $812730055$ respectively. For each measurement rule use only its own success indicator. Set $f=\ind\{\widehat p>q\}$ using the products of fitted observation probabilities. Controller probabilities cancel when comparing the two laws under a common positive policy.

We compared the neural action estimate with ordinary least squares on $1,s_1,s_2,s_3,O$ and with the same regression including $s_1s_2$. We fitted each on the ordinary pilot alone and clipped the estimates to $[.05,.95]$. The activation and event use the same fitted pilot throughout a budget series. We separately checked every bit against the supervisor formula \emph{after} writing the isolated estimates and recomputed the base, correction and limits using a second implementation.

\heading{Confidence.}
For total risk $\rho$ spend $\rho/2$ on the ordinary score using the nine fixed positive stakes of Appendix~\ref{app:compute}. For the charges use \eqref{eq:negative} at risk $\rho/2$ with stakes $.10,.25,.50,.75,.95,.9999$ divided by the maximum charge bound in Appendix~\ref{app:budget}, evaluated at minimum product $.05$ with $10^{-9}$ added. The ordinary lower bound uses an outward numerical guard of $10^{-7}$. Its truncation at zero before subtracting a nonnegative charge leaves the final positive part unchanged. This implements a finite-sample test. The proof of the precision rate uses other confidence choices discussed below.

\subsection{Individual decisions and simultaneous sensitivity}
The primary comparison is the $-4$ cm task under the original policy with the linear audit and $k=4096$. Compare its lower endpoint at $\rho=.025$ to the independent upper confidence bound $C^+$ from a feasible split at risk $.025$ using \eqref{eq:reference}. The two inequalities hold jointly with probability at least $.95$. For a separate simultaneous analysis take $\rho=.05/96$ per endpoint across the 90 lower endpoints (two policies, three goals, three fits, five budgets) and six reference upper endpoints. This correction allows dependence across goals, fits, budgets and the shared reference. Exact within-scene enumeration removes uncertainty about the discrete responses conditional on the scene. Scene averages still have sampling error. We compute the upper bounds from feasible costs because the solver reports its optimum in floating point.

\begin{center}
\captionof{table}{New reference sample. All entries are percentages. Split gives the mean feasible cost. The first $C^+$ column is for the primary comparison and All uses risk $.05/96$. Pred.\ and Actual use the supervisor. Loss and SE are for the decision calculation in Appendix~\ref{app:decisions}.}\label{tab:newref}
\smallskip
\setlength{\tabcolsep}{3.3pt}
\begin{tabular}{@{}llrrrrrrrrrr@{}}
\toprule
Policy&Goal&$R$&$C$&Split&$V$&$C^+$&All&Pred.&Actual&Loss&SE\\
\midrule
Linear & Nominal & 8.80 & 8.87 & 8.87 & 9.34 & 9.02 & 9.10 & 41.81 & 42.32 & 0.84 & 0.024 \\
Linear & $-3$ cm & 28.31 & 29.04 & 29.04 & 31.49 & 29.35 & 29.50 & 41.81 & 67.30 & 7.17 & 0.069 \\
Linear & $-4$ cm & 31.18 & 32.48 & 32.48 & 35.24 & 32.80 & 32.95 & 41.81 & 69.18 & 8.95 & 0.081 \\
Interaction & Nominal & 8.50 & 8.59 & 8.59 & 9.14 & 8.73 & 8.82 & 40.03 & 40.37 & 0.84 & 0.024 \\
Interaction & $-3$ cm & 27.19 & 28.13 & 28.13 & 30.78 & 28.41 & 28.54 & 40.03 & 63.50 & 7.17 & 0.069 \\
Interaction & $-4$ cm & 30.52 & 32.08 & 32.08 & 35.19 & 32.36 & 32.50 & 40.03 & 65.63 & 8.95 & 0.081 \\

\bottomrule
\end{tabular}
\end{center}

\begin{center}
\captionof{table}{Lower bounds by number of marked trajectories, in percent. Each endpoint spends individual risk $.025$. Only the original linear controller with linear fit, $-4$ cm and 4,096 bits is primary. The last column is the upper endpoint on the ordinary-log limit. The full simultaneous results are in the accompanying numerical tables.}\label{tab:newall}
\smallskip
\begin{tabular}{@{}lllrrrrrr@{}}
\toprule
Controller&Goal&Fitted rule&256&512&1,024&2,048&4,096&$C^+$\\
\midrule
Linear & Nominal & Linear & 0 & 1.74 & 3.73 & 4.19 & 4.78 & 9.02 \\
Linear & Nominal & Interaction & 0 & 1.74 & 3.73 & 4.19 & 4.78 & 9.02 \\
Linear & Nominal & Neural & 0 & 0 & 1.93 & 2.98 & 4.06 & 9.02 \\
Linear & $-3$ cm & Linear & 22.50 & 26.45 & 28.46 & 29.47 & 29.71 & 29.35 \\
Linear & $-3$ cm & Interaction & 22.50 & 26.46 & 28.46 & 29.47 & 29.71 & 29.35 \\
Linear & $-3$ cm & Neural & 22.38 & 26.34 & 28.35 & 28.47 & 29.14 & 29.35 \\
Linear & $-4$ cm & Linear & 26.08 & 30.06 & 32.07 & 33.09 & 33.32 & 32.80 \\
Linear & $-4$ cm & Interaction & 26.08 & 30.06 & 32.07 & 33.09 & 33.32 & 32.80 \\
Linear & $-4$ cm & Neural & 26.04 & 30.01 & 31.01 & 31.31 & 32.01 & 32.80 \\
Interaction & Nominal & Linear & 0 & 0 & 0.13 & 0.81 & 1.53 & 8.73 \\
Interaction & Nominal & Interaction & 0 & 1.60 & 3.58 & 4.58 & 4.81 & 8.73 \\
Interaction & Nominal & Neural & 0 & 1.72 & 2.81 & 3.85 & 4.35 & 8.73 \\
Interaction & $-3$ cm & Linear & 21.56 & 23.64 & 24.47 & 24.86 & 25.25 & 28.41 \\
Interaction & $-3$ cm & Interaction & 21.72 & 25.68 & 27.69 & 28.70 & 29.20 & 28.41 \\
Interaction & $-3$ cm & Neural & 21.88 & 25.84 & 26.92 & 27.99 & 28.10 & 28.41 \\
Interaction & $-4$ cm & Linear & 26.06 & 28.16 & 28.99 & 28.98 & 29.29 & 32.36 \\
Interaction & $-4$ cm & Interaction & 26.21 & 30.18 & 32.20 & 33.21 & 33.72 & 32.36 \\
Interaction & $-4$ cm & Neural & 26.16 & 30.14 & 31.23 & 31.48 & 32.05 & 32.36 \\

\bottomrule
\end{tabular}
\end{center}

\subsection{Sources of error in the fitted score}
After the isolated scores were complete, we evaluated \eqref{eq:exactloss} with the separate reference. We refit the pilots from identical seeds, checked their predictions and event decisions against the saved validation outputs, then used the fits on the independent scenes. This is a privileged diagnostic conditional on the fitted policies and event. The three losses integrate the expected score over all threshold positions. No ordering of the reference scenes relative to the thresholds is needed. The residual is the difference between the estimated population score and the realized lower endpoint. It combines confidence penalties with validation and reference sampling noise, and can have either sign. The recorded standard errors in the supplementary CSVs describe scene sampling only.

\pa
\begin{center}
\captionof{table}{Shortfall at 4,096 checks in percentage points. Event, Policy and Grid are the nonnegative terms in \eqref{eq:exactloss}. Score estimates $J_f$. Lower is the individual $.025$ endpoint. Resid.\ is Score minus Lower.}\label{tab:budgetloss}
\smallskip
\setlength{\tabcolsep}{3.5pt}
\begin{tabular}{@{}lllrrrrrrr@{}}
\toprule
Controller&Goal&Fit&$V$&Event&Policy&Grid&Score&Lower&Resid.\\
\midrule
Linear & Nominal & Linear & 9.344 & 3.220 & 0.120 & 0.021 & 5.983 & 4.782 & 1.201 \\
Linear & Nominal & Interaction & 9.344 & 3.219 & 0.120 & 0.021 & 5.983 & 4.782 & 1.201 \\
Linear & Nominal & Neural & 9.344 & 3.194 & 0.665 & 0.021 & 5.464 & 4.061 & 1.403 \\
Linear & $-4$ cm & Linear & 35.244 & 0.577 & 0.193 & 0.029 & 34.446 & 33.325 & 1.121 \\
Linear & $-4$ cm & Interaction & 35.244 & 0.577 & 0.193 & 0.029 & 34.446 & 33.325 & 1.121 \\
Linear & $-4$ cm & Neural & 35.244 & 0.572 & 0.863 & 0.028 & 33.781 & 32.008 & 1.773 \\
Interaction & Nominal & Linear & 9.139 & 3.072 & 2.310 & 0.020 & 3.737 & 1.525 & 2.212 \\
Interaction & Nominal & Interaction & 9.139 & 3.162 & 0.141 & 0.021 & 5.815 & 4.809 & 1.006 \\
Interaction & Nominal & Neural & 9.139 & 3.132 & 0.534 & 0.020 & 5.453 & 4.352 & 1.101 \\
Interaction & $-4$ cm & Linear & 35.193 & 0.527 & 3.472 & 0.027 & 31.166 & 29.288 & 1.878 \\
Interaction & $-4$ cm & Interaction & 35.193 & 0.551 & 0.224 & 0.028 & 34.389 & 33.720 & 0.669 \\
Interaction & $-4$ cm & Neural & 35.193 & 0.551 & 0.871 & 0.028 & 33.743 & 32.047 & 1.695 \\

\bottomrule
\end{tabular}
\end{center}

\subsection{Sensitivity to the confidence method}
The positive-stake test is valid but a fixed finite grid of strictly positive stakes can be conservative even at large sample size. For nonconstant $A$ and fixed $\lambda>0$, Jensen gives
\[
       [\exp\{\E\log(1+\lambda A)\}-1]/\lambda < \E A .
\]
Taking the maximum over finitely many such stakes preserves strict inequality. Thus the implemented lower bound need not attain the asymptotic rates. The column labeled Gap below plugs the empirical distribution of $A$ into this difference at the best of the nine stakes, omitting confidence penalties and floating-point guards. This estimates neither the rate nor the population error of the fitted model.

For a direct check, replace the ordinary endpoint by
$\overline A-\sqrt{2\log(2/\rho)/m}$.
The hybrid retains the six reverse stakes. The simple procedure uses the sole reverse stake $1/(2b)$ as in Corollary~\ref{cor:oracle}. Both retain the outward guard for the numerical experiment. All evaluations use the original recorded bits and fitted scores, with total risk $.025$ per lower bound. These are sensitivity analyses. They do not replace the primary procedure.

\begin{center}
\captionof{table}{Ordinary Jensen gap and three lower endpoints, in percentage points, at $k=4096$. The confidence procedure changes. The learned event, fitted policy and observations stay fixed.}\label{tab:budgetrate}
\smallskip
\begin{tabular}{@{}lllrrrr@{}}
\toprule
Controller&Goal&Fit&Gap&Original&Hybrid&Simple\\
\midrule
Linear & Nominal & Linear & 0.068 & 4.782 & 4.549 & 4.579 \\
Linear & Nominal & Interaction & 0.068 & 4.782 & 4.549 & 4.579 \\
Linear & Nominal & Neural & 0.068 & 4.061 & 3.829 & 4.019 \\
Linear & $-4$ cm & Linear & 0.059 & 33.325 & 33.075 & 33.035 \\
Linear & $-4$ cm & Interaction & 0.059 & 33.325 & 33.075 & 33.035 \\
Linear & $-4$ cm & Neural & 0.059 & 32.008 & 31.759 & 32.037 \\
Interaction & Nominal & Linear & 0.068 & 1.525 & 1.293 & 1.571 \\
Interaction & Nominal & Interaction & 0.068 & 4.809 & 4.577 & 4.535 \\
Interaction & Nominal & Neural & 0.068 & 4.352 & 4.119 & 4.244 \\
Interaction & $-4$ cm & Linear & 0.060 & 29.288 & 29.040 & 29.317 \\
Interaction & $-4$ cm & Interaction & 0.060 & 33.720 & 33.471 & 33.270 \\
Interaction & $-4$ cm & Neural & 0.060 & 32.047 & 31.798 & 32.077 \\

\bottomrule
\end{tabular}
\end{center}

\pa
\subsection{Alternative ways to spend 4,096 controller checks}\label{app:controls}
These are retrospective reconstructions from the supervisor formula for the same 4,096 trajectories, performed after computing the primary results. They compare access rules at the same number of queried starts. An exact probability contains more information than a bit and can always recover the indexed comparison. Neither reconstructed message enters the reported indexed test.

\heading{Full issued probability.}
Use $f-c$ on the ordinary paths and charge $f(1-G/D)_+$ on the marked paths. This is the unrounded clipping argument of Section~\ref{sec:implementation}. A full local policy table might allow a better procedure.

\heading{Flag fitted before logging.}
As in Appendix~\ref{app:band}, a pilot choice $\gamma_0$ determines the flag $B$ for leaving a band of half-width $.01$ around the command-one probability. Allow another evaluation fit $\gamma$ to determine $d_o$ and the model price $c$. Keep the band centered on the original $\gamma_0$. Let $s_{\rm in}$ and $s_{\rm all}$ be the multipliers for the original interval and $[0,1]$. The ordinary term is $s_{\rm in}f-c$. The correction on the checked paths is $B(s_{\rm in}-s_{\rm all})f$. This estimates the actual nonnegative loss from using the flag. The correction never exceeds one. Both methods use the same risk split, nine ordinary stakes and six reverse stakes as the indexed method, now with correction cap one. A flag can be reused for a new price, but the interval cannot be changed retrospectively.

\begin{center}
\captionof{table}{Exploratory lower bounds at $-4$ cm, in percent, at individual risk $.025$. Each column uses the same 4,096 trajectories for controller information. The second column gives the fit at evaluation. The last three headings give the fit available to the logger.}\label{tab:budgetctrl}
\smallskip
\begin{tabular}{@{}llrrrrr@{}}
\toprule
&&&&\multicolumn{3}{c}{Original band center}\\
\cmidrule(l){5-7}
Controller&Evaluation fit&Indexed&Probability&Linear&Interaction&Neural\\
\midrule
Linear & Linear & 33.32 & 33.80 & 33.11 & 33.11 & 23.67 \\
Linear & Interaction & 33.32 & 33.80 & 33.11 & 33.11 & 23.67 \\
Linear & Neural & 32.01 & 33.15 & 33.01 & 33.01 & 23.67 \\
Interaction & Linear & 29.29 & 30.40 & 15.68 & 31.73 & 21.14 \\
Interaction & Interaction & 33.72 & 33.88 & 15.84 & 33.19 & 21.94 \\
Interaction & Neural & 32.05 & 33.21 & 15.78 & 33.06 & 21.88 \\

\bottomrule
\end{tabular}
\end{center}
The archive also reports a separate simultaneous comparison across 18 indexed, 18 probability and 54 band endpoints at this budget plus the six reference endpoints. This family and the original budget family each have 96 members. Their union does not have a combined 95\% guarantee.

\pa\subsection{Results under the two error allocations}
The primary lower endpoint $.333247$ exceeds $.327992$. The corresponding simultaneous result misses by about $.00021$. Three of the 90 lower bounds exceed their simultaneous reference. All three use the interaction fit for the second policy. At $-4$ cm and 4,096 checks, including the interaction in the pilot estimate increases the simultaneous lower endpoint from $.2861$ to $.3334$. The matched full-disclosure control and a correctly centered band remain competitive. Even though the same model and data permit several analyses, choosing a fit after seeing which endpoint is high would require protection for that choice.

\begin{center}
\captionof{table}{Simultaneous results with 4,096 marked runs. Entries in percent. The last three columns give lower bounds with the indicated controller fit. Bold marks a lower endpoint above the simultaneous $C^+$.}
\smallskip
\begin{tabular}{@{}llrrrrrr@{}}
\toprule
Policy&Goal&$V$&$C$&$C^+$&Linear&Interaction&Neural\\
\midrule
Linear & Nominal & 9.34 & 8.87 & 9.10 & 4.30 & 4.30 & 3.56 \\
Linear & $-3$ cm & 31.49 & 29.04 & 29.50 & 29.30 & 29.30 & 28.64 \\
Linear & $-4$ cm & 35.24 & 32.48 & 32.95 & 32.93 & 32.93 & 31.51 \\
Interaction & Nominal & 9.14 & 8.59 & 8.82 & 0.83 & 4.39 & 3.85 \\
Interaction & $-3$ cm & 30.78 & 28.13 & 28.54 & 24.56 & \textbf{28.81} & 27.61 \\
Interaction & $-4$ cm & 35.19 & 32.08 & 32.50 & 28.61 & \textbf{33.34} & 31.53 \\

\bottomrule
\end{tabular}
\end{center}

\fig{\includegraphics[width=\linewidth]{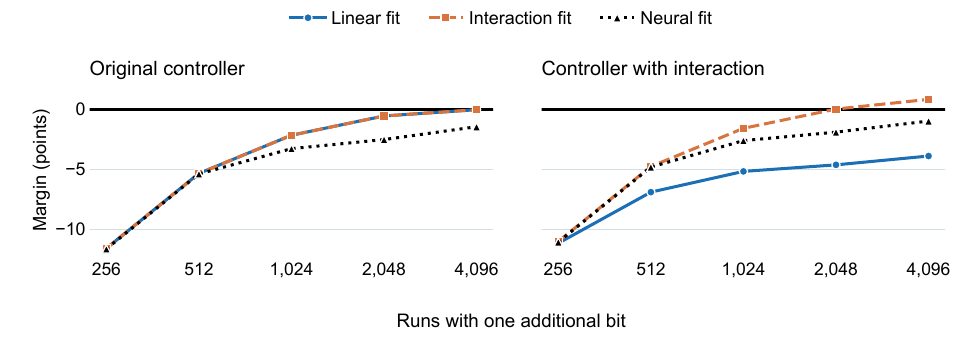}}{Simultaneous margin $L-C^+$ in percentage points for the $-4$ cm task. The horizontal line is zero. A positive margin certifies trajectory error above the ordinary limit.}{fig:budget}

\pa
\section{Cart-pole with a fixed world model}\label{app:pole}
\subsection{Choosing a failure mode}
We first looked for a setting in which discarding history affected action choice while leaving average success nearly unchanged. We then collected independent samples to test that particular failure mode. The search determined the task, so these samples cannot measure how often such failures occur.

The first screen used the equations below at 96 equally spaced angle midpoints, with no initial velocity report and first rightward probability $.50+.22 X/.06$. The 36 combinations used three or four initial steps, four, six or eight later steps, three intermediate reports (nonnegative angle, nonnegative angular velocity, or absolute angle below six degrees) and two objectives (survival or centering). For a second screen we included an initial velocity report, either $W>0$ or $|W|>.45$, on 512 angle midpoints. We examined survival at step ten and centering at step twelve, each after four initial steps. The idealized reduced model had the correct early transitions and the pooled conditional terminal probability under the controller.

With the direction report and centering, the second screen gave $V=.2267$, $C=.1934$ and decision loss $.1123$ while matching mean success by construction. We chose that setting for the main comparison and retained survival as a sensitivity check. The two grids are in \texttt{pole-screen.csv} and \texttt{pole-feedback-screen.csv}. We fixed this comparison before sampling the training data. After seeing the results, we specified a direct test of decision loss on independent data (Appendix~\ref{app:refits}).

\subsection{Mechanics and reports}
We use the equations of Gymnasium \texttt{CartPole-v1} \citep{gympole} with a custom reset, reports, action durations and objectives. The cart starts at rest at the origin. Initial angle $X$ is uniform on $[-.06,.06]$ radians. Angular velocity $W$ is independent and uniform on $\{3j/20:-6\le j\le6,\ j\in\mathbb Z\}$ radians per second. It is drawn once. The model receives $X$ and predicts the first report $H=\ind\{W>0\}$. Rightward push probabilities are
\[
 \Pr(A=1\mid X,H)=.50+.12(2\ind\{X\ge0\}-1)+.12(2H-1),
 \qquad \Pr(A'=1\mid O)=.28+.44O.
\]
The commands use independent uniforms. Push $A$ lasts four steps, $O=\ind\{\theta_4\ge0\}$, and push $A'$ lasts eight. With force $U$ equal to $+10$ or $-10$ newtons and angular velocity $\omega$, the angular subsystem is
\[
 \ddot\theta=\frac{9.8\sin\theta-\cos\theta(U+.05\omega^2\sin\theta)/1.1}
 {.5(4/3-.1\cos^2\theta/1.1)} .
\]
We update $\theta$ and $\omega$ together by explicit Euler steps of $.02$ seconds. Termination occurs if the absolute angle exceeds $\pi/15$ or absolute cart position exceeds $2.4$ meters. The survival outcome requires no termination through step ten. Centering requires no termination through step twelve and $|\theta_{12}|<\pi/45$. Failure is absorbing.

No initial command terminates before the second decision. For $|\omega|\le4$, absolute angular acceleration is below $32$, so the velocity remains below $4$ in magnitude for four steps. Then $|\theta_j|\le .06+.08(.9)+6(.02)^2(32)=.2088<\pi/15$ through step four. Over all twelve steps a bound $|\omega|\le12$ gives $|\ddot\theta|<41$ and hence $|\omega|\le.9+12(.02)(41)<12$ by induction. Cart acceleration is $(U+.05(\omega^2\sin\theta-\ddot\theta\cos\theta))/1.1$, below $18$ in magnitude. Thus absolute position stays below $66(.02)^2(18)<.48$ meters. This permits evaluation of the angular subsystem alone. A check of 3,328 trajectories against the installed environment exercised all 52 continuations at 64 angles, including the endpoints and zero.

\pa
\subsection{Training and restricted audit}
We used NumPy SeedSequence with entropy $[275931064,i]$. Group 0 supplies 65,536 ordinary training trajectories. Group 1 supplies 65,536 independent reference starts. Groups 2 through 25 each supply 65,536 pilot and 262,144 validation trajectories. The 24 audits share only the trained candidates and reference bank. There is one trajectory per training, pilot or validation start.

For each binary row we estimated the probability of one by $(n_1+1/2)/(n_0+n_1+1)$. We pooled counts for $H$ and estimated $O$ conditional on $H$, $A$ and one of 64 equal angle bins. The reduced terminal row conditions on $(O,A')$, the history row on the angle bin and $(H,A,O,A')$. A separate fit uses each objective's own label, even though the two labels come from the same trajectory. The reduction can average out effects of different initial velocities on the final motion.

On the pilot we fitted a separate history model to choose the event $f=\ind\{\widehat p>q\}$ by comparing the two products of observation probabilities. We estimated command probabilities as in Section~\ref{sec:cart} with the same half counts and clipped the estimates to $[.25,.75]$, giving $G\ge.0625$. This fit uses prior knowledge of possible controller inputs. The proof also allows misspecification. At collection the controller compared the product of the two actual command probabilities to the assigned threshold, following the schedule in Appendix~\ref{app:budgetstudy}. The first 4,096 validation starts carry comparisons. Each smaller budget $k$ uses records $1+j(4096/k)$, $0\le j<k$.

The isolated calculation uses Python, NumPy, model arrays, the angle, the ordinary five-bit path $(H,A,O,A',Y)$ and the indexed bits. The two-objective version stores both possible labels but selects just one per fit and score. No exact action probabilities, velocity values, simulator code, training sample or reference starts are loaded. At risk $\rho$ split equally between ordinary and correction bounds, use the stakes and guards in Appendix~\ref{app:budgetstudy}. For a nested threshold grid $0=t_0<\cdots<t_k=1$, the charge cap used here is
\[
   b_k=k\max_{i:t_{i-1}\ge.05}(1-t_{i-1}/t_i)+10^{-9}.
\]
No earlier interval is charged since the trigger requires $G\le t_{i-1}$. Script \texttt{pole\_audit.py} implements this calculation.

\subsection{Reference calculations with known dynamics}
For each scene enumerate 13 velocities and four command pairs, keeping the initial velocity fixed for both pushes. Use their known probabilities to compute real success, model success, $V$ and decision loss. The first decision follows the supervisor for both strategies. The informed final decision maximizes the real conditional mean given $(X,H,A,O)$, averaging over velocities consistent with these reports. Neither decision maker observes $W$. Ties go left. Optimal values average the maximum of the two conditional means, which can differ from the mean maximum with velocity revealed.

For $C$ use the recorded-start program of Appendix~\ref{app:recorded}. There are 32 paths and 64 distinct pure choices. Two bits specify $A(H)$ and four specify $A'(H,O)$. In a pure choice the first command is fixed given $H$, so off-path choices at other $A$ give duplicate columns. This reduction preserves all 512 compatible strategy and path pairs. It does not restrict the learned predictor. Renormalize the nonnegative allocations to each path mass, dividing equally across the 16 compatible strategies at a zero denominator. Evaluate the resulting cost for the upper bound and subtract the largest positive constraint violation from the signed dual score for the lower estimate. Reuse solutions only for bitwise equal numerical inputs. There were 99 distinct inputs for centering and 100 for survival per candidate.

\pa
\subsection{Fixed-model results}
For reference upper or lower endpoints use \eqref{eq:reference} in the appropriate direction, multiplying the linear term by the range width. The signed real minus predicted success lies in $[-1,1]$, and all other reference quantities used for confidence lie in $[0,1]$. A separate check by \texttt{pole\_check.py} reconstructs the arithmetic of the first lower endpoint by bisection, replays 10,348 trajectories in Gymnasium and solves a second linear program using overlap variables. The largest discrepancy in reference quantities was below $3\times10^{-13}$.

\begin{center}
\captionof{table}{Reference estimates in percent. Pred.\ and Real use the original feedback rule. Greedy and Best use the model and the true law for the final decision. $C^+$ uses risk $.01$ and All uses $.05/484$.}\label{tab:poleref}
\smallskip
\setlength{\tabcolsep}{3.5pt}
\begin{tabular}{@{}llrrrrrrrrr@{}}
\toprule
Objective&Memory&Pred.&Real&Greedy&Best&Loss&$V$&$C$&$C^+$&All\\
\midrule
Center & Reduced & 17.23 & 17.40 & 19.80 & 31.01 & 11.21 & 22.76 & 19.45 & 19.52 & 19.55 \\
Center & History & 17.74 & 17.40 & 31.00 & 31.01 & 0.01 & 2.51 & 2.20 & 2.23 & 2.26 \\
Survive & Reduced & 72.89 & 72.96 & 82.59 & 84.83 & 2.24 & 26.12 & 22.28 & 22.33 & 22.35 \\
Survive & History & 72.80 & 72.96 & 84.83 & 84.83 & 0 & 2.80 & 2.49 & 2.52 & 2.54 \\

\bottomrule
\end{tabular}
\end{center}

The primary test used the first reduced centering audit, with $.01$ for each of five endpoints. All requirements held jointly at the specified 95\% confidence level. The lower endpoint $21.0456\%$ exceeds $C^+=19.5175\%$. The interval for signed success error was $[.0917,.2388]$ percentage points inside the required $[-1,1]$. Privileged reference data put the loss above $11.13$ points, exceeding the required five. This last calculation uses known dynamics. It motivates the separate direct test below.

\begin{center}
\captionof{table}{Fixed model, 4,096 bits per audit. The columns First, Mean and SD describe $L$ over 24 audits in percent. Simple gives the mean for Hoeffding with one reverse stake. The last two columns count $L>C^+$ and its simple counterpart.}\label{tab:polepower}
\smallskip
\setlength{\tabcolsep}{4pt}
\begin{tabular}{@{}lllrrrrrr@{}}
\toprule
Objective&Memory&Risk&First&Mean&SD&Simple&Pass&Simple pass\\
\midrule
Center & History & All & 0 & 0 & 0 & 0 & 0 & 0 \\
Center & History & Single & 0 & 0.06 & 0.11 & 0 & 0 & 0 \\
Center & Reduced & All & 20.50 & 20.44 & 0.38 & 19.68 & 24 & 17 \\
Center & Reduced & Single & 21.05 & 20.96 & 0.35 & 20.63 & 24 & 24 \\
Survive & History & All & 0 & 0.00 & 0.01 & 0 & 0 & 0 \\
Survive & History & Single & 0.03 & 0.15 & 0.18 & 0.00 & 0 & 0 \\
Survive & Reduced & All & 23.55 & 23.67 & 0.37 & 22.95 & 24 & 24 \\
Survive & Reduced & Single & 24.09 & 24.19 & 0.33 & 23.89 & 24 & 24 \\

\bottomrule
\end{tabular}
\end{center}

Single uses $.01$ per endpoint separately. All uses $.05/484$ for each of $24\times2\times2\times5=480$ lower endpoints and four reference upper endpoints. The nested audits are dependent across budgets. For a fixed candidate, objective, budget and common reference, groups are independent. The exact two-sided 95\% binomial interval for 24 of 24 is $[.858,1]$ after rounding. This interval concerns power conditional on that fitted model and reference. It does not measure variation across environments.

\begin{center}
\captionof{table}{Descriptive mean trajectory lower bounds at individual risk $.01$ in percent. The ordinary score solves the dual using the fitted pilot law in each angle bin. Full uses exact products at the same 4,096 positions.}\label{tab:polefirst}
\smallskip
\begin{tabular}{@{}llrrrr@{}}
\toprule
Objective&Memory&Ordinary&Full&Indexed&Simple\\
\midrule
Center & History & 0.88 & 0.58 & 0.06 & 0 \\
Center & Reduced & 19.01 & 21.75 & 20.96 & 20.63 \\
Survive & History & 1.08 & 0.77 & 0.15 & 0.00 \\
Survive & Reduced & 21.77 & 25.05 & 24.19 & 23.89 \\

\bottomrule
\end{tabular}
\end{center}
The ordinary comparator nearly attains $C$ for the reduced fit. The full score uses the unrounded charge of Appendix~\ref{app:controls} after the isolated results were written. For the history models these data provide little reason to pay for extra logging.

\pa
\section{Cart-pole refits and a prospective reaching study}\label{app:refits}
\subsection{A test on fresh models and data}
The reference calculation in Appendix~\ref{app:pole} could use the simulator to evaluate every action. Before generating fresh data we specified a test using only the trajectories and the recorded bits. We kept the centering objective, mechanics, training procedure, model inputs, policy fits, grid and sample sizes. NumPy SeedSequence with $[190651702,i]$ supplies independent groups. Group zero gives 65,536 shared reference starts. Each of groups $1$ through $24$ supplies, in order, 65,536 training, 65,536 pilot and 262,144 validation episodes. The first 4,096 validation records carry the additional bit. The two candidates are trained again from scratch in each group.

\subsection{Estimating decision loss and trajectory error from the same log}
The pilot history model chose the competing action $s$ and the candidate chose $d$. Each maximized its own predicted success given the final history, breaking ties to the left. The observed response in \eqref{eq:decisiontarget} is binary. The construction of Section~\ref{sec:losstest} gives $1\le F\le5$ since each fitted final probability $g$ is at least $.25$. When $s=d$, take $F=2$. In the ordinary part of the adjusted score use $F G/T(G)-2\in[-2,3]$. The correction (also called the charge) on inspected trajectory $i$ with left endpoint $t_{i-1}$ is
\[
 Z_i=kF_i \chi_i\ind\{0<G_i\le t_{i-1}\}G_i(1/t_{i-1}-1/t_i)
\]
with value zero at $i=1$. Here $\chi_i$ denotes the logged comparison bit, recorded before the fitted query is evaluated, and $k=4096$. The product tests use the nine ordinary stakes divided by two and the six reverse fractions divided by $5b_k$. For trajectory TV use the same records and bits with the event and pricing rule of Appendix~\ref{app:pole}. The scripts \texttt{decision\_audit.py} and \texttt{pole\_audit.py} together compute both endpoints in isolation. Recomputing by direct record indexing instead of binned totals changed them by less than $10^{-9}$.

\par\medskip\begingroup\centering
\captionof{table}{First CartPole refit. Success rates use the original controller. The last two columns give lower bounds. $C^+$ bounds what ordinary logs can establish about trajectory TV under unrestricted feedback.}\label{tab:lead}
\smallskip
\setlength{\tabcolsep}{5pt}
\begin{tabular}{@{}lrrrrrrr@{}}
\toprule
&\multicolumn{2}{c}{Success (\%)}&\multicolumn{2}{c}{Estimated errors}&\multicolumn{1}{c}{Log limit}&\multicolumn{2}{c}{With 4,096 bits}\\
\cmidrule(lr){2-3}\cmidrule(lr){4-5}\cmidrule(lr){6-6}\cmidrule(l){7-8}
Model & Predicted & Reference & TV (\%) & Loss (pt) & $C^+$ (\%) & TV (\%) & Loss (pt)\\
\midrule
Reduced & 17.43 & 17.38 & 22.83 & 11.23 & 19.60 & 20.98 & 7.23 \\
History & 17.85 & 17.38 & 2.43 & 0 & 2.19 & 0 & 0 \\

\bottomrule
\end{tabular}
\par\endgroup\medskip
\par\medskip\begingroup\centering
\captionof{table}{Values behind Figure~\ref{fig:cart}. Lower bounds on the reduced model's decision loss, in percentage points. Each row summarizes 24 bounds at risk $.05/3$ each. We evaluated the alternatives to bits retrospectively.}\label{tab:access}
\smallskip
\begin{tabular}{@{}llcc@{}}
\toprule
Study & Controller information & Mean & Range\\
\midrule
24 independent refits & 4,096 comparisons & 7.06 & 5.58--7.80 \\
 & 4,096 exact products & 9.08 & 8.26--9.55 \\
 & Both final probabilities at least $.25$ & 7.80 & 7.49--8.13 \\
 & All final probabilities and a $.25$ floor & 10.84 & 10.63--11.08 \\

\midrule
24 new validation sets & 4,096 comparisons & 6.77 & 5.64--8.00 \\
 & Last push depends only on tilt direction & 10.39 & 10.20--10.57 \\

\bottomrule
\end{tabular}
\par\endgroup\medskip
\heading{Confidence allocation.}
For the first reduced model we required both $L_D>.05$ and $L>C^+$. We assigned risk $.05/3$ to each of $L_D,L,C^+$, splitting the risk for each lower bound equally between its ordinary and correction terms. The upper bound $C^+$ follows \eqref{eq:reference}. The joint guarantee allows dependence between the scores. The two success rates in Table~\ref{tab:lead} are descriptive estimates. Their closeness has no separate equivalence guarantee.

With a separate simultaneous correction over 144 endpoints, the first reduced model gives $L_D=.05606$ and $L=.20522$ versus $C^+=.19631$. Across groups the 24 reduced models give the same last command at every common reference history, explaining their identical measured loss. Their fitted probabilities and audit pilots vary. These repetitions measure training and audit variation on a single selected system.

\begin{center}
\captionof{table}{Means in percent, followed by counts out of 24. Three applies the primary risk separately per group and model. All covers the 144 endpoints together. Simple is the mean simplified decision bound. Counts indicate $L>C^+$, $L_D>0$, $L_D>.05$, and both primary conditions.}\label{tab:decisionpower}
\smallskip
\setlength{\tabcolsep}{3.5pt}
\begin{tabular}{@{}llrrrrrrrrrr@{}}
\toprule
Memory&Risk&$V$&$C$&Loss&$L$&$L_D$&Simple&TV&Pos.&Five&Both\\
\midrule
History & All & 2.39 & 2.12 & 0.00 & 0 & 0 & 0 & 0 & 0 & 0 & 0 \\
History & Three & 2.39 & 2.12 & 0.00 & 0.03 & 0 & 0 & 0 & 0 & 0 & 0 \\
Reduced & All & 22.82 & 19.52 & 11.23 & 20.57 & 5.44 & 1.51 & 24 & 24 & 18 & 18 \\
Reduced & Three & 22.82 & 19.52 & 11.23 & 21.02 & 7.06 & 5.05 & 24 & 24 & 24 & 24 \\

\bottomrule
\end{tabular}
\end{center}

\pa
\subsection{Comparisons with stronger controller access}\label{app:minprobability}
To isolate the effect of the confidence method, we also subtracted $w\sqrt{\log(2/\rho)/(2n)}$ from the ordinary mean for $n$ validation records, taking $w=2$ for TV and $w=5$ for decision loss. We used a single reverse stake at half the inverse charge cap and kept the same numerical guards. At primary risks this yields $.20723$ and $.05131$ for the first reduced model, enough for both criteria. In all, 15 of 24 reduced models pass both conditions at those risks. None pass both with simultaneous correction under this simpler procedure. Power depends appreciably on the confidence method.

\begin{center}
\captionof{table}{Mean decision lower endpoints in percentage points. Each descriptive calculation uses risk $.05/3$. The four tests have different information.}\label{tab:decisioncomparators}
\smallskip
\begin{tabular}{@{}lrrrr@{}}
\toprule
Memory&Known floor&Indexed&Full products&Final probabilities\\
\midrule
History & 0.000 & 0 & 0 & 0.000 \\
Reduced & 7.798 & 7.064 & 9.078 & 10.841 \\

\bottomrule
\end{tabular}
\end{center}

A trusted floor $\eta=.25$ permits Proposition~\ref{pr:floor} with $l=\eta$ and $u=1-\eta$. Choose between the two lower and two upper affine scores using the fitted pilot joint distribution at each history. Use the chosen contrast only if the pilot prefers the alternative action and the fitted contrast is positive. This gives a validation score bounded below by $-4$. The full-product comparator on the same 4,096 trajectories uses $F-2$ on all records and charges $F(1-G/D)_+$ on the marked subset. With all final propensities and the floor, use the ordinary score $Y(\ind\{A'=s\}-\ind\{A'=d\})/\pi(A'\mid h)$, also bounded below by $-4$. The first reduced fit gives $7.749$, $7.230$, $9.059$ and $10.734$ points in table order. Both the known floor and the complete propensities are substantive assumptions about access. The indexed procedure uses only the bits and ordinary records for controller information.

\heading{A known minimum for each final action.}
After exploring 24 fits we fixed the grid and confidence procedure for the first reduced fit. On 1,048,576 fresh reference scenes (seed 3806251371), we evaluated the sharp limit for guaranteed floors $j/1000$, $1\le j\le280$. The true minimum is $.28$. We computed the complete conditional average at each scene and applied both directions of \eqref{eq:reference} at $.05/560$ each. At $.001$ the estimate is 4.51 points (simultaneous 95\% interval 4.49--4.52). The upper limit at $.153$ is $.049972$ and the lower limit at $.162$ is $.050008$ after rounding. The feasible class shrinks as the floor rises. Monotonicity therefore places the five-point crossover between those two floors, with a first grid estimate of $.158$. This is a separate 95\% family, conditional on this candidate. It concerns unlimited ordinary logs and an assumed guarantee. It does not estimate an unknown floor from logged frequencies. We also compared the formula to 2,500 numerical linear programs over extreme probabilities and binary responses.

\pa
\subsection{Auditing a controller with documented inputs}\label{app:baseline}
The earlier fixed-model experiment varied the number of comparisons. After correction over 484 bounds, $L>C^+$ held in zero of 24 audits at 1,024 comparisons, nine at 2,048 and all 24 at 4,096. The right panel uses the first refitted candidate from Table~\ref{tab:lead}. A sufficiently strong guaranteed floor would let unlimited ordinary records establish more than five points of loss. These are different studies.

\fig{\includegraphics[width=\linewidth]{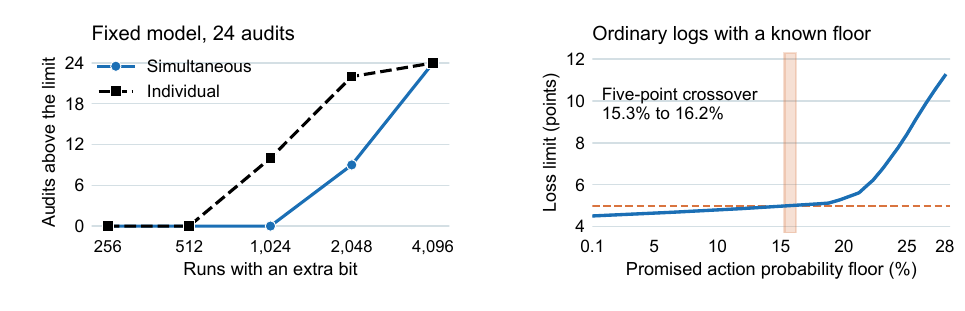}}{Left, fixed-model audits with $L>C^+$ as the budget doubles. Right, the ordinary limit for decision loss in the first refit and the 95\% interval for the five-point crossover.}{fig:frontier}

\heading{Known inputs with unknown probabilities.}
For the first refit we applied Appendix~\ref{app:structure} retrospectively. The final command depends only on $O$. The pilot and candidate disagree on $61.29\%$ of validation histories. Grouping disagreements by $(O,s)$ gives an empirical weighted success contrast of $.112077$. The sampling and weight margins are $.005275$ and $.003022$, giving $L_D=.103780$. To bound $V$ we additionally assume the first command uses only $(\ind\{X\ge0\},H)$. The six action intervals use risk $\rho/24$ per tail. The pilot event occurs with frequency $.845303$. Its mean upper price is $.622622$ and the sampling margin is $.006044$, giving $L=.216637$. Both procedures use $\rho=.05/3$ and a $10^{-9}$ numerical guard. We independently recomputed these bounds by direct grouping, binomial tail inversion and enumeration of model paths.

\heading{New validation data.}
We fixed the comparison before collecting 24 more validation sets with NumPy SeedSequence $[2026122082,i]$ for $i=1,\ldots,24$. Each uses the same trained candidates, pilot and sample sizes as the first refit. These sets measure variation in validation data alone. Each ordinary audit takes the candidate and pilot, observations, actions and outcomes. It receives no comparisons or true probabilities. On all 24 sets the known-input procedures gave larger bounds than the comparisons for the reduced model at the individual risk. Both loss bounds were zero for the history model, whose last decisions agreed with the pilot.

\begin{center}
\captionof{table}{Reduced model, 24 new validation sets. Means and ranges are percentages for TV and percentage points for loss. The count is the number above five. The two risk allocations are described below.}\label{tab:fixedaccess}
\smallskip
\begin{tabular}{@{}lrrrrrr@{}}
\toprule
&\multicolumn{3}{c}{Individual}&\multicolumn{3}{c}{Simultaneous}\\
\cmidrule(lr){2-4}\cmidrule(l){5-7}
Test&Mean&Range&Count&Mean&Range&Count\\
\midrule
Loss, final input known & 10.39 & 10.20--10.57 & 24 & 10.02 & 9.83--10.20 & 24 \\
Loss, bits & 6.77 & 5.64--8.00 & 24 & 4.58 & 3.44--5.81 & 7 \\
TV, inputs known & 21.68 & 21.53--21.82 & 24 & 21.27 & 21.12--21.41 & 24 \\
TV, bits & 21.04 & 20.56--21.54 & 24 & 20.44 & 19.94--21.04 & 24 \\

\bottomrule
\end{tabular}
\end{center}
The individual risk is $.05/3$ for comparison with Table~\ref{tab:lead}. The simultaneous risk is $.05/550$ per endpoint, counting 25 sets including the original, two candidates, and eleven tests (two comparison bounds, two known-input bounds and seven slope assumptions). Counting the original set does not undo the exploratory choice of problem. This family is separate from the 144 bounds for the refits.

\pa
\subsection{Sensitivity to smooth dependence on the angle}\label{app:angles}
At fixed discrete prefix $(H,A,O)$ let the probability of the final rightward command be $\lambda$-Lipschitz in the angle rescaled to $[0,1]$. The actual rule uses $O$ alone. Increasing $\lambda$ weakens the promise given to the auditor while leaving the data unchanged. Even $\lambda=0$ allows different probabilities for all eight discrete prefixes. This explains the small difference from the stronger assumption of a common probability at each $O$.

Apply Appendix~\ref{app:slope} with $B=1,8,32,128,512,2048$ and take the largest lower endpoint over resolutions. At each resolution assign one sixth of the endpoint risk, divided equally among the three steps. There are $16B$ possible disagreement groups since there are eight prefixes and two directions. We charged for all of them in the binomial intervals. The decision to drop a cell can vary with the slope. We therefore counted every slope separately in the simultaneous allocation. For each slope the simultaneous assertion concerns the bound when that slope restriction holds.

\begin{center}
\captionof{table}{Loss lower bounds in points under progressively weaker promises. The first two rows use the individual risk. The last uses the simultaneous allocation over 550 bounds.}\label{tab:angles}
\smallskip
\begin{tabular}{@{}lrrrrrrr@{}}
\toprule
Assumed slope $\lambda$ & 0 & .25 & 1 & 4 & 16 & 64 & 256\\
\midrule
Original & 10.20 & 9.98 & 9.55 & 8.04 & 3.11 & 0.00 & 0.00 \\
New sets, mean & 10.23 & 10.01 & 9.54 & 8.08 & 3.06 & 0.00 & 0.00 \\
New sets, corrected mean & 9.91 & 9.66 & 8.96 & 7.05 & 0.92 & 0.00 & 0.00 \\

\bottomrule
\end{tabular}
\end{center}

For example, take a starting angle differing by $.0012$ radians at the same prefix. This is one percent of the full range. With $\lambda=1$ the two command probabilities can differ by at most $.01$. With $\lambda=16$ they can differ by $.16$. Refining the groups reduces the worst possible bias but leaves fewer observations per arm. For the individual risk, every new set clears five points through $\lambda=4$ and none clears five points at $\lambda=16$. A small bound from this test does not show that every ordinary procedure would fail.

\heading{Storage costs.}
The comparison test needs an accurate record of whether the product exceeded a given threshold. The exact-product comparator saves that product instead. Storing 4,096 values as 32-bit numbers takes only 16 KiB before indexing, with separate care needed for rounding. We used double precision. We have no evidence of a deployed system in which storage forces a single bit. Our lower bound concerns how many runs disclose controller information. The algorithm shows one way to attain the order with very little information per inspected run.

If the team can document all policy inputs or retain exact probabilities, Tables~\ref{tab:access} and~\ref{tab:fixedaccess} give good reasons to do so. When those inputs cannot be verified, fitting the same low-dimensional guess still gives valid comparison bounds under the recorded-history assumption. Estimated frequencies alone cannot establish that the guessed inputs suffice.

\pa
\subsection{A recurrent simulator on a task chosen before observing errors}\label{app:reach}
We wanted to test a learned world model that received the complete recorded history and faced no deliberately shifted observations. The cart-pole and pushing results were already known. We recorded a local plan for one task, controller, candidate, pilot, training seed, validation sample, comparison budget and pair of tolerances before generating the first trajectory for this study. There was no trial of other configurations, checkpoint selection, or search for a failure in this task. The plan was not publicly registered.

\heading{Simulated arm and controller interface.}
Use Gymnasium-Robotics \texttt{FetchReach-v4} \citep{fetch,reachdocs} with its native reset, target distribution, physics and success condition. Let $x$ be the initial three-dimensional displacement from the gripper to the target, in meters. The high-level controller selects one of two options at steps $0,12,25,37$. Option zero corrects horizontal error and option one corrects vertical error. At every low-level step recompute the displacement $z$ from current gripper position to target. Send $(2z_1,2z_2,0,0)$ under option zero or $(0,0,2z_3,0)$ under option one, clipping each entry to $[-1,1]$. At step 50 use the environment's success indicator, a final Euclidean distance below five centimeters. We score the high-level decisions under this interface. We do not evaluate arbitrary continuous commands.

Before each option, report whether the horizontal distance $\sqrt{z_1^2+z_2^2}$ exceeds $.05$ and whether $|z_3|$ exceeds $.05$. Encode the reports as $O_t\in\{0,1,2,3\}$, horizontal flag first with weight two. The first report is determined by $x$. Each ordinary record contains $x$ and $(O_0,A_0,O_1,A_1,O_2,A_2,O_3,A_3,Y)$. The low-level feedback rule is part of the dynamics for these actions.

\heading{The logging controller.}
On 8,192 independent episodes with fair option choices, label each decision by whether the absolute vertical error is larger than the horizontal distance. Fit a network on the two current flags to imitate these labels, with 16 tanh units and one linear output. For output $l$, choose vertical with probability $.2+.6/(1+\exp(-l))$ using fresh randomness. Train for 20 epochs on the 32,768 labels with binary cross entropy on the logits. The four resulting probabilities are fixed thereafter. The fitted policy used in the audits below comes from separate pilot trajectories.

\heading{Learning the dynamics.}
Train a 32-unit gated recurrent unit (GRU) \citep{gru} on 16,384 independent controller episodes. Initialize its hidden state as $\tanh(W(x/.15)+b)$. Each of four recurrent steps takes the concatenation of one-hot report and option vectors. A shared linear head with softmax predicts the next report at each of the first three steps. A linear head with sigmoid predicts final success at the fourth. Minimize the sum of four negative log likelihoods using observed reports as inputs. Retain the final weights after 30 epochs. Use the same recipe to fit a separate 64-unit pilot on 65,536 independent episodes. In all three fits use PyTorch defaults for initialization, Adam with learning rate $.003$, batches of 256, one random permutation per epoch, single precision and one CPU thread. Evaluation uses double precision.

\heading{Randomness.}
In order of controller training, candidate, pilot, validation and reference, use NumPy \texttt{default\_rng} with SeedSequence $[2026122073,i]$, $i=0,\ldots,4$. Per split first draw an unsigned 32-bit reset seed per episode with replacement, then four independent uniform command draws per episode in row order. PyTorch seeds are $7300,7301,7302$ for controller, candidate and pilot respectively. The analysis treats the draws as independent, including repeated seeds. We keep all records. Finite-precision resets are not used as evidence of atomlessness.

\pa
\subsection{Scoring and reference calculations in FetchReach}\label{app:reachscore}
At each of 262,144 validation starts, we integrate over $2^4\cdot4^3\cdot2=2{,}048$ possible continuations. For event $f$ compare the pilot and candidate products of the three report probabilities and final outcome probability. Choose $f=1$ where the pilot product is larger. Both use the same commands at a given history. For the competing action $s$ and model choice $d$, maximize predicted final success given the actual prefix, breaking ties toward zero. Fit the surrogate controller from pilot counts separately at each time and report, adding half a count to each command and clipping to $[.2,.8]$.

The comparison positions are the first $k=4096$ validation records. The grid starts at zero, followed by $.2^4$ and 4,095 logarithmically equal steps to one. The surrogate product $G\ge .2^4$ by construction, irrespective of the true policy. The controller records $\ind\{D_i>t_{i-1}\}$. During the isolated analysis the available data files contain only the two sets of fitted world-model weights, ordinary pilot records, validation records and comparisons. The executable controller, exact products and physical reference are absent. We compute the two comparison bounds first and save them before the controls with additional access.

\heading{Calibration.}
For the ordinary part, use the nine stakes in Appendix~\ref{app:budgetstudy} divided by one for TV and two for loss. Use the six reverse stakes divided by the correction cap. The cap for the bits is
$k\max_{2\le i\le k}(1-t_{i-1}/t_i)+10^{-9}$ for TV and six times that value for loss, since $F\le6$. The first correction vanishes. For exact products at the same positions the ordinary scores become $f-c$ and $F-2$. Their respective corrections are $f(1-G/D)_+$ and $F(1-G/D)_+$, with caps one and six plus $10^{-9}$. All four tests split risk equally between the ordinary and correction terms and subtract a $10^{-7}$ numerical guard on the lower side.

\heading{Ordinary and full-information controls.}
The unrestricted ordinary test uses $f$ minus its largest model probability over all controller rows at that start. Backward induction maximizes over commands at every decision. We report zero for ordinary loss without restrictions. For documented inputs use Appendix~\ref{app:structure}, with 16 simultaneous time-report rows for TV and final report plus disagreement direction for loss. This procedure treats the probabilities at different times as potentially different. For an executable controller use the exact model price and the last-command contrast
\[
 Y\{\ind(A_3=s)-\ind(A_3=d)\}/\pi(A_3\mid h).
\]
The latter uses the supplied $.2$ floor. For the unrestricted and executable event scores use the nine stakes with divisor one. For the last contrast use divisor five.

\heading{A separate reference.}
At 32,768 independent starts we executed both last options from the same prefix by seeded reset and replay. The deterministic arm starts at a fixed state. Its target is determined by $x$, so each option sequence determines all reports and success. Let $q_{\rm obs}$ denote the candidate product of observation probabilities along a real path. At a fixed start and option sequence the real path has mass $D$ and its model mass is $D q_{\rm obs}\le D$. All other paths for that sequence have zero real mass. Summing the smaller masses gives
\[
 V=1-\E_{P^\pi}q_{\rm obs}.
\]
In fact $C=V$ in this example. Every component of a split in Section~\ref{sec:protocols} must be supported on the same deterministic responses. For a fixed strategy only one such path is possible. Its weighted overlap is its mass times the same $q_{\rm obs}$. Summing over strategies preserves the total overlap. Thus an empirical advantage over one ordinary test here cannot show an advantage over the ordinary limit.

We later applied the identity to the 262,144 validation runs, separately from the planned tests. The observed mean of $1-q_{\rm obs}$ was $.0768301$. Subtracting $\sqrt{\log(1/.025)/(2\cdot262{,}144)}$ gives $.0741776$. This one-sided Hoeffding calculation requires deterministic responses given the recorded start and actions. It does not share the simultaneous coverage of Table~\ref{tab:reach}.

For loss subtract success of the model's selected last command from the larger success of the two commands in each reference episode. Determinism conditional on the recorded prefix is essential. With extra response noise, maximizing two realized outcomes could overstate the best attainable success.

\pa
\subsection{The missed trajectory discrepancy in FetchReach}\label{app:reachgap}
The planned primary family contains the TV and decision bounds from the bits, each at risk $.025$. The tests ask separately whether each error exceeds $.05$. A second family covers the ten lower bounds in Table~\ref{tab:reach} and six reference intervals, using risk $.05/16$ each. For a reference mean of a variable in $[0,1]$ use a two-sided Hoeffding half-width $\sqrt{\log(2/\rho)/(2\cdot32768)}$, clipped to the unit interval. Standard errors in the table describe sampling variation. We use the Hoeffding intervals even when the sample variance is zero.

\begin{center}
\captionof{table}{Reference means in percent or percentage points from independent starts. SE is the sample standard deviation divided by $\sqrt{32768}$. Intervals use the simultaneous allocation.}\label{tab:reachref}
\smallskip
\begin{tabular}{@{}lrrr@{}}
\toprule
Reference quantity & Estimate & SE & Interval\\
\midrule
Trajectory TV & 7.64 & 0.095 & 6.64--8.63 \\
Loss from final choice & 0.00 & 0.000 & 0.00--0.99 \\
Predicted success, original controller & 92.65 & 0.050 & 91.66--93.64 \\
Observed success, original controller & 92.45 & 0.146 & 91.46--93.44 \\
Success following the model & 98.10 & 0.075 & 97.11--99.09 \\
Success under the best last command & 98.10 & 0.075 & 97.11--99.09 \\

\bottomrule
\end{tabular}
\end{center}

\begin{center}
\captionof{table}{Validation scores in percentage points at risk $.025$ each. Base and Lower give the ordinary score mean and its lower endpoint. Count is the number of positive corrections among 4,096. Mean and Upper summarize the correction. Subtract Upper from Lower, then truncate at zero.}\label{tab:reachcost}
\smallskip
\begin{tabular}{@{}llrrrrrr@{}}
\toprule
Record & Target & Base & Lower & Count & Mean & Upper & Bound\\
\midrule
Bit & TV & 4.12 & 3.95 & 2 & 0.31 & 1.86 & 2.09 \\
Bit & Loss & -0.25 & -0.50 & 2 & 0.62 & 6.57 & 0.00 \\
Product & TV & 4.20 & 4.03 & 1552 & 0.49 & 0.65 & 3.38 \\
Product & Loss & -0.07 & -0.33 & 1670 & 1.06 & 1.96 & 0.00 \\

\bottomrule
\end{tabular}
\end{center}

\heading{Descriptive check after the planned comparisons.}
A confidence margin explains only part of the missed TV. At a recorded start let $c_\pi(x)$ be the model probability of the pilot event under the true controller. With deterministic real responses the difference between TV and the event contrast is
\[
 V-\{\E_{P^\pi}f-\E_{Q^\pi} f\}=
 \underbrace{\E_{P^\pi}[(1-q_{\rm obs})(1-f)]}_{\text{real excess outside the event}}
 +\underbrace{\E_{P^\pi}[c_\pi(X)-q_{\rm obs} f]}_{\text{model mass on impossible paths inside the event}} .
\]
The first term counts real paths excluded by $f$. For the second, averaging $q_{\rm obs} f$ over real paths integrates exactly the model's probability of the event on the real support. Hence both terms are nonnegative. They explain two ways that a learned event can miss TV even with perfect knowledge of the controller.

On validation data the event frequency was $91.74\%$ and the mean exact model probability $87.55\%$, a difference of $4.18$ points before rounding. The two missed terms were $1.88$ and $1.61$ points. Adding the two missed terms to the event contrast gives the validation estimate $7.68\%$ of TV using determinism, with small differences due to rounding. This calculation uses the original event, trajectories and saved probabilities. It introduces no new hypothesis test. The pilot and candidate chose different last commands on 33,788 validation records. Disagreement alone need not imply a loss. The independent reference estimate is in Table~\ref{tab:reachref}.

\pa
\subsection{Using the commands observed in the log}\label{app:reachpost}
The first test in Table~\ref{tab:reach} subtracts the largest probability the model could give the event under any controller. This permits the maximizing controller to choose a different command even at a history where we observed the command. We examined the effect of enforcing agreement at those histories after completing the original comparisons.

\heading{A score for a fixed event.}
Fix a recorded start and an event indicator $f$. For a trajectory $\omega$ let $\mathcal T(\omega)$ contain the deterministic strategies that agree with the commands at every decision on $\omega$. Write $Q^t$ for the model law at this start under strategy $t$. Set
\[
 c(\omega)=\max_{t\in\mathcal T(\omega)}\E_{Q^t} f,\qquad
 g(\omega)=f(\omega)-c(\omega).
\]
Compute $c$ backwards from the leaves. At a decision on the recorded path take the observed command. At every other decision take the branch with the larger value. At an observation average the branch values with the model probabilities.

To check \eqref{eq:signed}, fix a strategy $t$ and put $e_t=\E_{Q^t}f$. At every path consistent with $t$, $g\le f-e_t$, so $M_t\le 1-e_t$. Since $f\ge0$, both $g$ and $M_t-1$ are at most $f-e_t$ there. Thus
\[
                 \E_{Q^t}\max\{g,M_t-1\}\le \E_{Q^t}(f-e_t)=0 .
\]
This gives a valid score for trajectory TV if the event and scoring rule are chosen independently of validation. The score is one feasible choice in Appendix~\ref{app:signed}. It need not attain the optimal ordinary limit.

\heading{Retrospective comparison.}
We kept the candidate, pilot, event and all 262,144 validation records fixed. The calculation used the recorded starts, observations and commands. It required no controller probabilities, comparison bits, reference runs or further interactions with the simulated arm.

The event occurred on $91.736\%$ of trajectories. The mean maximum model probability fell from $99.657\%$ to $87.864\%$ when we required agreement with the log. This left a mean score of $3.872$ percentage points. With the same nine positive stakes and $10^{-7}$ numerical guard as the original ordinary test, the lower endpoint at nominal risk $.025$ was $3.761\%$. We used the results of the first analysis to choose this comparison. The endpoint has no post-selection coverage guarantee and lies outside the simultaneous family in Table~\ref{tab:reach}.

A separate implementation using the saved weights reproduced the event indicator and the original maximum on all records. We also computed the network probabilities and the constrained maximum recursively at 32 starts, enumerating all 2,048 leaves at each. The largest absolute difference was below $10^{-14}$.

\heading{Checks on the original analysis.}
The 262,144 validation draws gave 262,137 distinct starts. Five validation draws matched an earlier split. Two reference draws matched previous splits. We sampled with replacement and removed none. The collector checked exact reset and replay for the first 16 records of each split. An independent implementation also replayed the last record of each 512-run block in each split, 752 records and 64 alternative last commands, with no mismatches. A separate NumPy calculation expanded all 2,048 leaves from the saved network weights at 32 validation and eight reference starts. It checked decisions and prices, then reconstructed the bounds on all validation records from the saved predictions by numerical inversion. All reported lower endpoints agreed to within $10^{-9}$.

\pa
\section{Related work and practical limitations}\label{app:context}
\subsection{Auditing a simulator under feedback}
\citet{cornish} build on \citet{manski} to bound expected outcomes under specified action sequences, including conditioning on intermediate observations. Their Theorem~6 and Proposition~8 give identifiable bounds and a construction showing sharpness. In that setting, potential outcomes can differ under identical observational laws. Here the controller is shared conditional on recorded history, so the population law determines the overlap of the two trajectory distributions. The difficulty arises with finite logs. For any sample size we can construct systems with smaller errors whose samples are nearly indistinguishable from the original data. The construction depends on which system supplies the starting scene.

Prior work on partial and sequence models explains how treating actions as ordinary observations can distort predictions \citep{partial,delusion}. Controlled probes test whether a world model executes commands faithfully \citep{co}. TwinTrial compares replay with feedback from matched robot starts using executable policies \citep{twintrial}. WorldGym \citep{worldgym} runs policies in generated environments. Our evaluator has only the saved interactions with the original controller. The value equivalence principle \citep{grimm} studies which model differences matter for Bellman updates. \citet{ariq} analyze policy rankings and paired evaluations. Our decision target fixes earlier actions in distribution. \citet[Theorem 1]{dualfrontier} vary the split between operator error and world model error across systems with identical passive logs and the same total regret. Theorem~\ref{th:budgetmain} instead bounds power for a contrast with the best last action at each history. At systems with positive action probabilities the population law identifies this contrast, yet a test valid over unrestricted systems still has limited power.

Given two samples under feedback, a classifier can lower-bound TV \citep{michel}. Upper bounds face the obstruction of \citet{horebarber}. Appendix~\ref{app:upper} uses their argument for generated starts and derives a different limit when the model must reuse a recorded start. Conditional access to both systems permits other estimators of sequence TV \citep{price}. Tests of the current response can remain valid under adaptive actions \citep{bortolato}. The timing matters because future actions may reveal information about the current motion. Our test covers an entire trajectory and allows a nonzero error tolerance without requiring a second sample under feedback.

\subsection{Statistical limits and controller access}
Convex testing duality gives general conditions for distinguishing hypotheses \citep{kraft,donoho,zhang,existence}. Applying it here requires identifying which mixtures preserve the data law under each starting protocol. Variation at fine scales can obstruct distribution-free tests and conditional prediction \citep{shah,barberLimits,barberBinary,cha}. Theorem~4 of \citet{priorFalsification} limits what an honest lower bound on best-in-class risk can report using the risk on a larger empirical sample and a collision probability. Related results address finite support, repeated responses and squared conditional error \citep{leeSupport,hierarch,johnson,mimori,kania2025binomial}. Here each mixture component must use one controller in both systems. That constraint determines which action probabilities matter and why the starting protocol can change the rate even with two physical runs.

Active inference allocates expensive labels and corrects predictions \citep{active2024}. In policy evaluation, \citet{chaeseq} acquire missing reward labels and \citet{xiangbudget} allocate counterfactual annotations. We observe each reward but lack the probabilities the controller assigned to actions. Distribution testing can augment samples with probability queries \citep{dualcanonne} or disclose an item's mass at sampling \citep{onak2018}. Our controller knows only the action factors in the probability of a trajectory. The factor $\min(1,G/D)$ resembles rejection sampling in policy evaluation \citep{reject2012}. We use it to bound the model's probability of an event. The inspected runs control the nonnegative correction for estimated action probabilities. This leads to the $1/k$ term, which persists even if the evaluator can inspect full policies adaptively at $k$ starts.

Current-status data record a binary comparison at an inspection time \citep{yang2000}. One-bit estimators also vary the question across observations \citep{onebitmean,benbasat,comparison,lau,huzhong}. Here the evaluator can choose the model, fitted controller and event after logging, even if path probabilities become arbitrarily small. Our converse in Appendix~\ref{app:sweep} concerns a fixed deterministic finite code in the stated experiment. \citet{shahnazari} studies policy comparisons from pooled counts of labels and outcomes, including the case of unknown transitions. Our log retains each trajectory. The comparison bit supplements it on selected runs. We charge for the number of inspected starts. We have no lower bound on storage in bits.

\pa
\subsection{Known and unknown action probabilities}
\citet{strehl2010} estimate action probabilities from contextual bandit logs. \citet{maope} distinguish known, unknown and partially known logging probabilities in minimax policy evaluation for bandits. A lower bound on those probabilities is already a form of access. In our setting the interval in Proposition~\ref{pr:floor} constrains every last action row. It gives the exact ordinary limit on a one-sided claim about loss. Knowing only the controller's inputs is a different promise. The group contrasts in Appendix~\ref{app:structure} adjust for the observed variables that determine assignment. They do not require a trusted numeric probability.

The gap between identification and uniform statistical inference under unknown assignment goes back to \citet{robinsritov}. \citet{aronowknown} explain why knowledge of assignment probabilities matters. \citet{zengdiscrete} analyze treatment effects when there are many discrete strata. Their lower bounds use within-stratum collisions, including mixtures with identical one-observation marginals. Related minimax arguments use smooth local perturbations \citep{kennedycate}. We use these ideas in Proposition~\ref{pr:smooth}. The same perturbation here must preserve the whole ordinary record in the mixture and change how the shared controller responds to a fixed simulator. This changes trajectory TV and final decision loss together, even though both actions remain available and the target's conditional mean success agrees with the model's.

\citet{khanoverlap} use outcome smoothness to bound policy value in regions without overlap. Here the lower example has overlap everywhere. In the positive comparison we need only a bound on the variation of the assignment probability. The finite-sample bound pays for that variation and for small cells. Both arguments depend on the complexity of the controller class. Smooth conditional independence tests also trade resolution against observations per bin \citep{smoothci}. In Theorem~\ref{th:smoothcost} the number of regions grows exponentially with dimension. We have an explicit sample range and a Lipschitz constant that grows linearly with dimension. The theorem gives no asymptotic impossibility at fixed dimension and fixed smoothness. A team that can verify a small input list can do better than an audit that allows arbitrary histories.

\subsection{Choosing a collection protocol}
An independent repeat requires fresh dynamics and policy randomness at the same recorded start. To test this assumption we forced the second progress bit to differ from the first while preserving each trajectory's marginal law. At 8,192 runs the paired test reported positive error for a correct model in all 8,192 trials. A shared unobserved state can also spoil independence. Treating nearby scenes as identical requires regularity, and a human choice is rarely repeatable on demand.

Long-horizon TV can approach one. Coarsening can hide important faults and change the effective policy. Our robot comparisons cover six categorical steps. The pushing simulation uses a binary report and a deliberately large sensor shift. The reaching study uses native goal and success definitions with a custom action abstraction. Its single trained model cannot establish the frequency of a failure in a model family. Trusted restrictions on the policy or smoothness across starts can improve the limits derived here.

The choice of event resolution and tolerance belongs before validation. An executable controller permits direct comparison of samples under feedback. For later audits, a software controller can save the probability product or a comparison bit with its run index. Testing the fitted event on a known discrepancy helps assess whether independent resets would justify their cost.

\pa
\section{Reproduction, limitations and responsible use}\label{app:repro}
\subsection{Computing environment and costs}
\heading{Code and data.} The code and Lean proofs are at \url{https://github.com/ay-bh/world-model-audit}. \href{https://github.com/ay-bh/world-model-audit/releases/tag/v1.0.0}{Release~v1.0.0} includes the processed trajectories, fitted parameters and reference tables. The README gives separate commands for checking the saved results, refitting the models and regenerating the data. Rebuilding from the original numeric files requires neither video nor a pretrained controller.

\heading{Environment.}
We ran the experiments on the 12-core CPU of an Apple M4 Pro with 24\,GiB unified memory. We used Python 3.12.11, NumPy 2.5.5, SciPy 1.18.1, pandas 3.1.2, PyArrow 26.0.1, PyTorch 2.16.0 and Matplotlib 3.11.2. Physics uses Gymnasium 1.4.0, Gymnasium-Robotics 1.4.2 and MuJoCo 3.3.7. The raw robot tables occupy approximately 840\,MiB. The code fixes random seeds, limits numerical library threads and uses separate CPU workers. Network outputs and linear program solutions may differ slightly across numerical libraries.

\heading{Compute.}
The jobs shared a laptop. Timings exclude installation, downloads and exploratory work, for which we lack a reliable total.

\begin{center}
\begin{tabular}{@{}lrr@{}}
\toprule
Stage & Workers & Seconds\\
\midrule
Validate and project 3,345 retained episodes & 1 & 12\\
Fit and evaluate all robot models and pilots & 4 & 70\\
Generate original physics data, then fresh validation & 6 & 272 + 452\\
Fit push models and compute 28 comparisons & 1--4 & 42\\
Fit 20 new pilots, resample and check classifier & 1--3 & 77\\
Simulate the 24-group and offset studies & 6 & 1,093 + 879\\
Simulate the comparison-bit study & 8 & 1,184\\
Generate limited-access validation and reference data & 6 & 2,921\\
Score both controller studies and check the scores & 5 & 97\\
Fit and audit both cart-pole studies including checks & 1--5 & 66\\
Check power on nine artificial episode trees & 4 & 328\\
Collect reaching trajectories and train the controller & 8 & 1,734\\
Train the reaching candidate and pilot & 1 & 2 + 10\\
Integrate reaching trees for audits, controls and reference & 4, 5, 3 & 294 + 215 + 21\\
Recompute the ordinary FetchReach score in Appendix~\ref{app:reachpost} & 4 & 193\\
\bottomrule
\end{tabular}
\end{center}

\heading{Proof verification.}
All 14 theorems, five propositions, six lemmas and two corollaries in this paper are proved in full in Lean 4.37.1 \citep{lean4} using the mathlib library \citep{mathlib}. Results about general systems are formalized for any standard Borel space of starts, any finite tree, all measurable dynamics and policies, and audits that choose their inspections adaptively using their own randomness. No step is left unproved, and the only axioms are the three standard ones (propositional extensionality, choice and quotient soundness). Lean's kernel accepted exports of the 27 results with every library result they depend on. The separately written checker \texttt{nanoda} accepted the same exports. Lean's comparator confirmed that the results have exactly the statements in two files without proofs, one for the main text and one for the appendices.

The formal proofs establish the numbered statements and sometimes take a different route. The main differences are as follows.
\begin{itemize}
\item For the upper bounds in Theorem~\ref{th:mainrates} they use the scores of Algorithm~\ref{alg:bits} on a uniform grid, with margins from variance bounds instead of exponential ones.
\item For Theorem~\ref{th:smoothcost} they use another smooth family with smaller constants. For Proposition~\ref{pr:smooth} they use another smooth amplitude and prove the numbers in the statement.
\item For the precision in Theorem~\ref{th:sweep} they use Chebyshev's inequality in place of the product of scores.
\item For the fixed logging rule in Theorem~\ref{th:supportbudget} they use another family of questions than Appendix~\ref{app:fixedbits}.
\item For Theorem~\ref{th:compressed} they use explicit scores in place of a compactness argument.
\end{itemize}

\pa
Claims made in the text without a number are outside these proofs. Examples are the version of Theorem~\ref{th:sweep} for an indefinite stream and the construction with separated start regions in Appendix~\ref{app:separated}. The explicit constants in \eqref{eq:smoothwindow} and in our tables, and the software, also rest on the written proofs and numerical checks. An earlier set of 395 declarations checks finite parts of the argument, among them the corrections in Algorithm~\ref{alg:bits}, the transfer of a confidence bound through a finite partition, and the finite inequalities behind \eqref{eq:sharp-gap}, \eqref{eq:pathcap} and \eqref{eq:upper}.

\subsection{Data, impacts and disclosure}
The RW-RL intervention subset and parent release \citep{hil,rwrl} credit BodenAI, Boden Intelligence, Junpu Innovation Center and MINT Lab at Shanghai Jiao Tong University. Both data cards list \href{https://creativecommons.org/licenses/by/4.0/}{CC BY 4.0}. The projected records transform numeric measurements into windowed categorical data as described in Appendix~\ref{app:robot}. Our cart-pole task uses the classic control equations of Gymnasium with a custom starting distribution and two held commands. Gymnasium-Robotics is maintained by the Farama Foundation under the MIT license. The bundled Fetch model is based on Fetch Robotics assets adapted by OpenAI. MuJoCo is maintained by Google DeepMind under Apache 2.0. The reproduction files use installed packages and contain no copy of the robot meshes or simulator source.

An audit could help identify simulation failures before expensive evaluations. Inadequate follow-up is a potential harm if weak evidence of error is treated as proof of safety. Misreading behavior at a coarse resolution could also lead to unjustified conclusions about an operator. The analysis concerns recorded trajectories only. No new participants were recruited or contacted.

Language models assisted with study design, mathematical derivations, Lean proofs, experimental code, literature review and writing.

\pa
\newcommand{\answerYes}[1][]{\textcolor{blue}{[Yes] #1}}
\newcommand{\answerNo}[1][]{\textcolor{orange}{[No] #1}}
\newcommand{\answerNA}[1][]{\textcolor{gray}{[NA] #1}}
\pdfbookmark[0]{ICWM paper checklist}{icwmchecklist}
\phantomsection\label{nav:checklist}
\lfoot{\small\hyperref[nav:checklist]{ICWM paper checklist}}
\newcommand{\checktopic}[2]{\textbf{\leavevmode\pdfbookmark[1]{#1. #2}{check.#1}#2}}
\section*{ICWM Paper Checklist}
\begin{enumerate}

\item \checktopic{1}{Claims}
    \item[] Question: Do the main claims made in the abstract and introduction accurately reflect the paper's contributions and scope?
    \item[] Answer: \answerYes{}
    \item[] Justification: Sections~\ref{sec:setting}--\ref{sec:rates} specify the controller, starting protocols, data and power criterion. Sections~\ref{sec:cart} and~\ref{sec:discussion} describe task selection and the scope of the simulation results.

\item \checktopic{2}{Limitations}
    \item[] Question: Does the paper discuss the limitations of the work performed by the authors?
    \item[] Answer: \answerYes{}
    \item[] Justification: Section~\ref{sec:limits} states the main limitations. Section~\ref{sec:setting} discusses hidden information. Sections~\ref{sec:cart} and~\ref{sec:discussion} discuss selection and missed error. Appendices~\ref{app:dependence} and~\ref{app:context} cover episode dependence and limits on interpretation.

\pa
\item \checktopic{3}{Theory assumptions and proofs}
    \item[] Question: For each theoretical result, does the paper provide the full set of assumptions and a complete (and correct) proof?
    \item[] Answer: \answerYes{}
    \item[] Justification: Sections~\ref{sec:setting}--\ref{sec:rates} and Appendices~\ref{app:mixture}--\ref{app:compute} state the assumptions and give the proofs. All theorems, propositions, lemmas and corollaries are also formally verified in Lean. Appendix~\ref{app:repro} gives the scope of these checks.

    \item \checktopic{4}{Experimental result reproducibility}
    \item[] Question: Does the paper fully disclose all the information needed to reproduce the main experimental results of the paper to the extent that it affects the main claims and/or conclusions of the paper (regardless of whether the code and data are provided or not)?
    \item[] Answer: \answerYes{}
    \item[] Justification: Appendices~\ref{app:compute}--\ref{app:repro} specify the score construction, data source, simulation, evaluation and reproduction procedure.
    \item[] Guidelines:
    \begin{itemize}
        \item The answer NA means that the paper does not include experiments.
        \item If the paper includes experiments, a No answer to this question will not be perceived well by the reviewers: Making the paper reproducible is important, regardless of whether the code and data are provided or not.
        \item If the contribution is a dataset and/or model, the authors should describe the steps taken to make their results reproducible or verifiable. 
        \item Depending on the contribution, reproducibility can be accomplished in various ways. For example, if the contribution is a novel architecture, describing the architecture fully might suffice, or if the contribution is a specific model and empirical evaluation, it may be necessary to either make it possible for others to replicate the model with the same dataset, or provide access to the model. In general. releasing code and data is often one good way to accomplish this, but reproducibility can also be provided via detailed instructions for how to replicate the results, access to a hosted model (e.g., in the case of a large language model), releasing of a model checkpoint, or other means that are appropriate to the research performed.
        \item While ICWM does not require releasing code, the conference does require all submissions to provide some reasonable avenue for reproducibility, which may depend on the nature of the contribution. For example
        \begin{enumerate}
            \item If the contribution is primarily a new algorithm, the paper should make it clear how to reproduce that algorithm.
            \item If the contribution is primarily a new model architecture, the paper should describe the architecture clearly and fully.
            \item If the contribution is a new model (e.g., a large language model), then there should either be a way to access this model for reproducing the results or a way to reproduce the model (e.g., with an open-source dataset or instructions for how to construct the dataset).
            \item We recognize that reproducibility may be tricky in some cases, in which case authors are welcome to describe the particular way they provide for reproducibility. In the case of closed-source models, it may be that access to the model is limited in some way (e.g., to registered users), but it should be possible for other researchers to have some path to reproducing or verifying the results.
        \end{enumerate}
    \end{itemize}

\pa
\item \checktopic{5}{Open access to data and code}
    \item[] Question: Does the paper provide open access to the data and code, with sufficient instructions to faithfully reproduce the main experimental results, as described in supplemental material?
    \item[] Answer: \answerYes{}
    \item[] Justification: The \href{https://github.com/ay-bh/world-model-audit}{repository} provides the analysis code, Lean proofs and instructions. \href{https://github.com/ay-bh/world-model-audit/releases/tag/v1.0.0}{Release v1.0.0} includes the processed data, fitted parameters and reference tables.
    \item[] Guidelines:
    \begin{itemize}
        \item The answer NA means that paper does not include experiments requiring code.
        \item Please see the ICWM code and data submission guidelines (as published by the ICWM organizers) for more details.
        \item While we encourage the release of code and data, we understand that this might not be possible, so “No” is an acceptable answer. Papers cannot be rejected simply for not including code, unless this is central to the contribution (e.g., for a new open-source benchmark).
        \item The instructions should contain the exact command and environment needed to run to reproduce the results. See the ICWM code and data submission guidelines for more details.
        \item The authors should provide instructions on data access and preparation, including how to access the raw data, preprocessed data, intermediate data, and generated data, etc.
        \item The authors should provide scripts to reproduce all experimental results for the new proposed method and baselines. If only a subset of experiments are reproducible, they should state which ones are omitted from the script and why.
        \item Providing as much information as possible in supplemental material (appended to the paper) is recommended, but including URLs to data and code is permitted.
    \end{itemize}

\item \checktopic{6}{Experimental setting/details}
    \item[] Question: Does the paper specify all the training and test details (e.g., data splits, hyperparameters, how they were chosen, type of optimizer, etc.) necessary to understand the results?
    \item[] Answer: \answerYes{}
    \item[] Justification: Appendices~\ref{app:robotoverview}--\ref{app:refits} describe data splits, learning algorithms, fixed settings, pilot choices, comparisons and seeds.

\item \checktopic{7}{Experiment statistical significance}
    \item[] Question: Does the paper report error bars suitably and correctly defined or other appropriate information about the statistical significance of the experiments?
    \item[] Answer: \answerYes{}
    \item[] Justification: Appendices~\ref{app:compute}--\ref{app:refits} report the sampling units, confidence procedures, multiplicity correction and uncertainty for Monte Carlo comparisons. Descriptive archive quantities are labeled separately.

\item \checktopic{8}{Experiments compute resources}
    \item[] Question: For each experiment, does the paper provide sufficient information on the computer resources (type of compute workers, memory, time of execution) needed to reproduce the experiments?
    \item[] Answer: \answerYes{}
    \item[] Justification: Appendix~\ref{app:repro} gives hardware, memory, software, worker counts and approximate reproduction times. Additional historical development work was not metered.
    
\item \checktopic{9}{Code of ethics}
    \item[] Question: Does the research conducted in the paper conform, in every respect, with the ICWM Code of Ethics (as published by the ICWM organizers)?
    \item[] Answer: \answerNA{}
    \item[] Justification: We have not reviewed a separate ICWM Code of Ethics. Appendix~\ref{app:repro} describes data use and potential harms.
    \item[] Guidelines:
    \begin{itemize}
        \item The answer NA means that the authors have not reviewed the ICWM Code of Ethics.
        \item If the authors answer No, they should explain the special circumstances that require a deviation from the Code of Ethics.
    \end{itemize}

\item \checktopic{10}{Broader impacts}
    \item[] Question: Does the paper discuss both potential positive societal impacts and negative societal impacts of the work performed?
    \item[] Answer: \answerYes{}
    \item[] Justification: Appendix~\ref{app:repro} discusses simulation failures, potential misuse of inconclusive bounds as assurances and risks of drawing conclusions about operators.
    
\item \checktopic{11}{Safeguards}
    \item[] Question: Does the paper describe safeguards that have been put in place for responsible release of data or models that have a high risk for misuse (e.g., pretrained language models, image generators, or scraped datasets)?
    \item[] Answer: \answerNA{}
    \item[] Justification: The work introduces statistical tests and analysis code for robot and simulated control trajectories. It does not release a controller for hardware deployment, personal media or a general-purpose generative model.

\item \checktopic{12}{Licenses for existing assets}
    \item[] Question: Are the creators or original owners of assets (e.g., code, data, models), used in the paper, properly credited and are the license and terms of use explicitly mentioned and properly respected?
    \item[] Answer: \answerYes{}
    \item[] Justification: Appendix~\ref{app:repro} and the references credit the source datasets and simulation tools, name the applicable licenses and describe the transformations. The simulation dependencies are installed separately.
    \item[] Guidelines:
    \begin{itemize}
        \item The answer NA means that the paper does not use existing assets.
        \item The authors should cite the original paper that produced the code package or dataset.
        \item The authors should state which version of the asset is used and, if possible, include a URL.
        \item The name of the license (e.g., CC-BY 4.0) should be included for each asset.
        \item For scraped data from a particular source (e.g., website), the copyright and terms of service of that source should be provided.
        \item If assets are released, the license, copyright information, and terms of use in the package should be provided. For popular datasets, \nolinkurl{paperswithcode.com/datasets} has curated licenses for some datasets. Their licensing guide can help determine the license of a dataset.
        \item For existing datasets that are re-packaged, both the original license and the license of the derived asset (if it has changed) should be provided.
        \item If this information is not available online, the authors are encouraged to reach out to the asset's creators.
    \end{itemize}

\pa
\item \checktopic{13}{New assets}
    \item[] Question: Are new assets introduced in the paper well documented and is the documentation provided alongside the assets?
    \item[] Answer: \answerYes{}
    \item[] Justification: The \href{https://github.com/ay-bh/world-model-audit}{repository} documents the commands, dependencies, data sources and licenses. Appendices~\ref{app:robot}--\ref{app:repro} describe the data transformations, simulations and limitations.
    \item[] Guidelines:
    \begin{itemize}
        \item The answer NA means that the paper does not release new assets.
        \item Researchers should communicate the details of the dataset/code/model as part of their submissions via structured templates. This includes details about training, license, limitations, etc. 
        \item The paper should discuss whether and how consent was obtained from people whose asset is used.
    \end{itemize}

\item \checktopic{14}{Crowdsourcing and research with human subjects}
    \item[] Question: For crowdsourcing experiments and research with human subjects, does the paper include the full text of instructions given to participants and screenshots, if applicable, as well as details about compensation (if any)? 
    \item[] Answer: \answerNA{}
    \item[] Justification: No participants were recruited or given instructions. This is a secondary analysis of published numerical robot telemetry and simulated tasks.
    \item[] Guidelines:
    \begin{itemize}
        \item The answer NA means that the paper does not involve crowdsourcing nor research with human subjects.
        \item Including this information in the supplemental material is fine, but if the main contribution of the paper involves human subjects, then as much detail as possible should be included in the main paper. 
        \item According to the ICWM Code of Ethics, workers involved in data collection, curation, or other labor should be paid at least the minimum wage in the country of the data collector. 
    \end{itemize}

\pa
\item \checktopic{15}{Institutional review board (IRB) approvals or equivalent for research with human subjects}
    \item[] Question: Does the paper describe potential risks incurred by study participants, whether such risks were disclosed to the subjects, and whether Institutional Review Board (IRB) approvals (or an equivalent approval/review based on the requirements of your country or institution) were obtained?
    \item[] Answer: \answerNA{}
    \item[] Justification: There was no new human-subject intervention or interaction. Appendix~\ref{app:repro} describes the use of existing measurements and the risks of overinterpreting them.
    \item[] Guidelines:
    \begin{itemize}
        \item The answer NA means that the paper does not involve crowdsourcing nor research with human subjects.
        \item Depending on the country in which research is conducted, IRB approval (or equivalent) may be required for any human subjects research. If you obtained IRB approval, you should clearly state this in the paper. 
        \item We recognize that the procedures for this may vary significantly between institutions and locations, and we expect authors to adhere to the ICWM Code of Ethics and the guidelines for their institution. 
    \end{itemize}

\end{enumerate}

\end{document}